\documentclass[11pt]{article}
\usepackage[margin=1in]{geometry}
\usepackage{graphicx}
\usepackage{amsmath,amssymb,amsthm,mathtools,bm}
\usepackage{booktabs,array,longtable}
\usepackage[dvipsnames]{xcolor}
\usepackage[round,authoryear]{natbib}
\usepackage{enumitem}
\usepackage{aliascnt}
\usepackage{pgfplots}
\pgfplotsset{compat=1.18}
\usepgfplotslibrary{groupplots}
\usepackage[colorlinks=true,linkcolor=blue!50!black,citecolor=blue!50!black,urlcolor=blue!50!black]{hyperref}
\usepackage[capitalise]{cleveref}
\crefname{fact}{Fact}{Facts}\crefname{example}{Example}{Examples}\Crefname{example}{Example}{Examples}\Crefname{fact}{Fact}{Facts}
\crefname{assumption}{Assumption}{Assumptions}\Crefname{assumption}{Assumption}{Assumptions}

\newtheorem{theorem}{Theorem}[section]
\newcommand{\sharedthm}[2]{\newaliascnt{#1}{theorem}\newtheorem{#1}[#1]{#2}\aliascntresetthe{#1}}
\sharedthm{proposition}{Proposition}
\sharedthm{lemma}{Lemma}
\sharedthm{corollary}{Corollary}
\theoremstyle{definition}
\sharedthm{definition}{Definition}
\sharedthm{assumption}{Assumption}
\sharedthm{fact}{Fact}
\sharedthm{example}{Example}
\theoremstyle{remark}
\sharedthm{remark}{Remark}

\newcommand{\R}{\mathbb{R}}
\newcommand{\E}{\mathbb{E}}
\newcommand{\Var}{\operatorname{Var}}
\newcommand{\tr}{\operatorname{tr}}
\newcommand{\sym}{\operatorname{sym}}
\newcommand{\Sylv}{\operatorname{Sylv}}
\newcommand{\cS}{\mathcal{S}}
\newcommand{\cG}{\mathcal{G}}
\newcommand{\cR}{\mathcal{R}}
\newcommand{\cX}{\mathcal{X}}
\newcommand{\cA}{\mathcal{A}}
\newcommand{\cT}{\mathcal{T}}
\newcommand{\cP}{\mathcal{P}}
\newcommand{\cY}{\mathcal{Y}}

\newcommand{\eps}{\varepsilon}
\newcommand{\minus}{\mathrm{min}}
\newcommand{\plus}{\mathrm{max}}
\newcommand{\Op}{O_{\mathbb{P}}}
\newcommand{\ip}[2]{\langle #1,#2\rangle}
\newcommand{\norm}[1]{\lVert #1\rVert}
\newcommand{\eqdef}{\overset{\mathrm{def}}{=}}
\newcommand{\nwl}{\nonumber \\}

\title{A Frozen Gaussian Comparison for High-Dimensional Training Dynamics}
\author{David Bosch \\ \texttt{\href{mailto:david@davidbosch.net}{David@davidbosch.net}}}
\date{December 2026}

\begin{document}
\maketitle

\begin{abstract}
Gradient-based training on a Gaussian design is described, in the proportional limit, by dynamical mean-field theory (DMFT). We prove DMFT, with rates, by a single Gaussian comparison applied to the whole trajectory. The trajectory of gradient flow or gradient descent is written as the saddle point of one variational problem in time, $\Omega(L,R)=\tr(L^\top XR)+f(L,R)$, in which the data matrix $X$ enters only through a bilinear term, $L$ and $R$ are matrices with $k$ columns (the time-discretised fields), and $f$ is row-separable. For convex losses this is the Brezis--Ekeland--Nayroles (BEN) principle, and for arbitrary smooth losses it is the causal Martin--Siggia--Rose (MSR) action.

We interpolate between this problem and an explicitly decoupled one along a \emph{frozen} path. The Gaussian auxiliary
process is linear, with covariance fixed at the deterministic DMFT correlations, and the self-consistent responses enter as an explicit quadratic Onsager term. Along this path the Hessian has no low-rank part, and under a min/max pairing condition the problem is strongly convex--concave for every realisation of $X$. Exact Gaussian integration-by-parts identities, closed by a Gr\"onwall argument, show that the correlation and response functions stay within $O(n^{-1/2})$ of their DMFT values along the whole path.

We obtain the following consequences. Correlations, responses, the value and the empirical law of single-coordinate trajectories converge, and the DMFT fixed point exists and is unique. Observables that do not involve $X$ transfer from the decoupled to the original problem, with $W_2$ convergence of trajectory laws and propagation of chaos. These results hold for gradient descent and stochastic gradient descent with arbitrary smooth non-convex losses at a fixed horizon, where causality replaces convexity. Under a stability condition that can be checked on the DMFT at one finite time, the limits $n\to\infty$ and $T\to\infty$ commute, and the DMFT describes the minimiser that gradient descent selects. For convex losses and regularisers, a uniform-in-$n$ Galerkin estimate gives continuous time. Numerical experiments confirm the identities, the rates, and the necessity of the assumptions on the
observables. Every theorem, lemma, proposition and corollary of the paper is formalised in Lean~4.
\end{abstract}

\tableofcontents

\section{Introduction}\label{sec:intro}

Consider training a model by gradient descent on $n$ samples in dimension $p$, with a Gaussian data matrix. In the \emph{proportional limit}, where $n,p\to\infty$ with $n/p\to\alpha$, the training dynamics are described by dynamical mean-field theory (DMFT). DMFT makes the following claim. Follow one coordinate $w_j$ ($j \leq p$) of the weight vector during training, giving a path $t\mapsto w_j(t)$. The empirical law of these $p$ paths converges to the law of a single effective one-dimensional process. This process is driven by a Gaussian field and by a memory term. The covariance of the field is the \emph{correlation function}, and the memory term is built from the \emph{response function}. Both solve a closed system of self-consistent equations \citep{sompolinsky1981,sompolinsky1982,benarous1995,celentano2021}.

The analogous description for static convex problems, the exact asymptotics of an M-estimator, is often obtained by means of the convex Gaussian min--max theorem (CGMT) \citep{gordon1985,gordon1988,stojnic2013,thrampoulidis2015,thrampoulidis2018}. The CGMT compares a min--max problem that is bilinear with respect to a Gaussian matrix with a simpler auxiliary problem, driven by two independent Gaussian vectors. This paper develops a Gaussian comparison of the same kind for whole training trajectories, and uses it to prove DMFT with rates.

\paragraph{Trajectories as saddle points.} Our starting point is that a training trajectory on a random design is itself the saddle point of a variational problem in time. In this problem the data matrix $X$ appears in a single bilinear term. There are two ways to obtain such a problem.
\begin{itemize}[nosep]
\item \emph{Convex losses: the BEN principle.} Let $\Phi$ be a convex training objective (i.e. loss plus regulariser), and consider gradient flow $w'=-\nabla\Phi(w)$ on a time interval $[0,T]$, with $w(0)=0$ and $w'=dw/dt$. Let $\Phi^*$ be the convex conjugate of $\Phi$. The Brezis--Ekeland--Nayroles (BEN) principle \citep{brezis1976a,brezis1976b,nayroles1976} states that
\[
\int_0^T\big[\Phi(w)+\Phi^*(-w')\big]\,dt+\tfrac12|w(T)|^2\ \ge\ 0
\]
for every path $w$ with $w(0)=0$, with equality exactly on the gradient-flow path. As such, the trajectory is the minimiser of this functional. The data enters $\Phi$ through the loss of the predictions $Xw$. Writing the loss through its convex conjugate (``dualising'' it) introduces dual paths $v_1,v_2\in\R^n$, one value per sample, and a second path $\rho\in\R^p$. This turns the functional into a saddle problem in which $X$ appears only through $v_1^\top Xw+v_2^\top X\rho$ (\cref{sec:ben}).
\item \emph{Smooth losses: the MSR action.} For gradient descent with an arbitrary smooth, possibly non-convex, loss, the Martin--Siggia--Rose (MSR) action \citep{msr1973,janssen1976,dedominicis1978} plays the same role (\cref{sec:msr}). It attaches a dual variable to each update equation. The stationary point of the action is the trajectory.
\end{itemize}
After time is discretised, either by taking discrete steps or by a Galerkin projection (an expansion of each path in a basis of polynomials in time), both problems take the form
\begin{equation}\label{eq:intro-omega}
\Omega(L,R)=\tr(L^\top XR)+f(L,R),\qquad L\in\R^{n\times k},\quad R\in\R^{p\times k}.
\end{equation}
Here $f$ is a sum of independent terms, one for each row of $L$ and one for each row of $R$, and $k$ is twice the number of time degrees of freedom (one primal and one dual column for each). The rows of $R$ are the discretised single-coordinate trajectories and their conjugate fields. The rows of $L$ are residual-type fields, one per sample. Two kinds of $k\times k$ matrices summarise the saddle point:
\begin{itemize}[nosep]
\item the Gram matrices $\Gamma_L=L^\top L/n$ and $\Gamma_R=R^\top R/p$, which are the empirical correlation functions;
\item the normalised partial traces of the inverse Hessian, which are the empirical response functions (\cref{def:ops}).
\end{itemize}
A Gaussian comparison for \eqref{eq:intro-omega} that controls both is therefore a proof of DMFT.

\paragraph{Why not the matrix Gordon process.} The natural auxiliary process is the matrix analogue of Gordon's,
\[
\Psi_{\rm old}=p^{-1/2}\big[\tr(g^\top R|L|)+\tr(h^\top L|R|)\big],\qquad |L|=(L^\top L)^{1/2},\quad |R|=(R^\top R)^{1/2},
\]
with $g\in\R^{p\times k}$ and $h\in\R^{n\times k}$ standard Gaussian. Two difficulties arise. First, for $k>1$ the matrix form of the comparison with $\Psi_{\rm old}$ is known only as an equality of expected optimal values, under strict convexity--concavity \citep[Cor.~1]{bosch2025}. It does not give the probabilistic two-sided statement, and it does not apply to the non-convex problems we need (\cref{sec:nonconvex}). Second, consider an interpolation between $\Omega$ and $\Psi_{\rm old}+f$. Its Hessian is the sum of a Kronecker (``bulk'') part and a low-rank part, which comes from the second derivatives of $|L|$ and $|R|$. To control this Hessian uniformly along the path one needs the invertibility of a capacitance matrix with no simple structure (\cref{rem:capacitance}). One also needs to localise the stationary points and to bound the spectral edge of $X$.

\paragraph{The frozen path.} We avoid both difficulties by \emph{freezing} the order parameters at their deterministic DMFT values. The auxiliary process is then linear in $(L,R)$:
\[
\Psi_Q=\sqrt\alpha\tr(g^\top R\hat A)+\tr(h^\top L\hat B),\qquad \hat A^2=Q_L,\quad \hat B^2=Q_R,
\]
where $Q_L,Q_R$ are the $k\times k$ DMFT correlation matrices. Gordon's process produces the reaction of the environment implicitly, through its dependence on $|L|$ and $|R|$. We put this reaction in by hand, as the quadratic Onsager term $(1-s)[\tr(LS_LL^\top)+\tr(RS_RR^\top)]$. Here $S_L$ and $S_R$ equal $-\frac12$ times the DMFT responses (times $\alpha$ for $S_R$). This is the analogue of the reaction term in the Thouless--Anderson--Palmer (TAP) equations of spin glasses \citep{tap1977,mezard1987}. For $s\in[0,1]$, we study the interpolation,
\[
\Omega_s=\sqrt s\tr(L^\top XR)+\sqrt{1-s}\,\Psi_Q+f+(1-s)\mathsf S
\]
(\cref{def:frozen}). At $s=1$ it is the original problem. It has three properties.
\begin{itemize}[nosep]
\item At $s=0$ there is no $X$, and the rows of the saddle point are \emph{exactly} independent copies of the DMFT single-row problems.
\item The Hessian is $\sqrt s\,\cX+\nabla^2f+(1-s)\cS_0$, with no low-rank part. Assume a min/max pairing condition, and a sign pattern of $S$ that the fixed-point map preserves automatically. Then the problem is $\mu$-strongly convex--concave for every $s$ and every realisation of $X$ (\cref{thm:blockdef}). No bound on $\norm X$ is needed.
\item The $s$-derivatives of the value, of any observable and of the responses are given by exact Gaussian integration-by-parts identities (\cref{sec:ibp}). All zeroth-order terms cancel. What remains is linear in the response deviation or in the Gram deviation, or is an explicit ``crossing'' term of size $O(n^{-1/2})$. A Gr\"onwall argument, started from the exactly decoupled point $s=0$, closes the estimate.
\end{itemize}
So the comparison is not a probabilistic min--max inequality but an exact identity. It controls responses as well as correlations, at the rate $n^{-1/2}$.

\paragraph{Contributions.}
\begin{enumerate}[label=(\arabic*),nosep]
\item \emph{Frozen comparison} (\cref{thm:main,cor:rowlaw}). Consider row-separable, strongly convex--concave problems with a min/max pairing. Along the whole path, the Gram matrices and responses are $O(n^{-1/2})$-close to their decoupled values. The value satisfies $\E V(1)=\E V(0)+n\,c_\star+O(1)$ with an explicit constant $c_\star$. The empirical row law of the original saddle point converges to the law of the decoupled row problem. Under the same assumptions the DMFT fixed point exists (\cref{prop:fp-exist}), and the comparison itself shows that it is unique (\cref{cor:fp-unique}).
\item \emph{Observables} (\cref{thm:obs,cor:obs-smooth,thm:obs-w2,cor:chaos}). Expectations of observables that do not involve $X$ transfer from the decoupled to the original problem. The error is at most $C(M_1+\sqrt n\,M_2)$, in terms of the sizes $M_1,M_2$ of the observable's first two derivatives. Empirical trajectory laws converge in $W_2$ under continuity and quadratic growth only. Single coordinates and propagation of chaos follow. The restriction to observables that do not involve $X$ cannot be dropped
(\cref{rem:necessity}).
\item \emph{Non-convex gradient descent} (\cref{thm:nonconvex}). The causal MSR action has a unique stationary point along the whole path, without any convexity. So the frozen comparison, and hence DMFT with rates and the observable statements, holds for arbitrary smooth non-convex losses and regularisers at a fixed horizon. The same holds for stochastic gradient descent (\cref{thm:sgd}). There the data seen at each step are $\mathsf B_t\odot X$, with a rank-one $0/1$ mask $\mathsf B_t=\mathsf s_t\mathsf c_t^\top$ (minibatches, random feature subsets, or both). The masks are absorbed into the row functions as discrete row inputs (\cref{lem:mask}).
\item \emph{Long times} (\cref{thm:longtime,lem:gedge,prop:Scrit}). Under a local stability hypothesis, gradient descent is controlled uniformly in time, and the limits $n\to\infty$ and $T\to\infty$ commute. The minimiser that gradient descent selects is described coordinate by coordinate by the $T\to\infty$ limit of the DMFT. The hypothesis follows from a criterion that can be checked on the DMFT at one finite time. It is obtained by applying Gordon's inequality to the Hessian.
\item \emph{Convex losses in continuous time.} For smooth strongly convex losses the BEN principle gives an encoding that satisfies the strong convexity--concavity condition. Continuous time then follows from a Galerkin estimate that is uniform in $n$ (\cref{lem:galerkin,thm:ben-ct}). Ridge regression is a special case (\cref{rem:ridge-noreg}). General convex separable regularisers are covered, and so, for gradient flow, are merely convex smooth losses and regularisers (\cref{thm:reg,thm:convex}).
\end{enumerate}
Two further results are in the appendices. First, the value also equals that of the classical Gordon auxiliary problem, under $Q\succ0$ and a finite-dimensional non-degeneracy condition (\cref{prop:gordon}). Second, an exactly solvable regularised ridge action, in which an SVD reduction and the Marchenko--Pastur law apply, gives an independent check of \cref{thm:main} (\cref{sec:ridge}).

\paragraph{Formal verification.} The results of this paper are checked in Lean~4 \citep{deMoura2021Lean4} with Mathlib \citep{mathlib2020}. Every theorem, lemma, proposition and corollary is formalised. Only facts cited from the literature and the remarks are not. A map from the results of this paper to the Lean files is in the accompanying repository.\footnote{\url{https://github.com/DBosch0/Gaussian-Comparison-Formalization}.}

\paragraph{Organisation.} \Cref{sec:lit} discusses related work. \Cref{sec:setting} introduces the notation and the class of problems, with two steps of gradient descent as a running example (\cref{ex:gd2}). \Cref{sec:fixed} defines the decoupled row problems and the DMFT fixed point. \Cref{sec:frozen} defines the frozen path and states the main results, and \cref{sec:proofidea} gives the exact identities and the proof of the main theorem. \Cref{sec:nonconvex} applies the comparison to gradient descent and stochastic gradient descent without convexity, and \cref{sec:longtime} to long times. \Cref{sec:ben,sec:convex} treat convex losses in continuous time and merely convex problems. \Cref{sec:discussion} reports the numerical verification and discusses the assumptions, and \cref{sec:conclusion} concludes. The appendices contain the remaining proofs and estimates, the relation to the Gordon auxiliary problem (\cref{sec:gordon}), the exactly solvable ridge cross-check (\cref{sec:ridge}), further numerical results and a list of scripts.

\section{Related work}\label{sec:lit}

\paragraph{Gaussian comparison and the CGMT.} Gordon's min--max comparison \citep{gordon1985,gordon1988} goes back to Slepian's lemma \citep{slepian1962}. It compares a bilinear Gaussian min--max problem with an auxiliary problem driven by two Gaussian vectors. Its convex form, the CGMT \citep{stojnic2013,thrampoulidis2015,thrampoulidis2018}, adds the reverse inequality under convexity--concavity on compact convex sets. It has become the standard tool for exact asymptotics of convex M-estimators \citep{salehi2019,miolane2021}. Problems with several weight vectors are usually reduced to Gordon's theorem by working with norms or low-dimensional projections \citep{thrampoulidis2020multiclass}, or are treated by AMP instead, as in \citet{loureiro2021}, where convex Gaussian comparison does not apply directly. Recent work extends the pair of comparison processes itself: to rows that are independent but not identically distributed \citep{akhtiamov2025}, and to repeated features \citep{bosch2025}; the latter includes a matrix (trace) form with $k$ columns, as an equality in expectation. These comparison theorems all use the norm-based auxiliary process $\Psi_{\rm old}$ of \cref{sec:gordon}, and their two-sided statements need convexity.

Here the variables are matrices with $k$ columns coupled through a full Gram matrix, which is the situation of a time-discretised trajectory. Our comparison is not a probabilistic min--max inequality. It is an exact integration-by-parts identity along the frozen path (\cref{sec:ibp}), closed by Gr\"onwall's inequality. This gives $O(n^{-1/2})$ control of Gram matrices \emph{and} responses, and a transfer statement for observables (\cref{sec:observables}). The probabilistic CGMT does not give these directly. The auxiliary process with frozen $Q^{1/2}$ and an explicit Onsager term plays the role of the TAP reaction term \citep{tap1977,mezard1987}. Dropping the dependence on $|L|,|R|$ removes the low-rank part of the Hessian (\cref{rem:capacitance}). The classical Gordon form is recovered afterwards (\cref{prop:gordon}). Universality in the distribution of $X$ \citep{hanshen2023,montanari2022universality,hulu2023} is not addressed.

\paragraph{DMFT.} The dynamical mean-field equations go back to the MSR formalism \citep{msr1973,janssen1976,dedominicis1978} and to \citet{sompolinsky1981,sompolinsky1982}. In learning they were derived for the perceptron and for SGD on Gaussian mixtures \citep{agoritsas2018,mignacco2020}. Rigorous proofs use several routes:
\begin{itemize}[nosep]
\item large deviations for Langevin spin-glass dynamics \citep{benarous1995,benarous2006};
\item AMP and state evolution \citep{donoho2009,bayati2011,bolthausen2014,javanmard2013}, through the class of general first-order methods \citep{celentano2020gfom,celentano2021,gerbelot2024};
\item a dynamical cavity method \citep{dandi2026};
\item a leave-$k$-out state evolution with entrywise control and universality \citep{han2024entrywise}, applied to gradient descent in \citet{hanxu2024};
\item propagation of chaos for adaptive Langevin dynamics \citep{fan2025chaos}.
\end{itemize}
For linear models the dynamics are explicit \citep{ali2019,paquette2021}; this is the ridge cross-check of \cref{sec:ridge}. \Cref{thm:nonconvex} recovers the fixed-horizon DMFT for smooth non-convex gradient descent. What is new is the route: a single Gaussian comparison for the trajectory, written as one saddle point in time, in which causality of the MSR action replaces convexity (\cref{lem:causal}). For convex losses, the BEN form gives a genuinely variational statement in continuous time (\cref{thm:ben-ct}). The Brezis--Ekeland--Nayroles principle \citep{brezis1976a,brezis1976b,nayroles1976,ghoussoub2009,stefanelli2008} is classical in the analysis of evolution equations. We are not aware of earlier uses of it for learning dynamics with random design.

\paragraph{Gaussian comparison for algorithms.} Gordon's inequality has been applied to iterative algorithms one step at a time. In \citet{chandrasekher2023} each iteration is a convex program, and fresh samples are used at each iteration (sample splitting). In \citet{celentano2025beyond} a sequential Gordon inequality is combined with Bolthausen's conditioning, for algorithms that mix first-order and saddle-point updates. Closest in spirit is \citet{panahi2026}. It proves a comparison lemma for zeros of $\R^N$-valued Gaussian processes by the route used here: interpolation, the implicit function theorem and Gaussian integration by parts. It applies this lemma to $L$ steps of general differentiable first-order procedures with Lipschitz updates on Gaussian-mixture data, a broader algorithmic and data setting than ours. The two approaches differ in the auxiliary process and in what is proved.
\begin{itemize}
\item \emph{Auxiliary process.} In \citet{panahi2026} it is built from Cholesky-type factors of the overlaps of the trajectory itself. So it is defined implicitly, like the Gordon process $\Psi_{\rm old}$ of \cref{sec:gordon}. Here it is frozen at the deterministic fixed point $Q$, and the Onsager term is explicit.
\item \emph{Type of comparison.} There, exact equality in law is obtained for an original process regularised by auxiliary noise $\sigma>0$. This works by matching second moments and a mixed Jacobian--process moment, which plays the role of our Onsager term. The DMFT limit $\sigma\to0$ is then derived under an assumption of existence and concentration of the DMFT solution, with a sketched proof and no rate. An exact finite-$n$ formula at $\sigma=0$ is stated as a conjecture, via analytic continuation.
\item \emph{What is proved here.} Existence of the fixed point (\cref{prop:fp-exist}). $O(n^{-1/2})$ rates for Gram matrices, responses and observables along the whole path. Continuous time (BEN) and long times, neither of which is treated there.
\end{itemize}

\paragraph{Long times.} In mean-field glassy dynamics the limits $n\to\infty$ and $T\to\infty$ generically do not commute \citep{cugliandolo1993,benarous2006}. Differential inequalities for one-time observables (``bounding flows'') control spherical spin-glass dynamics on time scales of order one \citep{benarous2020bounding}. For adaptive Langevin dynamics whose posterior satisfies a log-Sobolev inequality, \citet{fan2025rs} show that the DMFT trajectory converges, on a time horizon that does not depend on the dimension, to an equilibrium described by replica-symmetric fixed-point equations. For non-convex gradient descent in single-index models with large aspect ratio, \citet{han2025longtime} tracks the full trajectory until convergence. \Cref{thm:longtime} is of a different type. It holds for every $\alpha\ge1$ under a local strong-convexity hypothesis, which \cref{prop:Scrit} reduces to a worst-case Gordon bound for the Hessian, evaluated on the DMFT at one finite time. Removing the worst case would need leave-one-out control \citep{elkaroui2018,ma2020,han2024entrywise}.

\paragraph{Spin glasses and static problems.} The frozen path is close in spirit to Guerra's interpolation \citep{guerra2002,guerra2003}. In \citet{guerra2002} the system is interpolated against two independent subsystems, which gives the thermodynamic limit. In \citet{guerra2003} the interaction is interpolated against a Gaussian field whose covariance is fixed at a candidate (Parisi, replica-symmetry-breaking) order parameter. Here the order parameters are matrices indexed by time, the reaction term is fixed at the responses, and the remainder is controlled by Gr\"onwall's inequality rather than by its sign. Static non-convex min--max problems have multiple optimisers. These force a nested (Ruelle cascade) version of the interpolation, and the overlap structure of spin glasses enters; see the companion paper \citep{companion}.

\section{Setting and notation}\label{sec:setting}

This section fixes the notation, states the class of problems we treat (\cref{ass:main}), and shows on a small example
how a training trajectory fits into this class (\cref{ex:gd2}).

\subsection{Dimensions, data, variables}
Let $p\to\infty$ with $n=\alpha p$ for a fixed $\alpha>0$\footnote{If $\alpha p$ is not an integer, read $n/p=\alpha+O(1/p)$. The exact identities then carry $n/p$ in place of
$\alpha$ in $\cS$ and in \cref{lem:structure}(ii). The extra terms $(n/p-\alpha)\chi_L$ and $(n/p-\alpha)\Gamma_L$ on the $R$-blocks
have norm $O(1/n)$, which is smaller than every error term below, so they change no result or rate.}. The data matrix $X\in\R^{n\times p}$ has i.i.d.\ $\mathcal N(0,1/p)$
entries. Fix an integer $k$, the
number of columns of the unknowns. In the applications $k=2K$, where $K$ is the number of time degrees of freedom (time steps,
or Galerkin modes in time). Each time degree of freedom carries one primal and one dual column. The unknowns are two matrices,
\[
L\in\R^{n\times k}\ \text{with rows }\ell_1,\dots,\ell_n\in\R^k,\qquad R\in\R^{p\times k}\ \text{with rows }\rho_1,\dots,\rho_p\in\R^k.
\]
There is one row of $L$ per sample and one row of $R$ per coordinate of the weights.

\paragraph{Vectorisation and blocks.} We stack all rows into one long vector,
\[
x=(\ell_1,\dots,\ell_n,\rho_1,\dots,\rho_p)\in\R^d,\qquad d=(n+p)k .
\]
So $x$ consists of $n+p$ blocks of length $k$. We call these blocks $L_1,\dots,L_n,R_1,\dots,R_p$. For a vector $z\in\R^d$
we write $z_{L_i},z_{R_j}\in\R^k$ for its blocks. For $x$ itself, $x_{L_i}=\ell_i$ and $x_{R_j}=\rho_j$. For a matrix
$A\in\R^{d\times d}$ we write $A_{L_iL_{i'}}$, $A_{L_iR_j}$, $A_{R_jL_i}$ and $A_{R_jR_{j'}}$ for its $k\times k$ blocks. For example,
$A_{L_iR_j}$ has its rows in block $L_i$ and its columns in block $R_j$. A matrix is \emph{row-block-diagonal} if only its
blocks $A_{L_iL_i}$ and $A_{R_jR_j}$ can be non-zero.

Let $e_{L_i},e_{R_j}\in\R^{n+p}$ denote the standard basis vectors that pick out block $L_i$ or $R_j$, and let $\otimes$ be the
Kronecker product. Then $e_{L_i}\otimes a\in\R^d$, for $a\in\R^k$, is the vector with $a$ in block $L_i$ and zeros elsewhere.
For square matrices $A$ and $B$ we write $A\oplus B=\begin{psmallmatrix}A&0\\0&B\end{psmallmatrix}$ for the
\emph{direct sum} (block-diagonal matrix). So $I_n\otimes M\oplus I_p\otimes M'$ is the
$d\times d$ row-block-diagonal matrix with blocks $M$ on every $L_i$ and $M'$ on every $R_j$.

\paragraph{Norms.} $\norm{\cdot}$ is the Euclidean norm of a vector and the operator norm of a matrix. $\norm{\cdot}_F$ is the
Frobenius norm and $\norm{\cdot}_*$ the trace norm (i.e. the sum of the singular values).

\subsection{The bilinear form and associated operators}
The data enter the problems only through the bilinear form $\tr(L^\top XR)=\sum_{i,j}X_{ij}\,\ell_i^\top\rho_j$. We write it as a
quadratic form in $x$. For $i\le n$ and $j\le p$ let $E_{ij}\in\R^{d\times d}$ be the symmetric matrix with $I_k$ in the blocks
$(L_i,R_j)$ and $(R_j,L_i)$, and zeros elsewhere. Let $\cX \eqdef \sum_{ij}X_{ij}E_{ij}$. This is the $d\times d$ symmetric
matrix whose $(L_i,R_j)$ block is $X_{ij}I_k$ and whose row-diagonal blocks vanish. Then
\begin{equation}\label{eq:Z}
Z(x) \eqdef \tr(L^\top XR)=\tfrac12 x^\top\cX x,\qquad \cX x=(XR,\,X^\top L),\qquad
E_{ij}x=e_{L_i}\otimes\rho_j+e_{R_j}\otimes\ell_i .
\end{equation}
Here $\cX x=(XR,X^\top L)$ means that the $L$-blocks of $\cX x$ are the rows of the $n\times k$ matrix $XR$, and its $R$-blocks are the
rows of the $p\times k$ matrix $X^\top L$.

\begin{definition}[Self-energy map, Gram and response matrices]\label{def:ops}
\leavevmode
\begin{enumerate}[label=(\alph*),nosep]
\item \emph{Self-energy map.} For $A\in\R^{d\times d}$ let
\[
\cS[A] \eqdef \frac1p\sum_{i\le n,\,j\le p}E_{ij}AE_{ij}\ \in\R^{d\times d}.
\]
\item \emph{Gram matrices.} For $x\in\R^d$ let
\[
\Gamma_L(x)\eqdef\tfrac1n L^\top L=\tfrac1n\textstyle\sum_i\ell_i\ell_i^\top,\qquad \Gamma_R(x)\eqdef\tfrac1p R^\top R=\tfrac1p\sum_j\rho_j\rho_j^\top .
\]
\item \emph{Normalised partial traces.} For $A\in\R^{d\times d}$ let
\[
\chi_L(A)\eqdef\tfrac1n\textstyle\sum_i A_{L_iL_i},\qquad \chi_R(A)\eqdef\tfrac1p\sum_j A_{R_jR_j},
\]
the averages of the diagonal $k\times k$ blocks of $A$ over the $L$-rows and over the $R$-rows.
\item For $x\in\R^d$ let $W(x) \eqdef p^{-1}\sum_{ij}(E_{ij}x)(E_{ij}x)^\top\in\R^{d\times d}$.
\item For a pair $Q=(Q_L,Q_R)$ of $k\times k$ matrices let $\cG(Q) \eqdef I_n\otimes Q_R\,\oplus\,I_p\otimes \alpha Q_L\in\R^{d\times d}$.
\end{enumerate}
The matrices $\Gamma_L,\Gamma_R,\chi_L(A),\chi_R(A)$ are all $k\times k$. We write $\Gamma=(\Gamma_L,\Gamma_R)$ and
$\chi(A)=(\chi_L(A),\chi_R(A))$.
\end{definition}

\noindent These objects have a simple meaning. Let $X'$ be an independent copy of $X$ and $\cX'$ the matrix built from it. Its
entries are independent with variance $1/p$, so
\[
\E_{X'}[\cX'A\cX']=\sum_{ij,i'j'}\E[X'_{ij}X'_{i'j'}]\,E_{ij}AE_{i'j'}=\frac1p\sum_{ij}E_{ij}AE_{ij}=\cS[A].
\]
So $\cS[A]$ is the average of $\cX'A\cX'$ over the Gaussian matrix. This is the term that Gaussian integration by parts in $X$
produces (\cref{sec:ibp}); in physics it is the self-energy. The Gram matrices $\Gamma$ hold the empirical correlations between
the $k$ columns. When the rows are discretised trajectories, $\Gamma_R$ is the empirical two-time correlation function. When $A$
is the inverse Hessian at the saddle point, $\chi_L(A)$ and $\chi_R(A)$ are the empirical response functions (see the discussion
after \cref{def:fp}). Finally, $W(x)$ is the covariance of the Gaussian vector $\cX'x$, and $\cG(Q)$ is what this covariance
would be if the Gram matrices were replaced by $Q$ and the cross terms were dropped. The next lemma makes this precise.

\begin{lemma}[Structure]\label{lem:structure}
The maps of \cref{def:ops} split into a row-block-diagonal part, which depends only on the $k\times k$ summaries $\chi$ and
$\Gamma$, and a small remainder:
\begin{enumerate}[label=(\roman*),nosep]
\item $\cS[A]=\cS_d[A]+\cS_o[A]$. The diagonal part is $\cS_d[A]=I_n\otimes\chi_R(A)\oplus I_p\otimes\alpha\chi_L(A)$. The off-diagonal
part $\cS_o[A]$ has non-zero blocks only of type $LR$ and $RL$, given by $(\cS_o[A])_{L_iR_j}=p^{-1}A_{R_jL_i}$. Moreover
$\norm{\cS_o[A]}\le k\norm{A}/p$.
\item $W(x)=\cG(\Gamma(x))+\cR(x)$. The remainder $\cR(x)$ has non-zero blocks only of type $LR$ and $RL$, given by
$(\cR(x))_{L_iR_j}=p^{-1}\rho_j\ell_i^\top$. It has rank at most $2k^2$ and $\norm{\cR(x)}\le\norm{L}_F\norm{R}_F/p$.
\end{enumerate}
\end{lemma}
\noindent The proof is a direct computation, given in \cref{app:proofs-setting}. The diagonal parts $\cS_d$ and $\cG(\Gamma)$ will
produce the ``first-order'' terms of \cref{sec:proofidea}, and the remainders $\cS_o$ and $\cR$ the small ``crossing'' terms.

\subsection{The class of problems}
We study the saddle point of
\begin{equation}\label{eq:omega-setting}
\Omega(x)=\Omega(L,R)=\tr(L^\top XR)+f(L,R),\qquad L\in\R^{n\times k},\ R\in\R^{p\times k},
\end{equation}
which is \eqref{eq:intro-omega} written in the notation above. Here $f:\R^d\to\R$ is a random function that does not depend on
$X$. Its randomness comes from the \emph{row inputs}: one random vector $\xi_i$ per $L$-row and one random vector $\varsigma_j$ per
$R$-row. In applications these are the labels, the noise, the coordinates of a teacher vector, the initial condition, or
external sources.

The columns of $L$ and $R$ are split into \emph{min} and \emph{max} variables (\cref{ass:main}(A2)). A \emph{saddle point} of
$\Omega$ is a point $x_\star$ with $\nabla\Omega(x_\star)=0$ that is a minimum of $\Omega$ over the min variables, with the max variables
held fixed, and a maximum over the max variables, with the min variables held fixed.

\begin{assumption}\label{ass:main}
\begin{enumerate}[label=(A\arabic*),nosep]
\item \emph{(Row separability.)} The function $f$ is a sum of independent row terms,
\[
f(x)=\sum_{i\le n}f^L(\ell_i;\xi_i)+\sum_{j\le p}f^R(\rho_j;\varsigma_j),
\]
with row functions $f^L(\ell;\xi)$ and $f^R(\rho;\varsigma)$ of a row $\ell$ or $\rho$ in $\R^k$ and a row input. The row inputs $\xi_1,\dots,\xi_n,\varsigma_1,\dots,\varsigma_p$ are independent Gaussian
vectors, independent of $X$. The $\xi_i$ are identically distributed, and so are the $\varsigma_j$.

\emph{Smoothness in the row variable.} $f^L(\cdot;\xi)$ and $f^R(\cdot;\varsigma)$ are $C^4$. Their third and fourth derivatives are
bounded uniformly over all arguments: for all $\ell,\xi$ and all $a,b,c,e\in\R^k$,
\[
|\nabla^3f^{L}(\ell;\xi)[a,b,c]|\le c_3|a||b||c|,\qquad |\nabla^4f^{L}(\ell;\xi)[a,b,c,e]|\le c_4|a||b||c||e|,
\]
and the same for $f^R$. In other words, $c_3$ and $c_4$ bound the operator norms of $\nabla^3f$ and $\nabla^4f$ as multilinear forms on
$(\R^k,|\cdot|)$.

\emph{Regularity in the row input.} Write $\ell$ for the first argument and $\xi$ for the second. The maps $f^{L,R}(0;\cdot)$,
$\nabla_\ell f^{L,R}$ and $\nabla_\ell^2f^{L,R}$ are $C^1$ in $\xi$, and, for a polynomial $P$, a constant $C$ and all $\ell,\xi$,
\begin{gather*}
|f^{L,R}(0;\xi)|+|\nabla_\xi f^{L,R}(0;\xi)|\le P(|\xi|),\\
\norm{\partial_\xi\nabla_\ell f^{L,R}(\ell;\xi)}\le C,\qquad
\norm{\partial_\xi\nabla_\ell^2 f^{L,R}(\ell;\xi)}\le C(1+|\ell|+|\xi|).
\end{gather*}
Here $\partial_\xi\nabla_\ell f$ is a linear map from the space of row inputs to $\R^k$, and $\partial_\xi\nabla_\ell^2f$ a linear map
from the space of row inputs to the $k\times k$ matrices. Both norms are operator norms. In particular $\nabla_\ell f^{L,R}(0;\xi)$ grows at most linearly in $|\xi|$.
\item \emph{(Min/max split and pairing.)} The column indices $[k]=\{1,\dots,k\}$ are split into two disjoint sets,
$\cA_\minus$ and $\cA_\plus$. For $L$-rows, the columns in $\cA_\minus$ are min variables and those in $\cA_\plus$ are max variables. For
$R$-rows the roles are swapped. So column $a$ of $R$ is a max variable exactly when column $a$ of $L$ is a min variable. Since
$Z=\sum_aL_{\cdot a}^\top XR_{\cdot a}$, this means that $X$ couples each min variable only to max variables, and vice versa.
\item \emph{(Row block-definiteness.)} There is $\mu>0$ such that for all arguments
\[
\nabla^2 f^L|_{\cA_\minus\cA_\minus}\succeq\mu I,\qquad \nabla^2 f^L|_{\cA_\plus\cA_\plus}\preceq-\mu I,
\]
and the same holds for $f^R$ with $\cA_\minus$ and $\cA_\plus$ swapped. Here $M|_{\cA\cA}$ is the submatrix of $M$ with rows and columns
in $\cA$. The cross blocks (min--max inside one row) are arbitrary.
\end{enumerate}
\end{assumption}

\noindent In other words: each row term is $\mu$-strongly convex in its min variables and $\mu$-strongly concave in its max variables,
and $X$ only joins a min variable to a max variable. \Cref{thm:blockdef} shows that this makes the saddle point unique. The
conditions on $\partial_\xi$ in (A1) are used only in the Gaussian Poincar\'e inequality in the row inputs (\cref{lem:var}), and
only at the saddle points $x_s$ (which matters for the MSR actions of \cref{sec:nonconvex}). They hold in all our applications,
where the inputs enter linearly or through shifts such as $r(\cdot+w^\star_j)$ with $r''$ and $r'''$ bounded. Discrete row inputs,
such as $\pm1$ labels or minibatch patterns, can be conditioned on (see \cref{thm:sgd}), or kept random with the
bounded-difference form of \cref{cor:obs-smooth}.

Gaussianity of the row inputs is used only through this Poincar\'e inequality. Conditionally on the row inputs, the proofs of
\cref{thm:main,cor:rowlaw,thm:obs} use the Poincar\'e inequality only in $X$ and $\psi$, followed by a law of large numbers over
the rows. These results therefore hold for i.i.d.\ row inputs with any law that has finite polynomial moments, and the variance
statement of \cref{cor:obs-smooth} holds for any row-input law that satisfies a Poincar\'e inequality. For any row-input law with
finite moments, it holds in the bounded-difference form stated in \cref{cor:obs-smooth}. These extensions are checked in the Lean
formalisation. So for \cref{thm:main,cor:rowlaw,thm:obs,cor:obs-smooth}, Gaussian row inputs are a convenience: i.i.d.\ row inputs
with finite moments of all orders suffice, with the bounded-difference condition in place of the gradient bound in $\xi$.

The same conditioning shows that the bound on $\partial_\xi\nabla^2_\ell f$ is not needed for \cref{thm:main,cor:rowlaw,thm:obs,cor:obs-smooth}.
In our proof it controls only the variance of the responses $\chi$ over the row inputs (\cref{lem:var}), which Step~2 of the proof of
\cref{thm:main} uses. Conditionally on the row inputs, Step~1 gives $\beta(0)=\Op(n^{-1/2})$ instead of $\beta(0)=0$, where $\beta(0)$ is then the
deviation of averages over $n$ or $p$ independent rows from their means. Steps~2--3 use the Poincar\'e inequality only in $X$ and
$\psi$, and Step~4 gives $\beta(s)+n^{-1/2}\le(\beta(0)+n^{-1/2})e^{C's}$. The variance statement of \cref{cor:obs-smooth}
differentiates $\zeta(x_s;\xi)$ in $\xi_i$ only through $\partial_\xi\zeta$ and $\partial_{\xi_i}x_s=-H_s^{-1}\partial_{\xi_i}\nabla\Omega_s(x_s)$,
so it needs only the bound on $\partial_\xi\nabla_\ell f$. This route is the one checked in the Lean formalisation.

\subsection{A running example: two steps of gradient descent}
The following example shows how a training trajectory fits the setting. \Cref{sec:nonconvex} treats the general case.

\begin{example}[Two steps of gradient descent]\label{ex:gd2}
Let $\ell(z;y)$ be a loss for one sample, with prediction $z\in\R$ and label $y\in\R$, and let $r:\R\to\R$ be a regulariser.
Both are applied entrywise to vectors, and primes denote derivatives in the first argument.\footnote{The loss $\ell$ should not
be confused with the rows $\ell_i$ of $L$. The loss always appears with a prime and with the label as second argument.}
Take labels $y\in\R^n$ and an initial point $w^{\rm in}_0\in\R^p$; both are row inputs. Two steps of gradient descent with step size
$\eta$ on $\sum_i\ell((Xw)_i;y_i)+\sum_jr(w_j)$ read
\[
w_{t+1}=w_t-\eta r'(w_t)-\eta X^\top\ell'(Xw_t;y),\qquad t=0,1,\qquad w_0=w^{\rm in}_0 .
\]

\emph{Step 1: unknowns and equations.} Introduce the fields $z_t=Xw_t\in\R^n$ and $\tilde u_t=\eta\,\ell'(z_t;y)\in\R^n$. The
trajectory is then the unique solution of the system
\begin{align*}
&w_{t+1}-w_t+\eta r'(w_t)+X^\top\tilde u_t=0, && z_t-Xw_t=0,\\
&\eta\,\ell'(z_t;y)-\tilde u_t=0, && w_0-w^{\rm in}_0=0,
\end{align*}
for $t=0,1$. We call $(w_0,w_1,w_2,z_0,z_1,\tilde u_0,\tilde u_1)$ the \emph{primal} variables.

\emph{Step 2: dual variables.} We attach one \emph{dual} (or response) variable to each equation: $\hat w_{t+1}\in\R^p$ to the
update, $\hat z_t\in\R^n$ to $z_t=Xw_t$, $\hat u_t\in\R^n$ to the definition of $\tilde u_t$, and $\hat w_0\in\R^p$ to the initial
condition.

\emph{Step 3: the action.} The MSR action is the sum, over all equations, of the dual variable times the left-hand side:
\begin{align}\label{eq:two_step_gradient_msr_action}
\mathcal A=\sum_{t=0}^{1}\Big[\hat w_{t+1}\cdot\big(w_{t+1}-w_t+\eta r'(w_t)\big)+\tilde u_t^\top X\hat w_{t+1}+\hat z_t^\top Xw_t-\hat z_t\cdot z_t \nwl
+\hat u_t\cdot\big(\eta\ell'(z_t;y)-\tilde u_t\big)\Big]+\hat w_0\cdot(w_0-w_0^{\rm in}).
\end{align}
This is not a min--max problem. $\mathcal A$ is linear in the dual variables, so it has no maximum over them. The object of interest is its
\emph{stationary point}, the point where all partial derivatives of $\mathcal A$ vanish. There are two groups of equations.
\begin{itemize}[nosep]
\item The derivative of $\mathcal A$ in a dual variable is the left-hand side of its equation. So these derivatives vanish
exactly when the primal variables solve the system of Step~1, that is, when they are the gradient-descent trajectory.
\item The derivative of $\mathcal A$ in a primal variable is linear in the dual variables and has no constant term. So these
equations are solved by setting all dual variables to zero. (They are the adjoint equations; \cref{lem:causal} shows that this
solution is the only one.)
\end{itemize}
Hence the stationary point of $\mathcal A$ is the gradient-descent trajectory, with all dual variables equal to zero.

\emph{Step 4: the form \eqref{eq:omega-setting}.} The matrix $X$ appears in $\mathcal A$ only in the terms
\begin{gather*}
\tilde u_0^\top X\hat w_1+\tilde u_1^\top X\hat w_2+\hat z_0^\top Xw_0+\hat z_1^\top Xw_1=\tr(L^\top XR),\\
L=(\tilde u_0,\tilde u_1,\hat z_0,\hat z_1)\in\R^{n\times4},\qquad R=(\hat w_1,\hat w_2,w_0,w_1)\in\R^{p\times4}.
\end{gather*}
So $k=4$. Column $a$ of $L$ is paired with column $a$ of $R$: $\tilde u_t\leftrightarrow\hat w_{t+1}$ and $\hat z_t\leftrightarrow w_t$.
In each pair one field is primal and one is dual: in $L$ the columns $\tilde u_t$ are primal and $\hat z_t$ are dual, in $R$ the
columns $\hat w_{t+1}$ are dual and $w_t$ are primal. The remaining terms of \eqref{eq:two_step_gradient_msr_action} are
row-separable. Besides the columns of $L$ and $R$, they involve the row-local variables $(z_t,\hat u_t)$ on $L$-rows and $(w_2,\hat w_0)$
on $R$-rows:
\[
f^L=\sum_{t\le1}\big[-\hat z_tz_t+\hat u_t\big(\eta\ell'(z_t;y_i)-\tilde u_t\big)\big],\qquad
f^R=\sum_{t\le1}\hat w_{t+1}\big(w_{t+1}-w_t+\eta r'(w_t)\big)+\hat w_0\big(w_0-w^{\rm in}_{0,j}\big).
\]

\emph{Step 5: the assumptions.} (A1) holds, with row-local variables. The primal/dual split plays the role of the min/max split of
(A2), and the pairing joins a primal field to a dual field. (A3) fails: $f$ is linear in the duals, so the dual--dual block of
$\nabla^2f$ vanishes. \Cref{sec:nonconvex} shows that causality, the fact that each field depends only on earlier ones, can
replace (A3). For convex losses the BEN principle gives a different encoding that does satisfy (A3) (\cref{sec:ben}).

\emph{Looking ahead.} \Cref{sec:frozen} introduces a parameter $s\in[0,1]$ that interpolates between the original problem
($s=1$) and a decoupled problem without $X$ ($s=0$), in which each row is an independent copy of a small ``row problem''
(\cref{def:rows}). For the present example these row problems are the DMFT effective process of two steps of gradient descent
(\cref{lem:causal,rem:dmft-gd}):
\begin{gather*}
z_0=\gamma^L_0,\qquad z_1=\gamma^L_1+\Sigma_z(1,0)\,\tilde u_0,\qquad \tilde u_t=\eta\ell'(z_t;y),\\
w_1=w_0-\eta r'(w_0)-\gamma^R_0-\Sigma_w(0,0)w_0,\qquad w_2=w_1-\eta r'(w_1)-\gamma^R_1-\Sigma_w(1,0)w_0-\Sigma_w(1,1)w_1.
\end{gather*}
Here $\gamma^L=(\gamma^L_0,\gamma^L_1)$ and $\gamma^R=(\gamma^R_0,\gamma^R_1)$ are centred Gaussian vectors with covariances
$(\E w_tw_{t'})_{t,t'}$ and $(\alpha\E\tilde u_t\tilde u_{t'})_{t,t'}$, and the memory kernels $\Sigma_z$, $\Sigma_w$ are averaged
responses. The covariances and kernels are fixed by self-consistency (\cref{def:fp}).
\end{example}

\section{The decoupled problem and the fixed point}\label{sec:fixed}

At $s=0$ the frozen path of \cref{sec:frozen} contains no $X$, and the problem splits into independent problems, one per row.
This section defines these \emph{row problems} (\cref{def:rows}) and the fixed-point equations that choose their parameters
(\cref{def:fp}). In the dynamical applications the row problem is the effective single-coordinate process of DMFT, and the
fixed-point equations are the self-consistent DMFT equations. We first fix the sign pattern that the Onsager matrices must have.

\begin{definition}[Sign pattern]\label{def:signs}
$\cP$ is the set of pairs $(S_L,S_R)$ of symmetric $k\times k$ matrices with
\[
S_L|_{\cA_\minus\cA_\minus}\succeq0,\qquad S_L|_{\cA_\plus\cA_\plus}\preceq0,\qquad
S_R|_{\cA_\plus\cA_\plus}\succeq0,\qquad S_R|_{\cA_\minus\cA_\minus}\preceq0 .
\]
\end{definition}
\noindent By (A2) the min columns of $R$ are $\cA_\plus$. So $S\in\cP$ means: on each side, $S$ is positive semidefinite on the min
columns and negative semidefinite on the max columns. Adding $\ell^\top S_L\ell$ or $\rho^\top S_R\rho$ to a row function then keeps
(A3) intact. The set $\cP$ is a convex cone.

\begin{definition}[Row problems]\label{def:rows}
Let $Q_L,Q_R$ be symmetric positive semidefinite $k\times k$ matrices, and let $(S_L,S_R)\in\cP$. Let $\hat A=Q_L^{1/2}$ and
$\hat B=Q_R^{1/2}$ be their (unique) positive semidefinite square roots. Let $h,g\sim\mathcal N(0,I_k)$ be standard Gaussian
vectors in $\R^k$, independent of each other and of the row inputs $\xi\sim\xi_1$ and $\varsigma\sim\varsigma_1$. The \emph{row
problems} are the saddle problems for the following functions of $\ell,\rho\in\R^k$
\[
\omega^L(\ell) \eqdef f^L(\ell;\xi)+\ell^\top\hat Bh+\ell^\top S_L\ell,\qquad
\omega^R(\rho) \eqdef f^R(\rho;\varsigma)+\sqrt\alpha\,\rho^\top\hat Ag+\rho^\top S_R\rho ,
\]
with the min/max split of (A2): $\omega^L$ is minimised over the columns in $\cA_\minus$ and maximised over those in $\cA_\plus$, and
$\omega^R$ the other way round. Let $\ell^*\in\R^k$ and $\rho^*\in\R^k$ be their saddle points. They exist and are unique
(\cref{lem:signs} below).
\end{definition}

\noindent Each row problem is one row of the original problem in which the coupling to the other side through $X$ has been
replaced by two simpler terms. The first is a Gaussian field ($\hat Bh$ or $\sqrt\alpha\hat Ag$) whose covariance $Q_R$ or $\alpha Q_L$
is the correlation matrix of the \emph{other} side. The second is a quadratic reaction term with matrix $S_L$ or $S_R$. The
next definition chooses $Q$ and $S$ self-consistently.

\begin{definition}[Fixed point]\label{def:fp}
A triple $(Q,\chi^0,S)$, with $Q=(Q_L,Q_R)$, $Q_L,Q_R\succeq0$, $\chi^0=(\chi^0_L,\chi^0_R)$ and $S=(S_L,S_R)\in\cP$, is a
\emph{fixed point} if the saddle points $\ell^*,\rho^*$ of the row problems of \cref{def:rows}, built with these $Q$ and $S$, satisfy
\begin{gather*}
Q_L=\E\,\ell^*\ell^{*\top},\qquad Q_R=\E\,\rho^*\rho^{*\top},\qquad
\chi^0_L=\E\big[\nabla^2\omega^L(\ell^*)^{-1}\big],\qquad \chi^0_R=\E\big[\nabla^2\omega^R(\rho^*)^{-1}\big],\\
S_L=-\tfrac12\chi^0_R,\qquad S_R=-\tfrac\alpha2\chi^0_L .
\end{gather*}
The expectations over $\ell^*$ are over $(\xi,h)$, and those over $\rho^*$ are over $(\varsigma,g)$. Here $\nabla^2\omega^L(\ell^*)$ is
the $k\times k$ Hessian of the row problem at its saddle point; it is invertible by \cref{lem:signs}. All of $Q_L,Q_R,\chi^0_L,\chi^0_R$,
$S_L,S_R$ are $k\times k$ matrices. At a fixed point we further define the constant
\begin{equation}\label{eq:cstar}
c_\star \eqdef \tfrac12\big[\tr(\chi^0_RQ_L)+\tr(\chi^0_LQ_R)\big]=-\tr(S_LQ_L)-\alpha^{-1}\tr(S_RQ_R).
\end{equation}
\end{definition}

\paragraph{Meaning of the fixed point.} $Q$ holds the (Galerkin) correlation functions, $\chi^0$ the response functions, and $S$
the self-energy, or Onsager reaction term, of DMFT. The constant $c_\star$ is the increase of the value per sample between the
decoupled and the original problem (\cref{thm:main}).

\emph{Why $\chi^0$ is a response.} Add a small linear source $b^\top\rho$, with $b\in\R^k$, to $\omega^R$. Differentiating the
saddle-point equation $\nabla\omega^R(\rho^*)+b=0$ in $b$ (implicit function theorem) gives $\partial\rho^*/\partial
b=-\nabla^2\omega^R(\rho^*)^{-1}$. So $\chi^0_R$ is the negative of the average linear response of a decoupled $R$-row to a source that acts
on the same row. The same holds for $\chi^0_L$. In the dynamical applications the rows are discretised trajectories. Then $b$ is a
small external force added to the dynamics of one coordinate at time $t'$, and the blocks of $\chi^0_R$ are, up to sign, the
response functions $\partial w_j(t)/\partial b_j(t')$ of DMFT.

\emph{Why $S_L=-\frac12\chi^0_R$.} This is the reaction term of the cavity method \citep{mezard1987}. Fix one $L$-row $\ell_i$.
Through the terms $X_{ij}\ell_i^\top\rho_j$, it exerts a small field $X_{ij}\ell_i$ on every $R$-row. Each $R$-row reacts linearly,
through its response. Heuristically, the second-order part of the resulting change in the saddle value is $-\frac12X_{ij}^2\,\ell_i^\top\nabla^2\omega^R(\rho_j)^{-1}\ell_i$.
Summing over $j$, with $\E X_{ij}^2=1/p$, gives $-\frac12\ell_i^\top\chi_R\ell_i$: a quadratic term in $\ell_i$ with matrix $-\frac12\chi_R$.
The same computation for an $R$-row sums $n=\alpha p$ terms, which gives the factor $\alpha$ in $S_R=-\frac\alpha2\chi^0_L$. This is the
Onsager term of the TAP equations \citep{tap1977,mezard1987}. In dynamics the same mechanism produces the memory kernel of DMFT
\citep{sompolinsky1982,mignacco2020,celentano2021}. In the same way, the Gaussian field $\hat Bh$ stands in for the sum
$\sum_jX_{ij}\rho_j$, whose covariance, given the $R$-rows, is $\Gamma_R\approx Q_R$.

The next lemma rewrites the fixed-point equation for $S$ through correlations between the saddle point and the Gaussian field.
This form is the one used to compute the fixed point in practice (\cref{rem:damped}).

\begin{lemma}[Stein and Sylvester forms]\label{lem:stein}
For any $(Q,S)$ with $Q_L,Q_R\succeq0$ and $S\in\cP$, writing $\chi_L=\E[\nabla^2\omega^L(\ell^*)^{-1}]$ and
$\chi_R=\E[\nabla^2\omega^R(\rho^*)^{-1}]$,
\[
\E[\ell^*h^\top]=-\chi_L\hat B,\qquad \E[\rho^*g^\top]=-\sqrt\alpha\,\chi_R\hat A .
\]
We define $\sym M=\frac12(M+M^\top)$, and for $\hat A\succ0$ define $Y=\Sylv(\hat A,M)$ to be the solution of the Sylvester equation
$\hat AY+Y\hat A=M$. At a fixed point, if $\hat A\succ0$ then $S_L=\alpha^{-1/2}\Sylv(\hat A,\sym\E[\rho^*g^\top])$; similarly, if $\hat B\succ 0$
then $S_R=\alpha\Sylv(\hat B,\sym\E[\ell^*h^\top])$.
\end{lemma}
\begin{proof}
Stein's lemma \citep{stein1981} states that $\E[F(g)g^\top]=\E[\partial F/\partial g]$ for a standard Gaussian vector $g$ and a
smooth $F$ of moderate growth. Apply it conditionally on $\varsigma$ to $F(g)=\rho^*$. Differentiating the saddle-point equation
$\nabla f^R(\rho^*;\varsigma)+\sqrt\alpha\hat Ag+2S_R\rho^*=0$ in $g$ gives
\[
\partial\rho^*/\partial g=-\nabla^2\omega^R(\rho^*)^{-1}\sqrt\alpha\hat A .
\]
By \cref{lem:signs}(ii) and \cref{lem:B}, $\omega^R$ is block-definite with constant $\mu$, so
$|\rho^*|\le\mu^{-1}(|\nabla f^R(0;\varsigma)|+\sqrt\alpha\norm{\hat A}|g|)$ (linear growth in $|g|$) and
$\norm{\partial\rho^*/\partial g}\le\mu^{-1}\sqrt\alpha\norm{\hat A}$ (bounded). Hence Stein's lemma applies conditionally on $\varsigma$, and
taking expectations over $\varsigma$ (justified since $\E|\nabla f^R(0;\varsigma)|<\infty$ by (A1)) gives
$\E[\rho^*g^\top]=-\sqrt\alpha\chi_R\hat A$; the identity for $\ell^*$ is the same. At a fixed point $\chi_R=\chi^0_R$ is symmetric (as is
$\hat A$), so $\sym\E[\rho^*g^\top]=-\tfrac{\sqrt\alpha}2(\hat A\chi^0_R+\chi^0_R\hat A)$. Hence $Y=-\tfrac{\sqrt\alpha}2\chi^0_R$
solves
\[
\hat AY+Y\hat A=\sym\E[\rho^*g^\top].
\]
When $\hat A\succ0$ the Sylvester equation has exactly one solution: in an eigenbasis of $\hat A$ with eigenvalues $\lambda_a>0$, the
operator acts entrywise as $(\hat AY+Y\hat A)_{ab}=(\lambda_a+\lambda_b)Y_{ab}$ with $\lambda_a+\lambda_b>0$. So
$\Sylv(\hat A,\sym\E[\rho^*g^\top])=-\tfrac{\sqrt\alpha}2\chi^0_R=\sqrt\alpha S_L$.
The formula for $S_R$ follows in the same way.
\end{proof}

The next lemma shows that the sign pattern $\cP$ makes the row problems well posed, and that the fixed-point equations
preserve it. Write $\mathcal F$ for the \emph{fixed-point map}: it sends $(Q,S)$ to the right-hand sides of \cref{def:fp},
\[
\mathcal F(Q,S)=\Big(\E\,\ell^*\ell^{*\top},\ \E\,\rho^*\rho^{*\top},\ -\tfrac12\E\big[\nabla^2\omega^R(\rho^*)^{-1}\big],\ -\tfrac\alpha2\E\big[\nabla^2\omega^L(\ell^*)^{-1}\big]\Big),
\]
where $\ell^*,\rho^*$ are the saddle points of the row problems built with $(Q,S)$. A fixed point is a solution of
$\mathcal F(Q,S)=(Q,S)$.

\begin{lemma}[Inverse signs; invariance of $\cP$]\label{lem:signs}
\leavevmode
\begin{enumerate}[label=(\roman*),nosep]
\item Let $H=\begin{psmallmatrix}P&B\\B^\top&-N\end{psmallmatrix}$ be a symmetric block matrix with $P,N\succ0$. Then
$(H^{-1})_{11}=(P+BN^{-1}B^\top)^{-1}\succ0$ and $(H^{-1})_{22}=-(N+B^\top P^{-1}B)^{-1}\prec0$.
\item Let $(S_L,S_R)\in\cP$. Then the row problems of \cref{def:rows} satisfy (A3) with the same constant $\mu$, and their saddle
points $\ell^*,\rho^*$ exist and are unique. The matrices $\E[\nabla^2\omega^L(\ell^*)^{-1}]$ and $\E[\nabla^2\omega^R(\rho^*)^{-1}]$ are
positive definite on the min columns and negative definite on the max columns of their side. Consequently
$\mathcal F$ maps $\{Q_L,Q_R\succeq0\}\times\cP$ into itself. In particular, at a fixed point $\chi^0_L,\chi^0_R$ have these signs and
$(-\tfrac12\chi^0_R,-\tfrac\alpha2\chi^0_L)\in\cP$.
\end{enumerate}
\end{lemma}
\begin{proof}
(i) is the Schur-complement formula for the inverse of a block matrix.
(ii) Adding $\ell^\top S_L\ell$ adds the matrix $2S_L$ to the Hessian. Since $S\in\cP$, this adds a positive semidefinite matrix to the
min block and a negative semidefinite one to the max block, so (A3) still holds. The row problem then has a unique saddle point
by \cref{lem:B}. Order the variables as (min, max). By (A3) the Hessian has the form in (i) with $P,N\succeq\mu$, so each
$\nabla^2\omega^{-1}$ has the stated signs and satisfies $\norm{\nabla^2\omega^{-1}}\le1/\mu$ (\cref{lem:B}(i)); also
$|\ell^*|\le\mu^{-1}(|\nabla f^L(0;\xi)|+|\hat Bh|)\in L^2$ (\cref{lem:B}(ii) and (A1)), and likewise for $\rho^*$, so both expectations are finite.
Hence their averages have the stated signs, and second moments are positive semidefinite. Finally, by the
pairing (A2) the min columns of $L$ are the max columns of $R$. On these columns $\chi^0_R\preceq0$, so $-\tfrac12\chi^0_R\succeq0$ on
$\cA_\minus$; likewise $-\tfrac12\chi^0_R\preceq0$ on $\cA_\plus$. The same argument applies to $-\tfrac\alpha2\chi^0_L$.
\end{proof}

\begin{remark}[Computing the fixed point]\label{rem:damped}
In practice the fixed point is computed by a damped iteration. Start from $S=0$ and some $Q$, and repeat
\[
(Q,S)\ \leftarrow\ (1-\theta)\,(Q,S)+\theta\,\mathcal F(Q,S)
\]
for a damping parameter $\theta\in(0,1]$. The expectations in $\mathcal F$ are computed by quadrature or by Monte Carlo over many
independent rows, and the $S$-part can be evaluated through the Sylvester form of \cref{lem:stein}. (The scripts apply the same
damping to $Q^{1/2}$ in place of $Q$.) Since $\{Q\succeq0\}\times\cP$ is convex and $\mathcal F$ maps it into itself
(\cref{lem:signs}), every iterate stays in it.
\end{remark}

\noindent The next result shows that the fixed point exists, and bounds its size by the size of the row gradients at $0$.

\begin{proposition}[Existence of the fixed point]\label{prop:fp-exist}
Under (A1)--(A3) a fixed point with $S\in\cP$ exists (only $f^{L,R}\in C^2$, (A2)--(A3), and $\E|\nabla f^L(0;\xi)|^2,\E|\nabla f^R(0;\varsigma)|^2<\infty$ are
used; no third or fourth derivative bounds or Gaussianity of row inputs are needed). With $\mu$ the constant of (A3), every fixed point satisfies
\[
\tr Q_L+\alpha^{-1}\tr Q_R\le\mu^{-2}\Big(\E|\nabla f^L(0;\xi)|^2+\alpha^{-1}\E|\nabla f^R(0;\varsigma)|^2\Big).
\]
\end{proposition}
\noindent The proof is given in \cref{app:proofs-setting}. It uses a Brouwer degree argument along a homotopy that switches
off the Gaussian fields and the Onsager term. The fixed point is also unique (\cref{cor:fp-unique}). The uniqueness proof is not
a fixed-point argument: it is a consequence of the comparison theorem. Below, $(Q,\chi^0,S)$ denotes a fixed point with $S\in\cP$.
No result before \cref{cor:fp-unique} uses uniqueness: \cref{thm:main,cor:rowlaw} hold for every such fixed point (with constants
that may depend on it). \Cref{cor:fp-unique} then shows that there is only one, so the argument is not
circular.

\section{The frozen interpolation path and the main results}\label{sec:frozen}

We now connect the original problem \eqref{eq:omega-setting} to the decoupled row problems of \cref{sec:fixed}. Recall that the
original problem is the saddle point of $\Omega(x)=\tr(L^\top XR)+f(x)$. We interpolate between this problem, at $s=1$, and a
problem without $X$, at $s=0$. Along the way, the coupling through $X$ is replaced by a Gaussian field with frozen covariance and
by the Onsager term of \cref{def:fp}. Throughout, $(Q,\chi^0,S)$ is the fixed point of \cref{def:fp}, and $\hat A=Q_L^{1/2}$,
$\hat B=Q_R^{1/2}$.

\begin{definition}[Frozen path]\label{def:frozen}
Let $g\in\R^{p\times k}$ and $h\in\R^{n\times k}$ have i.i.d.\ $\mathcal N(0,1)$ entries, independent of $X$ and of the row inputs.
For $s\in[0,1]$ and $x=(L,R)\in\R^d$ let
\[
\Omega_s(x)=\sqrt s\,\tr(L^\top XR)+\sqrt{1-s}\,\Psi_Q(x)+f(x)+(1-s)\,\mathsf S(x),
\]
where the \emph{frozen Gaussian field} $\Psi_Q$ and the \emph{Onsager term} $\mathsf S$ are
\begin{align*}
\Psi_Q(x)&=\sqrt\alpha\tr(g^\top R\hat A)+\tr(h^\top L\hat B)=\psi^\top x,\qquad \psi\in\R^d,\ \psi\sim\mathcal N(0,\cG(Q)),\\
\mathsf S(x)&=\tr(LS_LL^\top)+\tr(RS_RR^\top)=\tfrac12x^\top\cS_0x .
\end{align*}
Here $\psi$ has blocks $\psi_{L_i}=\hat Bh_i$ and $\psi_{R_j}=\sqrt\alpha\hat Ag_j$, where $h_i,g_j\in\R^k$ are the rows of $h,g$; so its
covariance is $\cG(Q)$ of \cref{def:ops}. The $d\times d$ matrix $\cS_0$ is
\[
\cS_0=I_n\otimes2S_L\oplus I_p\otimes2S_R=-(I_n\otimes\chi^0_R\oplus I_p\otimes\alpha\chi^0_L).
\]
Let $x_s$ be the saddle point of $\Omega_s$ (it exists and is unique by \cref{thm:blockdef} below). We write
$H_s=\nabla^2\Omega_s(x_s)$ for the Hessian at the saddle point and $V(s)=\Omega_s(x_s)$ for the saddle value.
\end{definition}

\noindent At $s=1$, $\Omega_1$ is the original problem \eqref{eq:omega-setting}, so $x_1$ is the object we want to describe. At
$s=0$ there is no $X$. Then $\Omega_0=\Psi_Q+f+\mathsf S$ is a sum of row terms, and the row term of $L$-row $i$ is the row problem
$\omega^L$ of \cref{def:rows}, with $(\xi,h)=(\xi_i,h_i)$; likewise for $R$-rows. So the rows of $x_0$ are \emph{exactly}
independent copies of the row problems: $\ell_i(x_0)\sim\ell^*$ and $\rho_j(x_0)\sim\rho^*$.

Since $\Psi_Q$ is linear in $x$, it does not contribute to the Hessian. The Hessian of $Z(x)=\tr(L^\top XR)$ \eqref{eq:Z} is $\cX$ and that of $\mathsf S$ is $\cS_0$, as such
\begin{equation}\label{eq:hess}
H = \nabla^2\Omega_s(x)=\sqrt s\,\cX+\nabla^2f(x)+(1-s)\,\cS_0 .
\end{equation}
This is a row-block-diagonal matrix ($\nabla^2f$ and $\cS_0$) plus the coupling $\cX$, with no low-rank term. Recalling the self-energy
map $\cS[M]=\cS_d[M]+\cS_o[M]$ from \cref{sec:setting} (\cref{lem:structure}(i)), we have
$\cS_0=-\cS_d[M_0]$ for any matrix $M_0$ with $\chi_L(M_0)=\chi^0_L$ and $\chi_R(M_0)=\chi^0_R$. So the Onsager
term is designed to cancel the diagonal part of the self-energy $\cS[H^{-1}]$ when the responses are at their fixed-point values; this
is the cancellation behind all the identities of \cref{sec:ibp}.

The next lemma is the basic tool for strongly convex--concave problems. It turns a sign condition on the Hessian, as in (A3),
into a bound on the inverse Hessian and into existence and uniqueness of the saddle point.

\begin{lemma}[Block-definite matrices]\label{lem:B}
Call a symmetric matrix $H$ \emph{block-definite with constant $\mu$} if, after ordering the variables as (min, max),
$H=\begin{psmallmatrix}P&B\\B^\top&-N\end{psmallmatrix}$ with $P\succeq\mu I$ and $N\succeq\mu I$. Then:
\begin{enumerate}[label=(\roman*),nosep]
\item $\norm{Hz}\ge\mu\norm z$ for all $z$; in particular $H$ is invertible and $\norm{H^{-1}}\le1/\mu$.
\item Let $\Omega\in C^2(\R^d)$, and suppose $\nabla^2\Omega(x)$ is block-definite with constant $\mu$ at every $x$ (as \cref{ass:main}(A3)
gives row by row). Let $J$ be the diagonal matrix with $+1$ on the min variables and $-1$ on the max variables, and let
$F(x)=J\nabla\Omega(x)=(\nabla_\minus\Omega,-\nabla_\plus\Omega)$. Then $F$ is $\mu$-strongly monotone:
\[
\ip{F(x)-F(y)}{x-y}\ge\mu\norm{x-y}^2\qquad\text{for all }x,y.
\]
Moreover $\Omega$ has a unique stationary point $x_\star$; it is a saddle point, and $\norm{x_\star}\le\norm{\nabla\Omega(0)}/\mu$.
\end{enumerate}
\end{lemma}
\begin{proof}
(i) Write $z=(a,b)$ with $a$ the min part and $b$ the max part. Then
\[
\ip{Jz}{Hz}=a^\top(Pa+Bb)-b^\top(B^\top a-Nb)=a^\top Pa+b^\top Nb\ge\mu\norm z^2 .
\]
The left side is at most $\norm{Jz}\norm{Hz}=\norm z\norm{Hz}$, so $\norm{Hz}\ge\mu\norm z$.

(ii) \emph{Strong monotonicity.} Write $DF(x)=J\nabla^2\Omega(x)$ for the Jacobian matrix of $F$. By the computation in (i),
$\ip{z}{DF(x)z}\ge\mu\norm z^2$ for every $x$ and $z$. By the fundamental theorem of calculus along the segment from $y$ to $x$,
\[
\ip{F(x)-F(y)}{x-y}=\int_0^1\ip{x-y}{DF(y+t(x-y))\,(x-y)}\,dt\ge\mu\norm{x-y}^2 .
\]
\emph{Existence.} Take $y=0$ above and use Cauchy--Schwarz: $\norm{F(x)}\norm x\ge\mu\norm x^2-\norm{F(0)}\norm x$, so
$\norm{F(x)}\ge\mu\norm x-\norm{F(0)}$. Hence the continuous function $\phi(x)=\norm{F(x)}^2$ tends to infinity as $\norm x\to\infty$.
Such a function attains its minimum, at some $x_\star$. There its gradient vanishes: $\nabla\phi(x_\star)=2\,DF(x_\star)^\top F(x_\star)=0$.
Taking the inner product with $F(x_\star)$ gives $0=\ip{DF(x_\star)^\top F(x_\star)}{F(x_\star)}=\ip{F(x_\star)}{DF(x_\star)F(x_\star)}\ge\mu\norm{F(x_\star)}^2$, so
$F(x_\star)=0$, that is, $\nabla\Omega(x_\star)=0$.
\emph{Uniqueness.} If $F(x)=F(y)=0$, strong monotonicity gives $\mu\norm{x-y}^2\le0$, so $x=y$.
\emph{Saddle property.} For fixed max variables, $\Omega$ is strongly convex in the min variables (its Hessian there is $P\succeq\mu I$),
so the stationary point is a minimum in them; in the same way it is a maximum in the max variables.
\emph{Bound.} Since $F(x_\star)=0$, strong monotonicity gives
$\mu\norm{x_\star}^2\le\ip{F(x_\star)-F(0)}{x_\star}=-\ip{F(0)}{x_\star}\le\norm{F(0)}\norm{x_\star}$, and $\norm{F(0)}=\norm{\nabla\Omega(0)}$.
\end{proof}

We can now show that the whole frozen path is well posed, for every realisation of the randomness.

\begin{theorem}[Global block-definiteness of the frozen path]\label{thm:blockdef}
Assume (A1)--(A3). For every $s\in[0,1]$, every $x$ and every realisation of $X,g,h$, the Hessian \eqref{eq:hess} is
block-definite with the constant $\mu$ of (A3). Hence $\Omega_s$ has a unique saddle point $x_s$, $\norm{H_s^{-1}}\le1/\mu$, and
\[
\norm{x_s}\le\norm{\nabla f(0)+\sqrt{1-s}\,\psi}/\mu .
\]
Moreover $s\mapsto x_s$ is $C^1$ on $(0,1)$ and continuous on $[0,1]$.
\end{theorem}
\begin{proof}
\emph{Block-definiteness.} Look at the three terms of \eqref{eq:hess}. By (A2), $\cX$ has non-zero entries only between min and
max variables, so it contributes nothing to the min--min block $P$ or the max--max block $-N$. By (A3), $\nabla^2f$ is block-definite
with constant $\mu$, row by row, hence as a whole. Since $S\in\cP$, the row-block-diagonal term $(1-s)\cS_0$ adds a positive
semidefinite matrix to $P$ and a negative semidefinite matrix to $-N$. So $P\succeq\mu I$ and $N\succeq\mu I$ still hold.
\emph{Saddle point.} \Cref{lem:B} now gives existence, uniqueness and $\norm{H_s^{-1}}\le1/\mu$. For the bound on $x_s$, note that
$\nabla\Omega_s(0)=\nabla f(0)+\sqrt{1-s}\,\psi$, because $\cX x$ and $\cS_0x$ vanish at $x=0$.
\emph{Smoothness in $s$.} The map $(s,x)\mapsto\nabla\Omega_s(x)$ is $C^1$ on $(0,1)\times\R^d$ (the factors $\sqrt s$ and $\sqrt{1-s}$
are smooth there), and its Jacobian in $x$ is the invertible matrix \eqref{eq:hess}. By the implicit function theorem, near
each $s_0\in(0,1)$ the equation $\nabla\Omega_s(x)=0$ has a $C^1$ solution $s\mapsto x(s)$ with $x(s_0)=x_{s_0}$. By uniqueness of the
saddle point, $x(s)=x_s$. So $s\mapsto x_s$ is $C^1$ on $(0,1)$.
\emph{Continuity at the endpoints.} By strong monotonicity of $F_s=J\nabla\Omega_s$, $F_s(x_s)=0$, and $\norm{Jv}=\norm v$,
\begin{multline*}
  \mu\norm{x_s-x_{s'}}\le\norm{F_s(x_{s'})}=\norm{\nabla\Omega_s(x_{s'})-\nabla\Omega_{s'}(x_{s'})}
  \nwl
  =\norm{(\sqrt s-\sqrt{s'})\cX x_{s'}+(\sqrt{1-s}-\sqrt{1-s'})\psi+(s'-s)\cS_0x_{s'}},
\end{multline*}
which tends to $0$ as $s\to s'$ for every $s'\in[0,1]$ with $x_{s'}$ fixed (see also \cref{lem:regs}).
\end{proof}

\subsection{Main theorem}\label{sec:main}
The main theorem says that, along the whole frozen path, the empirical correlations and responses of the saddle point stay
within $O(n^{-1/2})$ of the fixed point. Recall from \cref{def:ops} that $\Gamma_L(x)=n^{-1}L^\top L$ and $\Gamma_R(x)=p^{-1}R^\top R$
are the $k\times k$ Gram matrices of the rows of $x$, and that $\chi_L(A)$, $\chi_R(A)$ are the averages of the diagonal
$k\times k$ blocks of $A$ over the $L$-rows and the $R$-rows. Evaluated at the saddle point $x_s$ and at the inverse Hessian
$H_s^{-1}$, they are the empirical correlation and response matrices. At $s=0$ their means are exactly $Q$ and $\chi^0$.

\begin{theorem}[Frozen comparison]\label{thm:main}
Assume (A1)--(A3). There is a constant $C$, independent of $n$, such that for all $s\in[0,1]$
\[
\norm{\E\Gamma_{L}(x_s)-Q_{L}}+\norm{\E\Gamma_{R}(x_s)-Q_{R}}+\norm{\E\chi_{L}(H_s^{-1})-\chi^0_{L}}+\norm{\E\chi_{R}(H_s^{-1})-\chi^0_{R}}\le\frac{C}{\sqrt n}.
\]
Moreover, with $c_\star$ the constant \eqref{eq:cstar},
\begin{gather*}
\big|\E V(1)-\E V(0)-n\,c_\star\big|\le C,\qquad \frac{V(1)}n=\frac{V(0)}n+c_\star+\Op(n^{-1/2}),\\
\frac{V(0)}n\to v_0:=\E\omega^L(\ell^*)+\alpha^{-1}\E\omega^R(\rho^*)\quad\text{in probability.}
\end{gather*}
\end{theorem}
\noindent In words: the original problem has the same correlations and responses as the decoupled one, up to $O(n^{-1/2})$, and
its value per sample is that of the decoupled problem plus $c_\star$. The proof is given in \cref{sec:proofidea}. The next corollary
turns these mean bounds into statements about the saddle point $x_1$ of the original problem itself.

\begin{corollary}[Order parameters and empirical row law of the original problem]\label{cor:rowlaw}
Assume (A1)--(A3). The saddle point $x_1$ of the original problem satisfies
\[
\Gamma(x_1)=Q+\Op(n^{-1/2}),\qquad \chi(H_1^{-1})=\chi^0+\Op(n^{-1/2}).
\]
Moreover, for every $\varphi:\R^k\to\R$ in $C^2$ with bounded Hessian,
\[
\frac1n\sum_{i\le n}\varphi(\ell_i(x_1))=\E\varphi(\ell^*)+\Op(n^{-1/2}),\qquad
\frac1p\sum_{j\le p}\varphi(\rho_j(x_1))=\E\varphi(\rho^*)+\Op(n^{-1/2}).
\]
\end{corollary}

\begin{remark}[Reading \cref{cor:rowlaw} as DMFT]\label{rem:rowlaw-dmft}
In the dynamical applications, row $j$ of $R$ holds the trajectory $t\mapsto w_j(t)$ of coordinate $j$ (or its Galerkin
coefficients), together with its conjugate (dual) field. The rows of $L$ hold residual-type fields, one per sample.
\begin{itemize}[nosep]
\item \emph{Correlations.} $\Gamma_R(x_1)$ contains the empirical two-time correlations $p^{-1}\sum_jw_j(t)w_j(t')$. The corollary says
that they converge to the DMFT correlation function contained in $Q_R$.
\item \emph{Trajectories.} The row average $p^{-1}\sum_j\varphi(\rho_j(x_1))$ is the integral of $\varphi$ against the empirical law of
the $p$ trajectories. The corollary says that it converges to $\E\varphi(\rho^*)$, where $\rho^*$ is the effective single-coordinate
process given by the row problem. This is the DMFT statement at the level of trajectories (see \cref{thm:obs-w2} for convergence of
the laws themselves).
\item \emph{Responses.} The response statement has the same meaning at finite $n$. If a source $b_j^\top\rho_j$ is added to row $j$ of
$\Omega_1$, then $\partial x_1/\partial b_j=-H_1^{-1}(e_{R_j}\otimes I_k)$, as in the discussion after \cref{def:fp}. So
$\chi_R(H_1^{-1})=p^{-1}\sum_j(H_1^{-1})_{R_jR_j}$ is minus the average response of a coordinate's trajectory to a small perturbation of
its own dynamics. The corollary says that these responses converge to the DMFT response function $\chi^0_R$.
\end{itemize}
\end{remark}

A first consequence of \cref{thm:main} is that the fixed point of \cref{def:fp} is unique. The idea is that the original
problem ($s=1$) does not depend on the frozen parameters, so two fixed points must both be close to the same empirical
quantities.

\begin{corollary}[Uniqueness of the fixed point]\label{cor:fp-unique}
Under (A1)--(A3) the fixed point of \cref{def:fp} is unique.
\end{corollary}
\begin{proof}
Let $(Q,\chi^0,S)$ and $(Q',\chi^{0\prime},S')$ be fixed points; they exist by \cref{prop:fp-exist}. Neither depends on $n$: both are
defined by the row problems, whose laws depend only on $f^L$, $f^R$, the laws of the row inputs, $\alpha$ and $k$. The frozen
parameters enter $\Omega_s$ only for $s<1$, so the saddle point $x_1$ and the Hessian $H_1$ of the original problem are the same
for both. Apply \cref{thm:main} at $s=1$ once with each fixed point, with constants $C$ and $C'$. By the triangle inequality,
\[
\norm{Q-Q'}\le\norm{\E\Gamma(x_1)-Q}+\norm{\E\Gamma(x_1)-Q'}\le\frac{C+C'}{\sqrt n},
\]
and likewise $\norm{\chi^0-\chi^{0\prime}}\le(C+C')/\sqrt n$. The left-hand sides do not depend on $n$, so letting $n\to\infty$ gives
$Q=Q'$ and $\chi^0=\chi^{0\prime}$. Hence $S=S'$, by the last line of \cref{def:fp}.
\end{proof}
\noindent In particular, the damped iteration of \cref{rem:damped}, whenever it converges, converges to the fixed point. Indeed,
the fixed-point map $\mathcal F$ is continuous, so the limit of the iteration is a fixed point, and there is only one. No condition
on the spectral radius of the linearised fixed-point map is needed for existence, uniqueness or the comparison.

\subsection{Observables at the stationary point: what transfers from \texorpdfstring{$s=0$}{s = 0} to \texorpdfstring{$s=1$}{s = 1}}\label{sec:observables}

\Cref{cor:rowlaw} covers Gram matrices, responses and row averages of $C^2$ functions. This subsection asks the general
question: which functions of the saddle point have the same mean in the original problem ($s=1$) and in the decoupled problem
($s=0$)?

An \emph{observable} is a measurable function $\zeta(x;\xi)$ of the optimisation variables $x$ and of the row inputs
$\xi=(\xi_i,\varsigma_j)_{i,j}$ (labels, noise, teacher coordinates, sources), but \emph{not} of $X$ or of the auxiliary Gaussians
$g,h$. We call such observables \emph{$X$-free}. We ask when $\E\zeta(x_1;\xi)$, a mean over the original problem, is close to
$\E\zeta(x_0;\xi)$, a mean over the decoupled problem, whose rows are i.i.d.\ copies of the row problems of \cref{def:rows}. Since
$\xi$ is independent of $(X,g,h)$, all identities of \cref{sec:ibp} hold conditionally on $\xi$, with $\Phi=\zeta(\cdot;\xi)$.

The first result is a general bound in terms of the size of the first two derivatives of $\zeta$.

\begin{theorem}[Observable comparison: quantitative form]\label{thm:obs}
Assume (A1)--(A3). Let $\zeta$ be $X$-free and $C^2$ in $x$, and let $\zeta$, $\nabla_x\zeta$ and $\nabla_x^2\zeta$ grow at most
polynomially in $(x,\xi)$ (with constants that may depend on $n$; this is needed only to justify the integrations by parts and
dominated convergence). Let
\[
M_1(\zeta):=\sup_{s\in[0,1]}\big(\E\norm{\nabla_x\zeta(x_s;\xi)}^4\big)^{1/4},\qquad
M_2(\zeta):=\sup_{s\in[0,1]}\big(\E\norm{\nabla_x^2\zeta(x_s;\xi)}^2\big)^{1/2}.
\]
Then, with $C$ depending only on $(\mu,c_3,c_4,k,\alpha)$ and the moments of the row inputs,
\[
\sup_{s\in[0,1]}\big|\E\zeta(x_s;\xi)-\E\zeta(x_0;\xi)\big|\le C\big(M_1(\zeta)+\sqrt n\,M_2(\zeta)\big).
\]
\end{theorem}
\noindent The proofs of \cref{thm:obs,thm:obs-w2,cor:chaos} are given in \cref{app:proofs-obs}. The bound is useful when
$M_1=o(1)$ and $M_2=o(n^{-1/2})$. This is the case for \emph{normalised} observables, such as averages over rows, as the next
corollary shows.

\begin{corollary}[Normalised smooth observables]\label{cor:obs-smooth}
Suppose that, for some $q$ and $C_\zeta$ and all $x,\xi$,
\[
\norm{\nabla_x\zeta(x;\xi)}\le\frac{C_\zeta}{\sqrt n}\Big(1+\frac{\norm x}{\sqrt n}+\frac{\norm\xi}{\sqrt n}\Big)^q,\qquad
\norm{\nabla_x^2\zeta(x;\xi)}\le\frac{C_\zeta}{n}\Big(1+\frac{\norm x}{\sqrt n}+\frac{\norm\xi}{\sqrt n}\Big)^q,
\]
and that $\zeta(0;\cdot)$ grows at most polynomially. Then $\sup_s|\E\zeta(x_s)-\E\zeta(x_0)|\le Cn^{-1/2}$. If moreover $\zeta$ satisfies the
same gradient bound in $\xi$, then $\Var\zeta(x_s)\le C/n$, and hence $\zeta(x_1)=\E\zeta(x_0)+\Op(n^{-1/2})$. The same variance bound
holds for i.i.d.\ row inputs with any law (for instance $\pm1$ labels) such that the inputs and the row gradients at the origin,
$\nabla f^L(0;\xi_1)$ and $\nabla f^R(0;\varsigma_1)$, have finite moments of all orders, and with no condition on $\partial_\xi$ in (A1), if
the gradient bound in $\xi$ is replaced by a bounded-difference condition: for fixed reference values $\xi^\circ,\varsigma^\circ$, replacing
the input $\xi_i$ of one row by $\xi^\circ$ (or $\varsigma_j$ by $\varsigma^\circ$) changes $\zeta(x;\xi)$ and $\nabla_x\zeta(x;\xi)$ by at most
\[
\frac{C_\xi}{n}\Big(1+\frac{\norm x}{\sqrt n}+\frac{\norm\xi}{\sqrt n}\Big)^q\big(1+\norm{\xi_i}+\norm{\xi^\circ}\big).
\]
\end{corollary}
\noindent Examples are smooth functions of the Gram matrices (such as $\log\det(I+\Gamma)$, or correlation functions), row averages
$n^{-1}\sum_i\varphi(\ell_i,\xi_i)$ with $\nabla^2\varphi$ bounded, U-statistics $n^{-2}\sum_{i,i'}\varphi(\ell_i,\ell_{i'})$, quadratic
forms $n^{-1}\ip{x_L}{Ax_L}$ with $A$ deterministic and $\norm A\le1$, and training losses written through the BEN dual
variables. The variance statement uses the Poincar\'e argument of \cref{lem:var}. The bounded-difference version needs neither a
Poincar\'e inequality nor differentiability in the row inputs, and so covers discrete inputs without conditioning on them.
Observables that do not depend on the row inputs satisfy the condition trivially.

\noindent The proof of the bounded-difference version is given in \cref{app:proofs-obs}.

\begin{remark}[The moment cost of the row-input factor]\label{rem:obs-moments}
The bounds of \cref{cor:obs-smooth} contain the factor $\lambda=\norm\xi/\sqrt n$. This remark records what that factor costs.
\begin{itemize}[nosep]
\item \emph{Where the cost comes from.} For fixed row inputs, the bounds of \cref{cor:obs-smooth} are bounds uniform in $x$ with the
constant $C_\zeta(1+\lambda)^q$. When expectations are taken jointly over the row inputs and $X$, this constant is random, and
every term of the argument needs H\"older's inequality to separate it from the rest. This raises the moment condition.
\item \emph{Gaussian row inputs.} All moments are finite, as in \cref{thm:nonconvex}, so the statements are unchanged.
\item \emph{Row inputs with finitely many moments.} Consider the MSR actions of \cref{sec:nonconvex} with i.i.d.\ row inputs. If the
bounds hold uniformly in $\xi$ (no factor $\lambda$), our argument needs finite moments of order $16(q+1)$ of the row gradients at the
origin (for gradient descent, of $\ell'(0;y_i)$ and $w_{0,j}$). With the factor $\lambda$ it needs moments of order $32(q+1)$, and in
addition $\E(1+\lambda)^{8q}<\infty$.
\item \emph{Row inputs with no Poincar\'e inequality,} such as minibatch masks that are not conditioned on (\cref{thm:sgd}). Here
the gradient bound in $\xi$ is replaced by the bounded-difference condition of \cref{cor:obs-smooth}, which already contains the
factor $(1+\norm x/\sqrt n+\lambda)^q$. The variance bound then holds for the MSR actions under the same moment conditions. The proof
is an Efron--Stein argument whose weight becomes $(1+\norm{x_0}/\sqrt n)(1+\lambda)$; its moments are split by $ab\le(a^2+b^2)/2$.
\end{itemize}
These moment counts are those of our argument, which is the one checked in the Lean formalisation.
\end{remark}

The next theorem drops the smoothness: it describes the empirical law of the rows, and needs only continuity of the test
functions. We use the Wasserstein distance of order $2$ between probability measures $\nu,\nu'$ with finite second moments,
\[
W_2(\nu,\nu')^2=\inf_\pi\int|z-z'|^2\,d\pi(z,z'),
\]
where the infimum is over all couplings $\pi$ of $\nu$ and $\nu'$ (joint laws with marginals $\nu$ and $\nu'$). Convergence in
$W_2$ is equivalent to weak convergence together with convergence of second moments. We write $\cY$ for the space in which the
row inputs take values.

\begin{theorem}[Empirical row laws under minimal regularity]\label{thm:obs-w2}
Assume (A1)--(A3). For $s\in[0,1]$ let
\[
\hat\mu^L_s=\frac1n\sum_{i\le n}\delta_{(\ell_i(x_s),\,\xi_i)},\qquad \hat\mu^R_s=\frac1p\sum_{j\le p}\delta_{(\rho_j(x_s),\,\varsigma_j)}
\]
be the empirical laws of the pairs (row, row input), and let $\mu^L=\mathrm{Law}(\ell^*,\xi)$ and $\mu^R=\mathrm{Law}(\rho^*,\varsigma)$ be
the corresponding laws in the row problems of \cref{def:rows}. These are probability measures on $\R^k\times\cY$. Test functions
are maps $\varphi:\R^k\times\cY\to\R$, written $\varphi(a,b)$: the first argument $a$ stands for a row ($\ell_i$ or $\rho_j$) and the
second argument $b$ for its row input ($\xi_i$ or $\varsigma_j$). Then for every $s\in[0,1]$:
\begin{enumerate}[label=(\roman*),nosep]
\item \emph{($W_2$ convergence.)} $W_2(\hat\mu^L_s,\mu^L)\to0$ and $W_2(\hat\mu^R_s,\mu^R)\to0$ in probability.
\item \emph{(Test functions.)} Let $\varphi$ be of one of two types: (a) continuous with $|\varphi(a,b)|\le C(1+|a|^2+|b|^2)$, or (b)
bounded and continuous at $\mu^L$-almost every point. Then $\int\varphi\,d\hat\mu^L_s\to\int\varphi\,d\mu^L$ both in probability and in
$L^1$, that is, $\E\big|\int\varphi\,d\hat\mu^L_s-\int\varphi\,d\mu^L\big|\to0$. The same holds for $R$, with $\mu^R$ in place of $\mu^L$.
\item \emph{(Rates.)} Suppose $|\varphi(0,b)|\le C(1+|b|^2)$. We bound the mean error
$\big|\E\int\varphi\,d\hat\mu^L_s-\int\varphi\,d\mu^L\big|$ in two cases.
\begin{itemize}[nosep]
\item If $\varphi(\cdot,b)\in C^2$ for each $b$, with $|\nabla_a\varphi(a,b)|\le C(1+|a|+|b|)$ and $|\nabla_a^2\varphi(a,b)|\le C$, the
mean error is $O(n^{-1/2})$.
\item If $\varphi$ is only pseudo-Lipschitz of order 2 in $a$, that is,
$|\varphi(a,b)-\varphi(a',b)|\le C(1+|a|+|a'|+|b|)|a-a'|$ for all $a,a',b$, the mean error is $O(n^{-1/4})$.
\end{itemize}
The same holds for $R$.
\end{enumerate}
\end{theorem}

\noindent Exchangeability of the rows turns these statements about empirical laws into statements about a fixed set of rows.

\begin{corollary}[Single coordinates and propagation of chaos]\label{cor:chaos}
Assume (A1)--(A3), fix $m\ge1$, and let $\mu^L$ be the row law of \cref{thm:obs-w2}. Let $\varphi:(\R^k\times\cY)^m\to\R$ be of one of two
types: (a) continuous with $|\varphi|\le C(1+\sum_{i\le m}(|a_i|+|b_i|)^{2-\eps})$ for some $\eps>0$, or (b) bounded and continuous at
$(\mu^L)^{\otimes m}$-almost every point. Then
\[
\E\,\varphi\big((\ell_1(x_1),\xi_1),\dots,(\ell_m(x_1),\xi_m)\big)\longrightarrow\E\,\varphi\big((\ell^{*(1)},\xi^{(1)}),\dots,(\ell^{*(m)},\xi^{(m)})\big),
\]
where $(\ell^{*(1)},\xi^{(1)}),\dots,(\ell^{*(m)},\xi^{(m)})$ are i.i.d.\ copies of $(\ell^*,\xi)$. The same holds for rows of $R$, and jointly
for finitely many rows of $L$ and of $R$. In the dynamical application: the trajectory of any fixed coordinate $w_1(\cdot)$ converges
in law to the effective single-coordinate process, and any fixed finite set of coordinates becomes asymptotically independent.
\end{corollary}

\begin{remark}[What is and is not needed]\label{rem:necessity}
\begin{enumerate}[label=(\alph*),nosep]
\item \emph{$X$-freeness is necessary.} Consider the observable $\zeta(x)=n^{-1}\norm{XR}_F^2$ that involves $X$. Since $x_0$ is independent of $X$,
$\E\zeta(x_0)=\E\tr\Gamma_R(x_0)$ exactly. But $\E\zeta(x_1)$ differs from this by an amount of order one. In \cref{tab:observables} the
difference is $-0.056\pm0.007$ at $p=80$, or $8$ standard errors (over seeds). A second example is the training residual of the BEN
problem of \cref{sec:ben}. Recomputed through $X$ as $n^{-1}\norm{Xw(T)-y}^2$, its $s=0$ and $s=1$ means differ by $-0.086\pm0.004$ at
$p=80$, that is $21$ standard errors. The same quantity written through the BEN dual variable $v_1(T)$ is $X$-free, and it transfers
(no significant difference in \cref{tab:observables}). A rigorous example of the same kind holds in every dimension. Take the ridge
saddle problem
\[
\Omega(\ell,r)=\ell^\top Xr-\tfrac12\norm{\ell}^2+a\cdot\ell+\tfrac{\lambda}{2}\norm{r}^2,\qquad\norm{a}^2=n,
\]
and the observable $\zeta(x)=n^{-1}\ell^\top Xr$, which is normalised but involves $X$. Its mean is exactly $0$ at any $x_0$
independent of $X$. At the saddle point, stationarity gives $r=-\lambda^{-1}X^\top\ell$ (so $\ell^\top Xr=-\lambda^{-1}\norm{X^\top\ell}^2$) and
$(I+\lambda^{-1}XX^\top)\ell=a$, hence $\norm{X^\top\ell}^2=a^\top XX^\top(I+\lambda^{-1}XX^\top)^{-2}a$. Applying the scalar inequality
$(1+u)^{-2}\ge1-2u$ ($u\ge0$) to the eigenvalues of $\lambda^{-1}XX^\top$ gives
$\norm{X^\top\ell}^2\ge\norm{X^\top a}^2-2\lambda^{-1}\norm{XX^\top a}^2$. Since $\E\norm{X^\top a}^2=n$ and
$\E\norm{X}^4\le C$ with $C=1536(\alpha^2+1)$, this gives $\E\zeta(x_1)\le-1/(2\lambda)$ for all $n$ and $p$ as soon as
$\lambda\ge4C$. So observables that involve $X$ must first be rewritten in terms of the saddle
variables. BEN always allows this, since the residuals are $\psi^{*\prime}(v_1)$.
\item \emph{Normalisation is sufficient; necessity is open.} \Cref{thm:obs} gives $o(1)$ exactly when $M_1=o(1)$ and $M_2=o(n^{-1/2})$.
Observables with $M_1=O(1)$ that see only finitely many rows are recovered by exchangeability (\cref{cor:chaos}). For un-normalised
observables at the fluctuation scale, such as $n(\Gamma-Q)_{11}^2$, the method gives no conclusion. Numerically no difference is
detected (\cref{tab:observables}), so the comparison may extend to the scale of the central limit theorem; this would require a
second-order version of the argument.
\item \emph{Regularity.} For empirical row laws, the natural minimal class is that of functions that are continuous $\mu$-a.e.\ and of quadratic
growth. Convergence for all of them is equivalent to the $W_2$ statement \cref{thm:obs-w2}(i), which implies both test-function classes
of \cref{thm:obs-w2}(ii). Without continuity on a set of positive $\mu$-measure, convergence of
$\int\varphi\,d\hat\mu$ fails in general (portmanteau theorem). For observables that are not row averages our method needs $C^2$;
Gaussian smoothing in dimension $d\sim n$ is too costly to remove this in general.
\item \emph{Problem assumptions.} Gaussianity of $X$ and of $(g,h)$ is used essentially, through integration by parts. Strong
convexity is not needed for gradient flow, at the price of losing the rate (\cref{sec:convex}). Smoothness ($C^4$, with bounded third
and fourth derivatives) is used in the identities. Non-smooth losses or regularisers (hinge, $\ell^1$) would require a
Moreau-envelope version of \cref{lem:gfstab}, which we have not done.
\end{enumerate}
\end{remark}

\section{Exact identities and the proof of the main theorem}\label{sec:proofidea}

The proof of \cref{thm:main} follows one idea. At $s=0$ the means of the Gram matrices and responses equal $(Q,\chi^0)$ exactly.
We show that their $s$-derivatives are small whenever they are close to $(Q,\chi^0)$, and then integrate from $s=0$ to $s=1$. The
proof has three steps.
\begin{enumerate}[label=(\arabic*),nosep]
\item \emph{Exact identities} (\cref{sec:ibp}). Gaussian integration by parts, in $X$ and in the frozen field $\psi$, gives exact
formulas for the $s$-derivatives of the value, of any observable and of the responses.
\item \emph{Bounds on the remaining terms} (\cref{sec:est-summary}, proved in \cref{sec:estimates}). In these formulas the large
terms cancel. Each remaining term is either small, of size $O(n^{-1/2})$, or proportional to the distance from $(Q,\chi^0)$.
\item \emph{Gr\"onwall's inequality} (\cref{sec:proof-main}). A derivative bounded by the distance itself, plus $O(n^{-1/2})$, keeps
the distance at $O(n^{-1/2})$, because the distance starts at zero.
\end{enumerate}

\subsection{Gaussian integration-by-parts identities}\label{sec:ibp}

Throughout this subsection $s\in(0,1)$ is fixed. We write $x=x_s$ for the saddle point and $H=H_s=\nabla^2\Omega_s(x_s)$ for the
Hessian there, as in \cref{def:frozen}. Recall the self-energy map $\cS$, the matrices $W(x)$ and $\cG(Q)$ of \cref{def:ops}, and the
matrix $\cS_0$ of \cref{def:frozen}. We define three $d\times d$ matrices:
\[
\Xi \eqdef H^{-1}W(x)H^{-1},\qquad \Xi_Q \eqdef H^{-1}\cG(Q)H^{-1},\qquad \Delta\cS \eqdef \cS[H^{-1}]+\cS_0 .
\]
The matrix $\Delta\cS$ measures how far the Onsager term is from cancelling the self-energy, and $\Xi-\Xi_Q$ how far the covariance
$W(x)$ produced by $X$ is from the covariance $\cG(Q)$ of the frozen field. Write $\chi_{L,R}=\chi_{L,R}(H^{-1})$ and $\Gamma_{L,R}=\Gamma_{L,R}(x)$
for the empirical responses and Gram matrices, and
\[
\delta\chi=\chi-\chi^0,\qquad \Delta=\Gamma-Q
\]
for their deviations from the fixed point. By \cref{lem:structure}, and since $\cS_0=-(I_n\otimes\chi^0_R\oplus I_p\otimes\alpha\chi^0_L)$,
\begin{equation}\label{eq:decomp}
\begin{aligned}
\Delta\cS&=\underbrace{I_n\otimes\delta\chi_R\oplus I_p\otimes\alpha\,\delta\chi_L}_{\text{response deviation}}
+\cS_o[H^{-1}],\\
W-\cG(Q)&=\underbrace{I_n\otimes\Delta_R\oplus I_p\otimes\alpha\Delta_L}_{\text{Gram deviation}}+\cR .
\end{aligned}
\end{equation}
So each of the two differences is a first-order term, linear in $\delta\chi$ or $\Delta$, plus a small remainder ($\cS_o$ or $\cR$).

\paragraph{Notation for derivatives of $f$.} For $u\in\R^d$ we write $\nabla^3f[u]$ for the $d\times d$ matrix
$(\nabla^3f[u])_{bc}=\sum_a\partial^3_{abc}f\,u_a$, the derivative of the Hessian $\nabla^2f$ in the direction $u$. For $d\times d$
matrices $A,N$ let $\nabla^3f[u,A] \eqdef \tr(\nabla^3f[u]A)$ and $\nabla^4f[A,N] \eqdef \sum_{abcd}\partial^4_{abcd}f\,A_{ab}N_{cd}$. All of
these are \emph{row-local}. Since $f$ is a sum of row terms (A1), its derivatives of every order vanish unless all indices lie in the
same row block. So $\nabla^3f[u]$ is row-block-diagonal, and its block for row $r$ depends only on $x_r$ and $u_r$; likewise
$\nabla^3f[u,A]$ and $\nabla^4f[A,N]$ only involve the diagonal blocks $A_{rr}$, $N_{rr}$. Finally, let
\[
q_{ij} \eqdef H^{-1}E_{ij}x\in\R^d,\qquad\text{so that}\qquad p^{-1}\textstyle\sum_{ij}q_{ij}q_{ij}^\top=\Xi
\]
by the definition of $W$.

The saddle point $x_s$ is a smooth function of $s$, of $X$ and of $\psi$ (\cref{thm:blockdef}). The next lemma gives its first
derivatives, and those of the Hessian. They are found by differentiating the saddle-point equation $\nabla\Omega_s(x_s)=0$.

\begin{lemma}[Derivatives of the saddle point]\label{lem:deriv}
Assume (A1)--(A3) and let $s\in(0,1)$. Then
\[
\partial_sx=-H^{-1}\Big(\tfrac1{2\sqrt s}\cX x-\tfrac1{2\sqrt{1-s}}\psi-\cS_0x\Big),\qquad
\partial_{X_{ij}}x=-\sqrt s\,q_{ij},\qquad \partial_{\psi}x=-\sqrt{1-s}\,H^{-1},
\]
where $\partial_\psi x$ is the $d\times d$ Jacobian matrix of $x$ in $\psi$, and
\[
\partial_{X_{ij}}H=\sqrt s\,(E_{ij}-\nabla^3f[q_{ij}]),\qquad \partial_{\psi_b}H=-\sqrt{1-s}\,\nabla^3f[H^{-1}e_b],
\]
where $e_b$ is the $b$-th standard basis vector of $\R^d$.
\end{lemma}
\begin{proof}
The saddle point solves $\nabla\Omega_s(x_s)=0$, where
$\nabla\Omega_s(x)=\sqrt s\,\cX x+\sqrt{1-s}\,\psi+\nabla f(x)+(1-s)\cS_0x$. Differentiate this equation in $s$, in $X_{ij}$ or in $\psi$,
and solve for the derivative of $x$ using the invertibility of $H$. For example, in $X_{ij}$ we get
$\sqrt s\,E_{ij}x+H\,\partial_{X_{ij}}x=0$. The derivatives of $H=\sqrt s\,\cX+\nabla^2f(x)+(1-s)\cS_0$ follow by the chain rule, since
$\partial(\nabla^2f(x))=\nabla^3f[\partial x]$.
\end{proof}

We use Gaussian integration by parts in two forms. Since the $X_{ij}$ are independent $\mathcal N(0,1/p)$ and $\psi\sim\mathcal N(0,\cG(Q))$,
\[
\E[X_{ij}F]=p^{-1}\E[\partial_{X_{ij}}F],\qquad \E[\psi_aF]=\sum_b\cG(Q)_{ab}\E[\partial_{\psi_b}F]
\]
for smooth $F$ of moderate growth. Both apply to all the quantities below: by \cref{thm:blockdef}, $\norm{H^{-1}}\le1/\mu$, and all
quantities are polynomially bounded in $\norm x$ (\cref{lem:regs}).

We now give the three identities. The first is for the mean saddle value $\E V(s)$.

\begin{proposition}[Value identity]\label{prop:V}
Assume (A1)--(A3). For $s\in(0,1)$, with $\delta\chi$ and $\Delta$ as above,
\begin{align*}
\frac{d}{ds}\E V(s)&=-\tfrac12\E\tr\big(H^{-1}(W-\cG(Q))\big)-\E\,\mathsf S(x)\\
&= n\,c_\star-\tfrac n2\,\E\big[\tr(\delta\chi_L\,\Delta_R)+\tr(\delta\chi_R\,\Delta_L)\big]-\tfrac12\E\tr(H^{-1}\cR).
\end{align*}
At the fixed point, $c_\star$ is the constant \eqref{eq:cstar}. The identity does not need the fixed-point equations for $Q$: it holds
for \emph{any} frozen parameters $(Q,S)$ with $S\in\cP$, if $\chi^0$ and $c_\star$ are defined from $S$ through $\chi^0_R=-2S_L$,
$\chi^0_L=-2S_R/\alpha$ and \eqref{eq:cstar}.
\end{proposition}

The second identity is for the mean of a general function $\Phi$ of the saddle point. We say that $\Phi\in C^2(\R^d)$ has
\emph{polynomial growth} if $|\Phi(x)|$, $\norm{\nabla\Phi(x)}$ and $\norm{\nabla^2\Phi(x)}$ are all at most $C(1+\norm x^q)$ for some
$C,q$ (which may depend on $n$).

\begin{proposition}[Observable identity (O1)]\label{prop:O1}
Assume (A1)--(A3). Let $\Phi\in C^2(\R^d)$ have polynomial growth, and let $u \eqdef H^{-1}\nabla\Phi(x)$. Then
\[
\frac d{ds}\E\Phi(x_s)=\E\big[u^\top\Delta\cS\,x\big]+\tfrac12\E\tr\big(\nabla^2\Phi\,(\Xi-\Xi_Q)\big)-\tfrac12\E\,\nabla^3f[u,\Xi-\Xi_Q].
\]
\end{proposition}

The third identity is for the mean responses. To test the response matrices $\chi_L,\chi_R$ in a given direction, fix two
symmetric $k\times k$ \emph{test matrices} $\Theta_L,\Theta_R$ and form the $d\times d$ row-block-diagonal matrix
\[
\Pi=I_n\otimes\tfrac1n\Theta_L\ \oplus\ I_p\otimes\tfrac1p\Theta_R .
\]
Then $\tr(\Pi H^{-1})=\tr(\Theta_L\chi_L)+\tr(\Theta_R\chi_R)$, so $\E\tr(\Pi H^{-1})$ is a linear functional of the mean responses.

\begin{proposition}[Response identity (O2)]\label{prop:O2}
Assume (A1)--(A3), and let $\Pi$ be as above. Define the $d\times d$ matrix $N$, the vectors $w,v\in\R^d$, the linear map $\cT$ on
$d\times d$ matrices, and the scalar $C_1$ by
\[
N=H^{-1}\Pi H^{-1},\qquad w_c=\sum_{ab}\partial^3_{abc}f\,N_{ab},\qquad v=H^{-1}w,
\]
\[
\cT(A)=\sum_{cd}A_{cd}\tr(\partial_c\nabla^2f\,H^{-1}\,\partial_d\nabla^2f\,N),\qquad
C_1=p^{-1}\sum_{ij}\tr(\nabla^3f[q_{ij}]\,N\,E_{ij}H^{-1}),
\]
where $\partial_c\nabla^2f$ is the derivative of the Hessian of $f$ in coordinate $c$. Then
\begin{align*}
\frac d{ds}\E\tr(\Pi H^{-1})={}&\E\tr(N\Delta\cS)-\E[v^\top\Delta\cS\,x]
+\tfrac12\E\nabla^3f[v,\Xi-\Xi_Q]-\tfrac12\E\nabla^4f[\Xi-\Xi_Q,N]\\
&+\E[\cT(\Xi)-\cT(\Xi_Q)]-2\E C_1 .
\end{align*}
\end{proposition}
\noindent The proofs of \cref{prop:V,prop:O1,prop:O2} are given in \cref{app:proofs-ibp}. In each of them, every term on the
right-hand side contains $\Delta\cS$, $\Xi-\Xi_Q$, $W-\cG(Q)$ or $C_1$. By \eqref{eq:decomp}, all of these are small when the deviations
$\delta\chi$ and $\Delta$ are small.

\begin{remark}[Hypotheses used by the identities]\label{rem:ibp-hyp}
The proofs of \cref{lem:deriv}, \cref{prop:O1}, \cref{prop:O2}, the first form of \cref{prop:V}, and the continuity and
integrated forms of \cref{lem:regs} for $\E\Phi(x_s)$, $\E\tr(\Pi H^{-1})$ and $\E V(s)$ use less than (A1)--(A3). They use
neither row separability nor the uniform bounds $c_3,c_4$ on the third and fourth derivatives from (A1), and no regularity in the
row inputs. They need only the following:
\begin{itemize}[nosep]
\item $f\in C^4$, with $\nabla^2f$ block-definite with constant $\mu$ (\cref{lem:B}) and $\norm{\nabla^3f(x)}$ polynomially bounded in
$\norm x$ (for \cref{prop:O2} also $\norm{\nabla^4f(x)}$);
\item $\cX$ couples only min to max variables, and $S\in\cP$;
\item $\psi$ is any centred Gaussian vector independent of $X$, with $\cG(Q)$ replaced by its covariance;
\item for \cref{prop:O2}, $\Pi$ is any fixed symmetric matrix.
\end{itemize}
Row separability and $c_3,c_4$ enter only through the estimates of \cref{sec:est-summary}.
\end{remark}

\begin{remark}[Mechanism]\label{rem:mechanism}
In each identity the large, zeroth-order terms cancel in pairs.
\begin{itemize}[nosep]
\item Integration by parts in $X$ produces the self-energy $\cS[H^{-1}]$. The Onsager term contributes $\cS_0$, which cancels it up to
$\cS_d[H^{-1}]-\cS_d[M_0]$ (the response deviation) and the small off-diagonal part $\cS_o[H^{-1}]$.
\item Every term that integration by parts in $X$ produces with $\Xi = H^{-1}WH^{-1}$ is matched by a term from integration by
parts in $\psi$ with $\Xi_Q=H^{-1}\cG(Q)H^{-1}$. The difference involves only the Gram deviation and the small remainder $\cR$.
\end{itemize}
What remains is linear in the response deviation $\delta\chi$ or in the Gram deviation $\Delta$, or is a crossing term ($\cS_o$, $\cR$,
$C_1$). The identities are exact for every $n$ and every choice of frozen parameters.
\end{remark}

\subsection{Bounds on the remaining terms}\label{sec:est-summary}
By \eqref{eq:decomp}, every term on the right-hand sides of \cref{prop:O1,prop:O2} is of one of two kinds.
\begin{itemize}[nosep]
\item \emph{Crossing terms} contain one of the off-diagonal remainders $\cS_o[H^{-1}]$ or $\cR$ of \cref{lem:structure}, or the term
$C_1$. These are small for every realisation: \cref{lem:crossing} shows that they are $O(n^{-1/2})$, uniformly in $s$, for normalised
observables.
\item \emph{First-order terms} are linear in the response deviation $\delta\chi=\chi-\chi^0$ or in the Gram deviation $\Delta=\Gamma-Q$.
\Cref{lem:firstorder} bounds them by $C\mathcal E(s)$, where
\[
\mathcal E(s)=(\E\norm{\delta\chi_s}^2)^{1/2}+(\E\norm{\Delta_s}^2)^{1/2}
\]
is the root-mean-square size of the deviations at $s$.
\end{itemize}
Gr\"onwall's inequality acts on the deviations of the \emph{means}, $\norm{\E\delta\chi_s}$ and $\norm{\E\Delta_s}$, not on $\mathcal E(s)$.
The Gaussian Poincar\'e inequality closes this gap. It shows that $\delta\chi_s$ and $\Delta_s$ fluctuate around their means only on
the scale $n^{-1/2}$ (\cref{lem:var}). So $\mathcal E(s)$ is at most the deviation of the means plus $Cn^{-1/2}$.
Two technical lemmas justify the calculus: a priori moment bounds on $x_s$ (\cref{lem:apriori}), and the regularity of the
expectations in $s$ (\cref{lem:regs}), which allows us to differentiate under the expectation and to integrate by parts. These
lemmas, and the precise powers of $k$ in the constants, are stated and proved in \cref{sec:estimates}.

\subsection{Proof of the main theorem}\label{sec:proof-main}
\begin{proof}[Proof of \cref{thm:main}]
\emph{Step 1: the quantity to control.} Let
\[
\beta(s):=\norm{\E\Gamma_L-Q_L}+\norm{\E\Gamma_R-Q_R}+\norm{\E\chi_L-\chi^0_L}+\norm{\E\chi_R-\chi^0_R},
\]
where $\Gamma_{L,R}=\Gamma_{L,R}(x_s)$ and $\chi_{L,R}=\chi_{L,R}(H_s^{-1})$. At $s=0$ the rows of $x_0$ are independent copies of the row
problems, and $H_0$ is row-block-diagonal with blocks $\nabla^2\omega^{L}(\ell_i)$ and $\nabla^2\omega^R(\rho_j)$. So, by \cref{def:fp},
$\E\Gamma(x_0)=Q$ and $\E\chi(H_0^{-1})=\chi^0$, that is, $\beta(0)=0$ \emph{exactly}.

\emph{Step 2: from mean deviations to $\mathcal E(s)$.} By Minkowski's inequality,
$(\E\norm{\Delta_s}^2)^{1/2}\le\norm{\E\Delta_s}+(\E\norm{\Delta_s-\E\Delta_s}^2)^{1/2}$, and the last term is at most $Cn^{-1/2}$ by the variance
bounds of \cref{lem:var}. The same holds for $\delta\chi_s$. Hence $\mathcal E(s)\le \beta(s)+Cn^{-1/2}$.

\emph{Step 3: a differential inequality.} Fix a symmetric $k\times k$ matrix $\Theta$ with $\norm\Theta_F\le1$. Apply
\cref{prop:O1} to $\Phi=\ip\Theta{\Gamma_L}$ (whose derivatives $\nabla_L\Phi(x)=2n^{-1}L\Theta$ and $\nabla^2_{LL}\Phi=2n^{-1}(I_n\otimes\Theta)$
satisfy \eqref{eq:Phiass}, and likewise for $\ip\Theta{\Gamma_R}$), and \cref{prop:O2} with $(\Theta_L,\Theta_R)=(\Theta,0)$ (and
$(0,\Theta)$). Bound the crossing terms by \cref{lem:crossing} and the first-order terms by \cref{lem:firstorder} and Step~2; \cref{lem:regs}
allows the differentiation. This gives, on $(0,1)$,
\[
\Big|\frac d{ds}\ip\Theta{\E\Gamma_{L,R}}\Big|+\Big|\frac d{ds}\ip\Theta{\E\chi_{L,R}}\Big|\le C\big(\beta(s)+n^{-1/2}\big).
\]
Each term of $\beta$ is the operator norm of a $C^1$ function $m(s)$ (one of $\E\Gamma_L-Q_L$, \dots) with values in the symmetric
$k\times k$ matrices. Such a norm need not be differentiable, so we use the upper right Dini derivative
\[
D^+\beta(s):=\limsup_{h\downarrow0}\frac{\beta(s+h)-\beta(s)}h .
\]
By the triangle inequality, $\big|\norm{m(s+h)}-\norm{m(s)}\big|\le\norm{m(s+h)-m(s)}$, so $D^+\norm{m}(s)\le\norm{m'(s)}$. Since $m(s)$
and hence $m'(s)$ are symmetric,
$\norm{m'(s)}\le\norm{m'(s)}_F=\sup_\Theta\ip\Theta{m'(s)}$, with the supremum over symmetric $\Theta$ with $\norm\Theta_F\le1$, and the display
above bounds each $\ip\Theta{m'(s)}$. Summing the four terms,
\[
D^+\beta(s)\le C'\big(\beta(s)+n^{-1/2}\big)\qquad\text{on }(0,1).
\]

\emph{Step 4: Gr\"onwall.} The function $e^{-C's}(\beta(s)+n^{-1/2})$ is continuous on $[0,1]$ (\cref{lem:regs}) and, by Step~3, has
$D^+[e^{-C's}(\beta(s)+n^{-1/2})]=e^{-C's}(D^+\beta(s)-C'(\beta(s)+n^{-1/2}))\le0$ on $(0,1)$. A continuous function with a non-positive
upper right Dini derivative on $(0,1)$ is non-increasing. Since $\beta(0)=0$,
\[
\beta(s)\le(e^{C's}-1)\,n^{-1/2}\qquad\text{for all }s\in[0,1].
\]
This is the first claim of the theorem.

\emph{Step 5: the value.} The right-hand side of \cref{prop:V} is bounded on $(0,1)$: the factors $s^{-1/2}$ and $(1-s)^{-1/2}$ in
$\partial_s\Omega_s$ disappear after integration by parts. So by \cref{lem:regs}, $\E V(1)-\E V(0)=\int_0^1\frac{d}{ds}\E V(s)\,ds$. We bound
the terms of the second form of \cref{prop:V}. Since $|\tr(AB)|\le k\norm A\norm B$ for $k\times k$ matrices, and by Cauchy--Schwarz,
the bilinear term is at most
\[
kn\,\E[\norm{\delta\chi}\norm\Delta]\le kn\,\mathcal E(s)^2\le kn\,(\beta(s)+Cn^{-1/2})^2=O(1).
\]
For the last term, $|\E\tr(H^{-1}\cR)|\le\norm{H^{-1}}\,\E\norm\cR_*\le\E\norm\cR_*/\mu$, and
$\norm\cR_*\le2k^2\norm\cR\le2k^2\norm L_F\norm R_F/p\le k^2\norm{x_s}^2/p$ by \cref{lem:structure}(ii); its mean is $O(k^2)$ by
\cref{lem:apriori}. Hence $|\E V(1)-\E V(0)-nc_\star|\le C$.

\emph{Step 6: fluctuations and the limit of $V(0)$.} By \cref{lem:var}, $\Var V(s)\le Cn$, so $V(s)=\E V(s)+\Op(\sqrt n)$ for $s=0,1$.
Combined with Step~5 and divided by $n$, this gives $V(1)/n=V(0)/n+c_\star+\Op(n^{-1/2})$. Finally, $V(0)=\sum_i\omega^L_i(\ell_i(x_0))
+\sum_j\omega^R_j(\rho_j(x_0))$ is a sum of independent row values, where $\omega^L_i$ is the row problem with inputs $(\xi_i,h_i)$
(each integrable by (A1) and \cref{lem:B}(ii)).
Since $p/n=\alpha^{-1}$, the law of large numbers gives $V(0)/n\to\E\omega^L(\ell^*)+\alpha^{-1}\E\omega^R(\rho^*)$ in probability.
\end{proof}

\begin{proof}[Proof of \cref{cor:rowlaw}]
\emph{Gram matrices and responses.} By \cref{thm:main}, $\norm{\E\Gamma(x_1)-Q}\le Cn^{-1/2}$. By \cref{lem:var}, each entry of $\Gamma(x_1)$
has variance at most $C/n$, so by Chebyshev's inequality $\Gamma(x_1)-\E\Gamma(x_1)=\Op(n^{-1/2})$. Together,
$\Gamma(x_1)=Q+\Op(n^{-1/2})$. The same argument applies to $\chi(H_1^{-1})$.

\emph{Row averages.} Let $\Phi(x)=n^{-1}\sum_i\varphi(\ell_i)$. Since $\nabla^2\varphi$ is bounded, $|\nabla\varphi(\ell)|\le C(1+|\ell|)$, so
$\norm{\nabla\Phi(x)}=n^{-1}(\sum_i|\nabla\varphi(\ell_i)|^2)^{1/2}\le Cn^{-1}(\sqrt n+\norm x)$ and
$\norm{\nabla^2\Phi(x)}\le n^{-1}\sup\norm{\nabla^2\varphi}$, which satisfies \eqref{eq:Phiass}. Apply \cref{prop:O1} to $\Phi$. By \cref{lem:crossing} the crossing terms are
$O(n^{-1/2})$. By \cref{lem:firstorder}, Step~2 of the proof above and the bound on $\beta$, the first-order terms are at most
$C\mathcal E(s)\le C(\beta(s)+n^{-1/2})\le Cn^{-1/2}$. So $|\frac d{ds}\E\Phi(x_s)|\le Cn^{-1/2}$ on $(0,1)$, and by \cref{lem:regs}
$|\E\Phi(x_1)-\E\Phi(x_0)|\le Cn^{-1/2}$. Since the rows of $x_0$ are copies of $\ell^*$, $\E\Phi(x_0)=\E\varphi(\ell^*)$ exactly.
Finally $\Var\Phi(x_1)\le C/n$ by \cref{lem:var}, and Chebyshev's inequality gives the claim. Rows of $R$ are treated in the same way.
\end{proof}

\section{Gradient descent without convexity}\label{sec:nonconvex}

This is the main application. As in \cref{ex:gd2}, the trajectory of gradient descent is encoded by its Martin--Siggia--Rose
(MSR) action. This is a function of the trajectory and of dual (response) fields, and its stationarity conditions are the update
equations. The encoding needs no convexity, so it applies to arbitrary smooth losses and regularisers.

The frozen path of an MSR action does not satisfy (A3): the action is linear in the dual fields, so the dual--dual block of its
Hessian vanishes. Instead it is \emph{causal}: each field depends only on fields at earlier times. Causality gives what the proof
of \cref{sec:proofidea} really needs. Along the whole path there is a unique stationary point, given by an explicit forward
recursion, and the Hessian there is invertible, with a bound polynomial in $\norm X$ (\cref{lem:causal}). The price is a time
discretisation: the constants grow with the number of steps, and gradient flow is reached by an Euler argument
(\cref{rem:gd-ct}). For convex losses the BEN principle gives a block-definite encoding in continuous time
(\cref{sec:ben,sec:convex}). Static non-convex problems, such as the set of minimisers of a non-convex empirical risk,
have genuinely many optimisers; they are treated in the companion paper \citep{companion}. The long-time behaviour of
gradient descent, which connects the two settings, is the subject of \cref{sec:longtime}.

\subsection{The causal MSR action}\label{sec:msr}
\paragraph{Setting.} Gradient descent with $M$ steps and step size $\eta$,
\[
w_{t+1}=w_t-\eta\,r'(w_t)-\eta X^\top\ell'(Xw_t;y),\qquad t=0,\dots,M-1,\qquad w_0\ \text{a row input},
\]
with $\ell(\cdot;y)$, $r\in C^4$ having bounded second to fourth derivatives and \emph{no convexity assumption}. As in
\cref{ex:gd2}, the loss $\ell$ and the regulariser $r$ act entrywise, and the labels $y_i$ and initial values $w_{0,j}=w^{\rm in}_{0,j}$ are
row inputs. Following \citet{msr1973,janssen1976,dedominicis1978}, introduce the primal fields $z_t=Xw_t$ and
$\tilde u_t=\eta\,\ell'(z_t;y)$, and the dual (response) fields $\hat w_{t+1},\hat z_t,\hat u_t$, one for each defining equation. The MSR
action is the $M$-step version of \eqref{eq:two_step_gradient_msr_action}:
\[
\mathcal A=\sum_{t=0}^{M-1}\Big[\hat w_{t+1}\cdot\big(w_{t+1}-w_t+\eta r'(w_t)\big)+\tilde u_t^\top X\hat w_{t+1}+\hat z_t^\top Xw_t-\hat z_t\cdot z_t
+\hat u_t\cdot\big(\eta\ell'(z_t;y)-\tilde u_t\big)\Big]+\hat w_0\cdot(w_0-w_{0}^{\rm in}).
\]
It is of the form \eqref{eq:omega-setting}, $\tr(L^\top XR)+f$. The \emph{coupled components}, those that meet $X$, form the columns
$L=(\tilde u_0,\dots,\tilde u_{M-1},\hat z_0,\dots,\hat z_{M-1})$, $R=(\hat w_1,\dots,\hat w_M,w_0,\dots,w_{M-1})$ ($k=2M$; the pairing is
$\tilde u_t\leftrightarrow\hat w_{t+1}$, $\hat z_t\leftrightarrow w_t$), plus row-local variables $(z_t,\hat u_t)$ on $L$-rows and $(w_M,\hat w_0)$ on
$R$-rows. All of \cref{sec:setting,sec:ibp,sec:estimates} extend verbatim to rows that carry such additional local variables:
$E_{ij}$ acts on the coupled components only, and the responses are the coupled blocks of the inverses of the row Hessians. As
explained in \cref{ex:gd2}, $\mathcal A$ is linear in the duals $(\hat w,\hat z,\hat u)$, and its stationary point is the gradient-descent
trajectory with all duals equal to zero.

The frozen parameters $(Q,S)$ must respect this structure. We index the rows and columns of the $k\times k$ matrices $Q_L,S_L$ by
the names of the columns of $L$, and those of $Q_R,S_R$ by the names of the columns of $R$. For example, $S_L[\hat z_t,\tilde u_{t'}]$ is
the entry of $S_L$ in row $\hat z_t$ and column $\tilde u_{t'}$. Since column $a$ of $L$ is paired with column $a$ of $R$, an equation such as
$S_L=-\frac12\chi^0_R$ compares entries of partners: $S_L[\hat z_t,\tilde u_{t'}]=-\frac12\chi^0_R[w_t,\hat w_{t'+1}]$.

\begin{definition}[Causal class]\label{def:causal}
The \emph{causal class} $\mathcal K$ is the set of frozen parameters $(Q,S)$ such that $Q_L$ vanishes on the dual components $\hat z$, $Q_R$ vanishes on $\hat w$, and $S_L,S_R$ are supported on
primal--dual pairs and are strictly causal: $S_L[\hat z_t,\tilde u_{t'}]=0$ unless $t'<t$, and $S_R[\hat w_{t+1},w_{t'}]=0$ unless $t'\le t$.
\end{definition}
\noindent In words: the correlations vanish on the dual fields, which are zero at the stationary point, and the Onsager term
only feeds a field at time $t$ with fields at strictly earlier times. The next lemma shows that this makes the stationary point
an explicit forward recursion.

\begin{lemma}[Causal structure of the frozen path]\label{lem:causal}
Let $(Q,S)\in\mathcal K$. For every $s\in[0,1]$ and every realisation, $\Omega_s$ has a unique stationary point $x_s$. Its dual
components vanish, and its primal components are given by the explicit recursion
\begin{align*}
z_t&=\sqrt s\,(Xw_t)_i+\sqrt{1-s}\,\gamma^L_{i,t}+2(1-s)\textstyle\sum_{t'<t}S_L[\hat z_t,\tilde u_{t'}]\,\tilde u_{t'},\qquad \tilde u_t=\eta\,\ell'(z_t;y_i),\\
w_{t+1}&=w_t-\eta r'(w_t)-\sqrt s\,(X^\top\tilde u_t)_j-\sqrt{1-s}\,\gamma^R_{j,t}-2(1-s)\textstyle\sum_{t'\le t}S_R[\hat w_{t+1},w_{t'}]\,w_{t'},
\end{align*}
with $\gamma^L_i\sim\mathcal N(0,Q_R|_{w})$, $\gamma^R_j\sim\mathcal N(0,\alpha Q_L|_{\tilde u})$ the components of the frozen Gaussian field $\psi$
on the dual coordinates $\hat z_t$ and (up to sign) $\hat w_{t+1}$, independent across rows and of $X$. Here
$Q_R|_w=(Q_R[w_t,w_{t'}])_{t,t'<M}$ is the $M\times M$ principal block of $Q_R$ on the $w$-columns (rows and columns both), and
$Q_L|_{\tilde u}=(Q_L[\tilde u_t,\tilde u_{t'}])_{t,t'<M}$ is the block of $Q_L$ on the $\tilde u$-columns. These are the only non-zero blocks,
since $Q_R$ vanishes on $\hat w$ and $Q_L$ on $\hat z$. The $\hat z_t$-component of $\psi_{L_i}=\hat Bh_i$ has covariance $Q_R|_w$ because
$\hat z_t$ is paired with $w_t$, and likewise for $\psi_{R_j}=\sqrt\alpha\hat Ag_j$, since $\hat w_{t+1}$ is paired with $\tilde u_t$. In the notation
of \cref{rem:dmft-gd}, $Q_R|_w=C_w$ and $\alpha Q_L|_{\tilde u}=\alpha C_{\tilde u}$. In (dual, primal) ordering the Hessian at $x_s$ is
$H_s=\begin{psmallmatrix}0&B_s\\B_s^\top&0\end{psmallmatrix}$, where $B_s$ is block lower-triangular in time with unit (up to sign)
diagonal; hence $\norm{H_s^{-1}}=\norm{B_s^{-1}}\le(1+\beta_s)^{3M}$ with $\beta_s\le C(1+\norm X)$, a polynomial in $\norm X$.
\end{lemma}

\noindent The fixed point of \cref{def:fp} lies in the causal class, and it can be found step by step in time.

\begin{lemma}[Existence and uniqueness of the fixed point]\label{lem:causal-fp}
The fixed-point map of \cref{def:fp} maps $\mathcal K$ into itself and has a unique fixed point in $\mathcal K$, obtained by induction
on $t$. It plays the role of \cref{prop:fp-exist,cor:fp-unique} for gradient descent. (The sign
condition $S\in\cP$ has no meaning here, because the MSR action has no min/max split.)
\end{lemma}

\begin{remark}[The DMFT equations in their usual form]\label{rem:dmft-gd}
At $s=0$ the recursion of \cref{lem:causal} is the effective single-coordinate process of DMFT for gradient descent:
\[
z_t=\gamma^L_t+\textstyle\sum_{t'<t}\Sigma_z(t,t')\,\eta\,\ell'(z_{t'};y),\qquad
w_{t+1}=w_t-\eta r'(w_t)-\gamma^R_t-\textstyle\sum_{t'\le t}\Sigma_w(t,t')\,w_{t'},
\]
with $\Sigma_z(t,t')=2S_L[\hat z_t,\tilde u_{t'}]$ and $\Sigma_w(t,t')=2S_R[\hat w_{t+1},w_{t'}]$. By \cref{def:fp} and the pairing, these
memory kernels are averaged responses of the other side. $\Sigma_z(t,t')=-\chi^0_R[w_t,\hat w_{t'+1}]$ is, up to sign, the response
of $w_t$ to a perturbation of the update at step $t'$. $\Sigma_w(t,t')=-\alpha\chi^0_L[\tilde u_t,\hat z_{t'}]$ is, up to sign, the response
of $\eta\ell'(z_t)$ to a perturbation of $z_{t'}$. The Gaussian fields have the covariances $C_w(t,t')=\E w_tw_{t'}$ and
$\alpha\,C_{\tilde u}(t,t')=\alpha\,\E\tilde u_t\tilde u_{t'}$. These are the usual self-consistent equations for the correlation
function, the response function and the memory kernel \citep{mignacco2020,celentano2021}. Strict causality of the kernels
(\cref{def:causal}) is what makes the process explicit.
\end{remark}

\subsection{Comparison theorem}

With the causal structure in place, the main results of \cref{sec:frozen} carry over to gradient descent with any smooth loss.

\begin{theorem}[Non-convex gradient descent]\label{thm:nonconvex}
Let $\ell(\cdot;y)$ and $r$ be $C^4$ with bounded second, third and fourth derivatives (no convexity), $M$ and $\eta$ fixed, and let
the row inputs $(y_i)$, $(w_{0,j})$ be i.i.d.\ Gaussian. Assume moreover that $\ell'$ is $C^1$ jointly in $(z,y)$ with $|\partial_y\ell'|$ bounded. This holds for residual losses
$\ell(z;y)=\ell_0(z-y)$, since $\partial_y\ell'=-\ell_0''$. Then the conclusions of \cref{thm:main} (with $c_\star=0$: the MSR value
vanishes identically), \cref{thm:obs,cor:obs-smooth,thm:obs-w2,cor:chaos} hold for the frozen path of the MSR action, with
constants depending on $M$, $\eta$ and the derivative bounds. In particular the empirical law of single-coordinate trajectories
$(w_{j,0},\dots,w_{j,M})$ converges in $W_2$ to the law of the DMFT process of \cref{lem:causal} at $s=0$, the empirical correlation
and response functions converge to $(Q,\chi^0)$ at rate $n^{-1/2}$, and finitely many coordinates become asymptotically independent.
(As in the remark after \cref{ass:main}, Gaussianity of $(y_i),(w_{0,j})$ and the bound on $|\partial_y\ell'|$ are used only for
the variance of row-input-dependent smooth observables in \cref{cor:obs-smooth}; all remaining conclusions, including
\cref{thm:obs,thm:obs-w2,cor:chaos} and the variance of input-free smooth observables via Efron--Stein, require only finite
polynomial moments of $\ell'(0;y)$ and $w_0$. That variance bound also holds for any
i.i.d.\ laws of $(y_i)$, $(w_{0,j})$ with finite moments of all orders, and with no condition on $\partial_y\ell'$, in the bounded-difference
form of \cref{cor:obs-smooth}.)
\end{theorem}
\noindent The proofs of \cref{lem:causal,lem:causal-fp,thm:nonconvex} are given in \cref{app:proofs-nonconvex}.

\begin{remark}[Continuous time and relation to the literature]\label{rem:gd-ct}
For gradient flow, take $\eta=T/M$. On $\{\norm X\le\sqrt\alpha+2\}$ the vector field is Lipschitz in the normalised norm, so the Euler error is
$O(\eta)$ uniformly in $n$, and the Moore--Osgood argument of \cref{thm:ben-ct} gives the continuous-time statement for non-convex
gradient flow. The growth of the constants of \cref{thm:nonconvex} with $M$ is irrelevant, as $n\to\infty$ is taken first. The
resulting DMFT is the one proved for first-order methods by \citet{celentano2021} (via time discretisation and AMP,
including universality in the distribution of $X$), by \citet{gerbelot2024} (for SGD), and
by \citet{dandi2026} (dynamical cavity method); see also \citet{han2024entrywise}. The contribution here is a Gaussian-comparison proof
in which convexity is replaced by causality, together with the observable statements of \cref{sec:observables} (\cref{sec:lit}).
\end{remark}

\begin{remark}[Why multiplicity does not arise]
The static problem $\min_w\Phi(w)$ in the example of \cref{tab:nonconvex} typically has many local minimisers (each coordinate
may sit in either well of $r$). Gradient descent selects one trajectory, and its MSR action has exactly one stationary point,
uniformly along the interpolation. The comparison is therefore about the algorithm's output, not about the landscape. Taking
$T\to\infty$ (convergence to a particular minimiser) requires control that is uniform in time; see \cref{sec:longtime}.
\end{remark}

\subsection{Stochastic gradient descent: data masks}\label{sec:sgd}

Stochastic gradient descent uses only part of the data at each step. We model this by a $0/1$ mask on $X$. The point of this
subsection is that masks of rank one can be moved from $X$ into the row functions $f^L,f^R$, where they act as discrete row inputs.
The theory above then applies with few changes.

\paragraph{Setting.} At step $t$ the algorithm sees the masked data $\mathsf B_t\odot X$, where $\odot$ is the entrywise product and
$\mathsf B_t\in\{0,1\}^{n\times p}$ is a $0/1$ matrix independent of $X$:
\begin{equation}\label{eq:sgd}
w_{t+1}=w_t-\eta\,r'(w_t)-\frac\eta b\,(\mathsf B_t\odot X)^\top\ell'\big((\mathsf B_t\odot X)w_t;y\big),\qquad t=0,\dots,M-1 .
\end{equation}
Here $b\in(0,1]$ is a fixed normalisation, the batch fraction. Three cases are of interest.
\begin{enumerate}[label=(\alph*),nosep]
\item \emph{Minibatch SGD}: $\mathsf B_t=\mathsf s_t\mathbf 1_p^\top$, with $\mathsf s_{t,i}=1$ if and only if sample $i$ is in the batch at step $t$. Rows of
$\mathsf B_t\odot X$ outside the batch vanish, so the update is $w_t-\eta r'(w_t)-\frac\eta bX^\top(\mathsf s_t\odot\ell'(Xw_t;y))$.
\item \emph{Random feature subsets} (coordinate subsampling, dropout on the inputs): $\mathsf B_t=\mathbf 1_n\mathsf c_t^\top$.
\item \emph{Both}: $\mathsf B_t=\mathsf s_t\mathsf c_t^\top$.
\end{enumerate}
With $\mathsf B_t=\mathbf 1\mathbf 1^\top$ and $b=1$, \eqref{eq:sgd} is the gradient descent of \cref{sec:msr}.

\begin{lemma}[Masks and the bilinear form]\label{lem:mask}
Let $\mathsf B_1,\dots,\mathsf B_k\in\{0,1\}^{n\times p}$ be fixed and $Z_{\mathsf B}(L,R)=\sum_{a\le k}L_{\cdot a}^\top(\mathsf B_a\odot X)R_{\cdot a}$. Then
\[
\E\,Z_{\mathsf B}(x)Z_{\mathsf B}(x')=\frac1p\sum_{i\le n,\,j\le p}\ \sum_{a,b\le k}(\mathsf B_a)_{ij}(\mathsf B_b)_{ij}\,L_{ia}L'_{ib}R_{ja}R'_{jb}.
\]
If every mask has rank one, $\mathsf B_a=\mathsf s_a\mathsf c_a^\top$, then $Z_{\mathsf B}(L,R)=\tr(\tilde L^\top X\tilde R)$, where $\tilde L=\mathbf S\odot L$ and $\tilde R=\mathbf C\odot R$, with
$\mathbf S=(\mathsf s_1,\dots,\mathsf s_k)\in\{0,1\}^{n\times k}$ and $\mathbf C=(\mathsf c_1,\dots,\mathsf c_k)\in\{0,1\}^{p\times k}$.
\end{lemma}
\begin{proof}
The entries of $X$ are independent $\mathcal N(0,1/p)$, which gives the covariance. For a rank-one mask,
$\mathsf s_a\mathsf c_a^\top\odot X=\mathrm{diag}(\mathsf s_a)X\mathrm{diag}(\mathsf c_a)$, so $L_{\cdot a}^\top(\mathsf s_a\mathsf c_a^\top\odot X)R_{\cdot a}=(\mathsf s_a\odot L_{\cdot a})^\top X(\mathsf c_a\odot R_{\cdot a})$.
\end{proof}
\noindent Rank-one masks are therefore invisible to the Gaussian part of the problem: they can be moved onto $L$ and $R$. Row $i$ of $\tilde L$ depends only on row $i$ of $L$
and on the pattern $\mathsf s_i=(\mathsf s_{1,i},\dots,\mathsf s_{k,i})$, and likewise for $R$, so the masks become \emph{discrete row inputs}. For masks of
higher rank the covariance is not a function of Gram matrices (\cref{rem:mask-general}).

\paragraph{The masked MSR action.} Let the masks be rank one, $\mathsf B_t=\mathsf s_t\mathsf c_t^\top$. Put $v_t=\mathsf c_t\odot w_t$, $z_t=Xv_t$,
$\tilde u_t=\frac\eta b\,\mathsf s_t\odot\ell'(z_t;y)$ and $g_t=X^\top\tilde u_t$, so that \eqref{eq:sgd} reads $w_{t+1}=w_t-\eta r'(w_t)-\mathsf c_t\odot g_t$. The
MSR action is
\begin{multline*}
\mathcal A=\sum_{t=0}^{M-1}\Big[\hat w_{t+1}\cdot\big(w_{t+1}-w_t+\eta r'(w_t)+\mathsf c_t\odot g_t\big)+\hat v_t\cdot(v_t-\mathsf c_t\odot w_t)
+\tilde u_t^\top X\hat g_t-\hat g_t\cdot g_t\\
+\hat z_t^\top Xv_t-\hat z_t\cdot z_t+\hat u_t\cdot\big(\tfrac\eta b\,\mathsf s_t\odot\ell'(z_t;y)-\tilde u_t\big)\Big]+\hat w_0\cdot(w_0-w_0^{\rm in}).
\end{multline*}
It has the form $\tr(L^\top XR)+f$ with coupled components $L=(\tilde u_0,\dots,\tilde u_{M-1},\hat z_0,\dots,\hat z_{M-1})$ and
$R=(\hat g_0,\dots,\hat g_{M-1},v_0,\dots,v_{M-1})$, so $k=2M$. The pairing is $\tilde u_t\leftrightarrow\hat g_t$, $\hat z_t\leftrightarrow v_t$, primal with
dual as in \cref{sec:msr}; all other variables are row-local. The masks enter only $f$: the pattern $\mathsf s_i\in\{0,1\}^M$ is a row input of
$L$-row $i$, and $\mathsf c_j\in\{0,1\}^M$ one of $R$-row $j$. For $\mathsf s\equiv\mathsf c\equiv1$ and $b=1$, stationarity in $g_t$ gives $\hat g_t=\hat w_{t+1}$, and
eliminating $g_t,v_t$ returns the action of \cref{sec:msr}. The causal class $\mathcal K$ of \cref{def:causal} is defined as before, with
$\hat w_{t+1}$ replaced by $\hat g_t$ and $w_t$ by $v_t$: $Q_L$ vanishes on $\hat z$, $Q_R$ vanishes on $\hat g$, $S_L[\hat z_t,\tilde u_{t'}]=0$ unless
$t'<t$, and $S_R[\hat g_t,v_{t'}]=0$ unless $t'\le t$.

\begin{assumption}[Masks]\label{ass:mask}
The patterns $\mathsf s_i\in\{0,1\}^M$ ($i\le n$) and $\mathsf c_j\in\{0,1\}^M$ ($j\le p$) are independent of $X$ and of the Gaussian row inputs
$(y_i)$, $(w_{0,j})$, which are i.i.d.\ as in \cref{thm:nonconvex}. Write $\pi^L_n$, $\pi^R_n$ for the empirical laws of the patterns.
\end{assumption}
\noindent The masks may be deterministic or random, and need not be independent across steps or across rows. Sampling with or
without replacement, random reshuffling over epochs and Bernoulli selection are all covered. The decoupled row problems
(\cref{def:rows}) now carry a pattern drawn from $\pi^L_n$ (for $L$-rows) or $\pi^R_n$ (for $R$-rows), and the fixed point
(\cref{def:fp}) is defined with expectations that include the pattern.

\begin{theorem}[Stochastic gradient descent]\label{thm:sgd}
Let $\ell$ and $r$ be as in \cref{thm:nonconvex}, let the masks be rank one and satisfy \cref{ass:mask}, and let $b$, $M$, $\eta$ be fixed.
Conditionally on the masks, the following hold.
\begin{enumerate}[label=(\roman*),nosep]
\item \Cref{lem:causal,lem:causal-fp} hold for the masked action, with $\norm{H_s^{-1}}\le(1+\beta_s)^{5M}$. The fixed point is that of the
row problems with patterns drawn from $\pi^L_n$ and $\pi^R_n$.
\item The conclusions of \cref{thm:nonconvex} hold, with constants that do not depend on the masks. In particular the
correlation and response functions of the masked fields converge to the fixed point at rate $n^{-1/2}$, and the empirical
law of $(\mathsf c_j,w_{j,0},\dots,w_{j,M})_{j\le p}$ is $W_2$-close to the law of the DMFT process with $\mathsf c\sim\pi^R_n$. Propagation of chaos
(\cref{cor:chaos}) holds when the patterns are exchangeable across rows.
\item The fixed point is Lipschitz in $(\pi^L,\pi^R)$ in total variation, with a constant depending on $M$. If $\pi^L_n\to\pi^L$ and
$\pi^R_n\to\pi^R$ in total variation, then (ii) holds with the DMFT for $(\pi^L,\pi^R)$. For patterns that are i.i.d.\ across rows,
$\norm{\pi_n-\pi}_{\rm TV}=\Op(2^{M/2}n^{-1/2})$, so the rate $n^{-1/2}$ is kept.
\end{enumerate}
\end{theorem}
\noindent The conditioning on the masks is needed only for the statements that hold mask by mask. For the variance part of
\cref{cor:obs-smooth} it is not: when the masks are i.i.d.\ across rows, with the labels and initial weights, observables that depend
on the masks, the labels and the initial weights (such as $n^{-1}\sum_i\varphi(\mathsf s_i,y_i,z_i)$) satisfy $\Var\zeta(x_s)\le C/n$ jointly over
$X$, the row inputs and the masks. This uses the bounded-difference form of \cref{cor:obs-smooth}, including the factor $\norm\xi/\sqrt n$
(\cref{rem:obs-moments}).

\noindent The DMFT process (the stationary point at $s=0$) is the recursion of \cref{lem:causal} with masks:
\begin{align*}
z_t&=\gamma^L_t+2\textstyle\sum_{t'<t}S_L[\hat z_t,\tilde u_{t'}]\,\tilde u_{t'},\qquad \tilde u_t=\frac\eta b\,\mathsf s_t\,\ell'(z_t;y),\qquad \gamma^L\sim\mathcal N(0,Q_R|_v),\\
w_{t+1}&=w_t-\eta r'(w_t)-\mathsf c_t\Big(\gamma^R_t+2\textstyle\sum_{t'\le t}S_R[\hat g_t,v_{t'}]\,\mathsf c_{t'}w_{t'}\Big),\qquad \gamma^R\sim\mathcal N(0,\alpha Q_L|_{\tilde u}).
\end{align*}
Here $(Q_R)_{v_tv_{t'}}=\E[\mathsf c_t\mathsf c_{t'}w_tw_{t'}]$, and by \cref{def:fp} the memory kernels $2S_L=-\chi^0_R$ and $2S_R=-\alpha\chi^0_L$ are minus the
averaged responses of the masked fields. For
$\mathsf c\equiv1$ and $\mathsf s_{t,i}$ i.i.d.\ Bernoulli$(b)$ this is the structure of the DMFT for SGD of \citet{mignacco2020}, made rigorous by
\citet{gerbelot2024}: the sample-selection variable multiplies the loss derivative in the single-sample process.
\noindent The proof is given in \cref{app:proofs-nonconvex}.

\begin{remark}[Masks of higher rank]\label{rem:mask-general}
Consider masks that are not rank one, for example with i.i.d.\ Bernoulli$(\pi)$ entries (missing data, entrywise dropout). The
covariance in \cref{lem:mask} is not a function of Gram matrices. A natural guess replaces each product $(\mathsf B_a)_{ij}(\mathsf B_b)_{ij}$ by its
mean $\Pi_{ab}$. This gives a frozen auxiliary process in which $Q_R$ is replaced by $\Pi\odot Q_R$ in the $L$-rows, and $Q_L$ by
$\Pi\odot Q_L$ in the $R$-rows. The covariance mismatch between the $X$-part and the $\psi$-part, which is $W-\cG(Q)$ in
\eqref{eq:decomp}, then acquires the term
\[
p^{-1}\sum_{a,b}\sum_{i,j}\big((\mathsf B_a)_{ij}(\mathsf B_b)_{ij}-\Pi_{ab}\big)L_{ia}L'_{ib}R_{ja}R'_{jb}.
\]
The centred mask matrices have independent entries and operator norm $O(\sqrt n)$. If the rows of $x_s$ have bounded fourth moments,
this term is therefore $O(\sqrt n)$, smaller by $n^{-1/2}$ than the terms that are controlled. We expect the comparison to extend
with the same rate. We have not re-derived the identities of \cref{sec:ibp} with the mask-weighted self-energy map, so this remark is
heuristic.
\end{remark}

\begin{remark}[Long times and continuous time]\label{rem:sgd-time}
\Cref{sec:longtime} does not apply to SGD with a constant step size and fresh masks, which does not converge to a critical point.
As $\eta\to0$ at fixed $b$ with masks resampled at every step, the selection noise averages out, and we expect (but do not prove)
the limit to be the gradient flow of the full risk. In \emph{persistent} SGD \citep{mignacco2020}, each sample's selection variable is a two-state Markov chain that switches at random times, at rates of order $1/\tau$. Consider instead the variant in which the masks are constant on time windows of fixed length $\tau$. The masks are
then finitely many row inputs on $[0,T]$, and the Euler argument of \cref{rem:gd-ct} gives the continuous-time statement.
\end{remark}

\noindent A numerical check for minibatch SGD, with and without feature masks, is reported in \cref{sec:numerics} (\cref{tab:sgd}).

\section{Long times: which minimiser gradient descent selects}\label{sec:longtime}

\Cref{thm:nonconvex} holds for every fixed number of steps $M$, with constants that grow with $M$. So it describes gradient
descent when $n\to\infty$ first and the number of steps $T$ stays fixed. This section asks what happens as $T\to\infty$: do the
limits $n\to\infty$ and $T\to\infty$ commute, and which minimiser does gradient descent eventually select? Answering this needs
control that is uniform in time. We give
\begin{itemize}[nosep]
\item a theorem under a local stability hypothesis (\cref{thm:longtime});
\item a sufficient condition for that hypothesis, which can be checked on the DMFT at one finite time
(\cref{lem:gedge,prop:Scrit});
\item numerical examples, including a regime where uniformity genuinely fails (\cref{rem:regimes-lt}).
\end{itemize}

\paragraph{Setting.} Let $\Phi(w)=\sum_i\ell((Xw)_i;y_i)+\sum_jr(w_j)$ be the training objective, with gradient descent
$w_{t+1}=w_t-\eta\nabla\Phi(w_t)$ as in \cref{sec:msr}. Here $t$ counts steps, and $T$ denotes a number of steps. Assume:
\begin{itemize}[nosep]
\item $\alpha\ge1$ and $d_0\le\ell''\le d_1$ with $d_0>0$ (strongly convex loss);
\item $r\in C^4$ with bounded second to fourth derivatives, $r''\ge-a$ and $|r'''|\le L_3$ (no convexity of $r$);
\item $\eta\le1/L_\Phi$ with $L_\Phi=d_1(\sqrt\alpha+2)^2+\sup r''$;
\item i.i.d.\ Gaussian inputs as in \cref{thm:nonconvex}.
\end{itemize}
$\Phi$ is globally non-convex as soon as $\inf r''<-d_1(\sqrt\alpha-1)^2$. We measure the speed of the iterates by the normalised
gradient
\[
g_t=p^{-1/2}\norm{\nabla\Phi(w_t)}=\frac{\norm{w_{t+1}-w_t}}{\eta\sqrt p}.
\]
The second form shows that $g_t$ is an $X$-free observable of the trajectory (it only involves the iterates). So its limit
$g_t^{\rm DMFT}$ is given by \cref{thm:nonconvex}.

\paragraph{Hypothesis (S$_{T_0,\varrho,\mu}$).} Let $\varrho,\mu>0$. With probability tending to one, $\lambda_{\min}(\nabla^2\Phi(w))\ge\mu$ for every $w$ with
$\norm{w-w_{T_0}}\le\varrho\sqrt p$. Here $\lambda_{\min}$ is the smallest eigenvalue. In words: around the iterate at step $T_0$, on a ball of
normalised radius $\varrho$, the objective is $\mu$-strongly convex.

\noindent The theorem says: if this holds, and if at step $T_0$ the iterates move slowly compared with $\mu\varrho$, then gradient
descent stays in the ball and converges there, at a rate that does not depend on $n$.

\begin{theorem}[Long-time limit]\label{thm:longtime}
Assume (S$_{T_0,\varrho,\mu}$) and $g^{\rm DMFT}_{T_0}<\mu\varrho$. Then, with probability tending to one:
\begin{enumerate}[label=(\roman*),nosep]
\item For all $t\ge T_0$, $\norm{\nabla\Phi(w_t)}\le(1-\eta\mu)^{t-T_0}\norm{\nabla\Phi(w_{T_0})}$, and $w_t\to w_\infty$ with
$p^{-1/2}\norm{w_t-w_\infty}\le\varrho(1-\eta\mu)^{t-T_0}$. The limit $w_\infty$ is a strict local minimiser with $\nabla^2\Phi(w_\infty)\succeq\mu$, and it is the
unique critical point of $\Phi$ in $\{\norm{w-w_{T_0}}\le\varrho\sqrt p\}$. The rate does not depend on $n$.
\item The DMFT laws $\mathcal L_T$ of single-coordinate pairs $(w_0,w_T)$ converge in $W_2$ as $T\to\infty$ to a law $\mathcal L_\infty$, with
$W_2(\mathcal L_T,\mathcal L_\infty)\le\varrho(1-\eta\mu)^{T-T_0}$.
\item The empirical law of $(w_{0,j},w_{\infty,j})_{j\le p}$ converges in $W_2$, in probability, to $\mathcal L_\infty$. In particular, for every continuous $\zeta$
of quadratic growth,
\[
\lim_n\lim_T\frac1p\sum_j\zeta(w_{0,j},w_{T,j})=\lim_T\lim_n\frac1p\sum_j\zeta(w_{0,j},w_{T,j})=\E_{\mathcal L_\infty}\zeta .
\]
\end{enumerate}
\end{theorem}
\noindent The proof is given in \cref{app:proofs-nonconvex}.

The three parts play different roles. Part (i) is a statement about the finite-$n$ trajectory: on an event of probability
tending to one, gradient descent converges, at a rate that does not depend on $n$, to a minimiser $w_\infty$ near $w_{T_0}$. Part (ii) is a
statement about the DMFT alone: its single-coordinate laws converge as $T\to\infty$. Part (iii) links the two. The empirical law of
the coordinates of the finite-$n$ limit point $w_\infty$ is the $T\to\infty$ limit of the DMFT, and the displayed double limit says that
the limits $n\to\infty$ and $T\to\infty$ commute.

In practice this means the following. To describe the minimiser that gradient descent selects at large $n$, solve the DMFT
up to a large time $T$ and let $T\to\infty$. For example, when $r$ is a double well, as in \cref{rem:regimes-lt} below, each
coordinate ends in one of two wells, and one may ask for the fraction of coordinates that end in the well opposite to their
initialisation. This fraction is $\frac1p\#\{j:w_{0,j}w_{\infty,j}<0\}$, and by (iii) it converges in probability to
$\mathbb P_{\mathcal L_\infty}(w_0w_\infty<0)=\lim_T\mathbb P_{\mathcal L_T}(w_0w_T<0)$. The indicator of $\{w_0w<0\}$ is not continuous, so (iii) does not
apply to it directly. The portmanteau theorem gives the limit provided $\mathcal L_\infty$ puts no mass on the boundary
$\{w_0w_\infty=0\}$.

\noindent Hypothesis (S) is a statement about the finite-$n$ Hessian on a ball of fixed normalised radius, so it cannot be
checked directly in the limit. The next two results give a sufficient condition for it, which can be checked on the DMFT at
step $T_0$. They apply Gordon's inequality for $k=1$ \citep{gordon1985,gordon1988}, in the form of \citet[Thm.~3(i)]{thrampoulidis2015}, which needs no convexity, to the Hessian
$\nabla^2\Phi(w)=X^\top\mathrm{diag}(\ell''((Xw)_i;y_i))X+\mathrm{diag}(r''(w_j))$. The first result bounds the smallest eigenvalue of such matrices
from below, uniformly over all diagonal parts whose empirical law is not too negative.

The uniformity is what makes the lemma useful. On the ball of (S) we will know, roughly, the empirical \emph{distribution} of the
diagonal entries $r''(w_j)$, but not which coordinate $j$ carries which value. The bound must therefore hold for every arrangement of
the diagonal entries with a given distribution. Two features of the lemma come from this.
\begin{itemize}[nosep]
\item The hypothesis is \emph{stochastic dominance}: the vector $\lambda$ has at most as many very negative entries as the reference law
$\nu$ prescribes. Making the entries of $\lambda$ larger can only increase the smallest eigenvalue, so this is the natural one-sided
condition.
\item The bound uses the \emph{counter-monotone} coupling of $G$ and $\Lambda$, which places the most negative diagonal entries on the
largest Gaussian components. By the rearrangement inequality this is the worst arrangement for the bound of the proof, so the
bound covers every arrangement at once.
\end{itemize}
In the formula for $\mathrm{AO}^*$ below, $\tau$ is the (normalised) overlap of a candidate eigenvector $v$ with the Gaussian direction
of Gordon's auxiliary problem, and $\theta$ is a Lagrange multiplier for the constraint $\norm v=1$. The first term,
$d_0(\sqrt\alpha-\tau)^2$, is the contribution of $X^\top\mathrm{diag}(d)X$, and the supremum over $\theta$ is a lower bound for $v^\top\mathrm{diag}(\lambda)v$ given
the overlap $\tau$. The case of a constant diagonal, given after the lemma, recovers the Marchenko--Pastur edge.

\begin{lemma}[Uniform Gordon edge for Hessians]\label{lem:gedge}
Let $\alpha\ge1$ and $n/p\to\alpha$ (for instance $n=\alpha p$ as in the setting above), let $\Lambda_{\max}\ge-a$, let $\nu$ be a probability law on $[-a,\Lambda_{\max}]$, and put
\[
\mathrm{AO}^*(\nu)=\min_{\tau\in[0,1]}\Big[d_0(\sqrt\alpha-\tau)^2+\sup_{\theta>-\inf\nu}\Big(\frac{\tau^2}{\E[G^2/(\Lambda+\theta)]}-\theta\Big)\Big],
\]
where $G\sim\mathcal N(0,1)$ and $\Lambda\sim\nu$ are coupled \emph{counter-monotonically} (the largest $|G|$ with the smallest $\Lambda$). Say that the
empirical law of $\lambda\in\R^p$ \emph{stochastically dominates} $\nu$ if, for every $c$, the fraction of entries $\lambda_j\le c$ is at most $\nu((-\infty,c])$.
Then for every $\eps>0$,
with probability tending to one, simultaneously for all $\lambda\in[-a,\Lambda_{\max}]^p$ whose empirical law stochastically dominates $\nu$ and all
$d\in\R^n$ with $d_i\ge d_0$,
\[
\lambda_{\min}\big(X^\top\mathrm{diag}(d)X+\mathrm{diag}(\lambda)\big)\ge\mathrm{AO}^*(\nu)-\eps .
\]
For $\nu=\delta_c$ one gets $\mathrm{AO}^*=d_0(\sqrt\alpha-1)^2+c$. This is sharp: the smallest eigenvalue of $X^\top X$ tends to
$(\sqrt\alpha-1)^2$, the lower edge of the Marchenko--Pastur law \citep{marchenko1967}. The name $\mathrm{AO}^*$ recalls that this is the limiting
value of Gordon's \emph{auxiliary optimisation} problem (see the proof).
\end{lemma}

\noindent The second result applies \cref{lem:gedge} with $\nu$ a pessimistic version of the DMFT law of $r''(w_{T_0})$. It accounts
for the fact that, on the ball of (S), coordinates may move away from $w_{T_0}$: a few coordinates may move a lot, and the rest
only a little.

The idea is as follows. Fix a small step $\delta>0$. Every $w$ in the ball of (S) has two kinds of coordinates.
\begin{itemize}[nosep]
\item \emph{Coordinates that moved by at most $\delta$.} Since $|r'''|\le L_3$, their value of $r''$ is at most $L_3\delta$ below its value at
$w_{T_0}$. This is accounted for by shifting the law down by $L_3\delta$.
\item \emph{Coordinates that moved by more than $\delta$.} The ball has radius $\varrho\sqrt p$, and each such coordinate contributes more than
$\delta^2$ to $\norm{w-w_{T_0}}^2$. So there are at most $(\varrho/\delta)^2p$ of them, a fraction $(\varrho/\delta)^2$. Nothing is known about their new
value of $r''$, except that it is at least $-a$. In the worst case the coordinates with the \emph{largest} values of $r''$ are the ones that
moved, and they all moved to $-a$. This is accounted for by moving the top $(\varrho/\delta)^2$ of the mass to $-a$.
\end{itemize}
Two small slacks $\delta',\eps'>0$ account for the fact that the empirical law of $r''(w_{T_0})$ at finite $n$ is only close to its DMFT
limit $\nu_{T_0}$. Mass shifted below $-a$ is put back at $-a$, since $r''\ge-a$. The choice of $\delta$ is a trade-off: a smaller $\delta$ makes the shift
smaller but the moved fraction $(\varrho/\delta)^2$ larger. The radius $\varrho$ cannot be taken too small either, because \cref{thm:longtime}
also needs $g^{\rm DMFT}_{T_0}<\mu\varrho$.

\begin{proposition}[A DMFT-checkable criterion for (S)]\label{prop:Scrit}
Let $\nu_{T_0}$ be the DMFT law of $r''(w_{T_0})$. For $\delta>0$ and $\varrho>0$, let $\nu^\flat$ be the law obtained from $\nu_{T_0}$ by shifting it down
by $L_3\delta+\delta'$ and moving its top $(\varrho/\delta)^2+\eps'$ mass, together with any mass shifted below $-a$, to $-a$, for some $\delta',\eps'>0$. If $\mathrm{AO}^*(\nu^\flat)>\mu$, then (S$_{T_0,\varrho,\mu}$) holds.
Consequently, if also $g_{T_0}^{\rm DMFT}<\mu\varrho$, the conclusions of \cref{thm:longtime} hold. Both conditions are finite-time DMFT quantities.
\end{proposition}
\noindent The proofs of \cref{lem:gedge,prop:Scrit} are given in \cref{app:proofs-nonconvex}.

\begin{remark}[Three regimes]\label{rem:regimes-lt}
Take the squared loss, $y\sim\mathcal N(0,\frac14)$, $w_0\sim\mathcal N(0,\frac14)$, and $r(w)=\frac m2w^2-\frac{m+a}{b^2}\log\cosh(bw)$. This $r$ is a \emph{double well}: it has two minima at $\pm w_*$ and,
between them, a local maximum (the \emph{barrier}) at $w=0$, where $r''(0)=-a$ is most negative. Coordinates near the top of the
barrier are therefore the ones that make the Hessian least convex. \Cref{tab:longtime} shows three regimes. In each, the
worst-case edge $\mathrm{AO}^*(\nu^\flat)$ of \cref{prop:Scrit} decides whether our criterion applies.
\begin{enumerate}[label=(\alph*),nosep]
\item \emph{Rigorous} ($\alpha=8$, $a=3.5>(\sqrt8-1)^2=3.34$, globally non-convex). We solve the DMFT numerically to $T_0=320$ by a forward
causal pass (\texttt{dmft\_long.py}: $4\cdot10^4$ paths, $10^3$ tangent paths for the responses). On the \emph{DMFT law} $\nu_{T_0}$, with $\delta=0.004$ and
$(\varrho/\delta)^2\in\{2\cdot10^{-4},10^{-3}\}$, we find $\mathrm{AO}^*(\nu^\flat)\approx0.35$, stable between $10^4$ and $4\cdot10^4$ samples. The DMFT velocity is
$g^{\rm DMFT}_{T_0}\approx1.0\cdot10^{-6}$, $17$ times below the required $\mu\varrho\approx1.8\cdot10^{-5}$ (with $\mu=0.9\,\mathrm{AO}^*$); already $g_{150}\approx6\cdot10^{-6}$. Both
conditions of \cref{prop:Scrit} therefore hold, up to the Monte Carlo accuracy of the DMFT solution. The DMFT observables (sign flips
$0.502$, mean $w^2$ $0.0469$) agree with the finite-$n$ values: with $40$, $20$, $10$ seeds at $p=300,1200,2400$ the sign-flip fraction at
$T=400$ is $0.502\pm0.004$, $0.503\pm0.003$, $0.499\pm0.004$ and the mean of $w^2$ is $0.0466$, $0.0465$, $0.0473$ ($\pm0.0004$) (\texttt{flipcheck.py}; the
three-seed means in \cref{tab:longtime} fluctuate by about $0.015$). The same check on the
finite-$n$ empirical laws holds in every run.
\item \emph{Stable but not covered} ($\alpha=8$, $a=4$). $\lambda_{\min}(\nabla^2\Phi(w_\infty))\approx1.25$ and the convergence time are independent of $p$, so numerically (S)
appears to hold; this is evidence, not a proof. Yet the criterion of \cref{prop:Scrit} fails. Computed on the finite-$n$ empirical
law at $T_0=400$, $\mathrm{AO}^*(\nu^\flat)$ is negative for the worst seed at every $p$ ($-0.009$, $-0.095$, $-0.060$), and the criterion holds in
only $1$ of the $9$ runs (\cref{tab:longtime}). The worst-case pairing of the most concave coordinates with the largest Gaussian directions is too
pessimistic. Closing this gap needs non-adversarial control of the Hessian edge along the trajectory, for instance by a
leave-one-out argument giving $\ell_\infty$ control of $w_t-w_{T_0}$ \citep{elkaroui2018,ma2020,han2024entrywise}. We do not provide it.
\item \emph{Marginal} ($\alpha=2$, $a=1$). Here the barrier is far more negative than the Marchenko--Pastur edge:
$a=1>(\sqrt2-1)^2\approx0.17$. The criterion fails by a wide margin, with $\mathrm{AO}^*(\nu^\flat)\approx-0.47$ at every $p$ ($-0.490$, $-0.465$,
$-0.468$ for the worst seed; \cref{tab:longtime}). $\lambda_{\min}(\nabla^2\Phi(w_\infty))$ decreases with $p$
($0.070$, $0.026$, $0.013$ for $p=300,1200,2400$), and the number of steps to convergence grows ($4.7$, $14$, $21$ thousand). The rate is not uniform
in $n$, and at $T=400$ the observables are still drifting. Numerically, (S) appears to fail for every fixed $\varrho,\mu$. Whether the limits commute is open,
and in mean-field glassy dynamics they generically do not (aging; \citealp{cugliandolo1993,benarous2006}).
\end{enumerate}
\end{remark}

\begin{remark}[What the DMFT limit selects]\label{rem:select}
Suppose that, under the hypotheses of \cref{thm:longtime}, the DMFT kernels become time-translation invariant with summable
responses. The single-coordinate limit then solves $r'(w_\infty)+c_\infty w_\infty=h_\infty$, where $h_\infty$ is Gaussian with variance given by
$C_u(\infty,\infty)$ and $c_\infty$ is the integrated response. This is the stationarity condition of the static replica-symmetric
problem. If $r(w)+\frac{c_\infty}2w^2$ is convex, the solution is unique and the selected minimiser is the replica-symmetric one. If it is
not (bistability), each coordinate's branch is fixed by its own DMFT history, and no static principle replaces the dynamics.
This is a heuristic consequence of the theorem, not part of it. For adaptive Langevin dynamics under a log-Sobolev inequality,
convergence of the DMFT to an equilibrium given by replica-symmetric fixed-point equations is proved by \citet{fan2025rs}.
\end{remark}

\section{Convex losses in continuous time: the BEN formulation}\label{sec:ben}

For convex losses a second encoding of the trajectory is available. By the Brezis--Ekeland--Nayroles (BEN) principle, as described in
\cref{sec:intro}, gradient flow is the minimiser of a convex functional of the whole path. Dualising the loss turns this into a
saddle problem of the form \eqref{eq:omega-setting}. Unlike the MSR action, it satisfies (A1)--(A3), with a constant $\mu$ that does not
depend on the time discretisation. Compared with
the MSR route of \cref{sec:nonconvex}, this gives three things: a Galerkin discretisation whose error is uniform in $n$, hence a
statement directly in continuous time (\cref{thm:ben-ct}); an exact value identity; and, after regularisation, merely convex
problems (\cref{sec:convex}).

\subsection{The BEN functional}
Let $\ell$ be a convex loss of the residual, with convex conjugate $\psi^*=\ell^*$, and let $\lambda>0$. Consider the ridge-regularised
gradient flow
\[
w'=-X^\top\ell'(Xw-y)-\lambda w,\qquad w(0)=0,
\]
on $[0,T]$, with labels $y\in\R^n$. By the BEN principle \citep{brezis1976a,brezis1976b,nayroles1976}, after dualising the loss, the
trajectory is the saddle point of the functional below. Its variables are four paths on $[0,T]$: the weights $w(t)\in\R^p$, two dual
paths $v_1(t),v_2(t)\in\R^n$ (one value per sample) and a second path $\rho(t)\in\R^p$. The functional is minimised over $(w,v_2)$ and
maximised over $(v_1,\rho)$:
\[
\mathcal I=\int_0^T\Big[v_1^\top Xw+v_2^\top X\rho-\textstyle\sum_i\psi^*(v_{1,i})+\sum_i\psi^*(v_{2,i})-y^\top(v_1-v_2)
+\tfrac\lambda2|w|^2-\tfrac\lambda2|\rho|^2+\rho^\top w'\Big]dt+\tfrac12|w(T)|^2 ,
\]
with saddle value $0$, $v_1=v_2=\ell'(Xw-y)$ and $\rho=-w$ (\cref{prop:ben-principle} with $r=\frac\lambda2w^2$; also verified
numerically to $10^{-9}$ in \texttt{ben.py}). Linear sources $b_\rho\cdot\rho$ and $b_v\cdot v_1$ may be added.

\paragraph{Galerkin discretisation in time.} Let $\mathcal P_{K-1}$ be the polynomials of degree less than $K$ on $[0,T]$, with orthonormal
Legendre basis $\phi_0,\dots,\phi_{K-1}$ of $L^2(0,T)$. Let $\Lambda_l(t)=\int_0^t\phi_l$, $\Lambda_T=(\Lambda_l(T))_l$, and let $G_{lk}=\int_0^T\phi_l\Lambda_k$
be the (invertible) Galerkin integration matrix. We take $w',\rho,v_1,v_2\in\mathcal P_{K-1}$ and $w=\int_0^tw'$. In the coordinates
\[
L=(v_1,v_2)\in\R^{n\times2K},\qquad R=(W,\rho)\in\R^{p\times2K},\quad W=aG^\top,
\]
where $a$ are the Legendre coefficients of $w'$, so that $W$ are the Legendre coefficients of $w=\int_0^tw'$ (the projection of $w$ onto
$\mathcal P_{K-1}$), the action is $\tr(L^\top XR)+f$ with row-separable $f$, and $k=2K$.
Numerics use $\psi^*(v)=v^2/(2A)+\kappa(\sqrt{1+v^2}-1)$, $A=1$, $\kappa=2$, $\lambda=0.3$, $T=2$, $y=\eps$, $\sigma_\eps=0.5$.
In the language of (A2), the min columns of $L$ are those of $v_2$ and the max columns those of $v_1$; the min columns of $R$ are those of $W$ and the max
columns those of $\rho$. The pairing joins $v_1$ with $W$ and $v_2$ with $\rho$.

\begin{assumption}[BEN]\label{ass:ben}
$\lambda>0$; $\psi^*\in C^4$ with $1/A\le\psi^{*\prime\prime}\le\kappa^*$ for constants $A,\kappa^*>0$, and $|\psi^{*\prime\prime\prime}|,|\psi^{*(4)}|$ bounded
(equivalently, $\ell$ is smooth and strongly convex with bounded third and fourth derivatives on the
relevant range).
\end{assumption}
\noindent The constant $\kappa^*$ is an upper bound on $\psi^{*\prime\prime}$; it should not be confused with the parameter $\kappa$ of the
numerical example above (for which $\kappa^*=1/A+\kappa$).
\noindent For each $K$ the fixed point exists and is unique (\cref{prop:fp-exist,cor:fp-unique}). The Galerkin saddle exists and is unique, since its monotone operator is
$\mu$-strongly monotone (\cref{prop:ben-bd}). All statements concern exact time integrals. The numerics evaluate the
$\psi^*$-terms by Gauss--Legendre quadrature, which is exact for the polynomial (quadratic) parts. This affects only the numerical
values in the tables, not any statement.

\begin{proposition}\label{prop:ben-bd}
Under \cref{ass:ben}, (A1)--(A3) hold with min $=(W,v_2)$, max $=(v_1,\rho)$ and $\mu=\min(\lambda,1/A)$ independent of $K$.
The constants $c_3,c_4$ of (A1) depend on $K$ (through $\sup_t|\phi_l(t)|\le C\sqrt{K/T}$), which is harmless because $n\to\infty$ is taken
first at fixed $K$.
\end{proposition}
\begin{proof}
The coupling is $v_1\cdot XW+v_2\cdot X\rho$ (min--max). Write $\phi(t)=(\phi_0(t),\dots,\phi_{K-1}(t))$ for the vector of Legendre basis functions, so that $v_{2,i}(t)=\phi(t)^\top V_{2,i}$ with $V_{2,i}\in\R^K$ the
coefficients of row $i$. The $v_2$-block of the row Hessian is $\int_0^T\psi^{*\prime\prime}(v_{2,i}(t))\phi(t)\phi(t)^\top dt\succeq A^{-1}I$ (by orthonormality of the $\phi_l$)
and the $v_1$-block $\preceq-A^{-1}I$; the $\rho$-block is $-\lambda I$. For a coordinate $j$ with $w_j'(t)=a^\top\phi(t)$, we have
$w_j(t)=a^\top\Lambda(t)$, $W_j=Ga$, and $\frac\lambda2\int w_j^2+\frac12w_j(T)^2=\frac12a^\top(\lambda M_W+\Lambda_T\Lambda_T^\top)a$ with
$M_W=\int\Lambda\Lambda^\top$. For any $c\in\R^K$, Bessel's inequality for the $L^2$-projection onto $\mathcal P_{K-1}$ gives
$c^\top M_Wc=\norm{\sum_lc_l\Lambda_l}_{L^2}^2\ge\norm{\Pi_{\mathcal P_{K-1}}(\sum_lc_l\Lambda_l)}_{L^2}^2=\norm{Gc}^2=c^\top G^\top Gc$, so
$M_W\succeq G^\top G$; hence the $W$-block is $G^{-\top}(\lambda M_W+\Lambda_T\Lambda_T^\top)G^{-1}\succeq\lambda I$. Finally,
$\int\rho\cdot w'=\rho^\top G^{-1}W$ is bilinear in $(\rho,W)$, hence purely min--max.
\end{proof}

\begin{theorem}[BEN, fixed $K$]\label{thm:ben-K}
Under \cref{ass:ben} the conclusions of \cref{thm:main,cor:rowlaw} hold for the BEN saddle point (the Galerkin
gradient-flow trajectory), with $\mu=\min(\lambda,1/A)$.
\end{theorem}

\subsection{Continuous time}
\Cref{thm:ben-K} holds at each fixed number $K$ of Galerkin modes, with constants that may grow with $K$. To reach continuous time
we let $K\to\infty$ after $n\to\infty$. This is allowed because the Galerkin error is small uniformly in $n$, which is the content of
the next lemma.

\noindent Here $H^1(0,T)$ is the Sobolev space of functions on $[0,T]$ with a square-integrable derivative. For a path
$z:[0,T]\to\R^N$ we write $\norm z_{L^2(0,T)\otimes\ell^2}^2=\int_0^T|z(t)|^2\,dt$, and for a tuple of paths we add the squares.

\begin{lemma}[Uniform-in-$n$ Galerkin convergence]\label{lem:galerkin}
Without sources (or with sources in $H^1(0,T)$), on the event $\norm X\le\sqrt\alpha+2$ (probability $\ge1-e^{-cn}$),
the Galerkin saddle $z_K=(w_K,v_{2,K},v_{1,K},\rho_K)$ and the continuous saddle $z_\infty$ satisfy
\[
\frac{\norm{z_K-z_\infty}_{L^2(0,T)\otimes\ell^2}}{\sqrt n}\le\frac{C(\lambda,A,\kappa^*,T)}{K}\Big(1+\frac{|\ell'(-y)|}{\sqrt n}\Big),
\]
where $|\ell'(-y)|/\sqrt n$ converges almost surely (law of large numbers).
\end{lemma}
\noindent The proof, a Galerkin-orthogonality argument for the strongly monotone operator of the BEN action, is given in \cref{app:proofs-ben}.

\begin{theorem}[BEN, continuous time]\label{thm:ben-ct}
Under \cref{ass:ben} (without sources), the correlation function $C_n(t,t')=p^{-1}w(t)\cdot w(t')$ of the gradient
flow and the analogous correlations of $v$, as elements of $L^2((0,T)^2)$, the terminal correlation $p^{-1}|w(T)|^2$, and the empirical laws of
the trajectories $\{w_j(\cdot)\}_j$ and $\{v_i(\cdot)\}_i$ in $L^2(0,T)$ (tested against pseudo-Lipschitz functionals on $L^2(0,T)$, in
particular $C^2$ functionals with bounded Hessian) converge in probability to the limits $\lim_K$ of the Galerkin fixed points.
\end{theorem}
\begin{proof}
We use the Moore--Osgood theorem: if a double sequence converges in one index uniformly in the other, the two limits commute.
(i) For each $K$, \cref{thm:ben-K} gives convergence in probability of $C_{n,K}$ to the deterministic $Q_K$;
(ii) \cref{lem:galerkin} gives $\norm{C_{n,K}-C_{n,\infty}}_{L^2((0,T)^2)}\le CK^{-1}$ w.h.p.\ uniformly in $n$, since
$\norm{C_{n,K}-C_{n,\infty}}_{L^2((0,T)^2)}\le p^{-1}(\norm{w_K}+\norm{w_\infty})\norm{w_K-w_\infty}$ in $L^2(0,T)\otimes\ell^2$ (likewise for $v$, and for
$w(T)$ by the terminal bound in the proof of \cref{lem:galerkin}); for a pseudo-Lipschitz functional $\varphi:L^2(0,T)\to\R$ with
$|\varphi(u)-\varphi(u')|\le C(1+\norm u_{L^2}+\norm{u'}_{L^2})\norm{u-u'}_{L^2}$, Cauchy--Schwarz and \cref{lem:galerkin} similarly give
$|p^{-1}\sum_j\varphi(w_{K,j})-p^{-1}\sum_j\varphi(w_{\infty,j})|\le C(1+p^{-1/2}\norm{w_K}+p^{-1/2}\norm{w_\infty})p^{-1/2}\norm{w_K-w_\infty}\le C'K^{-1}$
w.h.p.\ (and likewise for $v$);
(iii) for any $\eps>0$ and $K,K'$, the four high-probability events $\{\norm{C_{n,K}-Q_K}\le\eps\}$, $\{\norm{C_{n,K'}-Q_{K'}}\le\eps\}$,
$\{\norm{C_{n,K}-C_{n,\infty}}\le CK^{-1}\}$, and $\{\norm{C_{n,K'}-C_{n,\infty}}\le CK'^{-1}\}$ intersect for large $n$, giving
$\norm{Q_K-Q_{K'}}\le C(K^{-1}+K'^{-1})+2\eps$; letting $\eps\downarrow0$ shows $(Q_K)$ is Cauchy, so $Q_K\to Q_\infty$, and
$\norm{C_{n,\infty}-Q_\infty}\le CK^{-1}+\norm{C_{n,K}-Q_K}+\norm{Q_K-Q_\infty}$ yields $C_{n,\infty}\to Q_\infty$ in probability (and
likewise for the empirical trajectory laws). The $K$-dependence of the Gr\"onwall constant in \cref{thm:main} is irrelevant because
$n\to\infty$ is taken first.
\end{proof}

\begin{remark}
Without sources the continuous-time BEN value is $0$ for every $n$ (\cref{prop:ben-principle}). The Galerkin value is not
exactly $0$, but its normalised value tends to $0$ as $K\to\infty$, uniformly in $n$, by \cref{lem:galerkin}. By \cref{thm:ben-K}
the normalised Galerkin value converges to $v_0+c_\star$ (computed at Galerkin dimension $K$). The value statement in continuous
time is therefore the identity $\lim_K(v_0+c_\star)=0$ for the decoupled problems, a consistency check rather than new information.
\end{remark}

\subsection{Ridge regression}\label{sec:ridge-ben}
\begin{remark}[Ridge regression]\label{rem:ridge-noreg}
Ridge gradient flow $w'=-X^\top(Xw-y)-\lambda w$ is the BEN problem with $\psi^*(v)=v^2/2$ (the example family above with $\kappa=0$, $A=1$), which satisfies
\cref{ass:ben}. Hence \cref{thm:ben-K,thm:ben-ct} apply, with $\mu=\min(\lambda,1)$, and without the regularisation $c_{\rm reg}>0$ that the MSR form of ridge needs (\cref{sec:ridge}). A linear teacher, with
labels $y=Xw^\star+\eps$, is removed by the shift $w\mapsto w-w^\star$ of \cref{sec:convex}. \Cref{tab:ridgeben} confirms the
comparison numerically, including a case with rank-deficient $Q$. The frozen path never takes square roots of random Gram
matrices, so a degenerate $Q$ is harmless. Because the loss is quadratic, a regularised MSR version of the ridge problem can be
solved exactly at finite $n$ through the singular value decomposition of $X$. \Cref{sec:ridge} uses it as an independent
cross-check of every quantity in \cref{thm:main}.
\end{remark}

\section{General convex regularisers and merely convex problems}\label{sec:convex}

This section extends \cref{sec:ben} in two directions. First, the ridge penalty $\frac\lambda2|w|^2$ is replaced by a general
separable, strongly convex regulariser (\cref{thm:reg}). Second, strong convexity is dropped altogether: we add small quadratic terms
that make the problem strongly convex, apply the results above, and then remove these terms with a stability estimate for
gradient flow that holds uniformly in $n$ (\cref{lem:gfstab,thm:convex}). The second step loses the rate.

\subsection{BEN with a separable convex regulariser}
Let $\ell(\cdot;y)$ be a convex loss (row input $y$, independent of $X$) and $r$ a convex function on $\R$, and consider
\[
w'=-X^\top\ell'(Xw;y)-r'(w),\qquad w(0)=0,
\]
the gradient flow of $\Phi(w)=\sum_i\ell(x_i^\top w;y_i)+\sum_jr(w_j)$, with $\ell'$ and $r'$ acting entrywise. A linear teacher
$y=Xw^\star+\eps$ is reduced to this form by the shift $w\mapsto w-w^\star$, which turns $r$ into the row-dependent regulariser
$r(\cdot+w^\star_j)$ and the initial condition into $-w^\star$; both are row-separable with row input $w^\star_j$. Labels that depend
non-linearly on $X$, e.g.\ $y_i=\sigma(x_i^\top w^\star)$, are not covered (they violate (A1)).

\paragraph{Dualisation.} We rewrite the BEN functional so that $X$ appears only bilinearly. Let $\psi_i^*=\ell(\cdot;y_i)^*$ be the convex
conjugate of the loss of sample $i$, and $R(w)=\sum_jr(w_j)$ (not to be confused with the matrix $R$ of \eqref{eq:omega-setting}). Then $\Phi(w)=\max_{v_1}[v_1^\top Xw-\sum_i\psi_i^*(v_{1,i})]+R(w)$ and, by infimal convolution,
$\Phi^*(z)=\min_{v_2}[\sum_i\psi_i^*(v_{2,i})+R^*(z-X^\top v_2)]$, while
$R^*(-w'-X^\top v_2)=\max_\rho[\rho^\top w'+v_2^\top X\rho-R(-\rho)]$ (substituting $\rho\mapsto-\rho$). The BEN principle
(gradient flow is the unique minimiser of $\int_0^T[\Phi(w)+\Phi^*(-w')]\,dt+\tfrac12|w(T)|^2$, with value $0$) therefore gives the
saddle problem, min over $(w,v_2)$ and max over $(v_1,\rho)$ (\cref{prop:ben-principle}),
\[
\mathcal I_r=\int_0^T\Big[v_1^\top Xw+v_2^\top X\rho-\sum_i\psi_i^*(v_{1,i})+\sum_i\psi_i^*(v_{2,i})+\sum_jr(w_j)-\sum_jr(-\rho_j)+\rho^\top w'\Big]dt+\tfrac12|w(T)|^2,
\]
with saddle point $w=w_{\rm GF}$, $v_1=v_2=\ell'(Xw)$, $\rho=-w$. No conjugate of $r$ is needed. For $r=\tfrac\lambda2w^2$ this is
\cref{sec:ben}. The $R$-row problems are now non-linear:
$f^R(W,\rho)=\int[r(w(t))-r(-\rho(t))]dt+\rho\cdot a+\tfrac12(a\cdot\Lambda_T)^2$ in the Galerkin coordinates of \cref{sec:ben}.

\begin{proposition}[BEN principle in dualised form]\label{prop:ben-principle}
Let $\ell(\cdot;y)$ and $r$ be convex and $C^2$ with bounded second derivatives, $\psi_i^*$ strictly convex, and let $w_{\rm GF}$ be the (global,
unique) gradient flow from $w(0)=0$. On $\{w\in H^1((0,T);\R^p):w(0)=0\}\times L^2(v_2)$ (min) and $L^2(v_1)\times L^2(\rho)$ (max), the point
$z^*=(w_{\rm GF},\,v_2=\ell'(Xw_{\rm GF}),\,v_1=\ell'(Xw_{\rm GF}),\,\rho=-w_{\rm GF})$ is a saddle point of $\mathcal I_r$, with value $0$. Whenever
$\psi_i^*$ and $r$ are strictly convex (in particular under \cref{ass:reg}), it is the unique saddle point (a.e.). The same holds for $\mathcal I$
of \cref{sec:ben} ($r=\frac\lambda2w^2$), and, with sources, for the correspondingly modified functional, whose saddle value is then not $0$.
\end{proposition}
\noindent The proof is given in \cref{app:proofs-ben}.

\begin{assumption}[Strongly convex regulariser]\label{ass:reg}
$\psi^*\in C^4$ with $1/A\le\psi^{*\prime\prime}\le\kappa^*$ (i.e.\ $1/\kappa^*\le\ell''\le A$) and bounded $\psi^{*\prime\prime\prime},\psi^{*(4)}$; $r\in C^4$ with
$m_r\le r''\le M_r$, $m_r>0$, and bounded $r''',r''''$.
\end{assumption}

\begin{proposition}\label{prop:reg-bd}
Under \cref{ass:reg}, (A1)--(A3) hold with min $=(W,v_2)$, max $=(v_1,\rho)$ and $\mu=\min(m_r,1/A)$ independent of $K$ (as in
\cref{prop:ben-bd}, $c_3,c_4$ depend on $K$).
\end{proposition}
\begin{proof}
As in \cref{prop:ben-bd}: the $W$-block is
\[
G^{-\top}\Big(\int r''(w(t))\Lambda\Lambda^\top dt+\Lambda_T\Lambda_T^\top\Big)G^{-1}\succeq m_rG^{-\top}M_WG^{-1}\succeq m_rI
\]
by Bessel, the $\rho$-block is $-\int r''(-\rho(t))\phi\phi^\top\preceq-m_rI$, and the $v$-blocks are as before.
\end{proof}

\begin{theorem}[Strongly convex regulariser]\label{thm:reg}
Under \cref{ass:reg}, \cref{thm:main,cor:rowlaw,thm:obs,cor:obs-smooth,thm:obs-w2,cor:chaos} hold for the BEN saddle point at every
fixed $K$, and \cref{lem:galerkin,thm:ben-ct} hold with $\mu=\min(m_r,1/A)$.
\end{theorem}
\begin{proof}
Everything except the Galerkin lemma follows from \cref{prop:reg-bd}, since only (A1)--(A3) were used. In the proof of
\cref{lem:galerkin}, $\lambda$ is replaced by $m_r$ in the monotonicity constant, the consistency term
$\ip{r'(w_\infty)-r'(\hat w)}{e_w}$ is bounded by $M_r\norm{w_\infty-\hat w}\norm e$ (and likewise for $\rho$), and the regularity bound
becomes $\norm{w''}\le(A\norm X^2+M_r)\norm{w'}$ (differentiating $w'=-\nabla\Phi(w)$ gives $w''=-\nabla^2\Phi(w)w'$ with
$0\preceq\nabla^2\Phi(w)\preceq(A\norm X^2+M_r)I$), with $\norm{w'(t)}\le\norm{w'(0)}$ since
$\frac12\frac d{dt}\norm{w'}^2=-\ip{w'}{\nabla^2\Phi(w)w'}\le0$.
\end{proof}

\subsection{Merely convex losses and regularisers}
We now drop strong convexity. The plan has two steps. Add $\frac\eps2|w|^2$ to the regulariser and $\frac\delta2|Xw-c|^2$ to the loss; the
resulting problem satisfies \cref{ass:reg}, so \cref{thm:reg} applies to it. Then let $\eps,\delta\to0$. The next lemma shows that this
perturbation changes the gradient flow by $O(\eps+\delta)$ in the normalised norm, uniformly in $n$.

\begin{lemma}[Uniform stability of gradient flow]\label{lem:gfstab}
Let $\Phi_0$ be convex and $C^1$, $c\in\R^n$ a fixed vector with $|c|=O(\sqrt n)$ (e.g.\ $c=y$ for residual losses, $c=0$ for margin losses),
$\eps,\delta\in(0,1]$, and $\Phi_{\eps,\delta}=\Phi_0+\tfrac\eps2|w|^2+\tfrac\delta2|Xw-c|^2$. Let $w_0,w_{\eps,\delta}$ be the
gradient flows from $0$. Then for $t\le T$,
\[
|w_{\eps,\delta}(t)-w_0(t)|\le\int_0^t\big(\eps|w_{\eps,\delta}|+\delta\norm X|Xw_{\eps,\delta}-c|\big)\,ds\le C(T,\norm X)\,(\eps+\delta)\,\big(|\nabla\Phi_0(0)|+|c|\big).
\]
In particular, on $\{\norm X\le\sqrt\alpha+2\}$, $\sup_{t\le T}|w_{\eps,\delta}(t)-w_0(t)|/\sqrt p\le C(\eps+\delta)$ uniformly in $n$. If
$\Phi_0(w)=\sum_i\ell((Xw)_i;y_i)+\sum_jr(w_j)$ with $\ell''\le A$, the dual variables $v=\ell_\delta'(Xw)$ satisfy $|v_{\eps,\delta}-v_0|\le A\norm X|w_{\eps,\delta}-w_0|+\delta|Xw_{\eps,\delta}-c|$ and $\rho=-w$.
\end{lemma}

\begin{theorem}[Merely convex smooth losses and regularisers]\label{thm:convex}
Let $\ell(\cdot;y)$ and $r$ be convex and $C^4$ with $\ell''\le A$, $r''\le M_r$ and bounded third and fourth derivatives; no strong
convexity is assumed (e.g.\ $r\equiv0$, or the logistic loss with labels independent of $X$). The labels are i.i.d.\ and
independent of $X$, with finite moments of all orders. Except in the gradient-bound form of class (b) below, they need not be Gaussian and may be
discrete (for instance $\pm1$), without conditioning on them. Put $\ell_\delta(z;y)=\ell(z;y)+\tfrac\delta2(z-c_y)^2$ ($c_y=y$ or $0$),
$r_\eps=r+\tfrac\eps2w^2$; for every $(\eps,\delta,K)$ the fixed point exists and is unique (\cref{prop:fp-exist,cor:fp-unique}). Let $\zeta=\zeta_n$
be an $X$-free observable of the continuous-time saddle $z=(w,v_2,v_1,\rho)$ that is uniformly continuous on every ball
$\{\norm z_{L^2(0,T)\otimes\ell^2}\le M\sqrt n\}$ for the normalised metric $\norm{z-z'}_{L^2(0,T)\otimes\ell^2}/\sqrt n$, with a modulus depending on
$M$ but not on $n$, and that belongs to one of the following classes:
\begin{enumerate}[label=(\alph*),nosep]
\item $\zeta(z)=\Phi(\hat\mu^L_z,\hat\mu^R_z)$, a functional of the empirical trajectory laws
$\hat\mu^L_z=n^{-1}\sum_i\delta_{(v_{1,i},v_{2,i},\xi_i)}$ and $\hat\mu^R_z=p^{-1}\sum_j\delta_{(w_j,\rho_j,\varsigma_j)}$ on $L^2(0,T)^2\times\cY$, with $\Phi$
independent of $n$ and uniformly continuous for $W_2$ on sets of bounded second moment. This includes the correlation functions
$p^{-1}w(t)\cdot w(t')$ and $n^{-1}v(t)\cdot v(t')$ as elements of $L^2((0,T)^2)$, and averages $p^{-1}\sum_j\varphi(w_j,\varsigma_j)$ with $\varphi$
pseudo-Lipschitz on $L^2(0,T)\times\cY$.
\item $\zeta$ such that, at every fixed $(\eps,\delta,K)$, its composition with the Galerkin parametrisation satisfies the hypotheses of
\cref{cor:obs-smooth}, including the gradient bound in the row inputs, and its decoupled expectation $\E\zeta(z_0^{\eps,\delta,K})$ converges as
$n\to\infty$.
\end{enumerate}
In class (b) the labels are row inputs in the sense of (A1), and we assume that they enter the loss regularly: $\ell'(z;y)$ is
$C^1$ jointly in $(z,y)$, with
\[
\norm{\partial_y\ell'(z;y)}\le C.
\]
This holds for residual losses $\ell(z-y)$ and for the logistic loss $\log(1+e^z)-yz$, for which $\partial_y\ell'=-1$.
In class (b), the gradient bound in the row inputs can be replaced by the bounded-difference condition of \cref{cor:obs-smooth}
(in the labels); then the labels need not be Gaussian, and the bound on $\partial_y\ell'$ is used only to control the moments of
$\ell'(0;y)$.
Then $\zeta(z^{\rm GF})$ converges in probability, and its limit is
$\lim_{\eps,\delta\to0}\lim_{K\to\infty}$ of the decoupled (DMFT) prediction for the $(\eps,\delta,K)$ problem; all limits exist.
General non-separable Lipschitz observables are not covered: at fixed $(\eps,\delta,K)$, \cref{thm:obs} needs $C^2$ regularity
(\cref{rem:necessity}(c)), and their decoupled expectations need not converge.
\end{theorem}
\noindent The proofs of \cref{lem:gfstab,thm:convex} are given in \cref{app:proofs-ben}.

\begin{remark}
The constants of \cref{thm:main} deteriorate as $\mu=\min(\eps,1/(A+\delta))\to0$, which is why the limits must be taken in
the order $n\to\infty$ first; no rate in $n$ is claimed for merely convex problems. Non-smooth problems (hinge loss, $\ell^1$
penalty) would require replacing \cref{lem:gfstab} by the corresponding stability estimate for Moreau envelopes of subdifferential
flows; we have not done this.
\end{remark}

\section{Discussion and numerical verification}\label{sec:discussion}

\subsection{Numerical verification}\label{sec:numerics}

The experiments below check three things: that the identities of \cref{sec:ibp} are exact, that the rates of \cref{thm:main} are
visible at moderate $n$, and that the assumptions on the observables cannot be dropped.

\paragraph{Conventions.} Unless stated otherwise, $\alpha=2$ and $n=2p$. The sign ``$\pm$'' is one standard error over independent
seeds, and ``$m\sigma$'' means a deviation of $m$ standard errors. For a matrix-valued quantity, the relative deviation is the
largest absolute entry of the deviation divided by the largest absolute entry of the limit. Fixed points are computed by the
damped iteration of \cref{rem:damped}: by quadrature for ridge, and by Monte Carlo over $10^5$--$2\times10^5$ rows for BEN and for
general regularisers. Comparisons between $s=0$ and $s=1$ use common random numbers (the same $X$, $g$, $h$ and row inputs).
The scripts are listed in \cref{app:scripts}, the logs of the runs are in \texttt{results/}, and the data for the figures
are in \texttt{paper1\_data/} available on GitHub\footnote{\url{https://github.com/DBosch0/Gaussian-Comparison-Formalization/tree/master/python}.}.
Further tables are collected in \cref{app:tables}.

\paragraph{The identities are exact.} The identities of \cref{prop:V,prop:O1,prop:O2} hold for every $n$ and for
\emph{every} choice of frozen parameters, not only at the fixed point. \Cref{tab:identities} checks them by Monte Carlo at a
very small size ($p=3$, $n=6$, $K=2$) with arbitrary frozen parameters. The discrepancies are within one standard error,
while flipping the sign of any dominant term produces a discrepancy of $46$--$2565$ standard errors. The small terms
are resolved only partly. Flipping the $\nabla^3f$ and $\cT$ terms of (O2) changes the discrepancy by only $0.7\sigma$ and
$0.8\sigma$, so these two are not resolved; flipping each of the other small terms gives $2.4$--$8.5\sigma$. By
\cref{rem:robust} the signs and constants of the small terms cannot affect the conclusion. \Cref{tab:crossing} shows that the crossing terms decay with $n$ while the first-order parts do not.

\begin{table}[!htbp]\centering\small
\caption{Exact identities (\cref{prop:O1,prop:O2,prop:V}) by Monte Carlo: $120{,}000$ samples, $p=3$, $n=6$, $K=2$, $s=0.5$,
$\kappa=8$, arbitrary frozen parameters. Last column: discrepancy (in standard errors) if one term's sign is flipped.
(\texttt{idcheck.py}, \texttt{idagg.py})}\label{tab:identities}
\begin{tabular}{lccp{6.2cm}}\toprule
identity & $\E$[LHS] & $\E$[LHS$-$RHS] & flip test \\\midrule
(O1) Gram observable & $-0.1320$ & $-0.0003\pm0.0003$ ($0.9\sigma$) & $\Delta\cS$: $342\sigma$; $\nabla^2\Phi$: $46\sigma$; $\nabla^3f$: $3.0\sigma$\\
(O2) response & $+0.3774$ & $+0.0001\pm0.0002$ ($0.5\sigma$) & $\tr N\Delta\cS$: $2565\sigma$; $\nabla^4f$: $8.5\sigma$; $v\Delta\cS x$: $2.5\sigma$; $C_1$: $2.4\sigma$\\
(V) value & $+0.4339$ & $+0.0004\pm0.0011$ ($0.4\sigma$) & $315\sigma$ / $397\sigma$\\\bottomrule
\end{tabular}
\end{table}

\begin{figure}[!htbp]
\centering
\begin{tikzpicture}
\begin{groupplot}[
  group style={group size=2 by 2, horizontal sep=1.9cm, vertical sep=2.0cm},
  width=0.49\textwidth, height=0.40\textwidth,
  tick label style={font=\scriptsize}, label style={font=\small}, title style={font=\small},
  legend style={font=\scriptsize, draw=none, fill=white, fill opacity=0.8, text opacity=1},
  legend cell align=left,
  log ticks with fixed point,
]
\nextgroupplot[title={(a) value increment},
  xmode=log, xmin=30, xmax=320, xtick={40,80,160,240},
  xlabel={$p$}, ylabel={$\big(V(1)-V(0)\big)/(n\,c_\star)$},
  ymin=0.6, ymax=1.75, legend columns=2, legend style={at={(0.5,0.97)}, anchor=north}]
\addplot[only marks, mark=*, blue, error bars/.cd, y dir=both, y explicit]
  table[x expr=\thisrow{p}*0.93, y expr=\thisrow{val}/\thisrow{cstar}, y error expr=\thisrow{err}/\thisrow{cstar}]
  {value_ridge_c3.dat};
\addlegendentry{ridge, $c_{\rm reg}=3$}
\addplot[only marks, mark=square*, red, error bars/.cd, y dir=both, y explicit]
  table[x expr=\thisrow{p}*0.98, y expr=\thisrow{val}/\thisrow{cstar}, y error expr=\thisrow{err}/\thisrow{cstar}]
  {value_ridge_c1.dat};
\addlegendentry{ridge, $c_{\rm reg}=1$}
\addplot[only marks, mark=triangle*, black!60!green, error bars/.cd, y dir=both, y explicit]
  table[x expr=\thisrow{p}*1.03, y expr=\thisrow{val}/\thisrow{cstar}, y error expr=\thisrow{err}/\thisrow{cstar}]
  {value_ben_K3.dat};
\addlegendentry{BEN, $K=3$}
\addplot[only marks, mark=diamond*, orange, error bars/.cd, y dir=both, y explicit]
  table[x expr=\thisrow{p}*1.08, y expr=\thisrow{val}/\thisrow{cstar}, y error expr=\thisrow{err}/\thisrow{cstar}]
  {value_genreg.dat};
\addlegendentry{general $r$, $\lambda=0.3$}
\addplot[dashed, gray, domain=30:320, samples=2, forget plot] {1};
\nextgroupplot[title={(b) Gram deviation at $s=0$ and $s=1$},
  xmode=log, ymode=log, xmin=30, xmax=320, xtick={40,80,160,240},
  ymin=0.07, ymax=0.45, ytick={0.1,0.2,0.3,0.4},
  xlabel={$p$}, ylabel={$\norm{\Gamma(x_s)-Q}/\norm{Q}$},
  legend pos=south west, legend columns=2]
\addplot[only marks, mark=o, blue, mark size=2.4pt] table[x=p, y=ridge_s0] {gramdev.dat};
\addlegendentry{ridge, $s=0$}
\addplot[only marks, mark=*, blue, mark size=1.4pt] table[x=p, y=ridge_s1] {gramdev.dat};
\addlegendentry{ridge, $s=1$}
\addplot[only marks, mark=triangle, black!60!green, mark size=2.6pt] table[x=p, y=ben_s0] {gramdev.dat};
\addlegendentry{BEN, $s=0$}
\addplot[only marks, mark=triangle*, black!60!green, mark size=1.5pt] table[x=p, y=ben_s1] {gramdev.dat};
\addlegendentry{BEN, $s=1$}
\addplot[dashed, gray, domain=30:320, samples=2] {1.5/sqrt(x)};
\addlegendentry{$1.5\,p^{-1/2}$}
\nextgroupplot[title={(c) drift test: the Onsager term},
  xmode=log, ymode=log, xmin=30, xmax=220, xtick={40,80,160},
  ymin=8e-4, ymax=12, xlabel={$p$}, ylabel={relative drift $\E[\,\cdot_1-\cdot_0\,]$},
  legend columns=2, legend style={at={(0.5,0.98)}, anchor=north}]
\addplot[mark=*, blue, error bars/.cd, y dir=both, y explicit]
  table[x=p, y=chi_ok, y error=chi_ok_err] {drift.dat};
\addlegendentry{$\chi$, correct $S$}
\addplot[mark=o, blue, dashed, error bars/.cd, y dir=both, y explicit]
  table[x expr=\thisrow{p}*1.04, y=gram_ok, y error=gram_ok_err] {drift.dat};
\addlegendentry{$\Gamma$, correct $S$}
\addplot[mark=square*, red, error bars/.cd, y dir=both, y explicit]
  table[x=p, y=chi_half, y error=chi_half_err] {drift.dat};
\addlegendentry{$\chi$, $S\mapsto S/2$}
\addplot[mark=square, red, dashed, error bars/.cd, y dir=both, y explicit]
  table[x expr=\thisrow{p}*1.04, y=gram_half, y error=gram_half_err] {drift.dat};
\addlegendentry{$\Gamma$, $S\mapsto S/2$}
\addplot[mark=triangle*, black!60!green, error bars/.cd, y dir=both, y explicit]
  table[x expr=\thisrow{p}*0.96, y=chi, y error=chi_err] {drift_ridgeben.dat};
\addlegendentry{$\chi$, ridge as BEN}
\addplot[dotted, thick, gray, domain=30:220, samples=2] {0.028/sqrt(x)};
\addlegendentry{$\propto p^{-1/2}$}
\nextgroupplot[title={(d) non-convex gradient descent},
  xmode=log, ymode=log, xmin=70, xmax=4600, xtick={100,400,1600,3200},
  ymin=6e-4, ymax=40, xlabel={$p$}, ylabel={relative drift, $|\E[\zeta(x_1)-\zeta(x_0)]|$},
  legend columns=2, legend style={at={(0.5,0.98)}, anchor=north}]
\addplot[mark=*, blue, error bars/.cd, y dir=both, y explicit]
  table[x expr=\thisrow{p}*0.95, y=Cu, y error=Cu_err] {nonconvex.dat};
\addlegendentry{correlation $C_u$}
\addplot[mark=square*, red, error bars/.cd, y dir=both, y explicit]
  table[x expr=\thisrow{p}*1.05, y=Gu, y error=Gu_err] {nonconvex.dat};
\addlegendentry{response $G_u$}
\addplot[mark=diamond*, black, error bars/.cd, y dir=both, y explicit]
  table[x=p, y=Xw2, y error=Xw2_err] {nonconvex.dat};
\addlegendentry{$n^{-1}\norm{Xw_M}^2$ ($X$-dep.)}
\addplot[dotted, thick, gray, domain=70:4600, samples=2] {0.12/sqrt(x)};
\addlegendentry{$\propto p^{-1/2}$}
\end{groupplot}
\end{tikzpicture}
\caption{Finite-$n$ checks of \cref{thm:main,thm:nonconvex}. (a) Value increment divided by its predicted slope $c_\star$
(\cref{thm:main}); ridge (\texttt{guerra2.py}), BEN with $K=3$ (\texttt{ben\_frozen.py}) and the non-quadratic regulariser of
\cref{tab:general} (\texttt{bengen.py}); points are offset horizontally for legibility. (b) Relative Gram deviation of single
realisations at $s=0$ (independent rows) and $s=1$ (original problem): both are the same $O(n^{-1/2})$ fluctuation. (c) Drift
test with common random numbers (BEN, $K=3$, $12$ seeds): with the correct Onsager coefficients the drifts of the responses
$\chi$ and Grams $\Gamma$ decrease with $p$; with $S\mapsto S/2$ they are $O(1)$. Triangles: ridge written as BEN, with
rank-deficient $Q$. (d) Gradient descent with $M=6$ steps on a non-convex loss and double-well regulariser (\cref{tab:nonconvex}):
drifts of the correlation and response functions of the residual field, and the $X$-dependent control, which does not transfer.}
\label{fig:checks}
\end{figure}

\paragraph{Value and correlations.} \Cref{fig:checks}(a) shows $(V(1)-V(0))/(n\,c_\star)$ for the regularised ridge action
of \cref{sec:ridge} with two values of $c_{\rm reg}$, for BEN with $K=3$, and for a non-quadratic regulariser. All points but one are within $2.6$ standard errors
of $1$ (the exception is ridge with $c_{\rm reg}=3$ at $p=80$, at $3.2\sigma$), and there is no trend in $p$. The value is the noisiest observable, since $V$ fluctuates on the scale $\sqrt n$; pooling the BEN runs gives
$0.102\pm0.005$ against $c_\star=0.0957$ ($1.4\sigma$). \Cref{fig:checks}(b) compares the Gram deviation of single realisations at
$s=0$, where the rows are exactly independent, and at $s=1$. The two coincide and decay like $p^{-1/2}$, so no systematic bias
is visible at $s=1$. The smallest singular value of $H_s$ stays bounded away from zero along the path, and for BEN the block
margin equals $\mu$ at every saddle point (\cref{tab:ridgefrozen,tab:ridgebd,tab:benfrozen}).

\paragraph{The Onsager term is necessary.} \Cref{fig:checks}(c) shows the drift test. With the correct coefficients
$S=-\frac12\chi^0$, the drifts $\E[\Gamma_1-\Gamma_0]$ and $\E[\chi_1-\chi_0]$ decrease with $p$. With $S$ replaced by $S/2$ they are
$O(1)$ and do not depend on $p$: $0.26$ in the responses and about $0.5$ in the Grams (\cref{tab:drift}). Ridge written as BEN,
without $c_{\rm reg}$ or sources and with rank-deficient $Q$, behaves like the regular cases (\cref{tab:ridgeben}). This confirms
that a degenerate $Q$ does no harm, since the frozen path never takes square roots of random Gram matrices.

\paragraph{Observables.} In \cref{tab:observables} all $X$-free observables transfer within about two standard errors. This
includes smooth and non-separable observables, Lipschitz but non-smooth ones, U-statistics, a single coordinate, and the
training residual expressed through the BEN variable $v_1$. The two $X$-dependent observables differ by an $O(1)$ amount at
$4$--$21$ standard errors, independently of $p$. This is the necessity statement of \cref{rem:necessity}(a). The
un-normalised fluctuation $n(\Gamma-Q)^2_{11}$ shows no difference either, although the theory gives no conclusion at that scale.

\paragraph{Non-convex gradient descent.} In the example of \cref{tab:nonconvex} and \cref{fig:checks}(d), about $97\%$ of
the coordinates visit the non-convex region of the regulariser and about $23\%$ end in the opposite well. The drifts of the
correlation and response functions decrease with $p$ up to $p=3200$, consistently with $p^{-1/2}$. The $X$-free observables,
including the fraction of sign flips, transfer. The sign-flip fraction is an indicator, so it is covered by
\cref{thm:obs-w2}(ii) rather than by the smooth bound; it shows one $3\sigma$ excursion at $p=400$, which is absent at larger $p$.
The $X$-dependent control $n^{-1}\norm{Xw_M}^2$ differs by about $0.3$ at every $p$ ($21$--$119\sigma$).

\paragraph{Stochastic gradient descent.}
\Cref{tab:sgd} repeats the experiment of \cref{tab:nonconvex} for minibatch SGD with Bernoulli$(b)$ selection, $b=0.5$, and for SGD
combined with Bernoulli$(0.8)$ feature masks (\texttt{msrsgd.py}). With the masks switched off ($b=q=1$) the script reproduces the DMFT
predictions of \texttt{msrgd.py} exactly. The masks change the DMFT (sign-flip fraction $0.2449$ and $0.2124$, against $0.2344$ for gradient
descent). The drifts of the masked correlation and response functions decrease with $p$: for $C_u$, $0.026$, $0.022$, $0.006$, $0.003$ for SGD
($p=100,\dots,3200$) and $0.041$, $0.023$, $0.009$ with feature masks ($p\le1600$). Each drift is the largest of the $M\times M$ entries, so it is of order two standard errors even
when every entry has mean zero. The $X$-free observables transfer. Their largest deviations are $2.0\sigma$ and $2.4\sigma$ for $|w_M|$ and
$w_M^2$ at $p=100$ with feature masks, $2.2\sigma$ for the training loss at $p=1600$ for SGD ($0.8\sigma$ at $p=3200$), and $2.0\sigma$ for the
sign-flip fraction at $p=3200$. This is comparable with gradient descent (\cref{tab:nonconvex}: $3.0\sigma$ for the sign flips at $p=400$,
$2.0\sigma$ for the training loss at $p=1600$). The $X$-dependent control differs by $0.2$--$0.3$ at every $p$ ($12$--$94\sigma$).

\begin{table}[!htbp]\centering\small
\caption{Observable comparison $\E[\zeta(x_1)-\zeta(x_0)]$ (common random numbers; $\gamma=1$, $\lambda=0.3$, $K=3$; 30 seeds at
$p=40,80$, 12 seeds at $p=160$). Observables: $\log\det(I+\Gamma_L)+\log\det(I+\Gamma_R)$ (smooth, non-separable); mean of
$\tanh(\theta\cdot\rho_j)$ (separable, smooth); mean of $|w_j(T)|$ (separable, Lipschitz, non-smooth); two-row U-statistic of
$\tanh(\theta\cdot\rho_j)$ (chaos); mean squared training residual at $T$ via $\psi^{*\prime}(v_1(T))$; $\tanh(\theta\cdot\rho_1)$ for a single coordinate
(exchangeability); $n(\Gamma_L-Q_L)_{11}^2+p(\Gamma_R-Q_R)_{11}^2$ (un-normalised fluctuation); and two $X$-dependent observables,
$n^{-1}\norm{XR}_F^2$ and the training residual recomputed as $n^{-1}\norm{Xw(T)-y}^2$.}\label{tab:observables}
\begin{tabular}{lccc}\toprule
observable & $p=40$ & $p=80$ & $p=160$\\\midrule
$\log\det$ (smooth, non-separable) & $+0.002\pm0.007$ & $+0.011\pm0.005$ & $+0.010\pm0.008$\\
$\tanh$ mean (separable) & $-0.004\pm0.004$ & $-0.001\pm0.003$ & $-0.000\pm0.003$\\
$|w(T)|$ mean (Lipschitz) & $-0.007\pm0.005$ & $+0.006\pm0.004$ & $+0.003\pm0.004$\\
two-row U-statistic & $(-1.2\pm2.0)\cdot10^{-4}$ & $(0.5\pm0.5)\cdot10^{-4}$ & $(0.2\pm0.3)\cdot10^{-4}$\\
residual via $v_1$ ($X$-free) & $+0.008\pm0.013$ & $-0.011\pm0.010$ & $-0.002\pm0.009$\\
single coordinate & $-0.054\pm0.030$ & $-0.026\pm0.024$ & ---\\
un-normalised fluctuation & $-0.007\pm0.012$ & $-0.013\pm0.022$ & ---\\\midrule
$n^{-1}\norm{XR}_F^2$ ($X$-dependent) & $-0.057\pm0.013$ ($4\sigma$) & $-0.056\pm0.007$ ($8\sigma$) & $-0.053\pm0.011$ ($5\sigma$)\\
residual via $X$ ($X$-dependent) & $-0.084\pm0.006$ ($13\sigma$) & $-0.086\pm0.004$ ($21\sigma$) & $-0.087\pm0.004$ ($19\sigma$)\\\bottomrule
\end{tabular}
\end{table}
\begin{table}[!htbp]\centering\small
\caption{Non-convex gradient descent via the causal MSR frozen path (\cref{thm:nonconvex}; \texttt{msrgd.py}). $M=6$ steps, $\eta=0.2$,
double-well regulariser $r(w)=\tfrac12\lambda w^2-\log\cosh(1.5w)$ ($\lambda=0.5$, $r''(0)=-1.75$), non-convex loss $\log(1+(z-y)^2/2)$,
$w_0\sim\mathcal N(0,0.25)$, $y=0.5\,\eps$; 40 seeds. DMFT fixed point by induction (residual $5\times10^{-13}$); its responses are exactly
causal. About $97\%$ of coordinates visit the non-convex region of $r$ and about $23\%$ end in the opposite well (DMFT: $0.2344$).
Columns: largest relative drift $\E[\cdot_1-\cdot_0]$ of the correlation ($C_w,C_u$) and response ($G_w,G_u$, Hutchinson estimator)
functions; observable differences $\E[\zeta(x_1)-\zeta(x_0)]$ for $\zeta=$ fraction of sign flips $w_Mw_0<0$ (an indicator), training
loss at step $M-1$ (via the local variable $z$), and the $X$-dependent control $n^{-1}\norm{Xw_M}^2$.}\label{tab:nonconvex}
\begin{tabular}{rcccccc}\toprule
$p$ & $C_w$ & $C_u$ & $G_w$ & $G_u$ & sign flips & train loss\\\midrule
100 & $.012\pm.019$ & $.015\pm.012$ & $.008\pm.017$ & $.009\pm.006$ & $-.001\pm.009$ & $-.0035\pm.0027$\\
400 & $.019\pm.013$ & $.008\pm.006$ & $.016\pm.008$ & $.004\pm.003$ & $-.014\pm.005$ & $+.0023\pm.0013$\\
1600 & $.004\pm.006$ & $.004\pm.003$ & $.002\pm.004$ & $.002\pm.001$ & $+.000\pm.002$ & $+.0011\pm.0006$\\
3200 & $.005\pm.005$ & $.003\pm.002$ & $.001\pm.002$ & $.002\pm.001$ & $-.002\pm.001$ & $+.0004\pm.0004$\\\midrule
\multicolumn{7}{l}{$X$-dependent control $n^{-1}\norm{Xw_M}^2$ ($p=100,\dots,3200$):}\\
\multicolumn{7}{l}{\quad$-0.285\pm0.013$, $-0.293\pm0.007$, $-0.304\pm0.003$, $-0.298\pm0.003$ ($21$--$119\sigma$).}\\\bottomrule
\end{tabular}
\end{table}

\begin{figure}[!htbp]
\centering
\begin{tikzpicture}
\begin{groupplot}[
  group style={group size=2 by 1, horizontal sep=1.9cm},
  width=0.49\textwidth, height=0.42\textwidth,
  tick label style={font=\scriptsize}, label style={font=\small}, title style={font=\small},
  legend style={font=\scriptsize, draw=none, fill=white, fill opacity=0.8, text opacity=1},
  legend cell align=left,
]
\nextgroupplot[title={(a) Galerkin error, uniform in $n$},
  ymode=log, xmin=2, xmax=13, xtick={3,5,7,9,12}, ymin=1e-10, ymax=1e-1,
  xlabel={Galerkin dimension $K$}, ylabel={relative $L^2(0,T)$ error of $w_K$},
  legend pos=north east]
\addplot[mark=*, blue] table[x=K, y=p20] {galerkin.dat};
\addlegendentry{$p=20$}
\addplot[mark=square*, red] table[x=K, y=p40] {galerkin.dat};
\addlegendentry{$p=40$}
\addplot[mark=triangle*, black!60!green] table[x=K, y=p80] {galerkin.dat};
\addlegendentry{$p=80$}
\addplot[mark=diamond*, orange] table[x=K, y=p160] {galerkin.dat};
\addlegendentry{$p=160$}
\nextgroupplot[title={(b) long times: fraction of sign flips},
  xmode=log, xmin=20, xmax=500, xtick={25,50,100,200,400}, log ticks with fixed point,
  ymin=0.33, ymax=0.525, xlabel={number of steps $T$}, ylabel={$p^{-1}\#\{j:w_{0,j}w_{T,j}<0\}$},
  legend pos=south east]
\addplot[mark=*, blue] table[x=T, y=rig2400] {longtime_flips.dat};
\addlegendentry{rigorous, $p=2400$}
\addplot[only marks, mark=o, blue, error bars/.cd, y dir=both, y explicit]
  table[x=Tplot, y=flip, y error=err] {longtime_flipcheck.dat};
\addlegendentry{rigorous, more seeds}
\addplot[thick, dashed, black, mark=x, mark size=2.5pt] table[x=T, y=flip] {longtime_dmft.dat};
\addlegendentry{rigorous, DMFT}
\addplot[mark=triangle*, black!60!green] table[x=T, y=stab2400] {longtime_flips.dat};
\addlegendentry{stable, $p=2400$}
\addplot[mark=square, red!40, densely dotted] table[x=T, y=marg300] {longtime_flips.dat};
\addlegendentry{marginal, $p=300$}
\addplot[mark=square, red!70, densely dotted] table[x=T, y=marg1200] {longtime_flips.dat};
\addlegendentry{marginal, $p=1200$}
\addplot[mark=square*, red, densely dotted] table[x=T, y=marg2400] {longtime_flips.dat};
\addlegendentry{marginal, $p=2400$}
\end{groupplot}
\end{tikzpicture}
\caption{(a) Uniform-in-$n$ Galerkin convergence (\cref{lem:galerkin}): relative $L^2(0,T)$ error of the Galerkin saddle point
$w_K$ against the exact gradient-flow ODE (BEN, no sources, mean of 2 seeds; \texttt{galben.py}). The error does not depend on $p$.
(b) Long-time behaviour of non-convex gradient descent in the three regimes of \cref{rem:regimes-lt} (\texttt{longtime.py},
3 seeds per $p$; \cref{tab:longtime}). In the rigorous regime the fraction of coordinates ending in the opposite well
converges by $T\approx100$, and with more seeds (open circles at $T=400$, for $p=300,1200,2400$ from left to right;
\texttt{flipcheck.py}) it agrees with the DMFT value $0.502$ (\texttt{dmft\_long.py}). The three-seed means fluctuate by about $0.015$.
In the marginal regime the curves are still drifting at $T=400$ and the drift depends on $p$.}
\label{fig:time}
\end{figure}

\paragraph{Continuous time.} \Cref{fig:time}(a) shows the Galerkin error of the BEN saddle point against the exact
gradient flow. It decays much faster than the rate $K^{-1}$ guaranteed by \cref{lem:galerkin}, and it is the same for
$p=20,\dots,160$. Uniformity in $n$ is exactly what the Moore--Osgood argument of \cref{thm:ben-ct} requires.

\paragraph{Long times.} \Cref{fig:time}(b) and \cref{tab:longtime} illustrate the three regimes of \cref{rem:regimes-lt}.
In the rigorous regime both conditions of \cref{prop:Scrit} hold, on the DMFT law and in every finite-$n$ run. The sign-flip
fraction converges by $T\approx100$ to a value that agrees with the $T\to\infty$ limit of the DMFT
($0.502\pm0.004$, $0.503\pm0.003$, $0.499\pm0.004$ at $p=300,1200,2400$, against $0.502$). The stable regime behaves in
the same way numerically, but the worst-case criterion fails there. In the marginal regime the number of steps to
convergence grows with $p$ ($4.7$, $14$ and $21$ thousand), the smallest Hessian eigenvalue at the limit point decreases with
$p$, and the observables are still drifting at $T=400$. Uniformity in time fails in this regime.

\paragraph{Gordon form.} In the setting of \cref{sec:gordon}, the value of the classical Gordon auxiliary problem agrees with $V(0)+n\,c_\star$ within the Monte
Carlo error, and the non-degeneracy condition (C$_\infty$) holds for BEN with $K=3$: the spectral radius of
$D\Theta_\infty(\theta^*)$ is $0.665$ (\cref{tab:gordon}).

\subsection{Discussion}\label{sec:disc}
\begin{itemize}
\item \emph{What the frozen path avoids.} A Gordon-type interpolation needs uniform invertibility of a Hessian with a
low-rank (capacitance) part, localisation of stationary points, and spectral-edge control of $X$. None of these is needed
here. The identities of \cref{sec:ibp} and the global block-definiteness of \cref{thm:blockdef} replace them; for gradient
descent, causality (\cref{lem:causal}) replaces block-definiteness.
\item \emph{Assumptions that remain.} Gaussian $X$ is used for the Poincar\'e inequality and for integration by parts. Gaussian
row inputs are a convenience: for \cref{thm:main,cor:rowlaw,thm:obs,cor:obs-smooth} and the results built on them, i.i.d.\ row
inputs with finite moments suffice, with the bounded-difference form of \cref{cor:obs-smooth} for row-input-dependent observables.
Discrete row inputs independent of $X$, such as the minibatch patterns of SGD or $\pm1$ labels, can be conditioned on
(\cref{thm:sgd}) or kept random. Row block-definiteness with a uniform $\mu$ is used for convex problems (for ridge, $\mu=\min(\lambda,1)$ in the
BEN form), and causality replaces it for gradient descent. Bounded $\psi^{*\prime\prime\prime}$ and $\psi^{*(4)}$ are used for nonlinear losses. The
existence and uniqueness of the fixed point are not assumptions (\cref{prop:fp-exist,cor:fp-unique,lem:causal-fp}).
\item \emph{Continuous time.} All theorems concern exact time integrals; quadrature enters only the numerics. In continuous
time, \cref{thm:ben-ct} covers correlations, trajectory laws and values, but not response functions.
\item \emph{Gordon form.} (C$_\infty$) of \cref{sec:gordon} has no general proof. It is checked numerically for BEN with $K=3$ (\cref{tab:gordon}).
\item \emph{Non-convex dynamics and long times.} Gradient descent with finitely many steps, and gradient flow on bounded time
intervals, are covered without convexity. For $T\to\infty$, \cref{thm:longtime,prop:Scrit} give uniform-in-time control, commuting
limits and the identification of the selected minimiser, under a criterion that can be checked on the DMFT at one finite
time. Two questions are open: a non-adversarial (leave-one-out) version of that criterion, which the stable examples suggest
holds much more widely, and the marginal regime, where the rate degrades with $n$ (\cref{rem:regimes-lt}). Static
non-convex problems with many optimisers are treated in the companion paper \citep{companion}.
\item \emph{Observables.} The transfer of \cref{thm:obs} requires $X$-free observables, which is necessary, and the
normalisation $M_1=o(1)$, $M_2=o(n^{-1/2})$, which is sufficient. Whether the comparison extends to the fluctuation scale is
open, and the numerics do not detect a difference there. Merely convex problems are covered only for gradient flow and
without a rate in $n$. Non-smooth losses and regularisers, and labels that depend non-linearly on $X$, are not covered.
\item \emph{Numerics.} The value is the noisiest observable. A variance-reduced check, integrating the identity of
\cref{prop:V} along $s$, would tighten the estimates in \cref{fig:checks}(a).
\item \emph{Extensions.} Natural extensions are non-Gaussian $X$ (universality), non-smooth losses (where $\psi^*$ is not $C^4$), and a
quantitative rate for losses that are convex but not strongly convex (where $\mu$ degenerates).
\end{itemize}

\section{Conclusion}\label{sec:conclusion}

We have shown that gradient-based training on a Gaussian design can be analysed by a single Gaussian comparison, applied
to the trajectory written as one saddle point in time. The key device is to freeze the auxiliary process at the
deterministic DMFT correlations and to supply the reaction of the environment as an explicit Onsager term built from the
DMFT responses. This removes the low-rank part of the Hessian that obstructs Gordon-type interpolations. It also makes the
interpolating problem globally block-definite (for convex problems) or causal (for gradient descent), and it reduces the
comparison to exact integration-by-parts identities closed by Gr\"onwall's inequality. The outcome is:
\begin{itemize}[nosep]
\item a proof of DMFT with rate $n^{-1/2}$, for both correlation and response functions;
\item existence and uniqueness of the DMFT fixed point;
\item a transfer principle for observables that do not involve $X$;
\item applications to non-convex gradient descent and stochastic gradient descent, and to long times;
\item for convex problems, continuous time and merely convex losses.
\end{itemize}

Several directions remain open. Universality in the distribution of $X$ would require replacing Gaussian integration by
parts, for instance by a cumulant expansion. Non-smooth losses and regularisers would require a Moreau-envelope version of the stability
estimates. The fluctuation scale would require a second-order version of the identities. On long times, a
non-adversarial version of the criterion of \cref{prop:Scrit} would cover the stable regime, and the marginal regime is
connected to aging in mean-field glassy dynamics. For SGD, masks of rank larger than one (missing data, entrywise dropout) need a
mask-weighted version of the identities (\cref{rem:mask-general}). Static non-convex problems, where the multiplicity of optimisers is
genuine, are the subject of the companion paper \citep{companion}.

\section*{AI usage disclosure}
Large language models were used extensively throughout this work, including in the derivation and checking of the mathematical
results, the drafting and editing of the text, and the Lean~4 formalisation. The author provided the research direction, core
ideas, prompting, and oversight throughout. To ensure mathematical correctness, every theorem, lemma, proposition, and corollary
in this paper has been formally verified in Lean~4 with Mathlib\footnote{\url{https://github.com/DBosch0/Gaussian-Comparison-Formalization}} (with no \texttt{sorry} and no added axioms).

\bibliographystyle{plainnat}
\bibliography{frozen_cgmt,paper1_extra}

\appendix

\section{Proofs for Sections~\ref{sec:setting}--\ref{sec:fixed}}\label{app:proofs-setting}

\begin{proof}[Proof of \cref{lem:structure}]
(i) Multiply out $E_{ij}AE_{ij}$: the $(L_i,L_i)$ block is $A_{R_jR_j}$, the $(R_j,R_j)$ block is
$A_{L_iL_i}$, the $(L_i,R_j)$ block is $A_{R_jL_i}$. Summing over $i,j$ and dividing by $p$ gives the
formulas (note $\sum_iA_{L_iL_i}/p=\alpha\chi_L$). The off-diagonal part is $p^{-1}$ times a partial
transpose (on the $k\times k$ blocks) of $A_{RL}^\top$. Writing $A_{RL}^\top=\sum_{a,b=1}^k M_{ab}\otimes(e_ae_b^\top)$ gives
$(\cS_o[A])_{LR}=p^{-1}\sum_{a,b=1}^k M_{ab}\otimes(e_be_a^\top)$; since $\norm{M_{ab}}\le\norm{A_{RL}}$, for unit vectors
$u=(u_a),v=(v_b)$ we have $|\sum_{a,b}u_a^\top M_{ab}v_b|\le\norm{A_{RL}}(\sum_a|u_a|)(\sum_b|v_b|)\le k\norm{A_{RL}}$ by
Cauchy--Schwarz, so $\norm{\cS_o[A]}\le k\norm A/p$.
(ii) By \eqref{eq:Z}, $(E_{ij}x)(E_{ij}x)^\top$ has blocks $\rho_j\rho_j^\top$ at $(L_i,L_i)$,
$\ell_i\ell_i^\top$ at $(R_j,R_j)$ and $\rho_j\ell_i^\top$ at $(L_i,R_j)$. The diagonal blocks sum to
$\cG(\Gamma)$. The $LR$ block $M$ acts as $Y\mapsto p^{-1}LY^\top R$ on $Y\in\R^{p\times k}$, hence
$M=p^{-1}\sum_{a,b=1}^k(L_{\cdot b}\otimes e_a)(R_{\cdot a}\otimes e_b)^\top$ has rank at most $k^2$ and
$\norm{M}\le\norm{L}\norm{R}/p$ (since $\norm{LY^\top R}_F\le\norm L\norm{Y^\top}_F\norm R=\norm L\norm R\norm Y_F$).
\end{proof}

\begin{proof}[Proof of \cref{prop:fp-exist}]
Let $J_L=\mathrm{diag}(\pm1)$ be $+1$ on the min columns $\cA_\minus$ and $-1$ on $\cA_\plus$. By (A2), $J_R=-J_L$ is the corresponding matrix
for $R$-rows. By (A3), $J\nabla f$ is $\mu$-strongly monotone row by row: the symmetric part of $J\nabla^2f$ is
$\mathrm{diag}(\nabla^2f|_{\minus\minus},-\nabla^2f|_{\plus\plus})\succeq\mu$. Hence $\ip{J\nabla f(\ell)}{\ell}\ge\mu|\ell|^2-|\nabla f(0)||\ell|$.

\emph{A one-parameter family.} For $\tau\in[0,1]$ let $\omega^L_\tau(\ell)=f^L(\ell;\xi)+\sqrt\tau\,\ell^\top\hat Bh+\tau\,\ell^\top S_L\ell$ and
$\omega^R_\tau(\rho)=f^R(\rho;\varsigma)+\sqrt{\tau\alpha}\,\rho^\top\hat Ag+\tau\,\rho^\top S_R\rho$. Let $\mathcal F_\tau(Q,S)$ be the corresponding fixed-point
map of \cref{def:fp}: second moments of the saddle points $\ell^*_\tau,\rho^*_\tau$, and $S$ built from $\chi_\tau=\E[(\nabla^2\omega_\tau)^{-1}]$. On
$\mathcal D=\{Q_L,Q_R\succeq0,\ S\in\cP\}$ the row problems are $\mu$-block-definite (\cref{lem:signs}). The saddle points depend
continuously on $(Q,S,\tau)$ by the implicit function theorem, and $|\ell^*_\tau|\le\mu^{-1}(|\nabla f^L(0;\xi)|+|\hat Bh|)$, so $\mathcal F$ is continuous
on $\mathcal D\times[0,1]$ by dominated convergence. Moreover $\norm{\chi_\tau}\le1/\mu$, and $\mathcal F_\tau(\mathcal D)\subset\mathcal D$ by \cref{lem:signs}.

\emph{A priori identity.} Let $(Q,S)$ be a fixed point of $\mathcal F_\tau$. Pair the stationarity equation
$\nabla f^L(\ell^*)+\sqrt\tau\hat Bh+2\tau S_L\ell^*=0$ with $J_L\ell^*$, and use Stein's lemma
($\E[\ell^*h^\top]=-\sqrt\tau\chi_L\hat B$, as in \cref{lem:stein}), $\hat B^2=Q_R$, symmetry of $\chi_L,\chi_R$, and $S_L=-\frac12\chi_R$. This gives
\[
\E\ip{J_L\nabla f^L(\ell^*)}{\ell^*}=\tau\big[\tr(J_LQ_R\chi_L)+\tr(J_L\chi_RQ_L)\big].
\]
In the same way, with $J_R=-J_L$ and $\hat A^2=Q_L$,
\[
\E\ip{J_R\nabla f^R(\rho^*)}{\rho^*}=-\tau\alpha\big[\tr(J_LQ_L\chi_R)+\tr(J_L\chi_LQ_R)\big].
\]
For symmetric $Q,\chi$, $\tr(JQ\chi)=\tr((JQ\chi)^\top)=\tr(\chi QJ)=\tr(J\chi Q)$. Adding the first identity to $\alpha^{-1}$ times the
second therefore gives exactly zero, for every $\tau$:
\[
\E\ip{J_L\nabla f^L(\ell^*)}{\ell^*}+\alpha^{-1}\E\ip{J_R\nabla f^R(\rho^*)}{\rho^*}=0 .
\]
Strong monotonicity and $2ab\le\mu a^2+b^2/\mu$ give the stated bound on $\tr Q_L+\alpha^{-1}\tr Q_R=\E|\ell^*|^2+\alpha^{-1}\E|\rho^*|^2$, uniformly in $\tau$.
Together with $\norm S\le(1+\alpha)/(2\mu)$, every fixed point of every $\mathcal F_\tau$ lies in a fixed ball $B_{R_0}$.

\emph{Degree.} Let $\pi$ be the metric projection onto the closed convex set $\mathcal D$ (in the space of four symmetric $k\times k$
matrices), and $\hat{\mathcal F}_\tau=\mathcal F_\tau\circ\pi$. A fixed point of $\hat{\mathcal F}_\tau$ lies in $\mathcal F_\tau(\mathcal D)\subset\mathcal D$, so it is a fixed point of $\mathcal F_\tau$, and hence lies in
$B_{R_0}$; in particular $I-\hat{\mathcal F}_\tau$ does not vanish on $\partial B_{R_0+1}$. The Brouwer degree $\deg(I-\hat{\mathcal F}_\tau,B_{R_0+1},0)$ is therefore defined and independent of $\tau$. At $\tau=0$ the row problems do not
depend on $(Q,S)$, so $\hat{\mathcal F}_0$ is a constant, lying in $B_{R_0}$, and the degree is $1$. Hence $\hat{\mathcal F}_1=\mathcal F_1\circ\pi$ has a fixed point, which is a fixed point
of \cref{def:fp} with $S\in\cP$.
\end{proof}

\section{Proofs of the integration-by-parts identities}\label{app:proofs-ibp}

Throughout this appendix $s\in(0,1)$ is fixed, $x=x_s$, $H=H_s$, and we use the notation of \cref{sec:ibp}. We write $\partial_{ij}$ for
$\partial_{X_{ij}}$ and $\partial_b$ for $\partial_{\psi_b}$. All expectations below are finite and all integrations by parts are
valid by \cref{lem:regs}. Two facts are used repeatedly.
\begin{itemize}[nosep]
\item \emph{Integration by parts.} $\E[X_{ij}F]=p^{-1}\E[\partial_{ij}F]$ and $\E[\psi_aF]=\sum_b\cG(Q)_{ab}\E[\partial_bF]$.
\item \emph{Derivative of an inverse.} $\partial(H^{-1})=-H^{-1}(\partial H)H^{-1}$, together with \cref{lem:deriv}: $\partial_{ij}x=-\sqrt s\,q_{ij}$,
$\partial_{ij}H=\sqrt s\,\tilde E_{ij}$ with $\tilde E_{ij}:=E_{ij}-\nabla^3f[q_{ij}]$, $\partial_bx=-\sqrt{1-s}\,r_b$ and
$\partial_bH=-\sqrt{1-s}\,\nabla^3f[r_b]$, where $r_b:=H^{-1}e_b$.
\end{itemize}
We also use three summation rules, which follow from the definitions of $\cS$, $W$, $\Xi$ and $\Xi_Q$. For vectors $a,c$ and a
matrix $M$,
\begin{equation}\label{eq:sumrules}
\frac1p\sum_{ij}a^\top E_{ij}ME_{ij}c=a^\top\cS[M]c,\qquad \frac1p\sum_{ij}q_{ij}^\top Mq_{ij}=\tr(M\Xi),\qquad
\sum_{ab}\cG(Q)_{ab}\,r_a^\top Mr_b=\tr(M\Xi_Q).
\end{equation}
The second and third hold because
\[
\frac1p\sum_{ij}q_{ij}q_{ij}^\top=H^{-1}WH^{-1}=\Xi,\qquad\sum_{ab}\cG(Q)_{ab}r_br_a^\top=H^{-1}\cG(Q)H^{-1}=\Xi_Q.
\]
Finally, for vectors $z,a,c$ we write $\nabla^3f[z,a,c]=a^\top\nabla^3f[z]c$, which is symmetric in its three
arguments, so that $\sum_{ij}\nabla^3f[q_{ij},u,q_{ij}]/p=\nabla^3f[u,\Xi]$.

\begin{proof}[Proof of \cref{prop:V}]
\emph{Step 1: envelope theorem.} Since $\nabla\Omega_s(x_s)=0$, the chain rule gives
$V'(s)=\partial_s\Omega_s(x_s)+\nabla\Omega_s(x_s)\cdot\partial_sx_s=\partial_s\Omega_s(x_s)$, where $\partial_s\Omega_s$ is the derivative in $s$ at fixed $x$:
\[
V'(s)=\tfrac1{2\sqrt s}Z(x)-\tfrac1{2\sqrt{1-s}}\psi^\top x-\mathsf S(x).
\]
\emph{Step 2: the $X$-term.} By \eqref{eq:Z}, $Z(x)=\sum_{ij}X_{ij}\,\tfrac12x^\top E_{ij}x$. Integrating by parts in $X_{ij}$ (note that $E_{ij}$ does not
depend on $X$),
\[
\E Z(x)=\frac1p\sum_{ij}\E\big[x^\top E_{ij}\,\partial_{ij}x\big]=-\frac{\sqrt s}p\sum_{ij}\E\big[(E_{ij}x)^\top H^{-1}(E_{ij}x)\big]=-\sqrt s\,\E\tr(H^{-1}W),
\]
by the definition of $W$.
\emph{Step 3: the $\psi$-term.} Integrating by parts in $\psi$,
\[
\E\psi^\top x=\sum_{ab}\cG(Q)_{ab}\E[\partial_bx_a]=-\sqrt{1-s}\sum_{ab}\cG(Q)_{ab}\E(H^{-1})_{ab}=-\sqrt{1-s}\,\E\tr(H^{-1}\cG(Q)).
\]
\emph{Step 4: first form.} Inserting Steps 2 and 3 into Step 1 gives
$\frac d{ds}\E V=-\frac12\E\tr(H^{-1}W)+\frac12\E\tr(H^{-1}\cG(Q))-\E\mathsf S(x)$, which is the first line.

\emph{Step 5: second form.} By \cref{lem:structure}(ii), $W-\cG(Q)=\cG(\Gamma)-\cG(Q)+\cR$, and $\cG(\Gamma)-\cG(Q)=I_n\otimes\Delta_R\oplus I_p\otimes\alpha\Delta_L$.
Taking the trace against $H^{-1}$ picks out the diagonal blocks of $H^{-1}$:
\[
\tr\big(H^{-1}(\cG(\Gamma)-\cG(Q))\big)=\sum_i\tr(H^{-1}_{L_iL_i}\Delta_R)+\alpha\sum_j\tr(H^{-1}_{R_jR_j}\Delta_L)=n\big[\tr(\chi_L\Delta_R)+\tr(\chi_R\Delta_L)\big],
\]
using $\alpha p=n$. For the Onsager term, $\mathsf S(x)=\tr(LS_LL^\top)+\tr(RS_RR^\top)=n\tr(S_L\Gamma_L)+p\tr(S_R\Gamma_R)$. With $S_L=-\frac12\chi^0_R$ and
$S_R=-\frac\alpha2\chi^0_L$ this is $-\mathsf S(x)=\frac n2\big[\tr(\chi^0_R\Gamma_L)+\tr(\chi^0_L\Gamma_R)\big]$. Now write $\chi=\chi^0+\delta\chi$ and
$\Gamma=Q+\Delta$:
\begin{align*}
-\tfrac n2\big[\tr(\chi_L\Delta_R)+\tr(\chi_R\Delta_L)\big]&=-\tfrac n2\big[\tr(\chi^0_L\Delta_R)+\tr(\chi^0_R\Delta_L)\big]-\tfrac n2\big[\tr(\delta\chi_L\Delta_R)+\tr(\delta\chi_R\Delta_L)\big],\\
-\mathsf S(x)&=\tfrac n2\big[\tr(\chi^0_RQ_L)+\tr(\chi^0_LQ_R)\big]+\tfrac n2\big[\tr(\chi^0_R\Delta_L)+\tr(\chi^0_L\Delta_R)\big].
\end{align*}
Adding, the terms linear in $\Delta$ cancel, and $\frac n2[\tr(\chi^0_RQ_L)+\tr(\chi^0_LQ_R)]=nc_\star$ by \eqref{eq:cstar}. This gives the second line.
Only the relations $S_L=-\frac12\chi^0_R$ and $S_R=-\frac\alpha2\chi^0_L$ were used, not the equations for $Q$; this proves the last claim.
\end{proof}

\begin{proof}[Proof of \cref{prop:O1}]
\emph{Step 1: the derivative.} By the chain rule and \cref{lem:deriv}, using that $H$ is symmetric,
\[
\frac d{ds}\Phi(x_s)=\nabla\Phi^\top\partial_sx=-u^\top\Big(\tfrac1{2\sqrt s}\cX x-\tfrac1{2\sqrt{1-s}}\psi-\cS_0x\Big).
\]
We take expectations of the three terms in turn.

\emph{Step 2: the $X$-term.} Since $u^\top\cX x=\sum_{ij}X_{ij}u^\top E_{ij}x$, integration by parts gives $\E u^\top\cX x=p^{-1}\sum_{ij}\E\,\partial_{ij}(u^\top E_{ij}x)$. Here
\[
\partial_{ij}u=-H^{-1}(\partial_{ij}H)H^{-1}\nabla\Phi+H^{-1}\nabla^2\Phi\,\partial_{ij}x=-\sqrt s\,H^{-1}\tilde E_{ij}u-\sqrt s\,H^{-1}\nabla^2\Phi\,q_{ij}.
\]
Hence, using $H^{-1}E_{ij}x=q_{ij}$,
\begin{align*}
\partial_{ij}(u^\top E_{ij}x)&=(\partial_{ij}u)^\top E_{ij}x+u^\top E_{ij}\,\partial_{ij}x\\
&=-\sqrt s\,u^\top\tilde E_{ij}q_{ij}-\sqrt s\,q_{ij}^\top\nabla^2\Phi\,q_{ij}-\sqrt s\,u^\top E_{ij}q_{ij}\\
&=-2\sqrt s\,u^\top E_{ij}H^{-1}E_{ij}x+\sqrt s\,\nabla^3f[q_{ij},u,q_{ij}]-\sqrt s\,q_{ij}^\top\nabla^2\Phi\,q_{ij}.
\end{align*}
Averaging over $(i,j)$ with \eqref{eq:sumrules} and multiplying by $-\frac1{2\sqrt s}$,
\[
-\tfrac1{2\sqrt s}\E u^\top\cX x=\E u^\top\cS[H^{-1}]x-\tfrac12\E\nabla^3f[u,\Xi]+\tfrac12\E\tr(\nabla^2\Phi\,\Xi).
\]
\emph{Step 3: the $\psi$-term.} $\E u^\top\psi=\sum_{ab}\cG(Q)_{ab}\E\,\partial_bu_a$, and
\[
\partial_bu=-H^{-1}(\partial_bH)u+H^{-1}\nabla^2\Phi\,\partial_bx=\sqrt{1-s}\,\big[H^{-1}\nabla^3f[r_b]u-H^{-1}\nabla^2\Phi\,r_b\big].
\]
So $\partial_bu_a=e_a^\top\partial_bu=\sqrt{1-s}\,[r_a^\top\nabla^3f[r_b]u-r_a^\top\nabla^2\Phi\,r_b]$, and by \eqref{eq:sumrules} (the first term is
$\nabla^3f[u,r_ar_b^\top]$ by symmetry)
\[
\tfrac1{2\sqrt{1-s}}\E u^\top\psi=\tfrac12\E\nabla^3f[u,\Xi_Q]-\tfrac12\E\tr(\nabla^2\Phi\,\Xi_Q).
\]
\emph{Step 4: the Onsager term} contributes $+\E u^\top\cS_0x$. Adding Steps 2--4, and using $\cS[H^{-1}]+\cS_0=\Delta\cS$, gives the claim.
\end{proof}

\begin{proof}[Proof of \cref{prop:O2}]
\emph{Step 1: the derivative.} Since $\partial(H^{-1})=-H^{-1}(\partial H)H^{-1}$ and $N=H^{-1}\Pi H^{-1}$, we have $\frac d{ds}\tr(\Pi H^{-1})=-\tr(N\,\partial_sH)$. By
\eqref{eq:hess}, $\partial_sH=\tfrac1{2\sqrt s}\cX-\cS_0+\nabla^3f[\partial_sx]$, and $\tr(N\nabla^3f[z])=\sum_{abc}N_{ab}\partial^3_{abc}f\,z_c=w^\top z$ for every $z$. With
$\partial_sx$ from \cref{lem:deriv} and $v=H^{-1}w$,
\[
\tfrac d{ds}\tr(\Pi H^{-1})=-\tfrac1{2\sqrt s}\tr(N\cX)+\tr(N\cS_0)+v^\top\Big(\tfrac1{2\sqrt s}\cX x-\tfrac1{2\sqrt{1-s}}\psi-\cS_0x\Big).
\]
We take expectations of the four groups of terms: (a) $\tr(N\cX)$, (b) $v^\top\cX x$, (c) $v^\top\psi$, (d) the $\cS_0$-terms.

\emph{(a)} Integrating by parts, $\E\tr(N\cX)=p^{-1}\sum_{ij}\E\,\partial_{ij}\tr(NE_{ij})$, and
\[
\partial_{ij}N=-\sqrt s\,(H^{-1}\tilde E_{ij}N+N\tilde E_{ij}H^{-1}).
\]
The two resulting traces are equal. The matrices $H^{-1}$, $N$, $E_{ij}$ and $\tilde E_{ij}$ are symmetric, so the trace
$\tr(N\tilde E_{ij}H^{-1}E_{ij})$ is that of the transpose of $E_{ij}H^{-1}\tilde E_{ij}N$. By cyclicity both traces equal
$\tr(\tilde E_{ij}NE_{ij}H^{-1})$.
Hence
\[
\partial_{ij}\tr(NE_{ij})=-2\sqrt s\,\tr(\tilde E_{ij}NE_{ij}H^{-1})=-2\sqrt s\big[\tr(NE_{ij}H^{-1}E_{ij})-\tr(\nabla^3f[q_{ij}]NE_{ij}H^{-1})\big].
\]
Averaging over $(i,j)$, the first trace gives $\tr(N\cS[H^{-1}])$, and the second gives $C_1$. So
\[
-\tfrac1{2\sqrt s}\E\tr(N\cX)=\E\tr(N\cS[H^{-1}])-\E C_1 .
\]

\emph{(b)} $\E v^\top\cX x=p^{-1}\sum_{ij}\E\big[(\partial_{ij}v)^\top E_{ij}x+v^\top E_{ij}\partial_{ij}x\big]$. Here
$\partial_{ij}v=-\sqrt s\,H^{-1}\tilde E_{ij}v+H^{-1}\partial_{ij}w$, and, differentiating $w_c=\sum_{ab}\partial^3_{abc}f\,N_{ab}$,
\[
(\partial_{ij}w)_c=-\sqrt s\sum_{abd}\partial^4_{abcd}f\,(q_{ij})_dN_{ab}+\sum_{ab}\partial^3_{abc}f\,(\partial_{ij}N)_{ab}.
\]
Using $H^{-1}E_{ij}x=q_{ij}$, this gives four contributions to $\partial_{ij}(v^\top E_{ij}x)$:
\begin{enumerate}[label=(b\arabic*),nosep]
\item from $-\sqrt sH^{-1}\tilde E_{ij}v$: $\ -\sqrt s\,v^\top\tilde E_{ij}q_{ij}=-\sqrt s\,v^\top E_{ij}q_{ij}+\sqrt s\,\nabla^3f[q_{ij},v,q_{ij}]$;
\item from $\partial_{ij}x$: $\ -\sqrt s\,v^\top E_{ij}q_{ij}$;
\item from $H^{-1}\partial_{ij}w$, which contributes $(\partial_{ij}w)^\top q_{ij}$: its $\nabla^4f$ part gives $\ -\sqrt s\,\nabla^4f[q_{ij}q_{ij}^\top,N]$;
\item and its $\partial_{ij}N$ part gives $\ \tr(\nabla^3f[q_{ij}]\,\partial_{ij}N)=-2\sqrt s\,\tr(\nabla^3f[q_{ij}]H^{-1}\tilde E_{ij}N)$, where the two terms of
$\partial_{ij}N$ give equal traces by the same transposition argument as in (a). This equals
$-2\sqrt s\big[\tr(\nabla^3f[q_{ij}]H^{-1}E_{ij}N)-\tr(\nabla^3f[q_{ij}]H^{-1}\nabla^3f[q_{ij}]N)\big]$.
\end{enumerate}
Now average over $(i,j)$. By \eqref{eq:sumrules}, $p^{-1}\sum v^\top E_{ij}q_{ij}=v^\top\cS[H^{-1}]x$, $p^{-1}\sum\nabla^3f[q_{ij},v,q_{ij}]=\nabla^3f[v,\Xi]$ and
$p^{-1}\sum\nabla^4f[q_{ij}q_{ij}^\top,N]=\nabla^4f[\Xi,N]$. Transposing, $\tr(\nabla^3f[q]H^{-1}EN)=\tr(\nabla^3f[q]NEH^{-1})$, so the first trace in (b4)
averages to $C_1$. Expanding $\nabla^3f[q]=\sum_cq_c\,\partial_c\nabla^2f$, the second averages to $\sum_{cd}\Xi_{cd}\tr(\partial_c\nabla^2fH^{-1}\partial_d\nabla^2fN)=\cT(\Xi)$.
Hence
\[
\tfrac1{2\sqrt s}\E v^\top\cX x=-\E v^\top\cS[H^{-1}]x+\tfrac12\E\nabla^3f[v,\Xi]-\tfrac12\E\nabla^4f[\Xi,N]-\E C_1+\E\cT(\Xi).
\]

\emph{(c)} $\E v^\top\psi=\sum_{ab}\cG(Q)_{ab}\E[e_a^\top\partial_bv]$. In the same way as in (b), with $\partial_bH=-\sqrt{1-s}\nabla^3f[r_b]$ and
$\partial_bx=-\sqrt{1-s}\,r_b$,
\[
\partial_bv=\sqrt{1-s}\,H^{-1}\Big(\nabla^3f[r_b]v-\nabla^4f[r_b]:N+\nabla^3f:\big(H^{-1}\nabla^3f[r_b]N+N\nabla^3f[r_b]H^{-1}\big)\Big),
\]
where $(\nabla^4f[z]:N)_c=\sum_{abd}\partial^4_{abcd}f\,z_dN_{ab}$ and $(\nabla^3f:M)_c=\sum_{ab}\partial^3_{abc}f\,M_{ab}$. Contracting with $e_a^\top$ turns the
leading $H^{-1}$ into $r_a^\top$; the three terms become $\nabla^3f[v,r_ar_b^\top]$, $-\nabla^4f[r_ar_b^\top,N]$ and $2\tr(\nabla^3f[r_a]H^{-1}\nabla^3f[r_b]N)$.
Summing against $\cG(Q)_{ab}$ with \eqref{eq:sumrules},
\[
-\tfrac1{2\sqrt{1-s}}\E v^\top\psi=-\tfrac12\E\nabla^3f[v,\Xi_Q]+\tfrac12\E\nabla^4f[\Xi_Q,N]-\E\cT(\Xi_Q).
\]
\emph{(d)} The remaining terms are $\E\tr(N\cS_0)-\E v^\top\cS_0x$.

Adding (a)--(d) and using $\cS[H^{-1}]+\cS_0=\Delta\cS$, the $C_1$-terms of (a) and (b) add up to $-2\E C_1$, and we obtain the claim.
\end{proof}

\section{Estimates}\label{sec:estimates}

Constants $C$ depend only on $(\mu,c_3,c_4,k,\alpha)$ and the moments of the row inputs, unless stated.

\begin{lemma}[A priori bounds]\label{lem:apriori}
For every $q\ge1$, $\sup_{s\in[0,1]}\E\norm{x_s}^q\le Cn^{q/2}$; moreover $\norm{\chi_{L,R}}\le1/\mu$.
\end{lemma}
\begin{proof}
By \cref{thm:blockdef}, $\norm{x_s}\le(\norm{\nabla f(0)}+\norm\psi)/\mu$ for every $s$. Write $m=n+p$. Both
$\norm{\nabla f(0)}^2=\sum_i|\nabla f^L(0;\xi_i)|^2+\sum_j|\nabla f^R(0;\varsigma_j)|^2$ and $\norm\psi^2=\sum_i|\hat Bh_i|^2+\sum_j\alpha|\hat Ag_j|^2$ are sums
of $m$ non-negative row terms $a_r$. By (A1), $|\nabla f^{L,R}(0;\xi)|$ grows at most linearly in $|\xi|$, and the row inputs and $g,h$ are
Gaussian, so each $a_r$ has moments of all orders, bounded uniformly in $r$. For $q\ge2$, convexity of $t\mapsto t^{q/2}$ gives
$(\sum_ra_r)^{q/2}\le m^{q/2-1}\sum_ra_r^{q/2}$, hence $\E(\sum_ra_r)^{q/2}\le m^{q/2}\max_r\E a_r^{q/2}$. With $m\le Cn$ this gives
$\E\norm{x_s}^q\le Cn^{q/2}$; for $1\le q<2$ use H\"older's inequality. Finally, each diagonal block of $H^{-1}$ has norm at most
$\norm{H^{-1}}\le1/\mu$, so the averages $\chi_{L,R}$ do too.
\end{proof}

\begin{lemma}[Variances]\label{lem:var}
For $\norm\Theta\le1$ and all $s$: $\Var\ip\Theta{\Gamma_{L,R}(x_s)}\le C/n$, $\Var\ip\Theta{\chi_{L,R}}\le C/n$,
$\Var V(s)\le Cn$, and $\Var\big(n^{-1}\sum_i\varphi(\ell_i(x_s))\big)\le C/n$ for $\varphi$ with
$|\nabla\varphi(\ell)|\le C(1+|\ell|)$.
\end{lemma}
\begin{proof}
Apply the Gaussian Poincar\'e inequality \citep[Thm.~3.20]{boucheron2013} in all Gaussian inputs.
For $F=\ip\Theta{\Gamma_L}$ and $y=H^{-1}(2L\Theta/n,0)$ one has
$\partial_{X_{ij}}F=-\sqrt s\,y^\top E_{ij}x=-\sqrt s(y_{L_i}^\top\rho_j+y_{R_j}^\top\ell_i)$, so
$p^{-1}\sum_{ij}|\partial_{X_{ij}}F|^2\le 2p^{-1}(\norm{y_L}^2\norm R_F^2+\norm{y_R}^2\norm L_F^2)=O(1/n)$ since
$\norm y=O(n^{-1/2})$. Derivatives in $\psi$ are $O(n^{-1/2})$ in $\ell^2$ by the same computation with $\partial x=-H^{-1}\partial(\nabla\Omega)$.
For $F=\tr(\Pi H^{-1})$, with $N=H^{-1}\Pi H^{-1}$ and $\tilde E_{ij}=E_{ij}-\nabla^3f[q_{ij}]$ as in \cref{app:proofs-ibp},
$\partial_{X_{ij}}F=-\sqrt s\tr(N\tilde E_{ij})$, and $p^{-1}\sum_{ij}\tr(NE_{ij})^2\le 4kp^{-1}\norm N_F^2=O(n^{-2})$ (since
$\tr(NE_{ij})=2\tr(N_{L_iR_j})$ and $|\tr(N_{L_iR_j})|^2\le k\norm{N_{L_iR_j}}_F^2$), while
$p^{-1}\sum_{ij}(w^\top q_{ij})^2=p^{-1}\sum_{ij}(v^\top E_{ij}x)^2\le2p^{-1}\norm v^2(\norm R_F^2+\norm L_F^2)=O(1/n)$ since
$\norm v=O(n^{-1/2})$. For $V$, by the envelope theorem
$\partial_{X_{ij}}V=\sqrt s\,\ell_i^\top\rho_j$ and $p^{-1}\sum_{ij}(\ell_i^\top\rho_j)^2=p^{-1}\norm{LR^\top}_F^2\le\norm L_F^2\norm R_F^2/p=O(n)$.

\emph{Row inputs.} Write $g_i:=\partial_{\xi_i}\nabla\Omega(x_s)=\partial_{\xi}\nabla_\ell f^L(\ell_i;\xi_i)$ and
$G_i:=\partial_{\xi_i}\nabla^2\Omega(x_s)=\partial_\xi\nabla^2_\ell f^L(\ell_i;\xi_i)$; both are supported on row $L_i$, and by (A1)
$\norm{g_i}\le C$ and $\norm{G_i}\le C(1+|\ell_i|+|\xi_i|)$. Then $\partial_{\xi_i}x=-H^{-1}g_i$. For $F=\ip\Theta{\Gamma_L}$,
$\partial_{\xi_i}F=-y^\top g_i=-y_{L_i}^\top g_i$, so $\sum_i|\partial_{\xi_i}F|^2\le C^2\norm y^2=O(1/n)$. For $F=\tr(\Pi H^{-1})$,
$\partial_{\xi_i}F=-\tr(NG_i)-\tr(N\nabla^3f[\partial_{\xi_i}x])=-\tr(N_{L_iL_i}G_i)+v^\top g_i$, and since
$|\tr(N_{L_iL_i}G_i)|\le\norm{N_{L_iL_i}}_*\norm{G_i}\le k\norm N\norm{G_i}$ with $\norm{N}\le\norm\Pi/\mu^2=O(1/n)$,
\[
\sum_i|\partial_{\xi_i}F|^2\le 2k^2\norm N^2\sum_i\norm{G_i}^2+2C^2\norm v^2\le\frac{C}{n^2}\big(n+\norm L_F^2+\norm\xi^2\big)+C\norm v^2=O(1/n).
\]
For $V$, by the envelope theorem $\partial_{\xi_i}V=\partial_\xi f^L(\ell_i;\xi_i)$, and
$|\partial_\xi f^L(\ell;\xi)|\le|\nabla_\xi f^L(0;\xi)|+C|\ell|$, so $\sum_i|\partial_{\xi_i}V|^2\le2\sum_iP(|\xi_i|)^2+2C^2\norm L_F^2=O(n)$.
For $\zeta=n^{-1}\sum_{i'}\varphi(\ell_{i'})$, $\partial_{\xi_i}\zeta=-u^\top g_i$ with $u=H^{-1}\nabla\zeta$ and
$\norm u\le\mu^{-1}\norm{\nabla\zeta}=O(n^{-1/2})$, and the same bound applies. The rows of $R$ and the inputs $\varsigma_j$ are treated in
the same way. All bounds above hold in $L^1$ by \cref{lem:apriori}. Only global norms such as $\norm y$, $\norm v$ and $\norm L_F$ enter, and no
moment of a single row beyond the second is needed. This is why (A1) asks for a bounded $\partial_\xi\nabla_\ell f$.
\end{proof}

\begin{lemma}[Regularity in $s$]\label{lem:regs}
For every $\Phi\in C^2$ with polynomial growth and every $\Pi$ as in \cref{prop:O2}, the maps $s\mapsto\E\Phi(x_s)$,
$s\mapsto\E\tr(\Pi H_s^{-1})$ and $s\mapsto\E V(s)$ are continuous on $[0,1]$ and $C^1$ on $(0,1)$, the derivative
may be taken inside the expectation on $(0,1)$, and the Gaussian integrations by parts of \cref{sec:ibp} are valid.
Consequently, if the right-hand side of \cref{prop:V,prop:O1,prop:O2} is bounded on $(0,1)$, the corresponding
increment over $[0,1]$ is the integral of the right-hand side.
\end{lemma}
\begin{proof}
\emph{Continuity at the endpoints.} By strong monotonicity (\cref{lem:B}),
\begin{align*}
\norm{x_s-x_{s'}}&\le\mu^{-1}\norm{\nabla\Omega_s(x_{s'})}=\mu^{-1}\norm{\nabla\Omega_s(x_{s'})-\nabla\Omega_{s'}(x_{s'})}\\
&\le\mu^{-1}\big(|\sqrt s-\sqrt{s'}|\,\norm{\cX x_{s'}}+|\sqrt{1-s}-\sqrt{1-s'}|\,\norm\psi+|s-s'|\,\norm{\cS_0x_{s'}}\big),
\end{align*}
which tends to $0$ as $s\to s'\in[0,1]$; $H_s$ is then continuous in $s$, and all quantities are dominated by
polynomials in $\norm X,\norm\psi,\norm{\nabla f(0)}$ (\cref{thm:blockdef}), which have all moments; dominated
convergence gives continuity of the expectations.
\emph{Differentiation inside $\E$.} On $[\delta,1-\delta]$, \cref{lem:deriv} gives
$\norm{\partial_sx}\le\mu^{-1}(\norm X\norm x/\sqrt\delta+\norm\psi/\sqrt\delta+\norm{\cS_0}\norm x)$ and similar bounds for
$\partial_sH$, so $|\partial_s\Phi(x_s)|$ and $|\partial_s\tr(\Pi H_s^{-1})|$ are dominated by integrable functions independent
of $s$.
\emph{Integration by parts.} By the implicit function theorem $x$ is a $C^3$ function of $(X,\psi)$ (as $f\in C^4$) with
derivatives polynomially bounded by \cref{lem:deriv} and $\norm{H^{-1}}\le1/\mu$; Gaussian integration by parts applies to
$C^1$ functions with polynomially bounded derivatives.
Finally, $\E\Phi(x_{1-\delta})-\E\Phi(x_\delta)=\int_\delta^{1-\delta}\frac d{ds}\E\Phi(x_s)\,ds$; let $\delta\to0$.
\end{proof}

\paragraph{Elementary bounds.} We interpret $c_3,c_4$ row-wise:
\[
|\nabla^3f_r[a,b,c]|\le c_3|a||b||c|,\qquad |\nabla^4f_r[a,b,c,e]|\le c_4|a||b||c||e|
\]
for $a,b,c,e\in\R^k$ and every row $r$. For a vector $z\in\R^d$ write $z_r\in\R^k$
for its row components, and for $A\in\R^{d\times d}$ write $A_{rr'}$ for its $k\times k$ blocks. Then, for symmetric
$k\times k$ matrices $A,B$,
\begin{equation}\label{eq:rowbounds}
\norm{\nabla^3f_r[z_r]}\le c_3|z_r|,\qquad |\nabla^3f_r[z_r,A]|\le c_3|z_r|\,\norm A_*,\qquad |\nabla^4f_r[A,B]|\le c_4\norm A_*\norm B_* ,
\end{equation}
and $\nabla^3f[z]$ is row-block-diagonal with $\norm{\nabla^3f[z]}\le c_3\max_r|z_r|\le c_3|z|$ and
$\norm{\nabla^3f[z]}_F^2\le kc_3^2|z|^2$. We use the pinching inequality $\sum_r\norm{A_{rr}}_*\le\norm A_*$, and the following
deterministic bounds, valid at every $s$ (with $\norm\Theta\le1$):
\begin{equation}\label{eq:detbounds}
\begin{gathered}
\norm{H^{-1}}\le\mu^{-1},\quad \norm{H^{-1}}_F^2\le d\mu^{-2},\quad
\norm\Pi\le\tfrac{C}{n},\quad\norm\Pi_F\le C\sqrt{k/n},\quad\norm\Pi_*\le 2k,\\
\norm N\le\tfrac{C}{n\mu^2},\quad\norm N_F\le\tfrac{C\sqrt{k/n}}{\mu^2},\quad\norm N_*\le\tfrac{2k}{\mu^2},\quad
\norm w\le c_3\sqrt k\,\norm N_F,\quad\norm v\le\tfrac{c_3\sqrt k\,\norm N_F}{\mu}\le\tfrac{Cc_3k}{\mu^3\sqrt n}.
\end{gathered}
\end{equation}
(For $w$: $|w_r|=\sup_{|e|=1}|\nabla^3f_r[e,N_{rr}]|\le c_3\norm{N_{rr}}_*\le c_3\sqrt k\norm{N_{rr}}_F$.) The only random
quantities entering the bounds below are $\norm L_F,\norm R_F,\norm x$ (all with moments of order $\sqrt n$ by
\cref{lem:apriori}), $\norm u$ and $\norm\cR$. For the observables considered we assume
\begin{equation}\label{eq:Phiass}
\norm{\nabla\Phi}\le C\norm x/n,\qquad \norm{\nabla^2\Phi}\le C/n ,
\end{equation}
which holds for $\Phi=\ip\Theta{\Gamma_{L,R}}$ and for $\Phi=n^{-1}\sum_i\varphi(\ell_i)$ with $|\nabla\varphi(\ell)|\le C(1+|\ell|)$
and $\norm{\nabla^2\varphi}\le C$ (up to adding $C\sqrt{n}/n$ to the first bound). Then $\norm u\le C\norm x/(n\mu)$, and
$\norm\cR\le\norm L_F\norm R_F/p$, $\norm{H^{-1}\cR H^{-1}}_*\le2k^2\norm\cR/\mu^2$ by \cref{lem:structure}.

\begin{lemma}[Crossing terms]\label{lem:crossing}
Under \eqref{eq:Phiass}, with $A_\cR:=H^{-1}\cR H^{-1}$, all of the following are bounded by $C\,n^{-1/2}$, with $C$
depending only on $(\mu,c_3,c_4,k,\alpha)$ and input moments:
\[
\E|u^\top\cS_o[H^{-1}]x|,\ \ \E|\tr(\nabla^2\Phi A_\cR)|,\ \ \E|\nabla^3f[u,A_\cR]|,\ \ \E|\tr(N\cS_o[H^{-1}])|,\ \ \E|v^\top\cS_o[H^{-1}]x|,
\]
\[
\E|\nabla^3f[v,A_\cR]|,\ \ \E|\nabla^4f[A_\cR,N]|,\ \ \E|\cT(A_\cR)|,\ \ \E|C_1|,\ \ \E|\tr(H^{-1}\cR)|/n .
\]
More precisely: the first, second, fourth, fifth, seventh and eighth are $O(k^3/n)$, the third, sixth and ninth are
$O(k^{5/2}n^{-1/2})$, and $|\tr(H^{-1}\cR)|\le 2k^2\norm\cR/\mu=O(k^2)$.
\end{lemma}
\noindent The powers of $k$ are those of the proof below and are not optimised. A finer count, checked in the Lean
formalisation, gives at most $k^2$ in every term.
\begin{proof}
\emph{$\cS_o$ terms.} By \cref{lem:structure}(i), $\norm{\cS_o[H^{-1}]}\le k/(p\mu)$. Hence
$|u^\top\cS_o x|\le\norm u\norm x\,k/(p\mu)\le Ck\norm x^2/(n p\mu^2)$, whose expectation is $O(k/n)$;
$|\tr(N\cS_o)|\le\norm N_*k/(p\mu)=O(k^2/n)$; $|v^\top\cS_ox|\le\norm v\norm x k/(p\mu)=O(c_3k^2/n)$ in expectation.

\emph{$\cR$ terms.} We have
\[
|\tr(\nabla^2\Phi A_\cR)|\le\norm{\nabla^2\Phi}\,\norm{A_\cR}_*\le (C/n)\,2k^2\norm\cR/\mu^2,\qquad
\E\norm\cR\le(\E\norm L_F^2\,\E\norm R_F^2)^{1/2}/p=O(1),
\]
giving $O(k^2/n)$. By \eqref{eq:rowbounds} and pinching,
\[
|\nabla^3f[u,A_\cR]|=\Big|\sum_r\nabla^3f_r[u_r,(A_\cR)_{rr}]\Big|\le c_3\max_r|u_r|\sum_r\norm{(A_\cR)_{rr}}_*\le c_3\norm u\norm{A_\cR}_*,
\]
whose expectation is $O(c_3k^2n^{-1/2})$ by Cauchy--Schwarz; the same argument with $\norm v=O(n^{-1/2})$ bounds
$\nabla^3f[v,A_\cR]$. Next, $|\nabla^4f[A_\cR,N]|\le c_4\sum_r\norm{(A_\cR)_{rr}}_*\norm{N_{rr}}_*\le c_4k\norm N\norm{A_\cR}_*=O(c_4k^3/n)$.
For $\cT$, diagonalise $A_\cR=\sum_m\lambda_mz_mz_m^\top$ (at most $2k^2$ nonzero terms, $\sum|\lambda_m|=\norm{A_\cR}_*$);
with $B_m=\nabla^3f[z_m]$,
\[
|\tr(B_mH^{-1}B_mN)|\le\norm{B_mH^{-1}B_m}_*\norm N\le\norm{B_m}_F^2\norm N/\mu\le kc_3^2|z_m|^2\norm N/\mu,
\]
so
$|\cT(A_\cR)|\le kc_3^2\norm N\norm{A_\cR}_*/\mu=O(c_3^2k^3/n)$. Finally $|\tr(H^{-1}\cR)|\le\norm{H^{-1}}\norm\cR_*\le2k^2\norm\cR/\mu$.

\emph{The term $C_1$.} Write $q_{ij}=H^{-1}E_{ij}x=H^{-1}_{\cdot L_i}\rho_j+H^{-1}_{\cdot R_j}\ell_i$ (with $H^{-1}_{\cdot L_i}$ the
$d\times k$ block column), so $B_{ij}:=\nabla^3f[q_{ij}]=B'_{ij}+B''_{ij}$ with $B'_{ij}=\sum_b\rho_{jb}\,\nabla^3f[H^{-1}_{\cdot(L_i,b)}]$ and
$B''_{ij}=\sum_b\ell_{ib}\,\nabla^3f[H^{-1}_{\cdot(R_j,b)}]$. Since $E_{ij}$ has $I_k$ in blocks $(L_i,R_j)$ and $(R_j,L_i)$,
\[
\tr(B_{ij}NE_{ij}H^{-1})=\tr(H^{-1}B_{ij}N E_{ij})=\sum_r\Big[\tr\big(H^{-1}_{R_jr}(B_{ij})_{rr}N_{rL_i}\big)+\tr\big(H^{-1}_{L_ir}(B_{ij})_{rr}N_{rR_j}\big)\Big].
\]
This gives four sums $T_1,\dots,T_4$ ($B'$ or $B''$, first or second trace). In each, one of the row indices $i$ or $j$ enters
through exactly two factors which can be summed first:
\begin{itemize}[nosep]
\item $T_1$ ($B'$, block $N_{rR_j}$): $Y_{r,b}:=\sum_j\rho_{jb}N_{rR_j}$ satisfies $\norm{Y_{r,b}}_F\le\sqrt k\,\norm N\,\norm R_F$ (for any
$u\in\R^k$, $Y_{r,b}u=(N\tilde u)_r$ where $\tilde u$ has $R_j$-block $\rho_{jb}u$ and $0$ on $L$-rows, so $|\tilde u|\le|u|\norm R_F$,
giving $\norm{Y_{r,b}}\le\norm N\norm R_F$ and $\norm{Y_{r,b}}_F\le\sqrt k\norm{Y_{r,b}}$). Then
\[
|T_1|\le \frac1p\sum_{b}\sum_{i,r}\norm{H^{-1}_{L_ir}}_F\,c_3\norm{H^{-1}_{rL_i}}_F\,\norm{Y_{r,b}}_F
\le \frac{c_3k^{3/2}}p\norm N\norm R_F\norm{H^{-1}}_F^2=O\Big(\frac{c_3k^{5/2}\norm R_F}p\Big).
\]
\item $T_2$ ($B'$, block $H^{-1}_{R_jr}$): $Z_{r,b}:=\sum_j\rho_{jb}H^{-1}_{R_jr}$ satisfies $\norm{Z_{r,b}}\le\norm R_F/\mu$ (by the same
argument applied to $Z_{r,b}^\top$ with $H^{-1}$ in place of $N$). Then
\[
\begin{aligned}
|T_2|&\le\frac1p\sum_b\sum_{i,r}\norm{Z_{r,b}}\,c_3\norm{H^{-1}_{rL_i}}_F\sqrt k\norm{N_{rL_i}}_F\\
&\le\frac{c_3k^{3/2}}{p\mu}\norm R_F\norm{H^{-1}}_F\norm N_F=O\Big(\frac{c_3k^{5/2}\norm R_F}p\Big).
\end{aligned}
\]
\item $T_3$ ($B''$, block $H^{-1}_{L_ir}$): $Z'_{r,b}:=\sum_i\ell_{ib}H^{-1}_{L_ir}$, $\norm{Z'_{r,b}}\le\norm L_F/\mu$, and the remaining
sum over $(j,r)$ is bounded by $\norm{H^{-1}}_F\norm N_F$ as for $T_2$: $|T_3|=O(c_3k^{5/2}\norm L_F/p)$.
\item $T_4$ ($B''$, block $N_{rL_i}$): $Y'_{r,b}:=\sum_i\ell_{ib}N_{rL_i}$, $\norm{Y'_{r,b}}_F\le\sqrt k\norm N\norm L_F$, and the remaining sum
over $(j,r)$ is bounded by $c_3\norm{H^{-1}}_F^2$ as for $T_1$: $|T_4|=O(c_3k^{5/2}\norm L_F/p)$.
\end{itemize}
(We used $|\tr(XMY)|\le\norm X_F\norm M\norm Y_F$, $\norm{\nabla^3f_r[z]}\le c_3|z|$, $\norm{H^{-1}}_F^2\le d/\mu^2$,
$\norm N=O(1/n)$, $\norm N_F=O(\sqrt{k/n})$ and Cauchy--Schwarz over $(i,r)$ or $(j,r)$.) Since
$\E(\norm L_F+\norm R_F)=O(\sqrt n)$, $\E|C_1|=O(c_3k^{5/2}n^{-1/2})$.
\end{proof}

\begin{lemma}[First-order terms]\label{lem:firstorder}
Let $D_\Delta:=I_n\otimes\Delta_R\oplus I_p\otimes\alpha\Delta_L$, $D_\chi:=I_n\otimes\delta\chi_R\oplus I_p\otimes\alpha\delta\chi_L$ and
$A_\Delta:=H^{-1}D_\Delta H^{-1}$, so that by \eqref{eq:decomp} $\Delta\cS=D_\chi+\cS_o[H^{-1}]$ and $\Xi-\Xi_Q=A_\Delta+A_\cR$.
Under \eqref{eq:Phiass}, with $\mathcal E(s):=(\E\norm{\delta\chi_s}^2)^{1/2}+(\E\norm{\Delta_s}^2)^{1/2}$,
\[
\E|u^\top D_\chi x|+\E|\tr(\nabla^2\Phi A_\Delta)|+\E|\nabla^3f[u,A_\Delta]|\le C\mathcal E(s),
\]
\[
\E|\tr(ND_\chi)|+\E|v^\top D_\chi x|+\E|\nabla^3f[v,A_\Delta]|+\E|\nabla^4f[A_\Delta,N]|+\E|\cT(A_\Delta)|\le C\mathcal E(s).
\]
\end{lemma}
\begin{proof}
$\norm{D_\chi}\le(1+\alpha)\norm{\delta\chi}$, $\norm{D_\Delta}\le(1+\alpha)\norm\Delta$, $\norm{A_\Delta}\le\norm{D_\Delta}/\mu^2$ and
$\norm{A_\Delta}_*\le d\norm{A_\Delta}$, while every diagonal block satisfies $\norm{(A_\Delta)_{rr}}_*\le k\norm{A_\Delta}$.
Then:
\begin{itemize}[nosep]
\item $|u^\top D_\chi x|\le\norm u\norm x\norm{D_\chi}\le C\norm x^2\norm{\delta\chi}/n$;
\item $|\tr(\nabla^2\Phi A_\Delta)|\le\norm{\nabla^2\Phi}\,\norm{A_\Delta}_*\le\frac Cn\,d\,\norm{A_\Delta}\le Ck\norm\Delta$, since $d/n=k(1+\alpha^{-1})$;
\item $|\nabla^3f[u,A_\Delta]|\le c_3\sum_r|u_r|\,k\norm{A_\Delta}\le c_3k\sqrt{n+p}\,\norm u\norm{A_\Delta}\le C\norm x\norm\Delta/\sqrt n$;
\item $|\tr(ND_\chi)|\le\norm N_*\norm{D_\chi}$ and $|v^\top D_\chi x|\le\norm v\norm x\norm{D_\chi}$;
\item $|\nabla^3f[v,A_\Delta]|\le c_3k\sqrt{n+p}\,\norm v\norm{A_\Delta}$;
\item $|\nabla^4f[A_\Delta,N]|\le c_4\sum_r\norm{(A_\Delta)_{rr}}_*\norm{N_{rr}}_*\le c_4k\norm{A_\Delta}\norm N_*$;
\item as in the proof of \cref{lem:crossing}, $|\cT(A_\Delta)|\le kc_3^2\norm N\norm{A_\Delta}_*/\mu\le kc_3^2\,d\,\norm N\norm{A_\Delta}/\mu$,
which is $O(\norm\Delta)$ since $d\norm N=O(k)$.
\end{itemize}
All bounds are at most $C(\norm x/\sqrt n+1)^2(\norm{\delta\chi}+\norm\Delta)$; Cauchy--Schwarz with \cref{lem:apriori} gives the claim.
\end{proof}

\begin{remark}[Robustness of the argument]\label{rem:robust}
The proof of \cref{thm:main} uses the identities of \cref{sec:ibp} only through two facts: (i) all zeroth-order terms
cancel exactly, and (ii) every remaining term is bounded as in \cref{lem:crossing,lem:firstorder}. The signs and constant
factors of the remaining terms play no role. The identities are proved in \cref{app:proofs-ibp}, so the proof does not rely on any
numerical check. The numerics serve as an independent check of the algebra. The small $\nabla^3f$ and $\cT$ terms of (O2), which
the Monte Carlo check of \cref{tab:identities} cannot resolve individually, could not affect the conclusion even if their signs or
constants were wrong; only a missing zeroth-order term could. The identity check (dominant terms resolved at $46$--$2565\sigma$) and
the drift test (\cref{tab:drift}) both confirm that no such term is missing.
\end{remark}

\section{Proofs of the observable results}\label{app:proofs-obs}

\begin{proof}[Proof of \cref{thm:obs}]
By \cref{prop:O1} with $\Phi=\zeta(\cdot;\xi)$, \eqref{eq:decomp} and the notation of \cref{lem:firstorder}, $|\frac{d}{ds}\E\zeta(x_s)|$ is at most
\[
\E|u^\top D_\chi x|+\E|u^\top\cS_o x|+\tfrac12\E|\tr(\nabla^2\zeta A_\Delta)|+\tfrac12\E|\tr(\nabla^2\zeta A_\cR)|
+\tfrac12\E|\nabla^3f[u,A_\Delta]|+\tfrac12\E|\nabla^3f[u,A_\cR]|,
\]
with $\norm u\le\norm{\nabla\zeta}/\mu$. By H\"older, \cref{lem:apriori} and $\mathcal E(s)\le Cn^{-1/2}$ (\cref{thm:main} with \cref{lem:var}):
the first term is $\le CM_1(\E\norm x^4)^{1/4}(\E\norm{\delta\chi}^2)^{1/2}\le CM_1$; the second is $\le CkM_1n^{-1/2}$ by \cref{lem:structure}(i);
the third is $\le C\,d\,M_2(\E\norm\Delta^2)^{1/2}\le C k\sqrt n\,M_2$ since $\norm{\nabla^2\zeta}_*\le d\norm{\nabla^2\zeta}$; the fourth is $\le Ck^2M_2$;
the fifth is $\le c_3k\sqrt d\,\E[\norm u\norm{A_\Delta}]\le Ck^{3/2}M_1$; the sixth is $\le c_3\E[\norm u\norm{A_\cR}_*]\le Ck^2M_1$.
Integrate over $s$ using \cref{lem:regs}.
\end{proof}

\begin{proof}[Proof of the bounded-difference version of \cref{cor:obs-smooth}]
Write $\mathsf w=(\xi_1,\dots,\xi_n,\varsigma_1,\dots,\varsigma_p)$ for the row inputs and $\nu=(h,g)$ for the noise of the frozen field
($\psi_{L_i}=\hat Bh_i$, $\psi_{R_j}=\sqrt\alpha\hat Ag_j$). Index the rows by $r\in\{L_1,\dots,L_n,R_1,\dots,R_p\}$, and write $\mathsf w_r$ and
$\nu_r$ for the input and the noise of row $r$. Let $\lambda=\norm\xi/\sqrt n$ (the norm of all row inputs) and
\[
W(x,\mathsf w)=1+\frac{\norm x}{\sqrt n}+\lambda .
\]
The hypotheses are $\norm{\nabla_x\zeta}\le C_\zeta n^{-1/2}W^q$, $\norm{\nabla_x^2\zeta}\le C_\zeta n^{-1}W^q$ and the bounded-difference condition.
Constants $C$ depend on $(\mu,c_3,c_4,k,\alpha)$, $C_\zeta$, $C_\xi$, $q$ and finitely many moments of $\xi_1$, $\varsigma_1$, $\nabla f^L(0;\xi_1)$,
$\nabla f^R(0;\varsigma_1)$. The proof of \cref{lem:apriori} uses the row inputs only through the moments of
$|\nabla f^{L,R}(0;\cdot)|$, so it holds under these assumptions, and so does $\E W(x_s,\mathsf w)^m\le C_m$ for every $m$.

Fix $s\in[0,1]$, let $Y_s=\zeta(x_s;\mathsf w)$, $\mu_s(\mathsf w)=\E[Y_s\mid\mathsf w]$ (the expectation over $X$ and $\nu$) and $m_0=\E Y_0$. Then
\[
Y_s-m_0=\big(Y_s-\mu_s(\mathsf w)\big)+\big(\mu_s(\mathsf w)-\mu_0(\mathsf w)\big)+\big(\mu_0(\mathsf w)-m_0\big),
\]
so $\E(Y_s-m_0)^2\le3(A+B+D)$ with $A=\E(Y_s-\mu_s)^2$, $B=\E(\mu_s-\mu_0)^2$ and $D=\Var\mu_0$. We show that each is at most $C/n$. Then
$\Var Y_s\le\E(Y_s-m_0)^2\le C/n$, and Chebyshev's inequality gives $\mathbb P(|Y_s-m_0|\ge t/\sqrt n)\le C/t^2$.

\emph{Step 1: the conditional variance $A$.} Given $\mathsf w$, $Y_s$ is a smooth function of the Gaussian inputs $(X,\psi)$; we apply
the Gaussian Poincar\'e inequality in them only, as in the first part of the proof of \cref{lem:var}. Let $u=H_s^{-1}\nabla_x\zeta(x_s)$, so
$\norm u\le\norm{\nabla_x\zeta}/\mu$. Since $\zeta$ is $X$-free, $\partial_{X_{ij}}Y_s=-\sqrt s\,u^\top E_{ij}x_s$, and
$p^{-1}\sum_{ij}(u^\top E_{ij}x_s)^2\le2p^{-1}\norm u^2\norm{x_s}^2$. Since $\nabla\Omega_s$ depends on $\psi$ through $\sqrt{1-s}\,\psi$, the
gradient of $Y_s$ in $\psi$ is $-\sqrt{1-s}\,u$; as $\norm{\cG(Q)}\le C$, its contribution is at most $C\norm u^2$. Hence
\[
\E\big[(Y_s-\mu_s)^2\mid\mathsf w\big]\le C\,\E\Big[\norm{\nabla_x\zeta(x_s)}^2\Big(1+\frac{\norm{x_s}^2}n\Big)\Bigm|\mathsf w\Big]
\le\frac Cn\,\E\big[W(x_s,\mathsf w)^{2q+2}\mid\mathsf w\big],
\]
and taking expectations, $A\le C/n$.

\emph{Step 2: the transfer $B$.} We condition on $\mathsf w$ in the proofs of \cref{thm:main,thm:obs}, as in the remark after \cref{ass:main}
(and in Step~6 of the proof of \cref{thm:nonconvex}, which is the same argument for the MSR actions). Let $\E_{\mathsf w}=\E[\,\cdot\mid\mathsf w]$, let
$\beta_{\mathsf w}(s)$ be defined as in Step~1 of the proof of \cref{thm:main} with $\E_{\mathsf w}$ in place of $\E$, and let
$\mathcal E_{\mathsf w}(s)=(\E_{\mathsf w}\norm{\delta\chi_s}^2)^{1/2}+(\E_{\mathsf w}\norm{\Delta_s}^2)^{1/2}$. Let $\mathcal N(\mathsf w)$ be the finite list of
row averages $n^{-1}\sum_i a(\xi_i)$ and $p^{-1}\sum_j a(\varsigma_j)$, with $a$ ranging over $(1+|\cdot|+|\nabla f^{L,R}(0;\cdot)|)^m$ for $m\le m_0$, where
$m_0$ depends only on $q$ (it is fixed by the moments used below). Let $\mathcal G_n$ be the event that each of them lies within $1$ of its
mean. Each is an average of i.i.d.\ terms with finite fourth moment, so Markov's inequality for the fourth central moment gives
$\mathbb P(\mathcal G_n^c)\le C/n^2$.
\begin{itemize}[nosep]
\item \emph{Conditional moments.} By \cref{lem:B}(ii), $\norm{x_s}\le(\norm{\nabla f(0;\mathsf w)}+\norm\psi)/\mu$, and $\norm{H_s^{-1}}\le1/\mu$. So
$\E_{\mathsf w}\norm{x_s}^m\le Cn^{m/2}(1+\mathcal N(\mathsf w))^{m/2}$, and on $\mathcal G_n$, $\E_{\mathsf w}W(x_s,\mathsf w)^m\le C$ and $\lambda\le C$.
\item \emph{The start.} At $s=0$ the rows of $x_0$ are $\ell^*(\xi_i,h_i)$ and $\rho^*(\varsigma_j,g_j)$. So $\E_{\mathsf w}\Gamma_L(x_0)=n^{-1}\sum_i
\E_h[\ell^*(\xi_i,h)\ell^*(\xi_i,h)^\top]$, an average of i.i.d.\ functions of $\xi_i$ with mean $Q_L$ (\cref{def:fp}), and likewise for the other
blocks. Hence $\E\beta_{\mathsf w}(0)^2\le C/n$.
\item \emph{Conditional comparison.} \Cref{prop:O1,prop:O2} are integrations by parts in $(X,\psi)$, so they hold with $\E_{\mathsf w}$. The proofs of
\cref{lem:crossing,lem:firstorder} use only the moments of $\norm{x_s}$, $\norm{H_s^{-1}}$ and the derivative bounds on $f$, so on $\mathcal G_n$
they hold with $\E_{\mathsf w}$ and constants independent of $\mathsf w$. The fluctuation bounds of Step~2 of the proof of \cref{thm:main}, restricted
to the Poincar\'e inequality in $(X,\psi)$ (first part of the proof of \cref{lem:var}), give $\mathcal E_{\mathsf w}(s)\le\beta_{\mathsf w}(s)+Cn^{-1/2}$.
Steps~3--4 of that proof, started from $\beta_{\mathsf w}(0)$, give on $\mathcal G_n$
\[
\mathcal E_{\mathsf w}(s)\le\beta_{\mathsf w}(s)+Cn^{-1/2}\le C\big(\beta_{\mathsf w}(0)+n^{-1/2}\big)\qquad(s\in[0,1]).
\]
\item \emph{The observable on $\mathcal G_n$.} For fixed $\mathsf w$, $\zeta(\cdot;\mathsf w)$ satisfies the hypotheses of \cref{cor:obs-smooth} uniformly in $x$, with
$C_\zeta$ replaced by $C_\zeta(1+\lambda)^q$, since $1+a+\lambda\le(1+a)(1+\lambda)$ for $a,\lambda\ge0$. On $\mathcal G_n$ this constant is bounded, so
the conditional analogues of $M_1,M_2$ satisfy $M_{1,\mathsf w}\le Cn^{-1/2}$ and $M_{2,\mathsf w}\le Cn^{-1}$. The six terms in the proof of
\cref{thm:obs}, with $\E_{\mathsf w}$, are bounded as there: the first is at most $CM_{1,\mathsf w}(\E_{\mathsf w}\norm{x_s}^4)^{1/4}\mathcal E_{\mathsf w}(s)\le C\mathcal E_{\mathsf w}(s)$,
the third at most $C\,d\,M_{2,\mathsf w}\mathcal E_{\mathsf w}(s)\le C\mathcal E_{\mathsf w}(s)$, the fifth at most $C\sqrt d\,M_{1,\mathsf w}\mathcal E_{\mathsf w}(s)\le C\mathcal E_{\mathsf w}(s)$,
and the second, fourth and sixth at most $Cn^{-1/2}$. With \cref{lem:regs},
\[
|\mu_s(\mathsf w)-\mu_0(\mathsf w)|\le\int_0^s\Big|\frac d{dt}\E_{\mathsf w}\zeta(x_t)\Big|\,dt\le C\big(\beta_{\mathsf w}(0)+n^{-1/2}\big)\qquad\text{on }\mathcal G_n .
\]
\item \emph{Off $\mathcal G_n$.} By the mean value theorem along the segment from $x_0$ to $x_s$,
\[
|\zeta(x_s)-\zeta(x_0)|\le\frac{C_\zeta}{\sqrt n}\big(W(x_s,\mathsf w)+W(x_0,\mathsf w)\big)^q\norm{x_s-x_0}\le C\big(W(x_s,\mathsf w)+W(x_0,\mathsf w)\big)^{q+1}.
\]
So $|\mu_s-\mu_0|\le\mathcal B(\mathsf w):=C\E_{\mathsf w}(W(x_s,\mathsf w)+W(x_0,\mathsf w))^{q+1}$, and $\E\mathcal B^4\le C$.
\end{itemize}
Combining, $B\le C\,\E(\beta_{\mathsf w}(0)+n^{-1/2})^2+\mathbb P(\mathcal G_n^c)^{1/2}(\E\mathcal B^4)^{1/2}\le C/n$.

\emph{Step 3: $D=\Var\mu_0$, by Efron--Stein.} At $s=0$ the rows of $x_0$ are row problems with inputs $(\mathsf w_r,\nu_r)$, so $x_0=x_0(\mathsf w,\nu)$
with row $r$ a function of $(\mathsf w_r,\nu_r)$ only, and the blocks $(\mathsf w_r,\nu_r)$ are independent. For each row $r$, let
$(\mathsf w,\nu)^{(r)}$ be obtained by replacing $(\mathsf w_r,\nu_r)$ with $(\mathsf w_r^\circ,0)$, where $\mathsf w_r^\circ$ is the reference value $\xi^\circ$ or
$\varsigma^\circ$, and write $\mathsf w^{(r)}$ for its input part and $x'=x_0((\mathsf w,\nu)^{(r)})$. Let
\[
F=\zeta(x_0;\mathsf w),\qquad F^{(r)}=\zeta(x';\mathsf w^{(r)}),\qquad c_r(\mathsf w)=\E[F^{(r)}\mid\mathsf w].
\]
Then $\mu_0(\mathsf w)=\E[F\mid\mathsf w]$, and $c_r$ does not depend on $\mathsf w_r$. The Efron--Stein inequality, in the form
$\Var\mu_0\le\sum_r\E(\mu_0-c_r)^2$ for any $c_r$ not depending on $\mathsf w_r$, and Jensen's inequality in $\nu$ give
\[
D\le\sum_r\E\big(F-F^{(r)}\big)^2 .
\]
The point $x'$ differs from $x_0$ only in row $r$: $x_0-x'=e_r\delta$ with $\delta\in\R^k$. By \cref{lem:B}(ii) applied to the two row problems,
$|\delta|\le T_r$, where
\[
T_r=\big(|\nabla f^L(0;\xi_r)|+|\nabla f^L(0;\xi^\circ)|+|\hat Bh_r|\big)/\mu+1+|\xi_r|+|\xi^\circ|
\]
for an $L$-row (similarly for an $R$-row) depends only on the block of row $r$ and has moments of all orders, bounded uniformly in $r$. Every
point $y$ of the segment $[x',x_0]$ has $\norm y\le\norm{x_0}+T_r$, so $W(y,\mathsf w)\le W(x_0,\mathsf w)(1+T_r)$; write $W=W(x_0,\mathsf w)$. Split
\[
F-F^{(r)}=\big[\zeta(x_0;\mathsf w)-\zeta(x';\mathsf w)\big]+\big[\zeta(x';\mathsf w)-\zeta(x';\mathsf w^{(r)})\big].
\]
The second bracket is a bounded difference: it is at most $\varepsilon_r:=C_\xi n^{-1}W^q(1+T_r)^{q+1}$. For the first, Taylor's formula with the
Hessian bound gives
\[
\big|\zeta(x_0;\mathsf w)-\zeta(x';\mathsf w)-a_r^\top\delta\big|\le\frac{C_\zeta}{n}W^q(1+T_r)^qT_r^2,\qquad a_r:=\nabla_{x_r}\zeta(x';\mathsf w)\in\R^k .
\]
So $(F-F^{(r)})^2\le4|a_r|^2T_r^2+Cn^{-2}W^{2q}(1+T_r)^{2q+4}$. The vector $a_r$ depends on the block of row $r$ through $\mathsf w$; the bounded
difference for $\nabla_x\zeta$ removes this dependence. Let $b_r=\nabla_{x_r}\zeta(x';\mathsf w^{(r)})$, which is independent of $T_r$. Then
$|a_r-b_r|\le\varepsilon_r$, so $|a_r|^2T_r^2\le2|b_r|^2T_r^2+2\varepsilon_r^2T_r^2$ and, by independence, $\E|b_r|^2T_r^2=\E|b_r|^2\,\E T_r^2\le C\E|b_r|^2$. Going
back, $|b_r|^2\le2|a_r|^2+2\varepsilon_r^2$, and by the Hessian bound along the segment,
$|a_r|^2\le2|\nabla_{x_r}\zeta(x_0;\mathsf w)|^2+2C_\zeta^2n^{-2}W^{2q}(1+T_r)^{2q}T_r^2$. Collecting, with $c$ a fixed polynomial degree,
\begin{align*}
\E(F-F^{(r)})^2&\le C\,\E|\nabla_{x_r}\zeta(x_0;\mathsf w)|^2+\frac C{n^2}\E\big[W^{2q}(1+T_r)^c\big]\\
&\le C\,\E|\nabla_{x_r}\zeta(x_0;\mathsf w)|^2+\frac C{n^2}\Big(\E W^{4q}+\E(1+T_r)^{2c}\Big),
\end{align*}
using $ab\le(a^2+b^2)/2$. Summing over the $n+p$ rows,
\[
D\le C\,\E\norm{\nabla_x\zeta(x_0;\mathsf w)}^2+\frac{C(n+p)}{n^2}\le\frac{CC_\zeta^2}{n}\E W^{2q}+\frac Cn\le\frac Cn .
\]
This completes the proof. For the MSR actions the same argument gives the result with moments of order $32(q+1)$ of the row gradients at
the origin and $\E(1+\lambda)^{8q}<\infty$ (\cref{rem:obs-moments}).
\end{proof}

\begin{proof}[Proof of \cref{thm:obs-w2}]
(iii, smooth) \Cref{cor:obs-smooth} applies to $\zeta=n^{-1}\sum_i\varphi(\ell_i,\xi_i)$, and $\E\zeta(x_0)=\E\varphi(\ell^*,\xi)$ exactly.
(iii, pseudo-Lipschitz) Let $\varphi_\delta(a,b)=\E\varphi(a+\delta Z,b)$, $Z\sim\mathcal N(0,I_k)$. Then $|\varphi-\varphi_\delta|\le C\delta(1+|a|+|b|)$ and
$\norm{\nabla_a^2\varphi_\delta}\le C(1+|a|+|b|)/\delta$ for $\delta\le1$ (by Gaussian integration by parts,
$\nabla_a^2\varphi_\delta(a,b)=\delta^{-2}\E[(\varphi(a+\delta Z,b)-\varphi(a,b))(ZZ^\top-I_k)]$). In the proof of \cref{thm:obs}, use the row-block structure of $\nabla^2\zeta_\delta$
instead of its operator norm: $|\tr(\nabla^2\zeta_\delta A_\Delta)|\le n^{-1}\sum_i\norm{\nabla_a^2\varphi_\delta(\ell_i,\xi_i)}\,k\norm{A_\Delta}\le C\norm\Delta(1+(\norm L_F+\norm\xi)/\sqrt n)/\delta$
and, by pinching, $\max_i(1+|\ell_i|+|\xi_i|)\le1+\norm L_F+\norm\xi$, and Cauchy--Schwarz,
$|\tr(\nabla^2\zeta_\delta A_\cR)|\le Cn^{-1}\delta^{-1}(1+\norm L_F+\norm\xi)\norm{A_\cR}_*=O(k^2n^{-1/2}\delta^{-1})$.
All other terms are as before ($M_1=O(n^{-1/2})$). Hence $|\E\zeta_\delta(x_1)-\E\zeta_\delta(x_0)|\le Cn^{-1/2}\delta^{-1}$ and
$|\E\zeta(x_1)-\E\zeta(x_0)|\le C(\delta+n^{-1/2}\delta^{-1})$; take $\delta=n^{-1/4}$.
(i) Here, unlike in (iii), the test functions are pseudo-Lipschitz of order 2 \emph{jointly} in $(a,b)$, because the Poincar\'e
inequality also differentiates in the row inputs $b=\xi_i$; this covers bounded Lipschitz functions on $\R^k\times\cY$ and $|a|^2+|b|^2$. For such
$\varphi$, $\Var\int\varphi\,d\hat\mu^L_s\le C/n$ by Gaussian Poincar\'e exactly as in \cref{lem:var}
($\varphi$ is locally Lipschitz, hence differentiable a.e., with $|\nabla_{a,b}\varphi|\le C(1+|a|+|b|)$). With (iii), which applies since a jointly
pseudo-Lipschitz $\varphi$ is pseudo-Lipschitz in $a$ and has $|\varphi(0,b)|\le C(1+|b|^2)$, this gives
$\int\varphi\,d\hat\mu^L_s\to\int\varphi\,d\mu^L$ in probability for every such $\varphi$, in particular for a countable family of
bounded Lipschitz functions that is convergence-determining for the weak topology, and for $\varphi=|a|^2+|b|^2$. Weak convergence plus
convergence of second moments is equivalent to $W_2$ convergence; a subsequence argument gives convergence in probability.
(ii) follows from (i): $W_2$ convergence implies convergence of $\int\varphi$ for continuous $\varphi$ of quadratic growth, and weak convergence
implies it for bounded $\mu^L$-a.e.\ continuous $\varphi$ (portmanteau). Convergence in $L^1$ follows from uniform integrability:
$|\int\varphi\,d\hat\mu^L_s|\le C(1+\norm L_F^2/n+\norm\xi^2/n)$, which has bounded moments of all orders.
\end{proof}

\begin{proof}[Proof of \cref{cor:chaos}]
The law of $(X,\xi)$ is invariant under simultaneous permutation of the rows of $X$ and of the $\xi_i$, and the saddle point is
equivariant, so $(\ell_i(x_1),\xi_i)_i$ is exchangeable. Hence the left side equals $\E\int\varphi\,d\hat\nu_m$, where $\hat\nu_m$ is the
empirical measure of $m$-tuples of \emph{distinct} rows, and $\hat\nu_m$ differs from $(\hat\mu^L_1)^{\otimes m}$ by $O(m^2/n)$ in total variation
on the tuple index set (for $\varphi$ of growth $(1+|a|+|b|)^{2-\eps}$, H\"older's inequality with $\E|\ell_1|^2+\E|\xi_1|^2\le C$ shows
the $O(m^2n^{m-1})$ diagonal tuples contribute $O((m^2/n)^{\eps/2})$ in $L^1$). By \cref{thm:obs-w2}(i), $(\hat\mu^L_1)^{\otimes m}\to(\mu^L)^{\otimes m}$ in $W_2$ in probability, which gives convergence in
probability of $\int\varphi\,d\hat\nu_m$; uniform integrability follows from the growth condition and $\E|\ell_1|^2=\E\norm L_F^2/n\le C$
(exchangeability). Columns: the same with the columns of $X$.
\end{proof}

\section{Proofs for non-convex and long-time dynamics}\label{app:proofs-nonconvex}

\begin{proof}[Proof of \cref{lem:causal}]
Write $x=(\pi,\hat\pi)$, where $\pi$ collects the primal variables $(w_t,z_t,\tilde u_t)$ of all rows and $\hat\pi$ the dual variables
$(\hat w_t,\hat z_t,\hat u_t)$.

\emph{Step 1: $\Omega_s$ is linear in the duals.} We check each term of $\Omega_s$.
\begin{itemize}[nosep]
\item The MSR row functions $f^L,f^R$ are sums of (dual)$\times$(function of primals), as in \cref{ex:gd2}.
\item $\tr(L^\top XR)$ pairs each primal column with a dual column (the pairing $\tilde u_t\leftrightarrow\hat w_{t+1}$, $\hat z_t\leftrightarrow w_t$).
\item The frozen field $\Psi_Q=\psi^\top x$ acts only on dual coordinates. Indeed $\psi_{L_i}=\hat Bh_i$ has covariance $Q_R$ on the columns of
$L$, where column $a$ of $L$ is indexed by its partner in $R$. A primal column of $L$ ($\tilde u_t$) is paired with a dual column of $R$
($\hat w_{t+1}$), and $Q_R$ vanishes on dual columns in $\mathcal K$; so $\psi$ vanishes on $\tilde u_t$. In the same way $\psi_{R_j}=\sqrt\alpha\hat Ag_j$
vanishes on the primal columns $w_t$ of $R$.
\item The Onsager term $\mathsf S$ is supported on primal--dual pairs in $\mathcal K$.
\end{itemize}
Hence $\Omega_s(x)=\hat\pi^\top G_s(\pi)$ for a smooth map $G_s$ from primal to dual coordinates. Each component of $G_s$ is the left-hand
side of one of the equations defining the trajectory, now with the coupling $\sqrt s\,X$, the field $\sqrt{1-s}\,\psi$ and the
Onsager term $2(1-s)S$; for example the component paired with $\hat z_t$ in row $i$ is $-z_t+\sqrt s(Xw_t)_i+\sqrt{1-s}\gamma^L_{i,t}+2(1-s)\sum_{t'}S_L[\hat z_t,\tilde u_{t'}]\tilde u_{t'}$.

\emph{Step 2: stationary points.} Stationarity means $\partial_{\hat\pi}\Omega_s=G_s(\pi)=0$ and $\partial_\pi\Omega_s=DG_s(\pi)^\top\hat\pi=0$. Order the primal
variables by time, $(w_0;z_0,\tilde u_0;w_1;z_1,\tilde u_1;\dots;w_M)$ (each entry stands for that variable in all rows), and order the components of
$G_s$ in the same way, by the variable they define (the equation of $\hat w_0$ defines $w_0$, that of $\hat z_t$ defines $z_t$, that of $\hat u_t$
defines $\tilde u_t$, that of $\hat w_{t+1}$ defines $w_{t+1}$). Since $S$ is strictly causal, each component of $G_s$ depends only on the variable it
defines, with coefficient $\pm1$, and on variables earlier in this order. So $G_s(\pi)=0$ can be solved one variable at a time, and its
solution is unique and given by the displayed recursion. Moreover the Jacobian $B_s:=DG_s(\pi)$ is block lower-triangular in this order,
with diagonal blocks $\pm I$, so it is invertible. Hence $DG_s(\pi)^\top\hat\pi=0$ forces $\hat\pi=0$. So the stationary point is unique,
and its duals vanish.

\emph{Step 3: the Hessian.} At $x_s$ the dual--dual block of $\nabla^2\Omega_s$ vanishes (linearity in $\hat\pi$), the primal--primal block is
$\sum\hat\pi_c\nabla^2(G_s)_c=0$ (as $\hat\pi=0$), and the dual--primal block is $B_s$. In the $(\pi,\hat\pi)$ ordering,
$H_s=\begin{psmallmatrix}0&B_s^\top\\B_s&0\end{psmallmatrix}$ (equivalently $\begin{psmallmatrix}0&B_s\\B_s^\top&0\end{psmallmatrix}$ in the $(\hat\pi,\pi)$
ordering of the statement), so $\norm{H_s^{-1}}=\norm{B_s^{-1}}$.

\emph{Step 4: the bound.} There are $3M+1$ diagonal blocks. Write $B_s=J(I-N_s)$ with $J$ diagonal with entries $\pm1$ and $N_s$ strictly
block lower-triangular, hence nilpotent with $N_s^{3M+1}=0$. The entries of $N_s$ are built from $\sqrt sX$, $\eta\ell''$, $\eta r''$ and the
entries of $S$, so $\beta_s:=\norm{N_s}\le C(1+\norm X)$. The Neumann series terminates: $(I-N_s)^{-1}=\sum_{r=0}^{3M}N_s^r$, so
$\norm{B_s^{-1}}\le\sum_{r=0}^{3M}\beta_s^r\le(1+\beta_s)^{3M}$.
\end{proof}

\begin{proof}[Proof of \cref{lem:causal-fp}]
\emph{Indexing.} Recall the convention of \cref{sec:msr}: entries of $S_L$ are indexed by columns of $L$ and entries of $\chi^0_R$ by
columns of $R$. Column $a$ of $L$ and column $a$ of $R$ are partners, so the equation $S_L=-\frac12\chi^0_R$ reads entrywise
$S_L[\hat z_t,\tilde u_{t'}]=-\frac12\chi^0_R[w_t,\hat w_{t'+1}]$, and likewise $S_R[\hat w_{t+1},w_{t'}]=-\frac\alpha2\chi^0_L[\tilde u_t,\hat z_{t'}]$.

\emph{The map preserves $\mathcal K$.} Let $(Q,S)\in\mathcal K$. By \cref{lem:causal} at $s=0$ (no $X$), the saddle point of each row problem has
vanishing duals, so the new $Q$ vanishes on dual components. Each row Hessian has the form $\begin{psmallmatrix}0&B^\top\\B&0\end{psmallmatrix}$ in $(\pi,\hat\pi)$ ordering with $B$ block
lower-triangular, and its inverse is $\begin{psmallmatrix}0&B^{-1}\\B^{-\top}&0\end{psmallmatrix}$. So $\chi^0$ is supported on primal--dual pairs. Its
primal--dual entries are the entries of $B^{-1}$, which is again lower triangular: the response of a primal variable to a source in
the equation of a later variable vanishes. In particular $\chi^0_R[w_t,\hat w_{t'+1}]=0$ unless $t'+1\le t$, that is $t'<t$, and
$\chi^0_L[\tilde u_t,\hat z_{t'}]=0$ unless $t'\le t$. By the indexing above, the new $S$ is strictly causal. So the fixed-point map sends $\mathcal K$
into $\mathcal K$.

\emph{Construction by induction on time.} For $t\le M$ let $\mathsf P_t$ be the statement: the entries $Q_R[w_a,w_b]$ for $a,b\le t$, $Q_L[\tilde u_a,\tilde u_b]$
for $a,b<t$, $S_L[\hat z_a,\tilde u_b]$ for $b<a\le t$, and $S_R[\hat w_{a+1},w_b]$ for $b\le a<t$, are uniquely determined by the fixed-point
equations. $\mathsf P_0$ holds: $w_0=w^{\rm in}_0$ gives $Q_R[w_0,w_0]=\E(w^{\rm in}_0)^2$, and the other sets are empty. Assume $\mathsf P_t$ for some $t<M$.
\begin{itemize}[nosep]
\item The field $(\gamma^L_0,\dots,\gamma^L_t)$ has covariance $(Q_R[w_a,w_b])_{a,b\le t}$, which is known. The recursion of the $L$-row then
determines $z_0,\dots,z_t$ and $\tilde u_0,\dots,\tilde u_t$, since $z_t$ only uses $S_L[\hat z_t,\tilde u_b]$ with $b<t$. Hence $Q_L[\tilde u_a,\tilde u_b]$ for
$a,b\le t$ and the responses $\chi^0_L[\tilde u_t,\hat z_b]$, $b\le t$, are determined, and so are $S_R[\hat w_{t+1},w_b]$, $b\le t$.
\item The field $(\gamma^R_0,\dots,\gamma^R_t)$ has covariance $\alpha(Q_L[\tilde u_a,\tilde u_b])_{a,b\le t}$, now known. The recursion of the $R$-row then
determines $w_{t+1}$, since it only uses $S_R[\hat w_{t+1},w_b]$ with $b\le t$. Hence $Q_R[w_a,w_{t+1}]$ for $a\le t+1$ and the responses
$\chi^0_R[w_{t+1},\hat w_{b+1}]$, $b\le t$, are determined, and so are $S_L[\hat z_{t+1},\tilde u_b]$, $b<t+1$.
\end{itemize}
This is $\mathsf P_{t+1}$. At $t=M$ all entries allowed in $\mathcal K$ are determined (the remaining ones are zero by definition of $\mathcal K$). So the fixed point
in $\mathcal K$ exists and is unique.
\end{proof}

\begin{proof}[Proof of \cref{thm:nonconvex}]
Let $(Q,\chi^0,S)\in\mathcal K$ be the fixed point of \cref{lem:causal-fp}, and let $\Omega_s$ be the frozen path of the MSR action
built from it. Constants may depend on $M$, $\eta$, $k=2M$ and the derivative bounds of $\ell$ and $r$, and $P_1,P_2,\dots$ denote
polynomials with such coefficients. We go through the ingredients of the proof of \cref{thm:main} and of
\cref{sec:observables} and check that each one survives when block-definiteness is replaced by causality.

\emph{Step 1: stationary point and Hessian.} By \cref{lem:causal}, $\Omega_s$ has a unique stationary point $x_s$ for every
$s\in[0,1]$ and every realisation. Its duals vanish, and its primal part is given by the explicit forward recursion. The
recursion composes $\ell'$, $r'$ and linear maps in $(X,\psi,\text{row inputs})$ with coefficients $\sqrt s$, $\sqrt{1-s}$, $1-s$.
Hence $x_s$ is a $C^3$ function of $(X,\psi)$ (as $\ell,r\in C^4$) for each $s$, continuous in $s\in[0,1]$ and $C^1$ in
$s\in(0,1)$. Moreover $\norm{H_s^{-1}}\le P_1(\norm X)$ by \cref{lem:causal}. This replaces \cref{thm:blockdef}, and with it the only
use of \cref{lem:B}.

\emph{Step 2: which derivatives of $f$ are needed.} The MSR row functions have the form $f=\sum(\text{dual})\cdot G(\text{primal})$
plus terms that are bilinear in a dual and a primal. Here $G$ is built from $\eta\ell'$ and $\eta r'$. An entry of $\nabla^mf$
with two or more dual indices vanishes identically. An entry with no dual index carries a dual factor, so it vanishes at
$x_s$, and since the duals of $x_s$ vanish \emph{identically} in $(s,X,\psi)$, so do all its derivatives along the family $x_s$.
In the identities of \cref{sec:ibp}, the derivatives $\nabla^3f$, $\nabla^4f$ enter only evaluated at $x_s$ and through
differentiation along the family $x_s$ (\cref{lem:deriv}). The identities therefore hold with $\nabla^3f$, $\nabla^4f$ replaced by
their entries with exactly one dual index, which involve only $\ell''',\ell''''$ and $r''',r''''$. These are bounded, so the
row-wise bounds \eqref{eq:rowbounds} hold with $c_3,c_4$ given by the derivative bounds times $\eta$. (This is why $\ell,r\in C^4$
suffices, although the MSR action itself is only $C^4$ when $\ell,r\in C^5$.)

\emph{Step 3: a priori bounds} (replacing \cref{lem:apriori}). Since $|\ell'(z;y)|\le|\ell'(0;y)|+C|z|$ and $|r'(w)|\le|r'(0)|+C|w|$,
induction over the $3M$ steps of the recursion gives
\[
\norm{x_s}\le P_2(\norm X)\big(\norm{w^{\rm in}_0}+\norm{\ell'(0;y)}+\sqrt p\,|r'(0)|+\norm\psi\big).
\]
$\norm X$ has moments of all orders bounded uniformly in $n$, the other norms are square roots of sums of $n$ or $p$ i.i.d.\ row
contributions, and $\norm\psi$ is Gaussian. By H\"older, $\sup_s\E\norm{x_s}^q\le C_qn^{q/2}$. Also $\norm{\chi(H_s^{-1})}\le P_1(\norm X)$.

\emph{Step 4: the identities and their validity} (replacing \cref{lem:regs}). The derivations of
\cref{prop:V,prop:O1,prop:O2} use only stationarity, the implicit function theorem (\cref{lem:deriv}, valid because $H_s$ is
invertible) and Gaussian integration by parts. They use neither block-definiteness nor the sign pattern $\cP$. Rows carrying
row-local variables are handled as stated in \cref{sec:msr}: $E_{ij}$ acts on coupled components only, and $\chi$ is the
coupled block of the row-diagonal blocks of $H^{-1}$. All quantities in the identities are bounded by polynomials in
$\norm X,\norm\psi,\norm x$ and the input norms, which have all moments. Hence integration by parts is valid, the derivative
in $s$ may be taken inside the expectation on $[\delta,1-\delta]$, and continuity at $s=0,1$ follows from the continuity of the
recursion in $s$ by dominated convergence.

\emph{Step 5: variances and remaining terms} (replacing \cref{lem:var,lem:crossing,lem:firstorder}). Each bound in these lemmas is a
product of powers of $\norm{H^{-1}}$ (or $\norm{H^{-1}}_F^2\le d\norm{H^{-1}}^2$), of $c_3$, $c_4$, and of the random norms
$\norm x$, $\norm L_F$, $\norm R_F$, $\norm\cR$, $\norm u$, $\norm v$, with the same powers of $n$ as before. Replacing $\mu^{-1}$ by
$P_1(\norm X)$ and applying H\"older's inequality with the moment bounds of Step 3 changes only the constants. For the Poincar\'e
inequality in $(X,\psi)$, the gradients are again polynomially bounded with the same powers of $n$, which is all that inequality needs. For the
row inputs we do not differentiate $\nabla^2f$, which would need $\partial_y\ell''$. We need only the derivative of $x_s$ in the
row inputs, which we now compute, and we treat the responses conditionally on the row inputs (Step~6).

\emph{The derivative of $x_s$ in the row inputs.} Write $x=(\pi,\hat\pi)$ for the primal and dual variables. Every term of $\Omega_s$ has at most
one dual factor: $\Psi_Q$ is linear, $\mathsf S$ is supported on primal--dual pairs, $X$ couples primal to dual coordinates, and $f$ has the form of
Step~2. So $\Omega_s$ is linear in $\hat\pi$. By Step~2 of the proof of \cref{lem:causal}, with $\partial_{\hat\pi}\Omega_s=G_s(\pi)$, and $x_s=(\pi_s,0)$, where $\pi_s$ is the unique solution of
$G_s(\pi)=0$. Write $G_s(\pi;y,w^{\rm in}_0)$ to show the row inputs. That step computes $\pi_s$ one variable at a time, and each step
applies $\ell'$, $r'$ or a linear map to variables computed earlier. Since $\ell'$ is $C^1$ jointly in $(z,y)$ and $r'$ is $C^1$, $\pi_s$
is a $C^1$ function of the row inputs. Differentiating $G_s(\pi_s;y,w^{\rm in}_0)=0$ in $y_i$ gives
\[
B_s\,\partial_{y_i}\pi_s=-\partial_{y_i}G_s(\pi_s),\qquad B_s=DG_s(\pi_s).
\]
Since $\Omega_s$ is linear in $\hat\pi$, its Hessian at $x_s$ has a zero dual--dual block. Its primal--primal block is $\nabla^2_\pi(\hat\pi\cdot G_s)$, and
this vanishes at $\hat\pi=0$. So, in the blocks $(\pi,\hat\pi)$,
\[
H_s=\begin{pmatrix}0&B_s^\top\\B_s&0\end{pmatrix},\qquad H_s^{-1}\begin{pmatrix}0\\a\end{pmatrix}=\begin{pmatrix}B_s^{-1}a\\0\end{pmatrix}.
\]
Since $\hat\pi_s\equiv0$, this gives
\[
\partial_{y_i}x_s=-H_s^{-1}g_i,\qquad g_i:=\big(0,\partial_{y_i}G_s(\pi_s)\big).
\]
This is the formula $\partial_{\xi_i}x=-H^{-1}g_i$ used in the proof of \cref{lem:var}. When $\ell''$ is $C^1$ in $y$, this $g_i$ equals
$\partial_{y_i}\nabla\Omega_s(x_s)$, because the other entries of that vector carry a dual factor. In general, only $\ell'$ is differentiated
in $y$. In $G_s$ the label $y_i$ enters only through $\eta\,\ell'(z_{t,i};y_i)$, in the equations of $\hat u_{t,i}$ for $t<M$. So $g_i$ is
supported on row $L_i$, its entries are $\eta\,\partial_y\ell'(z_{t,i};y_i)$, and $\norm{g_i}\le\eta\sqrt M\sup|\partial_y\ell'|$. The input
$w^{\rm in}_{0,j}$ enters only the equation of $\hat w_{0,j}$, through $w_{0,j}-w^{\rm in}_{0,j}$, so its $g_j$ is a constant unit vector.

The proof of \cref{lem:var} uses the row inputs only through $\partial_{\xi_i}x_s=-H_s^{-1}g_i$ and $\norm{g_i}\le C$ for the Gram matrices,
the value and the row averages. The same holds for the variance part of \cref{cor:obs-smooth}, and for the row-input part of the
gradient in \eqref{eq:gram-fourth} below. All of these therefore apply. Only the bound on the variance of the responses over the
row inputs uses $G_i=\partial_{y_i}\nabla^2\Omega_s$, and hence $\partial_y\ell''$. We do not use it: the responses are handled in Step~6, where
the Poincar\'e inequality is applied only in $(X,\psi)$.

\Cref{thm:obs} needs one more bound. The third term in its proof is now bounded by a multiple of
$\E[\norm{\nabla^2\zeta}\norm{H_s^{-1}}^2\norm\Delta]$, which has three random factors. Since $M_2(\zeta)$ is an $L^2$ norm, the
second moment of $\Delta$ is not enough, and we use its fourth moment. Let $F$ be a smooth function of the Gaussian inputs which,
together with its gradient, has finite moments of all orders. Let $\nabla F$ be its gradient in the standardised inputs, and
assume without loss of generality that $\E F=0$. The Poincar\'e inequality for $F^2$ and for $F$, followed by Cauchy--Schwarz, gives
\[
\E F^4=\Var(F^2)+(\E F^2)^2\le4\,\E[F^2|\nabla F|^2]+(\E|\nabla F|^2)^2
\le4\,(\E F^4)^{1/2}(\E|\nabla F|^4)^{1/2}+\E|\nabla F|^4.
\]
Solving this quadratic inequality for $(\E F^4)^{1/2}$ gives $\E F^4\le(2+\sqrt5)^2\,\E|\nabla F|^4\le18\,\E|\nabla F|^4$. For an
entry $F$ of $\Gamma_L$ or $\Gamma_R$, the bounds in the proof of \cref{lem:var} hold pointwise. In all the Gaussian inputs
together, they read $|\nabla F|^2\le Z/n$, where $Z$ is a polynomial in $\norm{H_s^{-1}}$ and $n^{-1/2}\norm{x_s}$ and has moments of
all orders, bounded uniformly in $n$ and $s$. Hence, uniformly in $s$,
\begin{equation}\label{eq:gram-fourth}
\E(F-\E F)^4\le Cn^{-2}.
\end{equation}

\emph{Step 6: conclusion.} With Steps 1--5, the proof of \cref{thm:main} (\cref{sec:proof-main}) applies with one change. Step~2 of
that proof bounds the fluctuations of $\chi_s$ by \cref{lem:var} in all the inputs, and we have that bound only in $(X,\psi)$. So we
first condition on the row inputs $\mathsf w=(y,w^{\rm in}_0)$. Let $\beta_{\mathsf w}(s)$ be defined as in Step~1 of that proof, with the
expectations taken over $(X,\psi)$ only, and let $\E_{\mathsf w}$ denote this conditional expectation.
\begin{itemize}[nosep]
\item \emph{The conditional argument.} Steps~2--3 of that proof hold conditionally on $\mathsf w$, since they apply the Poincar\'e
inequality only in $(X,\psi)$. Their constants depend on $\mathsf w$ only through normalised input norms, such as
$n^{-1}\norm{\nabla f(0;\mathsf w)}^2$, via the moment bounds of Step~3. Let $\mathcal G_n$ be the event that these averages lie within $1$
of their means. On $\mathcal G_n$ the constants do not depend on $\mathsf w$, and Step~4 of that proof, started from $\beta_{\mathsf w}(0)$
instead of $0$, gives
\[
\beta_{\mathsf w}(s)+n^{-1/2}\le\big(\beta_{\mathsf w}(0)+n^{-1/2}\big)e^{C's}\qquad(s\in[0,1]).
\]
\item \emph{The start.} At $s=0$, conditionally on $\mathsf w$, the rows are independent solutions of the causal row problems with inputs
$y_i$ and $w^{\rm in}_{0,j}$. By \cref{def:fp} their means over the inputs are $Q$ and $\chi^0$. So $\beta_{\mathsf w}(0)$ is the deviation of averages
of $n$ (or $p$) independent row quantities from their means, and $\E\beta_{\mathsf w}(0)^2\le C/n$.
\item \emph{Off $\mathcal G_n$.} By Step~3, $\beta_{\mathsf w}(s)$ is at most a polynomial $B(\mathsf w)$ in the normalised input norms, for every
$\mathsf w$. The inputs are Gaussian, so the normalised input norms (and hence $B(\mathsf w)$) have finite moments of all orders. By
Markov's inequality for the fourth central moment of the averages (since $\E(n^{-1}\sum_iZ_i)^4\le3\E Z_1^4/n^2$ for i.i.d.\ centred $Z_i$),
$\mathbb P(\mathcal G_n^c)\le C/n^2$.
\end{itemize}
Combining the three items with Cauchy--Schwarz gives $\E\beta_{\mathsf w}(s)^2\le C/n$ uniformly in $s$. This implies the first display of
\cref{thm:main}, since $\norm{\E\Gamma_L-Q_L}\le\E\beta_{\mathsf w}(s)$, and likewise for the other blocks. It also implies the bound
$\mathcal E(s)\le Cn^{-1/2}$ used in the proof of \cref{thm:obs}, since
\[
\E\norm{\delta\chi_s}^2=\E\big[\E_{\mathsf w}\norm{\chi_s-\E_{\mathsf w}\chi_s}^2\big]+\E\norm{\E_{\mathsf w}\chi_s-\chi^0}^2.
\]
Here the first term is at most $C/n$ by the Poincar\'e inequality in $(X,\psi)$, on $\mathcal G_n$ and, through the polynomial bound and
Cauchy--Schwarz, off it. The second term is at most $\E\beta_{\mathsf w}(s)^2\le C/n$. The same holds for $\Delta_s$. The value vanishes identically along the path: $f$, $\Psi_Q$ (which acts only on dual components, because $Q\in\mathcal K$)
and $\mathsf S$ (supported on primal--dual pairs) all vanish when the duals do. Hence $V\equiv0$, consistent with $c_\star=0$,
which holds because $\chi^0$ is supported on primal--dual pairs and $Q$ on primal--primal ones. The bounds on the Gram
matrices and \eqref{eq:gram-fourth} give $\E\norm\Delta^4\le Cn^{-2}$. In the proof of \cref{thm:obs}, the third term is therefore at most
\[
Cd\,\big(\E\norm{\nabla^2\zeta}^2\big)^{1/2}\big(\E\norm{H_s^{-1}}^8\big)^{1/4}\big(\E\norm\Delta^4\big)^{1/4}
\le Cd\,M_2(\zeta)\,n^{-1/2}\le C\sqrt n\,M_2(\zeta),
\]
and in the other terms H\"older's inequality with the moments of Step~3 changes only the constants. The rest of that proof and
the proofs of \cref{cor:obs-smooth,thm:obs-w2,cor:chaos} in \cref{app:proofs-obs} use only the bounds above, and therefore also apply.
\end{proof}

\begin{proof}[Proof of \cref{thm:sgd}]
(i) By \cref{lem:mask} the coupling terms of $\mathcal A$ are $\tilde u_t^\top X\hat g_t+\hat z_t^\top Xv_t=\tr(L^\top XR)$. The masks enter $f$ linearly, with
coefficients in $\{0,1\}$, so the derivative bounds on the row functions do not depend on them. $\mathcal A$ is linear in the duals
$(\hat w,\hat v,\hat g,\hat z,\hat u)$, so at every $s$ the stationary point has vanishing duals, and its primal part is the recursion of
\cref{lem:causal} with the masked fields:
\begin{align*}
z_t&=\sqrt s\,(Xv_t)_i+\sqrt{1-s}\,\gamma^L_{i,t}+2(1-s)\textstyle\sum_{t'<t}S_L[\hat z_t,\tilde u_{t'}]\,\tilde u_{t'},\qquad \tilde u_t=\frac\eta bs_{t,i}\,\ell'(z_t;y_i),\\
g_t&=\sqrt s\,(X^\top\tilde u_t)_j+\sqrt{1-s}\,\gamma^R_{j,t}+2(1-s)\textstyle\sum_{t'\le t}S_R[\hat g_t,v_{t'}]\,v_{t'},\\
v_t&=\mathsf c_{t,j}w_t,\qquad w_{t+1}=w_t-\eta r'(w_t)-\mathsf c_{t,j}g_t .
\end{align*}
In the ordering $(w_0,v_0,z_0,\tilde u_0,g_0,w_1,v_1,\dots)$, with duals ordered alike, the primal--dual block of the Hessian is block
lower-triangular with identity diagonal blocks up to sign. Its off-diagonal entries are bounded by $C(1+\norm X)$, since the masks are
$0/1$. There are $5M+1$ diagonal blocks, so the Neumann series gives $\norm{H_s^{-1}}\le(1+\beta_s)^{5M}$. The fixed point is constructed by
induction on $t$ exactly as in \cref{lem:causal-fp}; the expectations now include the pattern.

(ii) Conditionally on the masks, the proof of \cref{thm:nonconvex} applies verbatim. That proof uses:
\begin{itemize}[nosep]
\item Gaussian integration by parts and the Gaussian Poincar\'e inequality in the Gaussian inputs $X,g,h,y,w_0$, never in the masks;
\item independence across rows, in \cref{lem:apriori,lem:var}, and conditionally on the masks the rows are independent;
\item the fixed point, only through $\E\,\Gamma(x_0)=Q$ and $\E\,\chi(x_0)=\chi^0$ at $s=0$. There the rows are independent, so the
average over $i$ of the row expectations equals the expectation under $\pi^L_n$ (and likewise for $R$).
\end{itemize}
Identical distribution of the rows is used only in \cref{cor:chaos}, through exchangeability.

(iii) By induction on $t$, each new entry of $(Q,\chi^0)$ is $\sum_\sigma\pi(\sigma)\,\E[F_\sigma]$, a sum over the at most $2^M$ patterns. Here $F_\sigma$
has moments bounded uniformly in $\sigma$, and $\E F_\sigma$ is Lipschitz in the earlier entries: Lipschitz in the earlier covariance
entries $Q$ by Gaussian interpolation ($\frac d{d\theta}\E F_\sigma(\gamma_\theta)=\frac12\ip{Q-Q'}{\E\nabla^2F_\sigma(\gamma_\theta)}$, which needs no
invertibility of $Q$), and in the earlier Onsager entries $S$ by smooth dependence of the recursion with polynomially bounded
derivatives; hence the Lipschitz bound in total variation. For the trajectory laws, couple the DMFT processes under $\pi_n$ and $\pi$ through the same Gaussians and a maximal coupling
of the patterns. The trajectories differ only on an event of probability $\norm{\pi_n-\pi}_{\rm TV}$, or through the kernels, and they have
bounded fourth moments; hence their $W_2$ distance tends to zero. For i.i.d.\ patterns,
$\E\norm{\pi_n-\pi}_{\rm TV}\le\frac12\sum_\sigma\sqrt{\pi(\sigma)/n}\le2^{M/2}/(2\sqrt n)$.
\end{proof}

\begin{proof}[Proof of \cref{thm:longtime}]
Let $E_n$ be the event that (S) holds, $g_{T_0}<\mu\varrho$ and $\norm X\le\sqrt\alpha+2$. By (S), the convergence in probability
$g_{T_0}\to g^{\rm DMFT}_{T_0}$ (\cref{thm:nonconvex,thm:obs-w2}) and $\mathbb P(\norm X>\sqrt\alpha+2)\le e^{-cp}$, $\mathbb P(E_n)\to1$. Work on $E_n$. Write $\gamma=1-\eta\mu$ and $G_t=\norm{\nabla\Phi(w_t)}$; note $G_{T_0}=\sqrt p\,g_{T_0}<\mu\varrho\sqrt p$. We show by induction on $t\ge T_0$
that $G_{t'}\le\gamma^{t'-T_0}G_{T_0}$ for all $T_0\le t'\le t$. This holds for $t=T_0$. Assume it for $t$. Every point $y$ of the segment $[w_t,w_{t+1}]$
satisfies, since $w_{t'+1}-w_{t'}=-\eta\nabla\Phi(w_{t'})$,
\[
\norm{y-w_{T_0}}\le\sum_{T_0\le t'\le t}\eta G_{t'}\le\eta G_{T_0}\sum_{r\ge0}\gamma^r=G_{T_0}/\mu<\varrho\sqrt p .
\]
So $y$ lies in the ball of (S), where $\nabla^2\Phi(y)\succeq\mu$; and $\nabla^2\Phi(y)\preceq d_1\norm X^2+\sup r''\le L_\Phi$ on $\{\norm X\le\sqrt\alpha+2\}$. Hence
$\bar H=\int_0^1\nabla^2\Phi(w_t+\theta(w_{t+1}-w_t))d\theta$ satisfies $\mu\preceq\bar H\preceq L_\Phi\preceq1/\eta$. By the fundamental theorem of calculus,
$\nabla\Phi(w_{t+1})=\nabla\Phi(w_t)+\bar H(w_{t+1}-w_t)=(I-\eta\bar H)\nabla\Phi(w_t)$, and $\norm{I-\eta\bar H}\le\gamma$. So $G_{t+1}\le\gamma G_t$, which completes the
induction. Consequently $\sum_t\norm{w_{t+1}-w_t}<\infty$, so $w_t$ converges to some $w_\infty$ in the ball, with
$\norm{w_t-w_\infty}\le\sum_{t'\ge t}\eta G_{t'}\le\gamma^{t-T_0}G_{T_0}/\mu<\varrho\sqrt p\,\gamma^{t-T_0}$. This gives (i). The limit is a critical point with Hessian $\succeq\mu$, and it is
unique in the ball because $\Phi$ is $\mu$-strongly convex there.

For (ii) and (iii), write $\widehat{\mathcal L}_T$ for the empirical law of $(w_{0,j},w_{T,j})$. On $E_n$, $W_2(\widehat{\mathcal L}_T,\widehat{\mathcal L}_\infty)\le\varrho(1-\eta\mu)^{T-T_0}$, and for
each fixed $T$, $W_2(\widehat{\mathcal L}_T,\mathcal L_T)\to0$ in probability by \cref{thm:obs-w2} in the setting of \cref{thm:nonconvex}. For any
$\eps>0$ and $T,T'$, the high-probability event $E_n\cap\{W_2(\widehat{\mathcal L}_T,\mathcal L_T)<\eps\}\cap\{W_2(\widehat{\mathcal L}_{T'},\mathcal L_{T'})<\eps\}$ is
non-empty for large $n$, so the triangle inequality through $\widehat{\mathcal L}_T,\widehat{\mathcal L}_\infty,\widehat{\mathcal L}_{T'}$ (letting $\eps\downarrow0$) gives
$W_2(\mathcal L_T,\mathcal L_{T'})\le\varrho\big[(1-\eta\mu)^{T-T_0}+(1-\eta\mu)^{T'-T_0}\big]$. Thus $(\mathcal L_T)$ is Cauchy and its limit $\mathcal L_\infty$
satisfies (ii). For (iii), given $\eps>0$, pick $T$ with $2\varrho(1-\eta\mu)^{T-T_0}<\eps/2$; then by the triangle inequality
$\{W_2(\widehat{\mathcal L}_\infty,\mathcal L_\infty)>\eps\}\subset E_n^c\cup\{W_2(\widehat{\mathcal L}_T,\mathcal L_T)>\eps/2\}$, whose probability tends to $0$. The statement
about $\zeta$ follows from $W_2$ convergence.
\end{proof}

\begin{proof}[Proof of \cref{lem:gedge}]
\emph{Reduction to a min--max.} $X^\top\mathrm{diag}(d)X\succeq d_0X^\top X$ deterministically. Let $\mathcal C_p\subset[-a,\Lambda_{\max}]^p$ be the compact set of $\lambda$ whose empirical law dominates $\nu$. Since $v^\top X^\top Xv=\max_u(2u^\top Xv-\norm u^2)$, on
$\{\norm X\le R_0:=\sqrt\alpha+2\}$ (probability $\ge1-e^{-p/2}$, \citealp[Theorem~2.13]{davidson2001}) we have
\[
\min_{\lambda\in\mathcal C_p}\lambda_{\min}\big(d_0X^\top X+\mathrm{diag}\lambda\big)=\Phi_{\rm PO}:=\min_{\norm v=1,\ \lambda\in\mathcal C_p}\ \max_{\norm u\le R_0}\Big[2d_0u^\top Xv-d_0\norm u^2+\sum_j\lambda_jv_j^2\Big].
\]
$\lambda$ enters only the continuous deterministic part, and all index sets are compact. Gordon's min--max theorem \citep[Thm.~3(i)]{thrampoulidis2015}, with $\sqrt p\,X$
standard Gaussian, therefore gives $\mathbb P(\Phi_{\rm PO}<c)\le2\,\mathbb P(\phi_{\rm AO}\le c)$, where
\[
\phi_{\rm AO}=\min_{v,\lambda}\max_{\norm u\le R_0}\Big[\frac{2d_0}{\sqrt p}\big(\norm u\,g^\top v+h^\top u\big)-d_0\norm u^2+\sum_j\lambda_jv_j^2\Big],
\]
with $g\in\R^p$, $h\in\R^n$ standard Gaussian. It suffices to show $\liminf_p\phi_{\rm AO}\ge\mathrm{AO}^*(\nu)$ in probability.

\emph{Lower bound for the auxiliary problem.} Put $a_p=\norm h/\sqrt p\to\sqrt\alpha$ and $\tau=-g^\top v/\sqrt p\in[-\bar \tau_p,\bar \tau_p]$, $\bar \tau_p=\norm g/\sqrt p\to1$. Taking
$u=\beta\,h/\norm h$ with $\beta=(a_p-\tau)_+$, which satisfies $\beta\le a_p+\bar\tau_p\le R_0$ with probability tending to one (as
$a_p+\bar\tau_p\to\sqrt\alpha+1<R_0$), gives $\max_u[\cdots]\ge d_0(a_p-\tau)_+^2+\sum\lambda_jv_j^2$. For $\tau\le0$ this is at least $d_0a_p^2+\min_j\lambda_j\ge d_0a_p^2+\inf\nu$, the value of the bound below at $\tau=0$. For $\tau\ge0$ and any $\theta>-\inf\nu$ (so $\lambda_j+\theta>0$), Cauchy--Schwarz gives
$\tau^2p=(\sum_jg_jv_j)^2\le\sum_jg_j^2/(\lambda_j+\theta)\cdot\sum_j(\lambda_j+\theta)v_j^2$, hence
\[
\sum_j\lambda_jv_j^2\ge\frac{\tau^2}{M_p(\lambda,\theta)}-\theta,\qquad M_p(\lambda,\theta)=\frac1p\sum_j\frac{g_j^2}{\lambda_j+\theta}.
\]
Dominance implies $\lambda_{(i)}\ge F_\nu^{-1}(i/p)\ge q_i:=F_\nu^{-1}((i-\frac12)/p)$ for the order statistics. So $M_p(\lambda,\theta)\le M_p(q\circ\sigma,\theta)$ for some permutation $\sigma$, and by the
rearrangement inequality this is at most the counter-monotone value $M_p^{\rm cm}(\theta)=\frac1p\sum_ig_{\downarrow i}^2/(q_i+\theta)$, with $g^2_{\downarrow i}$ decreasing. Thus
\[
\phi_{\rm AO}\ge A_p:=\min_{0\le \tau\le\bar \tau_p}\Big[d_0(a_p-\tau)_+^2+\sup_{\theta>-\inf\nu}\Big(\frac{\tau^2}{M_p^{\rm cm}(\theta)}-\theta\Big)\Big].
\]

\emph{Passage to the limit.} For fixed $\theta$, $M^{\rm cm}_p(\theta)\to M(\theta)=\E[G^2/(\Lambda+\theta)]$ (counter-monotone coupling) almost surely. This follows
because the empirical quantile function of $|g|$ converges in $L^2(0,1)$ to that of $|G|$, the quantile vector $q$ converges to that of $\nu$,
and $1/(\cdot+\theta)$ is bounded and continuous on $[\inf\nu,\infty)$. For a finite set $\Theta\subset(-\inf\nu,\infty)$ put
$h_\Theta(\tau)=d_0(\sqrt\alpha-\tau)_+^2+\max_{\theta\in\Theta}(\tau^2/M(\theta)-\theta)$, a continuous function. Replacing the supremum in $A_p$ by the maximum over
$\Theta$ only decreases it. Along finitely many $\theta$ the convergence $M_p^{\rm cm}\to M$ makes the integrand converge uniformly for $\tau$ in compacts.
With $a_p\to\sqrt\alpha$ and $\bar \tau_p\to1$, this gives $\liminf_pA_p\ge\min_{[0,1]}h_\Theta$ almost surely, for every finite $\Theta$. The $h_\Theta$ increase with $\Theta$ to
$h(\tau)=d_0(\sqrt\alpha-\tau)^2+\sup_\theta(\tau^2/M(\theta)-\theta)$ (since $\alpha\ge1$ and $\tau\le1$), and $\sup_\Theta\min_{[0,1]}h_\Theta=\min_{[0,1]}h=\mathrm{AO}^*(\nu)$. Indeed, if $\sup_\Theta\min h_\Theta<m<\min h$, the
compact sets $K_\Theta=\{\tau\in[0,1]:h_\Theta(\tau)\le m\}$ are non-empty and decrease in $\Theta$. By the finite intersection property some $\tau_*$ lies in all of them,
and then $h(\tau_*)\le m$, a contradiction. (The minimum of the lower semicontinuous $h$ over $[0,1]$ is attained by
compactness.) For $\nu=\delta_c$, $M(\theta)=1/(c+\theta)$ and $\sup_\theta(\tau^2/M(\theta)-\theta)=c$ for $\tau\le1$, which gives the Marchenko--Pastur edge.
\end{proof}

\begin{proof}[Proof of \cref{prop:Scrit}]
Write $F_w(x)=p^{-1}\#\{j:r''(w_j)\le x\}$, $F_\nu$ for the distribution function of $\nu_{T_0}$, and $\kappa=(\varrho/\delta)^2$.

\emph{Time $T_0$.} By \cref{thm:obs-w2} the empirical law of $w_{T_0}$ converges in $W_2$, hence that of $r''(w_{T_0})$ converges weakly to $\nu_{T_0}$, in
probability. Convergence in the L\'evy metric gives, with probability tending to one,
$F_{w_{T_0}}(y)\le F_\nu(y+\delta')+\eps'$ for all $y$.

\emph{The ball.} Let $\norm{w-w_{T_0}}\le\varrho\sqrt p$ and $\mathcal J=\{j:|w_j-w_{T_0,j}|>\delta\}$ (the coordinates that moved by more than $\delta$), so $|\mathcal J|\le\norm{w-w_{T_0}}^2/\delta^2\le\kappa p$. For $j\notin\mathcal J$, since $|r'''|\le L_3$, $r''(w_j)\le x$ implies
$r''(w_{T_0,j})\le x+L_3\delta$. Hence, for $x\ge-a$,
\[
F_w(x)\le F_{w_{T_0}}(x+L_3\delta)+\kappa\le\min\big(1,F_\nu(x+L_3\delta+\delta')+\kappa+\eps'\big)=:F_\flat(x),
\]
and $F_w(x)=0=F_\flat(x)$ for $x<-a$, since $r''\ge-a$. $F_\flat$ is the distribution function of $\nu^\flat$: $\nu_{T_0}$ shifted down by $L_3\delta+\delta'$, with the mass that falls below $-a$
and an extra mass $\kappa+\eps'$ (removed from the top) placed at $-a$; it is supported in $[-a,\sup r'']$. So the empirical law of $r''(w)$ dominates $\nu^\flat$ for every $w$ in the
ball. $\nu^\flat$ is deterministic, so \cref{lem:gedge} gives, with probability tending to one and simultaneously for all such $w$,
$\lambda_{\min}(\nabla^2\Phi(w))=\lambda_{\min}(X^\top\mathrm{diag}(\ell'')X+\mathrm{diag}(r''(w)))\ge\mathrm{AO}^*(\nu^\flat)-\eps>\mu$ for $\eps$ small. This is (S$_{T_0,\varrho,\mu}$).
\end{proof}

\section{Proofs for BEN and convex problems}\label{app:proofs-ben}

\begin{proof}[Proof of \cref{lem:galerkin}]
\emph{Spaces and operator.} Write $z=(w,v_2,v_1,\rho)$ with $w\in H^1((0,T);\R^p)$, $w(0)=0$, and $v_1,v_2\in L^2((0,T);\R^n)$,
$\rho\in L^2((0,T);\R^p)$, normed by $\norm z^2=\norm w^2+\norm{v_2}^2+\norm{v_1}^2+\norm\rho^2$ (all in $L^2(0,T)\otimes\ell^2$). Let
$V_K$ be the Galerkin subspace: $w'$, $v_1$, $v_2$, $\rho$ take values in $\mathcal P_{K-1}$, and $w=\int_0^tw'$. Let
$F=(\partial_w\mathcal I,\partial_{v_2}\mathcal I,-\partial_{v_1}\mathcal I,-\partial_\rho\mathcal I)$, understood weakly. The continuous saddle $z_\infty$
satisfies $\ip{F(z_\infty)}\zeta=0$ for all admissible $\zeta$, and the Galerkin saddle $z_K\in V_K$ satisfies $\ip{F(z_K)}\zeta=0$ for
all $\zeta\in V_K$. Hence (Galerkin orthogonality) $\ip{F(z_K)-F(z_\infty)}\zeta=0$ for $\zeta\in V_K$.

\emph{Strong monotonicity.} The bilinear terms $v_1^\top Xw$, $v_2^\top X\rho$ and $\int\rho\cdot w'$ couple a min variable to a max
variable, so they enter $\ip{F(z)-F(z')}{z-z'}$ with opposite signs and cancel. What remains is
\[
\lambda\norm{\delta w}^2+\tfrac12|\delta w(T)|^2+\lambda\norm{\delta\rho}^2+\int\ip{\nabla\psi^*(v_2)-\nabla\psi^*(v_2')}{\delta v_2}+\int\ip{\nabla\psi^*(v_1)-\nabla\psi^*(v_1')}{\delta v_1}
\ge\mu\norm{\delta z}^2,
\]
with $\delta z=z-z'$ and $\mu=\min(\lambda,1/A)$, independently of $X$ and $K$. The label and source terms are linear and drop out of
differences.

\emph{Error equation.} Let $P$ be the $L^2(0,T)$-orthogonal projection onto $\mathcal P_{K-1}$ (applied coordinatewise), and let
$\hat z\in V_K$ be given by $\hat w'=Pw_\infty'$, $\hat v_{1,2}=Pv_{1,2,\infty}$, $\hat\rho=P\rho_\infty$. For $e=z_K-\hat z\in V_K$,
\[
\mu\norm e^2\le\ip{F(z_K)-F(\hat z)}e=\ip{F(z_\infty)-F(\hat z)}e .
\]
We bound the right-hand side term by term, writing $\delta=z_\infty-\hat z$.
\begin{itemize}[nosep]
\item Derivative coupling. It contributes $\int\delta_\rho\cdot e_w'-\int e_\rho\cdot\delta_w'$. Both vanish:
$\delta_\rho=(I-P)\rho_\infty$ is orthogonal to $e_w'\in\mathcal P_{K-1}$, and $\delta_w'=(I-P)w_\infty'$ is orthogonal to $e_\rho$.
\item Boundary term. It contributes $\delta_w(T)\cdot e_w(T)$, and $\delta_w(T)=\int_0^T(I-P)w_\infty'=\ip{(I-P)w_\infty'}1=0$ since
$1\in\mathcal P_{K-1}$.
\item $X$-couplings. They contribute at most $2\norm X\norm\delta\norm e$.
\item Quadratic terms in $w$, $\rho$. They contribute at most $\lambda\norm\delta\norm e$.
\item $\psi^*$-terms. Since $\psi^{*\prime\prime}\le\kappa^*$, they contribute at most $\kappa^*\norm\delta\norm e$.
\end{itemize}
Hence $\norm e\le\mu^{-1}(\lambda+\kappa^*+2\norm X)\norm\delta$, and
$\norm{z_K-z_\infty}\le\norm e+\norm\delta\le\big(1+\mu^{-1}(\lambda+\kappa^*+2\norm X)\big)\norm\delta$. Keeping the boundary term
$\frac12|e_w(T)|^2$ on the left of the monotonicity bound also gives $|e_w(T)|^2\le2(\lambda+\kappa^*+2\norm X)\norm\delta\norm e$. Since
$\delta_w(T)=0$, $w_K(T)-w_\infty(T)=e_w(T)$, so the terminal values obey the same bound as $\norm{z_K-z_\infty}$, up to a constant. The two derivative couplings, which
would otherwise require a bound on $\delta_w'$ in a stronger norm, are exactly zero. This is why no inverse inequality, and
no entrywise ($\ell^\infty$) bound on the trajectory, is needed.

\emph{Approximation error.} For $g\in H^1(0,T)$, $\norm{(I-P)g}\le CTK^{-1}\norm{g'}$ (Legendre approximation). For the $w$
component, $|\delta_w(t)|=|\int_0^t(I-P)w_\infty'|\le\sqrt T\norm{(I-P)w_\infty'}$, so $\norm{\delta_w}\le T\norm{(I-P)w'_\infty}$. Thus
\[
\norm\delta\le CTK^{-1}\big(T\norm{w_\infty''}+\norm{v_{1,\infty}'}+\norm{v_{2,\infty}'}+\norm{\rho_\infty'}\big).
\]
Without sources the continuous saddle is $w_\infty=w_{\rm GF}$, $v_1=v_2=\ell'(Xw-y)$, $\rho=-w$ (\cref{prop:ben-principle}). Since
$w'=-X^\top\ell'(Xw-y)-\lambda w$ and $\ell''\le A$,
\[
|w''(t)|\le(A\norm X^2+\lambda)|w'(t)|,\qquad |v'(t)|\le A\norm X\,|w'(t)|,\qquad \rho'=-w'.
\]
Along a convex gradient flow $|w'(t)|$ is non-increasing (since $\frac12\frac d{dt}|w'|^2=-\ip{\nabla^2\Phi(w)w'}{w'}\le0$), so $|w'(t)|\le|w'(0)|=|X^\top\ell'(-y)|\le\norm X|\ell'(-y)|$. Each
$L^2(0,T)$ norm above is therefore at most $\sqrt T\,P(\norm X)\,|\ell'(-y)|$ for a polynomial $P$ with coefficients depending on
$(\lambda,A)$. On the event $\norm X\le\sqrt\alpha+2$ this gives the claim. Here $|\ell'(-y)|/\sqrt n$ is bounded almost surely
by the law of large numbers, and it is absorbed into $C$. Sources in $H^1(0,T)$ add their $H^1$ norms to these bounds.
\end{proof}

\begin{proof}[Proof of \cref{prop:ben-principle}]
$\Phi$ has a Lipschitz gradient, so $w_{\rm GF}\in C^1$ exists globally and is unique. $\mathcal I_r$ is convex in $(w,v_2)$ and concave in $(v_1,\rho)$: the
couplings $v_1^\top Xw$, $v_2^\top X\rho$ and $\rho^\top w'$ are bilinear, $\psi^*$ and $r$ are convex, and the boundary term is convex in $w$.

\emph{Maximality in $(v_1,\rho)$ at fixed $(w^*,v_2^*)$.} The integrand is concave and separable in $(v_1(t),\rho(t))$ for each $t$. Its
pointwise stationarity conditions are $Xw^*=\nabla\psi^*(v_1)$, i.e.\ $v_1=\ell'(Xw^*)$, and $X^\top v_2^*+\nabla R(-\rho)+w^{*\prime}=0$. The latter holds at
$\rho=-w^*$ because $w^{*\prime}=-X^\top\ell'(Xw^*)-\nabla R(w^*)$.

\emph{Minimality in $v_2$ at fixed $\rho^*$.} The integrand is convex in $v_2(t)$, and stationary where $\nabla\psi^*(v_2)=-X\rho^*=Xw^*$.

\emph{Minimality in $w$ at fixed $(v_1^*,\rho^*)$.} The map $w\mapsto\int[v_1^{*\top}Xw+R(w)+\rho^{*\top}w']+\frac12|w(T)|^2$ is convex. Its derivative in a
direction $\delta w\in H^1$ with $\delta w(0)=0$ is $\int(X^\top v_1^*+\nabla R(w^*))\cdot\delta w+\int\rho^*\cdot\delta w'+w^*(T)\cdot\delta w(T)$. Since $\rho^*=-w^*\in H^1$,
integration by parts turns the last two terms into $\int w^{*\prime}\cdot\delta w$, and the total vanishes by the gradient-flow equation.

\emph{Value.} At $z^*$ the $\psi^*$-terms and the $X$-couplings cancel pairwise ($v_1=v_2$, $\rho=-w$), the $r$-terms cancel, and what remains is
$-\int w\cdot w'\,dt+\frac12|w(T)|^2=0$.

\emph{Uniqueness.} Whenever $\psi_i^*$ and $r$ are strictly convex (in particular under \cref{ass:reg}, where the monotone operator of
$\mathcal I_r$ is $\mu$-strongly monotone as in the proof of \cref{lem:galerkin}), any saddle point satisfies the same Fenchel--Young
equality $\int_0^T[\Phi(w)+\Phi^*(-w')]dt+\frac12|w(T)|^2=0$, forcing $-w'=\nabla\Phi(w)$ a.e.\ and hence $w=w_{\rm GF}$, and strict
convexity of $\psi_i^*$ and $r$ then uniquely determines $v_1,v_2,\rho$ a.e. This is the
Brezis--Ekeland--Nayroles principle (see \citealp{ghoussoub2009,stefanelli2008} for modern treatments), and the dualised form is its saddle-point version.
\end{proof}

\begin{proof}[Proof of \cref{lem:gfstab}]
With $e=w_{\eps,\delta}-w_0$, monotonicity of $\nabla\Phi_0$ gives
$\tfrac12\frac d{dt}|e|^2=-\ip{\nabla\Phi_0(w_{\eps,\delta})-\nabla\Phi_0(w_0)}e-\ip{\eps w_{\eps,\delta}+\delta X^\top(Xw_{\eps,\delta}-c)}e\le
(\eps|w_{\eps,\delta}|+\delta\norm X|Xw_{\eps,\delta}-c|)|e|$. Differentiating $\sqrt{|e|^2+\eta^2}$ and letting $\eta\downarrow0$ gives
the first inequality. For a convex gradient flow $|w'(t)|$ is non-increasing (as $\frac12\frac d{dt}|w'|^2=-\ip{\nabla^2\Phi(w)w'}{w'}\le0$), so
$|w_{\eps,\delta}(t)|\le t|\nabla\Phi_{\eps,\delta}(0)|$, and $|\nabla\Phi_{\eps,\delta}(0)|\le|\nabla\Phi_0(0)|+\delta\norm X|c|$. Inserting these bounds,
the products $\eps\delta$ and $\delta^2$ that appear are at most $\eps+\delta$, because $\eps,\delta\le1$. The dual bound follows from
$v_{\eps,\delta}-v_0=\ell'(Xw_{\eps,\delta})-\ell'(Xw_0)+\delta(Xw_{\eps,\delta}-c)$ and $\ell''\le A$.
For $\Phi_0$ as above, $|\nabla\Phi_0(0)|=O(\sqrt n)$.
\end{proof}

\begin{proof}[Proof of \cref{thm:convex}]
For $(\eps,\delta)\in(0,1]^2$ the regularised problem satisfies \cref{ass:reg} with $m_r=\eps$ and $1/A$ replaced by $1/(A+\delta)$:
indeed $\psi^*_\delta=\ell_\delta^*$ has $\psi_\delta^{*\prime\prime}=1/\ell_\delta''\in[1/(A+\delta),1/\delta]$, $|\psi_\delta^{*\prime\prime\prime}|=|\ell'''|/(\ell_\delta'')^3\le C\delta^{-3}$,
and similarly $|\psi^{*(4)}_\delta|\le C\delta^{-5}$. Hence \cref{thm:reg} gives the $n\to\infty$ limit at fixed $(\eps,\delta,K)$: in class (a)
by \cref{thm:obs-w2}(i), since at fixed $K$ the trajectories are linear images (with $K$-dependent norm) of the rows of $L$ and $R$, so the empirical
trajectory laws converge in $W_2$, in probability, to the deterministic laws of the decoupled trajectories, and $\Phi$ is continuous there; in class (b)
by \cref{cor:obs-smooth} and the assumed convergence of $\E\zeta(z_0^{\eps,\delta,K})$. The variance part of \cref{cor:obs-smooth} also uses the
row-input regularity of (A1), here in the labels. By the discussion after \cref{ass:main}, only the bound on $\partial_y\nabla_\ell f^L$
is needed, together with joint continuity of $\partial_y\nabla_\ell f^L$. We check it now. The labels enter the BEN rows only through
$\psi^*_\delta(\cdot;y)$ (and, if $c_y=y$, through a term linear in $y$), and $f^L(0;y)=0$. Let $g=\psi_\delta^{*\prime}(v;y)$ be the inverse
of $\ell_\delta'(\cdot;y)$. The map $(z,y)\mapsto(\ell_\delta'(z;y),y)$ is $C^1$ and bijective, and its derivative is invertible since
$\ell_\delta''\ge\delta$. So its inverse $(v,y)\mapsto(g,y)$ is $C^1$, and the implicit function theorem gives
\[
\partial_yg=-\frac{\partial_y\ell_\delta'(g;y)}{\ell_\delta''(g;y)},
\]
so $\norm{\partial_y\psi^{*\prime}_\delta}\le C\delta^{-1}$ (since $\partial_y\ell_\delta'(z;y)=\partial_y\ell'(z;y)$ for $c_y=0$ and
$\partial_y\ell'(z;y)-\delta$ for $c_y=y$, both uniformly bounded). The Galerkin paths $v_1,v_2$ are linear in the row with a $K$-dependent norm.
Hence $\partial_y\nabla f^L$ is jointly continuous and $\norm{\partial_y\nabla f^L}\le C$, with a constant depending on $(\delta,K)$, which is
harmless because $n\to\infty$ is taken first. With the bounded-difference condition instead, the bounded-difference form of
\cref{cor:obs-smooth} applies directly; it needs only finite moments of the labels and of the row gradients at the origin, and
$|\ell'(0;y)|\le|\ell'(0;0)|+C|y|$. \Cref{lem:galerkin} gives
$K\to\infty$ uniformly in $n$, and \cref{lem:gfstab} gives $(\eps,\delta)\to0$ uniformly in $n$ (on $\{\norm X\le\sqrt\alpha+2\}$). The three-index
Moore--Osgood argument of \cref{thm:ben-ct} applies: the iterated limits of the deterministic predictions are Cauchy and equal the
limit in probability of $\zeta(z^{\rm GF})$. To transfer the trajectory bounds to the observable, note that the normalised norms
$\norm z/\sqrt n$ of all the saddles involved are bounded in probability on $\{\norm X\le\sqrt\alpha+2\}$. For the continuous-time saddles this holds
uniformly in $(\eps,\delta)\in(0,1]^2$, since $|w(t)|\le t|\nabla\Phi_{\eps,\delta}(0)|$ (proof of \cref{lem:gfstab}), $\rho=-w$ and
$v=\ell_\delta'(Xw)$. For the Galerkin saddles at fixed $(\eps,\delta)$ it holds uniformly in $K$, by \cref{lem:galerkin}. So with probability at least
$1-\eta$ the saddles compared at each step lie in a ball of radius $M_\eta\sqrt n$, on which $\zeta$ is uniformly continuous. In class (a) one uses in addition that $W_2$ between two empirical laws is at most the normalised distance of the
underlying trajectories (couple rows with the same index).
\end{proof}

\section{Relation to the Gordon auxiliary problem}\label{sec:gordon}

Let $\Psi_{\rm old}(x)=p^{-1/2}[\tr(g^\top R|L|)+\tr(h^\top L|R|)]$ and $\Omega_{\rm aux}=\Psi_{\rm old}+f$ be the
matrix Gordon auxiliary problem: the $k$-column analogue of the auxiliary problem of \citet{gordon1988,thrampoulidis2018}, stated in \citet[Cor.~1]{bosch2025}, with the same $g,h$ as the frozen path. Since $|L|=\sqrt n\,\Gamma_L^{1/2}$ and
$|R|=\sqrt p\,\Gamma_R^{1/2}$,
\[
\Psi_{\rm old}(x)=\sqrt\alpha\tr\big(g^\top R\,\Gamma_L(x)^{1/2}\big)+\tr\big(h^\top L\,\Gamma_R(x)^{1/2}\big).
\]
Unlike the frozen path, $\Omega_{\rm aux}$ is not convex--concave, and $\Psi_{\rm old}$ is smooth only where $\Gamma\succ0$.
Throughout this section we assume $Q\succ0$; this excludes, e.g., the source-free BEN problems with rank-deficient $Q$, which
the frozen theorem covers.

\paragraph{Collective variables.} For $x$ with $\Gamma(x)\succ0$ put
$\theta(x)=(\Gamma_L,\Gamma_R,M_g,M_h)$ with $M_g:=p^{-1}g^\top R=p^{-1}\sum_jg_j\rho_j^\top$ and $M_h:=n^{-1}h^\top L=n^{-1}\sum_ih_i\ell_i^\top$, and
\[
\tilde S_L(\theta):=\alpha^{-1/2}\Sylv\big(\Gamma_L^{1/2},\sym M_g\big),\qquad \tilde S_R(\theta):=\alpha\,\Sylv\big(\Gamma_R^{1/2},\sym M_h\big).
\]

\begin{lemma}[Gradient of $\Psi_{\rm old}$]\label{lem:psiold}
Where $\Gamma(x)\succ0$, $\nabla_L\Psi_{\rm old}=h\,\Gamma_R^{1/2}+2L\,\tilde S_L(\theta(x))$ and
$\nabla_R\Psi_{\rm old}=\sqrt\alpha\,g\,\Gamma_L^{1/2}+2R\,\tilde S_R(\theta(x))$.
\end{lemma}

\paragraph{Reduction to a finite-dimensional fixed point.} For $\theta$ in a closed neighbourhood $\bar U$ of
\[
\theta^*:=\big(Q_L,\ Q_R,\ \E[g\rho^{*\top}],\ \E[h\ell^{*\top}]\big)
\]
define the row problems $\omega^L_\theta(\ell)=f^L(\ell;\xi)+\ell^\top\Gamma_R^{1/2}h+\ell^\top\tilde S_L(\theta)\ell$ and
$\omega^R_\theta(\rho)=f^R(\rho;\varsigma)+\sqrt\alpha\,\rho^\top\Gamma_L^{1/2}g+\rho^\top\tilde S_R(\theta)\rho$. By \cref{lem:stein},
$\tilde S(\theta^*)=S\in\cP$, and the $\theta^*$-row problems are exactly those of \cref{def:rows}. Choosing $\bar U$ so small that
$\norm{\tilde S(\theta)-S}\le\mu/4$ on $\bar U$, all $\theta$-row problems are $\tfrac\mu2$-block-definite and have unique saddle points
$\ell_i(\theta),\rho_j(\theta)$, which are $C^3$ in $\theta$ (implicit function theorem, $f\in C^4$) with derivatives polynomially bounded in
the row inputs. Put $x(\theta):=(\ell_i(\theta),\rho_j(\theta))_{i,j}$ (note $x(\theta^*)=x_0$, the frozen saddle at $s=0$), and
\[
\Theta_n(\theta):=\Big(\tfrac1n\sum_i\ell_i\ell_i^\top,\ \tfrac1p\sum_j\rho_j\rho_j^\top,\ \tfrac1p\sum_jg_j\rho_j^\top,\ \tfrac1n\sum_ih_i\ell_i^\top\Big)(\theta),\qquad
\Theta_\infty(\theta):=\E\,\Theta_n(\theta).
\]
By \cref{def:fp}, $\Theta_\infty(\theta^*)=\theta^*$.

\begin{lemma}[Reduction]\label{lem:reduction}
Let $x$ satisfy $\theta(x)\in\bar U$. Then $\nabla\Omega_{\rm aux}(x)=0$ if and only if $\theta(x)=\Theta_n(\theta(x))$ and $x=x(\theta(x))$.
Conversely, every fixed point $\theta\in\bar U$ of $\Theta_n$ gives a stationary point $x(\theta)$ with $\theta(x(\theta))=\theta$.
\end{lemma}

\begin{enumerate}[label=(C$_\infty$),nosep,leftmargin=*]
\item $I-D\Theta_\infty(\theta^*)$ is invertible (as a linear map on $\mathrm{Sym}_k\times\mathrm{Sym}_k\times\R^{k\times k}\times\R^{k\times k}$).
\end{enumerate}
\noindent This is a deterministic condition in dimension $k(k+1)+2k^2$; it is the limiting form of the capacitance condition for the
Hessian of $\Omega_{\rm aux}$ (the low-rank part of $\nabla^2\Psi_{\rm old}$ acts exactly through the collective variables). It can be
evaluated by Monte Carlo on the row problems (\texttt{capC.py}). For BEN with $K=3$ the spectral radius of $D\Theta_\infty(\theta^*)$ is
$0.665<1$ (\cref{tab:gordon}), so (C$_\infty$) holds there and the collective fixed point is even locally attracting.

\begin{proposition}[Gordon form]\label{prop:gordon}
Assume (A1)--(A3), $Q\succ0$ and (C$_\infty$). There is a neighbourhood $U'\subset\bar U$ of $\theta^*$ such that, with probability
tending to one, $\Theta_n$ has a unique fixed point $\theta_n\in U'$, $|\theta_n-\theta^*|=\Op(n^{-1/2})$, and
$x^\circ:=x(\theta_n)$ is the unique stationary point of $\Omega_{\rm aux}$ with $\theta(x^\circ)\in U'$. Moreover
$\norm{x^\circ-x_0}=\Op(1)$ and
\[
\Omega_{\rm aux}(x^\circ)=V(0)+n\,c_\star+\Op(\sqrt n)=V(1)+\Op(\sqrt n).
\]
\end{proposition}
\noindent The proofs of \cref{lem:psiold,lem:reduction,prop:gordon} are given in \cref{app:proofs-gordon}.

\begin{remark}[Scope of \cref{prop:gordon}]
The proposition is not used anywhere else; it only translates \cref{thm:main} into the language of the classical Gordon
auxiliary problem. Its two extra hypotheses are genuine: $Q\succ0$ is needed for $|L|,|R|$ to be smooth, and (C$_\infty$) is a
non-degeneracy condition of the auxiliary problem itself for which we know no general structural proof (it is the same
low-rank/capacitance structure that blocked the old interpolation route). The stationary point $x^\circ$ is unique only within
the collective neighbourhood $U'$; since $\Omega_{\rm aux}$ is not convex--concave, no global statement is made.
\end{remark}

\begin{remark}[The old interpolation and its capacitance]\label{rem:capacitance}
Consider the Gordon-type interpolation $\Omega_s=\sqrt s Z+\sqrt{1-s}\Psi_{\rm old}+f$. Near the stationary point its Hessian is a
Kronecker (bulk) part $\mathcal K_s=\nabla^2f-(1-s)\cS[M_0]+\sqrt s\cX$, with $M_0$ as in \cref{rem:mde}, plus a
low-rank part $U\mathcal C U^\top$. The low-rank part comes from the second derivatives of $|L|$ and $|R|$, and has rank $O(k^2)$. By
the Woodbury formula, given that $\mathcal K_s$ is invertible, the Hessian is invertible if and only if the \emph{capacitance matrix}
$I+\mathcal C\,U^\top\mathcal K_s^{-1}U$ is, and a uniform bound on its inverse needs a uniform bound on the inverse of the capacitance. A natural guess is that at $s=0$ the capacitance equals $I-\mathsf T$, where
$\mathsf T$ is the two-step map of \cref{rem:mde}. Then its invertibility would follow from
$r(\mathsf T)<1$. We tested this for ridge (\texttt{capac.py}), and the guess is false. The largest modulus of an eigenvalue of
$-\mathcal C\,U^\top\mathcal K_0^{-1}U$ is $0.424$, against $r(\mathsf T)=0.0076$, for $c_{\rm reg}=3$, and $0.619$ against
$0.057$ for $c_{\rm reg}=1$. The capacitance is still invertible: the smallest modulus of an eigenvalue of $I+\mathcal C\,U^\top\mathcal K_0^{-1}U$
is $0.813$ and $0.631$, respectively. Its spectrum, however, has no simple structure that we could control uniformly in $s$. This
motivated the frozen path, which has no low-rank part.
\end{remark}

\clearpage

\subsection{Proofs}\label{app:proofs-gordon}

\begin{proof}[Proof of \cref{lem:psiold}]
For $A=\Gamma^{1/2}\succ0$, differentiating $A^2=\Gamma$ gives $A\,dA+(dA)A=d\Gamma$, so $D(\Gamma^{1/2})[E]=\Sylv(A,E)$. The map
$X\mapsto AX+XA$ is self-adjoint for the Frobenius inner product and commutes with transposition, so $d\tr(M\Gamma^{1/2})=\ip{\Sylv(A,\sym M)}{d\Gamma}$. With
$d\Gamma_L=(dL^\top L+L^\top dL)/n$ and $M=\sqrt\alpha\,g^\top R=\sqrt\alpha\,p\,M_g$ this gives
$\nabla_L\tr(\sqrt\alpha g^\top R\Gamma_L^{1/2})=\tfrac2n\sqrt\alpha\,p\,L\Sylv(\Gamma_L^{1/2},\sym M_g)=2L\tilde S_L$; the other terms are analogous.
\end{proof}

\begin{proof}[Proof of \cref{lem:reduction}]
By \cref{lem:psiold} and row-separability of $f$, $\nabla\Omega_{\rm aux}(x)=0$ reads, row by row,
$\nabla f^L(\ell_i)+\Gamma_R^{1/2}h_i+2\tilde S_L(\theta(x))\ell_i=0$ and the analogous $R$-row equation: these are the stationarity
equations of the $\theta(x)$-row problems. By uniqueness of their saddle points, $x=x(\theta(x))$, and then $\theta(x)=\Theta_n(\theta(x))$
by definition of $\Theta_n$. The converse is the same computation read backwards.
\end{proof}

\begin{proof}[Proof of \cref{prop:gordon}]
\emph{Step 1 (uniform law of large numbers).} $\Theta_n$ and $D\Theta_n$ are averages of i.i.d.\ functions of $\theta$ that are $C^1$ on the
compact set $\bar U$ with integrable envelopes (polynomial in the row inputs). By the uniform law of large numbers for such families
(e.g.\ via a finite net and the Lipschitz bound), $\sup_{\bar U}\big(|\Theta_n-\Theta_\infty|+\norm{D\Theta_n-D\Theta_\infty}\big)\to0$ in
probability, and $|\Theta_n(\theta^*)-\theta^*|=\Op(n^{-1/2})$ by the variance bound for i.i.d.\ averages.

\emph{Step 2 (finite-dimensional inverse function theorem).} Let $G_n(\theta)=\theta-\Theta_n(\theta)$, $G_\infty$ likewise, and
$\beta:=\norm{DG_\infty(\theta^*)^{-1}}<\infty$ by (C$_\infty$). Choose $U'=\{|\theta-\theta^*|\le r\}\subset\bar U$ with
$\norm{DG_\infty(\theta)-DG_\infty(\theta^*)}\le1/(4\beta)$ on $U'$. On the event
$\{\sup_{U'}\norm{DG_n-DG_\infty}\le1/(4\beta)\}\cap\{|G_n(\theta^*)|\le r/(2\beta)\}$, whose probability tends to one, the map
$\theta\mapsto\theta-DG_\infty(\theta^*)^{-1}G_n(\theta)$ is a $\tfrac12$-contraction of $U'$ into itself. Its unique fixed point $\theta_n$
is the unique zero of $G_n$ in $U'$, and $|\theta_n-\theta^*|\le2\beta|G_n(\theta^*)|=\Op(n^{-1/2})$.

\emph{Step 3 (stationary point).} By \cref{lem:reduction}, $x^\circ=x(\theta_n)$ is stationary for $\Omega_{\rm aux}$ and is the only
stationary point with $\theta(x)\in U'$. Since $\theta\mapsto\ell_i(\theta)$ is Lipschitz on $U'$ with constants $\mathrm{Lip}_i$ having all
moments, $\norm{x^\circ-x_0}^2\le|\theta_n-\theta^*|^2\sum_r\mathrm{Lip}_r^2=\Op(n^{-1})\,\Op(n)=\Op(1)$.

\emph{Step 4 (value).} Along the segment $[x_0,x^\circ]$, $\theta(y)$ stays in $U'$ w.h.p.\ (it moves by $\Op(n^{-1/2})$). As
$\nabla\Omega_{\rm aux}(x^\circ)=0$, Taylor's formula gives $\Omega_{\rm aux}(x_0)-\Omega_{\rm aux}(x^\circ)=\frac12(x_0-x^\circ)^\top\nabla^2\Omega_{\rm aux}(\tilde y)(x_0-x^\circ)$ for
some $\tilde y$ on the segment. The full-rank part of $\nabla^2\Psi_{\rm old}$ is $2\tilde S\otimes I$, and the remaining (low-rank) part, obtained by
differentiating $\tilde S(\theta(y))$ and $\Gamma^{1/2}(y)$ through $\Gamma=L^\top L/n,\,R^\top R/p$ and $M_g,M_h$, has norm at most
$C(Q)(1+\norm{M_g}+\norm{M_h})\big(\norm L_F^2/n+\norm R_F^2/p+\norm g_F\norm L_F/p+\norm h_F\norm R_F/p\big)=\Op(1)$ (as $\norm{\tilde y}_F=\Op(\sqrt n)$ along $[x_0,x^\circ]$); these contribute $\Op(1)\norm{x_0-x^\circ}^2=\Op(1)$.
The Hessian of $f$ is block-diagonal over rows but not uniformly bounded (under (A1), $\max_r\norm{\nabla^2f_r}$ may grow with $n$), so we bound it
row by row. With $\mathrm{Lip}_r$ as in Step 3 and $\norm{\nabla^2f_r(\tilde y_r)}\le\norm{\nabla^2f_r(0)}+c_3\sup_{\theta\in U'}|x_r(\theta)|=:B_r$,
\[
\tfrac12\sum_r\norm{\nabla^2f_r(\tilde y_r)}\,|x_{0,r}-x^\circ_r|^2\le\tfrac12|\theta_n-\theta^*|^2\sum_r\mathrm{Lip}_r^2B_r=\Op(n^{-1})\,\Op(n)=\Op(1),
\]
since $\mathrm{Lip}_r^2B_r$ are i.i.d.\ over the rows of each side with finite mean ($\nabla^2f_r(0)$ has polynomial growth in the row input by (A1), and
$x_r(\theta)$ is the saddle of a row problem). Hence $|\Omega_{\rm aux}(x_0)-\Omega_{\rm aux}(x^\circ)|=\Op(1)$. Next,
$V(0)=\Omega_0(x_0)=\Psi_Q(x_0)+f(x_0)+\mathsf S(x_0)$, hence
\[
\Omega_{\rm aux}(x_0)-V(0)=\sqrt\alpha\tr\big(g^\top R(\Gamma_L^{1/2}-\hat A)\big)+\tr\big(h^\top L(\Gamma_R^{1/2}-\hat B)\big)-\mathsf S(x_0).
\]
At $s=0$ the rows are i.i.d., so $\Gamma(x_0)-Q=\Op(n^{-1/2})$; as $Q\succ0$ the square root is Lipschitz near $Q$, and
$\norm{g^\top R}_F\le\norm g_F\norm R_F=\Op(n)$, so the first two terms are $\Op(\sqrt n)$. Finally
$-\mathsf S(x_0)=-n\tr(S_L\Gamma_L)-p\tr(S_R\Gamma_R)=n\,c_\star+\Op(\sqrt n)$. The last equality in the statement follows from
\cref{thm:main} together with $\Var V(0),\Var V(1)\le Cn$ (\cref{lem:var}).
\end{proof}

\section{An exactly solvable cross-check: the regularised ridge action}\label{sec:ridge}

\subsection{The Galerkin action}
Let $\{\phi_l\}_{l<K}$ be the orthonormal Legendre basis of $L^2(0,T)$, $\Lambda_l(t)=\int_0^t\phi_l$,
$m_l=\int_0^T\phi_l$, $G_{lk}=\int_0^T\phi_l\Lambda_k$ (the Galerkin integration matrix, invertible) and
$\Lambda_T=(\Lambda_l(T))_l$. We consider ridge gradient flow $w'=-X^\top(Xw-y)-\lambda w$ with teacher $w^\star$ and labels
$y=Xw^\star+\eps$, and a regularised Galerkin Martin--Siggia--Rose (MSR) action built from it. Because $f$ is quadratic, this
problem is exactly solvable at finite $n$ (\cref{prop:svd}), and it serves as a test case in which every quantity of
\cref{thm:main} can be computed independently. In the coordinates
\[
L=(r,u)\in\R^{n\times2K},\qquad R=(z,\tilde w)\in\R^{p\times2K},\qquad \tilde w=aG^\top-w^\star m^\top ,
\]
($a$: coefficients of $w'$; $\tilde w$: coefficients of $w(t)-w^\star$) the action is $\tr(L^\top XR)+f$ with
\[
f^L(r,u)=-u\cdot(\eps m+r)-\tfrac\nu2|u|^2+\tfrac{c_{\rm reg}}2(|r|^2-|u|^2)+u\cdot b_2,
\]
\[
f^R(z,a)=z\cdot a+\lambda\,z\cdot aG^\top+\tfrac\varphi2(a\cdot\Lambda_T-w^\star)^2+\tfrac{c_{\rm reg}}2|aG^\top-w^\star m|^2-(D+\tfrac{c_{\rm reg}}2)|z|^2+z\cdot b_1,
\]
with row inputs $(\eps_i,b_{2,i})$ and $(w^\star_j,b_{1,j})$ Gaussian. Here $D,\nu,\varphi\ge0$ are the
noise/smoothing and terminal parameters of the MSR action and $c_{\rm reg}>0$ is a regulariser
(numerics: $T=2$, $\lambda=0.3$, $\sigma_\eps=0.5$, $D=\nu=0.5$, $\varphi=1$, $\alpha=2$, $K=3$). In the shifted
coordinates $(L,R)$ the bilinear term is exactly $\tr(L^\top XR)$, so the $X$-correlated source
$Xw^\star$ disappears and (A1) holds. Implementation: \texttt{galerkin.py}, fixed point \texttt{limit.py}.

For $c_{\rm reg}=D=\nu=\varphi=0$ and no sources, the stationarity equations in the dual variables $u$ and $z$ are the Galerkin
form of the dynamics: $r=X\tilde w-\eps m$ is the residual $Xw-y$, and $a+\lambda aG^\top+X^\top r=0$ is $w'+\lambda w+X^\top(Xw-y)=0$
tested against the $\phi_l$. The regularisation parameter $c_{\rm reg}>0$ (with $D,\nu,\varphi\ge0$) makes the action block-definite (\cref{prop:ridge-bd}).
They also give the dual variables a non-zero saddle value, so the saddle point of this action is in general \emph{not} the
gradient-flow trajectory. The results of this section are statements about this regularised action. Ridge gradient flow
itself is the BEN problem of \cref{sec:ben} with a quadratic loss, which needs no regularisation (\cref{rem:ridge-noreg}).

\subsection{Block-definiteness}
\begin{proposition}\label{prop:ridge-bd}
With min $=(r,\tilde w)$ and max $=(u,z)$, (A2) holds and (A3) holds with $\mu=c_{\rm reg}$. The fixed point exists, and $S\in\cP$; hence $\norm{H_s^{-1}}\le1/c_{\rm reg}$ for all $s$, all $X$ (in $(L,R)$ coordinates).
\end{proposition}
\begin{proof}
$\tr(L^\top XR)=r\cdot Xz+u\cdot X\tilde w$ pairs min with max. Row Hessians: $r$-block $c_{\rm reg}I$; $u$-block
$-(\nu+c_{\rm reg})I$; $z$-block $-(2D+c_{\rm reg})I$; $\tilde w$-block
$c_{\rm reg}I+\varphi G^{-\top}\Lambda_T\Lambda_T^\top G^{-1}\succeq c_{\rm reg}I$ (substitute $a=(\tilde w+w^\star m)G^{-\top}$).
All other second-order terms ($u\cdot r$, $z\cdot a$, $\lambda z\cdot aG^\top$) are min--max. The fixed point exists by \cref{prop:fp-exist}.
\end{proof}
\noindent Write $P_s$ and $-N_s$ for the min--min and max--max blocks of $H_s$, as in \cref{lem:B}. Numerically $\lambda_{\min}(P_s)=c_{\rm reg}$ and $\lambda_{\min}(N_s)=c_{\rm reg}+0.5$ exactly, and the
response signs are as predicted (\cref{tab:ridgebd}).

\subsection{Exact SVD reduction and deterministic equivalents}
Because $f$ is quadratic and acts identically on every row, the Hessian $H_s$ does not depend on $x$, and
with $X=U\Sigma V^\top$ the change of variables $L\mapsto U^\top L$, $R\mapsto V^\top R$ gives:

\begin{proposition}[SVD reduction]\label{prop:svd}
Let $\alpha\ge1$ (for $\alpha<1$ exchange the roles of $L$ and $R$), and let $\sigma_1,\dots,\sigma_p$ be the singular values of $X$. Then
$H_s\cong\bigoplus_{m\le p}H_s(\sigma_m)\oplus A_{L,s}^{\oplus(n-p)}$ with
$H_s(\sigma)=\begin{psmallmatrix}A_{L,s}&\sqrt s\sigma I\\\sqrt s\sigma I&A_{R,s}\end{psmallmatrix}\in\R^{4K\times4K}$,
$A_{L,s}=\nabla^2f^L+2(1-s)S_L$, $A_{R,s}=\nabla^2f^R+2(1-s)S_R$ (in $(L,R)$ coordinates).
Hence normalised partial traces of $H_s^{-1}$, and of $H_s^{-1}\mathfrak B_sH_s^{-1}$ for any row-block-diagonal
$\mathfrak B_s$ with identical blocks on all $L$-rows and on all $R$-rows, are linear statistics of the empirical singular-value law of $X$.
\end{proposition}
\noindent The proofs of \cref{prop:svd,prop:mp} are given in \cref{app:proofs-ridge}.

\begin{proposition}[Marchenko--Pastur identities; ridge]\label{prop:mp}
For all $\alpha>0$, let $\mu_{\rm MP}$ be the limiting law of the eigenvalues $\lambda$ of $X^\top X$ (Marchenko--Pastur,
\citealp{marchenko1967}: support $[(\sqrt\alpha-1)^2,(\sqrt\alpha+1)^2]$ for $\alpha\ge1$, plus an atom of mass $1-\alpha$ at $0$ for
$\alpha<1$). For all $s\in[0,1]$:
\[
\alpha^{-1}\!\int\![H_s(\sqrt\lambda)^{-1}]_{LL}\,d\mu_{\rm MP}(\lambda)+(1-\alpha^{-1})A_{L,s}^{-1}=\chi^0_L,\qquad
\int\![H_s(\sqrt\lambda)^{-1}]_{RR}\,d\mu_{\rm MP}(\lambda)=\chi^0_R,
\]
and the analogous averages of $H_s(\sigma)^{-1}B_sH_s(\sigma)^{-1}$ equal $Q_L$, $Q_R$ (with the corresponding $(1-\alpha^{-1})A_{L,s}^{-1}B_{s,L}A_{L,s}^{-1}$ term on the $L$-side; for $\alpha<1$, the atom at $0$ cancels $(1-\alpha^{-1})A_{L,s}^{-1}$ on the $L$-side and supplies $(1-\alpha)A_{R,s}^{-1}$ on the $R$-side). Here $B_s=B_f+(1-s)\cG(Q)$ is the
covariance of the row sources $\nabla\Omega_s(0)$, and $B_f$ is that of $\nabla f(0)$. In particular these deterministic quantities do not depend on $s$.
\end{proposition}
\begin{remark}[A deterministic route]\label{rem:mde}
\Cref{prop:mp} can also be approached through random-matrix deterministic equivalents. Let $A=\nabla^2f$, let $M_0$ be the
row-block-diagonal matrix with blocks $\chi^0_L$ on $L$-rows and $\chi^0_R$ on $R$-rows, and let $Y_0$ be the one with blocks
$Q_L$, $Q_R$. The matrix Dyson equation for $H_s^{-1}$, $M=(A-(1-s)\cS_d[M_0]-s\cS_d[M])^{-1}$, is solved by $M=M_0$, because
$(A-\cS_d[M_0])^{-1}=M_0$ is the fixed-point equation for $\chi^0$. The two-resolvent equation $Y=M_0B_sM_0+s\,M_0\cS_d[Y]M_0$ is
solved by $Y_0$, because $\cS_d[Y_0]=\cG(Q)$ and $M_0(B_f+\cG(Q))M_0=Y_0$ is the fixed-point equation for $Q$. Write $P_n=\chi^0_L$
and $P_p=\chi^0_R$. The solution of the two-resolvent equation is unique if the two-step map
$\mathsf T:\Gamma_L\mapsto\alpha P_nP_p\Gamma_LP_pP_n$ has spectral radius $r(\mathsf T)=\alpha\,r(P_pP_n)^2<1$. Numerically
$r(\mathsf T)=0.057$, $0.0076$, $0.0002$ for $c_{\rm reg}=1,3,10$ (\texttt{potential.py}). Identifying the Marchenko--Pastur
integrals with the solution of the Dyson equation is the standard subordination argument. The proof of \cref{prop:mp} avoids
this route, and the remark is not used elsewhere.
\end{remark}
\noindent \Cref{tab:ridgemp} confirms the reduction to $10^{-13}$, the response identity to $3\times10^{-8}$ and the
Gram identity to $10^{-8}$ (quadrature accuracy).

\subsection{Theorem for ridge}
\begin{theorem}\label{thm:ridge}
For the ridge action with $c_{\rm reg}>0$, the conclusions of \cref{thm:main} and \cref{cor:rowlaw} hold, with
$\norm{H_s^{-1}}\le1/c_{\rm reg}$ deterministically. In particular
$V(1)/n=V(0)/n+c_\star+\Op(n^{-1/2})$ with $c_\star=\tfrac12[\tr(\chi^0_RQ_L)+\tr(\chi^0_LQ_R)]$.
\end{theorem}

\subsection{Proofs}\label{app:proofs-ridge}

\begin{proof}[Proof of \cref{thm:ridge}]
By \cref{prop:ridge-bd}, (A2) and (A3) hold with $\mu=c_{\rm reg}$, and the fixed point exists with $S\in\cP$. (A1) holds as well: $f^L$ and $f^R$
are sums of row terms, they are quadratic in the row variables, so $c_3=c_4=0$, and the row inputs $(\eps_i,b_{2,i})$ and $(w^\star_j,b_{1,j})$ are
Gaussian and enter linearly, so $\partial_\xi\nabla_\ell f$ is constant and $\partial_\xi\nabla^2_\ell f=0$. Hence \cref{thm:main,cor:rowlaw} apply. The bound
$\norm{H_s^{-1}}\le1/c_{\rm reg}$ is \cref{thm:blockdef}.
\end{proof}

\begin{proof}[Proof of \cref{prop:svd}]
$\nabla^2f+(1-s)\cS_0$ acts as $L\mapsto LA_{L,s}$, $R\mapsto RA_{R,s}$, which commutes with $L\mapsto U^\top L$, $R\mapsto V^\top R$, while
$\tr(L^\top XR)=\tr((U^\top L)^\top\Sigma(V^\top R))=\sum_{m\le p}\sigma_m\,\hat\ell_m\cdot\hat\rho_m$, where $\hat\ell_m$, $\hat\rho_m$ are the rows of $U^\top L$, $V^\top R$; rows $\hat\ell_m$ with $m>p$ are uncoupled.
Partial traces are invariant under these rotations.
\end{proof}

\begin{proof}[Proof of \cref{prop:mp}]
Fix $s$. Since the row inputs of ridge have mean zero, the source vector $c_s=\nabla\Omega_s(0)$ in $(L,R)$ coordinates has
i.i.d.\ Gaussian rows, $\mathcal N(0,B_{s,L})$ on $L$-rows and $\mathcal N(0,B_{s,R})$ on $R$-rows, independent of $X$, and
$x_s=-H_s^{-1}c_s$. The law of $c_s$ is invariant under $L\mapsto U^\top L$, $R\mapsto V^\top R$. By \cref{prop:svd},
\[
\E\chi_L(H_s^{-1})=\E\int F_s\,d\mu_n+(1-\alpha^{-1})A_{L,s}^{-1},\qquad F_s(\lambda):=\alpha^{-1}[H_s(\sqrt\lambda)^{-1}]_{LL},
\]
where $\mu_n$ is the empirical eigenvalue distribution of $X^\top X$, and similarly for $\chi_R$ and for
$\E\Gamma_{L,R}(x_s)=\E\chi_{L,R}(H_s^{-1}\,\mathfrak B_s\,H_s^{-1})$ with $\mathfrak B_s=I_n\otimes B_{s,L}\oplus I_p\otimes B_{s,R}$ (conditioning
on $X$ and averaging over $c_s$ first). By \cref{prop:ridge-bd}, $\norm{H_s(\sigma)^{-1}}\le1/c_{\rm reg}$ for every real
$\sigma$, so $F_s$ and the analogous functions are bounded and continuous on $[0,\infty)$. Since $\mu_n\to\mu_{\rm MP}$ weakly
almost surely (Marchenko--Pastur), bounded convergence gives $\E\int F_s\,d\mu_n\to\int F_s\,d\mu_{\rm MP}$. On the other hand
\cref{thm:ridge} (i.e.\ \cref{thm:main}) gives $\E\chi(H_s^{-1})\to\chi^0$ and $\E\Gamma(x_s)\to Q$. The limits coincide, which
proves the identities for every $s\in[0,1]$. (Only convergence, not a rate, is needed.)
\end{proof}

\section{Further numerical results}\label{app:tables}

This appendix collects the tables referred to in \cref{sec:numerics}. Conventions are as stated there.

\begin{table}[!htbp]\centering\small
\caption{Crossing terms (\cref{lem:crossing}): RMS over 30 samples, $\kappa=8$, normalised observables. (\texttt{crosscheck.py})}\label{tab:crossing}
\begin{tabular}{rcccc}\toprule
$n$ & crossing (O1) & crossing (O2) & $C_1$ & first-order part (O1 / O2)\\\midrule
6 & $1.1\times10^{-2}$ & $5.3\times10^{-3}$ & $3.8\times10^{-4}$ & $0.15$ / $0.36$\\
12 & $3.4\times10^{-3}$ & $1.5\times10^{-3}$ & $1.7\times10^{-4}$ & $0.23$ / $0.39$\\
24 & $1.0\times10^{-3}$ & $1.2\times10^{-3}$ & $2.5\times10^{-5}$ & $0.06$ / $0.37$\\
48 & $1.0\times10^{-3}$ & $5.3\times10^{-4}$ & $3.7\times10^{-5}$ & $0.15$ / $0.37$\\\bottomrule
\end{tabular}
\end{table}

\begin{table}[!htbp]\centering\small
\caption{Ridge frozen path (\texttt{guerra2.py}); predicted $(V(1)-V(0))/n=c_\star$; gaps are $\min|\mathrm{eig}\,H_s|$ in the
original coordinates.}\label{tab:ridgefrozen}
\begin{tabular}{rrcccc}\toprule
$c_{\rm reg}$ & $p$ (seeds) & $(V(1)-V(0))/n$ & $c_\star$ & Gram dev.\ $s=0,\tfrac12,1$ & gap $s=0,\tfrac12,1$\\\midrule
3 & 40 (40) & $0.0361\pm0.0027$ & 0.0344 & 0.23 / 0.24 / 0.25 & 0.359 / 0.349 / 0.342\\
3 & 80 (10) & $0.0420\pm0.0023$ & 0.0344 & 0.20 / 0.20 / 0.21 & same\\
3 & 160 (10) & $0.0329\pm0.0020$ & 0.0344 & 0.14 / 0.14 / 0.14 & same\\
3 & 240 (6) & $0.0336\pm0.0022$ & 0.0344 & 0.10 / 0.10 / 0.09 & same\\
1 & 40 (40) & $0.1110\pm0.0051$ & 0.1028 & 0.23 / 0.24 / 0.27 & 0.402 / 0.346 / 0.322\\
1 & 80 (10) & $0.1170\pm0.0054$ & 0.1028 & 0.19 / 0.20 / 0.22 & same\\
1 & 160 (10) & $0.1041\pm0.0050$ & 0.1028 & 0.13 / 0.12 / 0.14 & same\\\bottomrule
\end{tabular}
\end{table}

\begin{table}[!htbp]\centering\small
\caption{Ridge block-definiteness in $(L,R)$ coordinates and response signs (\texttt{ridge\_bd.py}).}\label{tab:ridgebd}
\begin{tabular}{rcccccc}\toprule
$c_{\rm reg}$ & $\min_s\lambda_{\min}(P_s)$ & $\min_s\lambda_{\min}(N_s)$ & $\min_{s,\tau}$ gap & $(P_n)_{rr}$ & $(P_n)_{uu}$ & $(P_p)_{zz}$, $(P_p)_{\tilde w\tilde w}$\\\midrule
1 & 1.000 & 1.500 & 1.283 & $\ge0.500$ & $\le-0.342$ & $\le-0.065$, $\ge0.028$\\
3 & 3.000 & 3.500 & 3.123 & $\ge0.285$ & $\le-0.245$ & $\le-0.087$, $\ge0.035$\\
10 & 10.000 & 10.500 & 10.040 & $\ge0.098$ & $\le-0.093$ & $\le-0.068$, $\ge0.037$\\\bottomrule
\end{tabular}
\end{table}

\begin{table}[!htbp]\centering\small
\caption{Ridge SVD reduction and Marchenko--Pastur identities (\texttt{ridge\_blocks.py}, \texttt{ridge\_gram.py}).}\label{tab:ridgemp}
\begin{tabular}{rcccc}\toprule
$c_{\rm reg}$ & spectrum vs.\ union of blocks & $\max_s\norm{\mathfrak M_s-\mathfrak M_1}$ & $\max_s\norm{\Gamma^{\rm MP}_s-Q}$ & pencil margin\\\midrule
1 & $\le4\times10^{-14}$ & $2.7\times10^{-8}$ & $1.0\times10^{-8}$ & 3.39\\
3 & $\le5\times10^{-14}$ & $6.9\times10^{-9}$ & $4.6\times10^{-9}$ & 13.4\\
10 & $\le1.4\times10^{-13}$ & $7.8\times10^{-10}$ & $1.4\times10^{-9}$ & 112\\\bottomrule
\end{tabular}
\end{table}

\begin{table}[!htbp]\centering\small
\caption{BEN frozen path, $K=3$ (and $K=5$), fixed point from $2\times10^5$ Monte Carlo samples (\texttt{ben\_frozen.py}).
Sign pattern: $S_L|_{v_1}\preceq-0.007$, $S_L|_{v_2}\succeq0.030$, $S_R|_W\succeq0.310$, $S_R|_\rho\preceq-0.268$;
$|S_L+\chi^0_R/2|=4.3\times10^{-11}$, $|S_R+\alpha\chi^0_L/2|=5.6\times10^{-11}$. Block margin $=\mu=0.300$ at every saddle.}\label{tab:benfrozen}
\begin{tabular}{rrccc}\toprule
$K$ & $p$ (seeds) & $(V(1)-V(0))/n$ vs.\ $c_\star$ & Gram dev.\ $s=0,\tfrac12,1$ & response dev.\\\midrule
3 & 40 (20) & $0.105\pm0.011$ vs.\ 0.0957 & 0.27 / 0.24 / 0.22 & 0.011\\
3 & 80 (10) & $0.098\pm0.007$ vs.\ 0.0957 & 0.16 / 0.16 / 0.19 & 0.008\\
3 & 160 (12) & $0.104\pm0.007$ vs.\ 0.0957 & 0.13 / 0.13 / 0.14 & 0.006\\
5 & 40 (6) & $0.090\pm0.016$ vs.\ 0.0961 & 0.21 / 0.21 / 0.19 & 0.011\\
5 & 80 (6) & $0.090\pm0.015$ vs.\ 0.0961 & 0.14 / 0.17 / 0.18 & 0.010\\\bottomrule
\end{tabular}
\end{table}

\begin{table}[!htbp]\centering\small
\caption{Drift test (common random numbers, 12 seeds, $K=3$): with the correct Onsager coefficients the drift
vanishes as $n\to\infty$; with $S\mapsto\tfrac12S$ it is $O(1)$. (\texttt{ben\_frozen.py}, env.\ \texttt{ONS})}\label{tab:drift}
\begin{tabular}{lrcc}\toprule
Onsager & $p$ & Gram drift $\E[\Gamma_1-\Gamma_0]$ & response drift $\E[\chi_1-\chi_0]$\\\midrule
correct & 40 & $0.09\pm0.05$ & $0.0044\pm0.0017$\\
correct & 160 & $0.04\pm0.03$ & $0.0020\pm0.0007$\\
$\times0.5$ & 40 & $0.44\pm0.07$ & $0.257\pm0.002$\\
$\times0.5$ & 160 & $0.52\pm0.04$ & $0.259\pm0.001$\\\bottomrule
\end{tabular}
\end{table}

\begin{table}[!htbp]\centering\small
\caption{Ridge as BEN ($\kappa=0$), no $c_{\rm reg}$, no sources; $Q_L$ has rank 3 and $Q_R$ rank 2 (of 6). Block margin
$=\min(\lambda,1)=0.300$. Fixed-point solver residual $6\times10^{-5}$.}\label{tab:ridgeben}
\begin{tabular}{rcc}\toprule
$p$ & Gram drift & response drift\\\midrule
40 & $0.20\pm0.04$ & $0.008\pm0.006$\\
80 & $0.07\pm0.09$ & $0.007\pm0.002$\\
160 & $0.02\pm0.02$ & $0.005\pm0.001$\\\bottomrule
\end{tabular}
\end{table}

\begin{table}[!htbp]\centering\small
\caption{Uniform-in-$n$ Galerkin convergence (\cref{lem:galerkin}): relative $L^2(0,T)$ error of $w_K$ against the exact
gradient-flow ODE, no sources, mean of 2 seeds (\texttt{galben.py}).}\label{tab:galerkin}
\begin{tabular}{rccccc}\toprule
$p\backslash K$ & 3 & 5 & 7 & 9 & 12\\\midrule
20 & $7.5\times10^{-3}$ & $1.6\times10^{-4}$ & $2.4\times10^{-6}$ & $4.9\times10^{-8}$ & $2.7\times10^{-10}$\\
40 & $8.1\times10^{-3}$ & $2.3\times10^{-4}$ & $5.2\times10^{-6}$ & $1.4\times10^{-7}$ & $1.0\times10^{-9}$\\
80 & $7.5\times10^{-3}$ & $2.0\times10^{-4}$ & $4.0\times10^{-6}$ & $9.7\times10^{-8}$ & $6.6\times10^{-10}$\\
160 & $8.2\times10^{-3}$ & $2.3\times10^{-4}$ & $5.4\times10^{-6}$ & $1.6\times10^{-7}$ & $1.3\times10^{-9}$\\\bottomrule
\end{tabular}
\end{table}

\begin{table}[!htbp]\centering\small
\caption{Gordon auxiliary vs.\ frozen path at $s=0$ (BEN, $K=3$, 3 seeds; \texttt{match.py}). At $p=20$ Newton on
$\Omega_{\rm aux}$ failed for one seed. Direct check of (C$_\infty$) (\texttt{capC.py}, $10^5$ Monte Carlo rows, central differences,
$\dim\theta=114$): $\Theta_\infty(\theta^*)=\theta^*$ to $3.9\times10^{-3}$ (Monte Carlo level); the spectral radius of $D\Theta_\infty(\theta^*)$
is $0.665$ (eigenvalue closest to $1$: $0.305$), so $I-D\Theta_\infty(\theta^*)$ is invertible (smallest singular value $0.057$ in the
coordinates used).}\label{tab:gordon}
\begin{tabular}{rcccc}\toprule
$p$ & $(V_{\rm aux}-V(0))/n$ & $c_\star$ & $\norm{x^\circ-x_0}/\norm{x_0}$ & $\min|\mathrm{eig}\,\nabla^2\Omega_{\rm aux}|$\\\midrule
20 & $0.0952\pm0.0031$ & 0.0957 & 0.21 & 0.62\\
40 & $0.0952\pm0.0028$ & 0.0957 & 0.15 & 0.74\\
80 & $0.0921\pm0.0018$ & 0.0957 & 0.10 & 0.78\\\bottomrule
\end{tabular}
\end{table}

\begin{table}[!htbp]\centering\small
\caption{General regulariser $r(w)=\tfrac\lambda2w^2+\gamma(\sqrt{1+w^2}-1)$ with $\gamma=1$ (non-quadratic, strongly convex with $m_r=\lambda$), BEN
loss as before, $K=3$, $12$ seeds, fixed point from $10^5$ Monte Carlo samples with non-linear rows on both sides (\texttt{bengen.py}).
Drifts are $\E[\Gamma_1-\Gamma_0]$ and $\E[\chi_1-\chi_0]$ (relative, common random numbers). The block margin is the smallest of
$\lambda_{\min}(P)$, $\lambda_{\min}(N)$ at the saddles; theory: $\ge\mu=\min(\lambda,1/A)$.}\label{tab:general}
\begin{tabular}{rrcccc}\toprule
$\lambda$ & $p$ & $(V(1)-V(0))/n$ vs.\ $c_\star$ & Gram drift & response drift & block margin\\\midrule
0.3 & 40 & $0.0629\pm0.0056$ vs.\ 0.0511 & $0.089\pm0.043$ & $0.0070\pm0.0029$ & 0.442\\
0.3 & 80 & $0.0471\pm0.0044$ vs.\ 0.0511 & $0.023\pm0.017$ & $0.0035\pm0.0018$ & 0.425\\
0.3 & 160 & $0.0551\pm0.0041$ vs.\ 0.0511 & $0.039\pm0.032$ & $0.0032\pm0.0021$ & 0.408\\
0.05 & 40 & $0.0762\pm0.0068$ vs.\ 0.0620 & $0.104\pm0.047$ & $0.0097\pm0.0043$ & 0.131\\
0.05 & 80 & $0.0575\pm0.0053$ vs.\ 0.0620 & $0.023\pm0.018$ & $0.0046\pm0.0026$ & 0.126\\
0.05 & 160 & $0.0670\pm0.0048$ vs.\ 0.0620 & $0.046\pm0.034$ & $0.0045\pm0.0031$ & 0.116\\\bottomrule
\end{tabular}
\end{table}
\begin{table}[!htbp]\centering\small
\caption{Uniform stability of gradient flow (\cref{lem:gfstab}) for a merely convex problem: loss $\log\cosh(z-y)$ ($\ell''\to0$),
regulariser $\sqrt{1+w^2}-1$ ($r''\to0$), perturbed by $\eps=\delta$. Entries: $\sup_t|w_{\eps,\delta}-w_0|/(\sqrt p(\eps+\delta))$ and the same for
$v$ with $\sqrt n$; mean of 3 seeds (\texttt{gfstab.py}). The ratio is independent of both $\eps$ and $p$.}\label{tab:gfstab}
\begin{tabular}{rccc}\toprule
$p$ & $\eps=\delta=0.1$ & $0.03$ & $0.01$\\\midrule
50 & 0.037 / 0.238 & 0.039 / 0.238 & 0.039 / 0.238\\
200 & 0.047 / 0.259 & 0.049 / 0.259 & 0.049 / 0.259\\
800 & 0.044 / 0.249 & 0.046 / 0.249 & 0.046 / 0.249\\\bottomrule
\end{tabular}
\end{table}
\begin{table}[!htbp]\centering\small
\caption{Stochastic gradient descent via the masked causal MSR frozen path (\cref{thm:sgd}; \texttt{msrsgd.py}). Same model as
\cref{tab:nonconvex} ($M=6$, $\eta=0.2$, double-well $r$, Cauchy loss, $\alpha=2$, 40 seeds). Top: minibatch SGD, $\mathsf s_{t,i}$ i.i.d.\ Bernoulli$(b)$ with
$b=0.5$, step $\eta/b$ on the batch. Bottom: the same with i.i.d.\ Bernoulli$(0.8)$ feature masks $\mathsf c_{t,j}$, $p\le1600$. DMFT fixed points by induction
(residuals $1\times10^{-13}$, $8\times10^{-14}$), exactly causal; DMFT sign-flip fractions $0.2449$ and $0.2124$ (gradient descent: $0.2344$). Columns as in
\cref{tab:nonconvex}, for the masked fields $v_t=\mathsf c_t\odot w_t$, $\tilde u_t$ and their responses; the drifts are the largest over the $M\times M$ entries.}\label{tab:sgd}
\begin{tabular}{rcccccc}\toprule
$p$ & $C_v$ & $C_u$ & $G_v$ & $G_u$ & sign flips & train loss\\\midrule
\multicolumn{7}{l}{minibatch SGD, $b=0.5$}\\
100 & $.029\pm.018$ & $.026\pm.012$ & $.008\pm.011$ & $.021\pm.007$ & $+.002\pm.008$ & $-.0036\pm.0031$\\
400 & $.010\pm.011$ & $.022\pm.008$ & $.008\pm.007$ & $.012\pm.004$ & $-.004\pm.004$ & $+.0008\pm.0014$\\
1600 & $.004\pm.004$ & $.006\pm.002$ & $.003\pm.003$ & $.004\pm.002$ & $-.002\pm.002$ & $+.0014\pm.0007$\\
3200 & $.003\pm.005$ & $.003\pm.004$ & $.003\pm.002$ & $.002\pm.002$ & $+.003\pm.002$ & $+.0004\pm.0005$\\
\multicolumn{7}{l}{minibatch SGD, $b=0.5$, with feature masks, $q=0.8$}\\
100 & $.046\pm.020$ & $.041\pm.015$ & $.017\pm.009$ & $.016\pm.005$ & $+.008\pm.009$ & $-.0051\pm.0033$\\
400 & $.009\pm.006$ & $.023\pm.009$ & $.005\pm.005$ & $.013\pm.005$ & $-.003\pm.004$ & $+.0004\pm.0013$\\
1600 & $.008\pm.005$ & $.009\pm.003$ & $.006\pm.004$ & $.005\pm.002$ & $-.000\pm.002$ & $+.0008\pm.0007$\\\midrule
\multicolumn{7}{l}{$X$-dependent control $n^{-1}\norm{Xw_M}^2$, $p=100,400,1600$ (and $3200$):}\\
\multicolumn{7}{l}{\quad SGD: $-0.281\pm0.017$, $-0.290\pm0.010$, $-0.296\pm0.004$, $-0.287\pm0.003$;}\\
\multicolumn{7}{l}{\quad with feature masks: $-0.191\pm0.016$, $-0.210\pm0.009$, $-0.214\pm0.004$.}\\\bottomrule
\end{tabular}
\end{table}
\begin{table}[!htbp]\centering\small
\caption{Long-time limit of non-convex gradient descent (\cref{thm:longtime,prop:Scrit,rem:regimes-lt}; \texttt{longtime.py}). Squared loss,
$r''=m-(m+a)\operatorname{sech}^2(bw)$, $\eta=1/((\sqrt\alpha+2)^2+m)$, $3$ seeds per $p$. Columns: smallest Hessian eigenvalue at the limit point; steps
until $g_t<10^{-10}$ ($<400$: converged before $T_0=400$); the worst-case edge $\mathrm{AO}^*(\nu^\flat)$ at $T_0=400$ (empirical
proxy for $\nu_{T_0}$, $\delta=0.004$, $(\varrho/\delta)^2=2\cdot10^{-4}$); the number of runs satisfying both conditions of \cref{prop:Scrit}; and the sign-flip
fraction $\frac1p\#\{w_{0,j}w_{T,j}<0\}$ at $T=50,100,400,\infty$. The DMFT solution for the rigorous regime gives sign flips $0.5005,\ 0.5020,\ 0.5020$ at
$T=50,100,320$ and satisfies the criterion of \cref{prop:Scrit} on its own law (\cref{rem:regimes-lt}(a)).}\label{tab:longtime}
\resizebox{\textwidth}{!}{\begin{tabular}{llccccc}\toprule
regime & $p$ & $\lambda_{\min}(\nabla^2\Phi(w_\infty))$ & steps & $\mathrm{AO}^*(\nu^\flat)$ & criterion & sign flips at $T=50,100,400,\infty$\\\midrule
rigorous & 300 & $1.764\pm.099$ & $<400$ & $+0.393$ & 3/3 & $.4889,\ .4867,\ .4867,\ .4867$\\
$\alpha=8,m=6,a=3.5,b=4$ & 1200 & $1.643\pm.021$ & $<400$ & $+0.326$ & 3/3 & $.4711,\ .4719,\ .4717,\ .4717$\\
 & 2400 & $1.650\pm.034$ & $<400$ & $+0.356$ & 3/3 & $.4904,\ .4928,\ .4928,\ .4928$\\\midrule
stable & 300 & $1.367\pm.094$ & $<400$ & $-0.009$ & 1/3 & $.4900,\ .4933,\ .4933,\ .4933$\\
$\alpha=8,m=5,a=4,b=4$ & 1200 & $1.248\pm.035$ & $412\pm5$ & $-0.095$ & 0/3 & $.4689,\ .4717,\ .4717,\ .4717$\\
 & 2400 & $1.256\pm.036$ & $407\pm8$ & $-0.060$ & 0/3 & $.4894,\ .4929,\ .4931,\ .4931$\\\midrule
marginal & 300 & $0.070\pm.029$ & $4694\pm1907$ & $-0.490$ & 0/3 & $.4233,\ .4600,\ .4789,\ .4811$\\
$\alpha=2,m=1,a=1,b=2$ & 1200 & $0.026\pm.013$ & $14344\pm6659$ & $-0.465$ & 0/3 & $.4258,\ .4678,\ .4881,\ .5006$\\
 & 2400 & $0.013\pm.003$ & $21065\pm5403$ & $-0.468$ & 0/3 & $.4411,\ .4693,\ .4946,\ .5040$\\\bottomrule
\end{tabular}}
\end{table}

\clearpage
\section{Scripts}\label{app:scripts}
All scripts are Python 3 and use \texttt{numpy} and \texttt{scipy}, and in some cases \texttt{jax} for automatic differentiation
\citep{harris2020array,2020SciPy-NMeth,jax2018github}. They are in \texttt{scripts/}\footnote{\url{https://github.com/DBosch0/Gaussian-Comparison-Formalization/tree/master/python}.}; run them from that directory (several scripts load others with \texttt{exec}). Logs of the runs
reported above are in \texttt{results/}.
\begin{longtable}{>{\ttfamily}p{3.3cm}p{11.5cm}}\toprule
\normalfont file & purpose / claim supported\\\midrule
galerkin.py & Ridge Galerkin MSR action $f$, coordinate map $(L,R)$; the old $|L|,|R|$ interpolation.\\
limit.py & Ridge decoupled fixed point (\cref{def:fp}) via the Sylvester form.\\
guerra2.py & Ridge frozen path at finite $n$: value, Gram deviation, gaps (\cref{tab:ridgefrozen}).\\
ridge\_bd.py & Block-definiteness constants and response signs (\cref{prop:ridge-bd}, \cref{tab:ridgebd}).\\
ridge\_blocks.py & SVD reduction and $s$-independence of MP responses (\cref{prop:svd,prop:mp}).\\
ridge\_gram.py & MP-level Gram identity and the pencil criterion (\cref{tab:ridgemp}).\\
potential.py & Scalarised potential, $r(\mathsf T)$ (positivity lemma, \cref{prop:mp}).\\
Ktrans.py, capac.py & Old interpolation: transformed margins and the capacitance test (\cref{rem:capacitance}).\\
bencore.py & BEN constants, $\psi^*$, Legendre basis; env.\ \texttt{KAP}, \texttt{SRCSCALE}.\\
limit\_ben.py & BEN decoupled fixed point by Monte Carlo (batched Newton).\\
ben.py & BEN saddle $=$ gradient flow, value $0$.\\
ben\_frozen.py & BEN frozen path: values, Gram/response deviations, drift test, block margins (\cref{tab:benfrozen,tab:drift,tab:ridgeben}); env.\ \texttt{ONS}.\\
idcheck.py, idagg.py & Monte Carlo verification of the exact identities (\cref{tab:identities}).\\
crosscheck.py & Scaling of crossing terms (\cref{tab:crossing}).\\
galben.py & Galerkin vs.\ exact gradient flow, uniformity in $n$ (\cref{tab:galerkin}).\\
match.py & Gordon auxiliary vs.\ frozen path (\cref{tab:gordon}).\\
capC.py & Direct Monte Carlo check of (C$_\infty$): Jacobian of $\Theta_\infty$ at $\theta^*$ (\cref{tab:gordon}).\\
bengen.py & General convex regulariser (non-linear $R$-rows): fixed point, frozen path, drifts, observable comparison including
negative controls (\cref{tab:general,tab:observables}); env.\ \texttt{GAMMA}, \texttt{LAMR}.\\
gfstab.py & Uniform-in-$n$ stability of gradient flow under regularisation of a merely convex problem (\cref{tab:gfstab}).\\
msrgd.py & Non-convex gradient descent: causal DMFT fixed point by induction, MSR frozen path, drifts of correlation and response
functions, observables and controls (\cref{tab:nonconvex}).\\
msrsgd.py & Stochastic gradient descent with rank-one data masks (minibatches, feature subsets): masked causal DMFT, MSR frozen
path, drifts and observables (\cref{tab:sgd}).\\
aostar.py & Worst-case Gordon Hessian edge $\mathrm{AO}^*(\nu)$ of \cref{lem:gedge} (with sanity checks).\\
longtime.py, scan2\_lt.py & Long-time regimes, criterion of \cref{prop:Scrit}, double-limit observables (\cref{tab:longtime}).\\
dmft\_long.py & Long-time DMFT by a forward causal pass; the criterion of \cref{prop:Scrit} evaluated on the DMFT law (\cref{rem:regimes-lt}).\\
flipcheck.py & Seed-to-seed spread of the finite-$n$ long-time observables, compared with the DMFT values (\cref{rem:regimes-lt}).\\
runs2.sh, idrun.sh & Batch scripts: drift, ridge-as-BEN and $K=5$ runs; identity check.\\\bottomrule
\end{longtable}
Typical commands:
\begin{itemize}[nosep]
\item \texttt{python3 guerra2.py 160 3 10}
\item \texttt{python3 ben\_frozen.py 3 200000 40,80,160 10}
\item \texttt{ONS=0.5 python3 ben\_frozen.py 3 200000 40,160 12}
\item \texttt{KAP=0 SRCSCALE=0 python3 ben\_frozen.py 3 200000 40,80,160 8}
\item \texttt{SRCSCALE=0 python3 galben.py 3,5,7,9,12 20,40,80,160 2}
\item \texttt{python3 match.py 20,40,80 3}
\item \texttt{sh idrun.sh}\quad(four parallel batches of \texttt{idcheck.py}, then \texttt{idagg.py})
\item \texttt{KAP=8 python3 crosscheck.py 24 30}
\item \texttt{python3 capC.py 3 100000}\quad(needs the cached BEN fixed point)
\item \texttt{python3 bengen.py 3 100000 40,80,160 12}
\item \texttt{LAMR=0.05 python3 bengen.py 3 100000 40,80,160 12}
\item \texttt{python3 gfstab.py 50,200,800}
\item \texttt{python3 msrgd.py 6 100,400,1600,3200 40}
\item \texttt{python3 msrsgd.py 6 0.5 1.0 100,400,1600 40}
\item \texttt{python3 msrsgd.py 6 0.5 1.0 3200 40}
\item \texttt{python3 msrsgd.py 6 0.5 0.8 100,400,1600 40}
\item \texttt{python3 aostar.py};\quad \texttt{python3 longtime.py 3};\quad \texttt{python3 dmft\_long.py 320 40000 1000}
\item \texttt{python3 flipcheck.py}
\end{itemize}
The BEN fixed point is cached in \texttt{benlim\_K*\_M*\_kap*\_src*.npz} (about 3--8 minutes to recompute).

\end{document}